\documentclass[11pt,a4paper]{article}

\usepackage{fancyhdr}

\usepackage{amsmath,mathtools}

\usepackage{bm}
\usepackage{esint}
\usepackage{amsfonts}
\usepackage{amsthm}
\usepackage{amssymb}
\usepackage{amsbsy}
\usepackage{verbatim}
\usepackage{graphicx}
\usepackage{subfig}
\usepackage{url}
\usepackage{mathrsfs}
\usepackage[hmargin = 1in,vmargin=.75in]{geometry}
\usepackage{color}
\usepackage{amstext}

\usepackage{enumerate}

\usepackage{prettyref}
\usepackage{hyperref}
\hypersetup{
    colorlinks = true,
}
\newif\ifshowrevisions
\showrevisionstrue
\hypersetup{hidelinks}
\usepackage{booktabs}  %
\usepackage{natbib}

\font\msbm=msbm10

\numberwithin{equation}{section}

\theoremstyle{plain}
\newtheorem{theorem}{Theorem}[section]
\newtheorem{lemma}[theorem]{Lemma}
\newtheorem{corollary}[theorem]{Corollary}

\newtheorem{definition}{Definition}[section]

\def\mathbb#1{\hbox{\msbm{#1}}}

\newcommand{\be}{\boldsymbol{e}}

\newcommand{\bg}{\boldsymbol{g}}

\newcommand{\bu}{\boldsymbol{u}}
\newcommand{\bv}{\boldsymbol{v}}

\newcommand{\bx}{\boldsymbol{x}}
\newcommand{\by}{\boldsymbol{y}}
\newcommand{\bz}{\boldsymbol{z}}

\newcommand{\BA}{\boldsymbol{A}}

\newcommand{\BC}{\boldsymbol{C}}
\newcommand{\BD}{\boldsymbol{D}}
\newcommand{\BE}{\boldsymbol{E}}

\newcommand{\BG}{\boldsymbol{G}}
\newcommand{\BH}{\boldsymbol{H}}
\newcommand{\BI}{\boldsymbol{I}}

\newcommand{\BK}{\boldsymbol{K}}

\newcommand{\BM}{\boldsymbol{M}}

\newcommand{\BQ}{\boldsymbol{Q}}
\newcommand{\BR}{\boldsymbol{R}}
\newcommand{\BS}{\boldsymbol{S}}

\newcommand{\BT}{\boldsymbol{T}}
\newcommand{\BU}{\boldsymbol{U}}
\newcommand{\BV}{\boldsymbol{V}}
\newcommand{\BW}{\boldsymbol{W}}
\newcommand{\BX}{\boldsymbol{X}}
\newcommand{\BY}{\boldsymbol{Y}}
\newcommand{\BZ}{\boldsymbol{Z}}

\newcommand{\BOmega}{\boldsymbol{\Omega}}

\newcommand{\bvarphi}{\boldsymbol{\varphi}}
\newcommand{\bxi}{\boldsymbol{\xi}}

\newcommand{\BPhi}{\boldsymbol{\Phi}}

\newcommand{\BGamma}{\boldsymbol{\Gamma}}

\newcommand{\BDelta}{\boldsymbol{\Delta}}

\newcommand{\bpsi}{\boldsymbol{\psi}}

\newcommand{\beps}{\boldsymbol{\eps}}

\newcommand{\RR}{\mathbb{R}}

\newcommand{\bzero}{\boldsymbol{0}}

\newcommand{\BLambda}{\boldsymbol{\Lambda}}
\newcommand{\BSigma}{\boldsymbol{\Sigma}}
\newcommand{\A}{\mathcal{A}}

\newcommand{\PP}{\mathcal{P}}

\newcommand{\pa}{\partial}

\newcommand{\I}{\boldsymbol{I}}
\newcommand{\reals}{{\mathbb{R}}}

\newcommand{\lag}{\langle}
\newcommand{\rag}{\rangle}

\newcommand{\ls}{\left[} 
\newcommand{\rs}{\right]} 
\newcommand{\lc}{\left\{} 
\newcommand{\rc}{\right\}} 

\newcommand{\eps}{\epsilon}

\newcommand*\diff{\mathop{} \mathrm{d}}
\DeclareMathOperator{\Tr}{Tr}

\DeclareMathOperator{\rgrad}{grad}
\DeclareMathOperator{\D}{D}

\DeclareMathOperator{\Proj}{Proj}
\DeclareMathOperator{\Hess}{Hess}
\DeclareMathOperator{\Real}{Re}

\DeclareMathOperator{\Cov}{Cov}
\DeclareMathOperator{\Var}{Var}

\DeclareMathOperator{\E}{\mathbb{E}}

\DeclareMathOperator{\diag}{diag}
\DeclareMathOperator{\ddiag}{ddiag}

\DeclareMathOperator{\SNR}{SNR}
\DeclareMathOperator{\sign}{sign}

\DeclareMathOperator{\St}{St}
\DeclareMathOperator{\Gr}{Gr}
\DeclareMathOperator{\Span}{span}

\DeclareMathOperator{\Od}{O}
\DeclareMathOperator{\Ran}{Ran}

\DeclareMathOperator{\Skew}{skew}
\DeclareMathOperator{\Sym}{sym}

\DeclareMathOperator{\blkdiag}{blkdiag}
\DeclareMathOperator{\argmin}{argmin}

\newcommand{\BSeig}{\widehat{\BS}^{\rm eig}}
\newcommand{\BSeigloo}{\widehat{\BS}^{\rm eig (i)}}
\newcommand{\BSeigloot}{\widehat{\BS}^{\rm eig (i) \top}}
\newcommand{\BSeigt}{\widehat{\BS}^{{\rm eig}\top}}

\newcommand{\BZeig}{\widehat{\BZ}^{\rm eig}}

\newcommand{\oinorm}[1]{{\left\vert \left\vert \left\vert #1 \right\vert \right\vert \right\vert}}

\renewcommand{\Pr}{\mathbb{P}}

\DeclareMathOperator{\rank}{rank}

\DeclareTextSymbolDefault{\textasteriskcentered}{OMS}
\DeclareTextSymbolDefault{\textdagger}{OMS}
\DeclareTextSymbolDefault{\textbullet}{OMS}
\begin{document}
\title{\bf High-Order Perturbation and Inference for Low-Rank Models: A Unified and Deterministic Framework
}
\author{Ziliang Samuel Zhong\thanks{Center for Data Science, NYU Shanghai, Shanghai, China. S.L. and Z.S.Z. are supported partly by the National Key R\&D Program of China, Project Number 2021YFA1002800, National Natural Science Foundation of China (NSFC) Grants No.~12571105 and No.~12001372, Science and Technology Commission of Shanghai Grants No.~24QA2706200 and No.~24ZR1455300, Shanghai Municipal Education Commission (SMEC) via Grant 0920000112, and the NYU Shanghai Boost Fund. Z.S.Z. is also supported by the NYU Shanghai Ph.D. fellowship.}\textsuperscript{~}\thanks{Center for Data Science, New York University.}\quad Shuyang Ling$^*$}
\maketitle

\begin{abstract}
Low-rank models arise in a wide range of problems, including principal component analysis, the Procrustes problem, and low-rank matrix recovery. Many such problems can be formulated as the minimization of a nonconvex empirical objective over a matrix manifold, where the objective admits a decomposition into population and perturbation components. Classical perturbation theory primarily studies the estimation error, namely, how close an empirical global minimizer is to its population counterpart. In many scientific applications, a finer characterization of the estimator, particularly its distribution which corresponds to the exact leading perturbation term, is essential for statistical inference and uncertainty quantification.

We develop a unified framework for characterizing the distributions of low-rank estimators through a single Riemannian Newton step at the population minimizer, using the population Hessian. The core result is deterministic and applies to a broad class of optimization problems on matrix manifolds. It provides a high-order expansion of the empirical minimizer with an explicit bound on the residual in terms of local curvature and the size of the perturbation. We apply the framework to principal component analysis, singular vector estimation, the orthogonal Procrustes problem, and low-rank matrix sensing. For eigenvectors, singular vectors, and polar factors, a single Riemannian Newton step recovers the leading terms in classical perturbation expansions with explicit second-order residual bounds. For matrix sensing, we derive a deterministic and non-asymptotic expansion of the jointly aligned factors of the matrix LASSO estimator and recover the classical matrix estimation rate under Gaussian sensing, up to condition number and logarithmic factors.
%
\end{abstract}



\tableofcontents

\section{Introduction}

Low-rank structure is fundamental in statistics, signal processing, numerical linear algebra, and data science. It underlies principal component analysis and spectral estimation~\cite{BDWW22,BBP05,FWWZ19,J01,PWBM18}, orthogonal Procrustes and synchronization problems~\cite{S66,GD04,S11,L22b,L23a}, and low-rank matrix sensing and completion~\cite{CR09,CT10,RFP10,CP11,NW11}, among many other examples. In a broad class of these problems, the parameter of interest is naturally represented by a point on a matrix manifold or a quotient manifold, and the estimator is defined by a nonlinear, often nonconvex, optimization problem
\[
\widehat{\BX}\in\argmin_{\BX\in\mathcal M} f(\BX),
\]
where $\mathcal M$ denotes the relevant parameter manifold.

Two distinct questions arise in the analysis of such estimators. The first is stability: how far can the estimator move when the data or the objective is perturbed? Classical perturbation theory answers this question by bounding an estimation error at the scale
\[
d(\widehat{\BX},\BX^{\star})\lesssim \mathrm{SNR}^{-1}, 
\]
where the signal-to-noise ratio $\SNR$ depends on the model and may involve the noise level or the sample size.
The second is fluctuation: what is the leading perturbation term of the estimator, and how accurately does it approximate the full estimation error? This finer question is essential for distributional approximation, bias analysis, hypothesis testing, and uncertainty quantification. A norm bound between $\widehat{\BX}$ and $\BX^{\star}$ alone does not identify the random fluctuation of $\widehat{\BX}$. For inference, one often seeks a linear representation in local coordinates of the form
\begin{equation}\label{eq:intro-generic-expansion}
R_{\BX^{\star}}^{-1}(\widehat{\BX})
={\cal L}(\BDelta)+\BR,
\qquad
\|\BR\|\lesssim \mathrm{SNR}^{-2},
\end{equation}
where $R_{\BX^{\star}}$ is a local retraction, ${\cal L}(\BDelta)$ is an explicit linear function of the effective perturbation $\BDelta$, and the residual is of second order in the perturbation.

The following four problems illustrate the common geometric structure considered in this paper.

\paragraph{Eigenspace estimation.}
Let $\BA=\BA^{\star}+\BDelta$ be a perturbed symmetric matrix. The top-$k$ eigenspace can be formulated as an optimization problem over the Grassmann manifold:
\begin{equation}\label{eq:top-k}
\begin{aligned}
\min & \quad f(\BU):=-\frac{1}{2}\langle \BA,\BU\BU^{\top}\rangle\\
{\rm s.t.} & \quad \BU^{\top}\BU=\I_k.
\end{aligned}
\end{equation}

\paragraph{Singular vector estimation.}
For a rectangular matrix $\BA=\BA^{\star}+\BDelta$, the leading left and right singular frames solve
\begin{equation}\label{eq:top-k-svd}
\begin{aligned}
\min & \quad f(\BU,\BV):=-\langle \BA,\BU\BV^{\top}\rangle\\
{\rm s.t.} & \quad \BU^{\top}\BU=\BV^{\top}\BV=\I_k.
\end{aligned}
\end{equation}
The simultaneous orthogonal ambiguity in $(\BU,\BV)$ leads naturally to a quotient of a product of Stiefel manifolds. 

\paragraph{Polar factor estimation.}
The orthogonal polar factor of a full-column-rank matrix, equivalently the solution of the orthogonal Procrustes problem below, is obtained from
\begin{equation}\label{eq:polar}
\begin{aligned}
\min & \quad f(\BX):=-\langle \BA,\BX\rangle\\
{\rm s.t.} & \quad \BX^{\top}\BX=\I_n,\qquad \BX\in\RR^{m\times n},
\end{aligned}
\end{equation}
where $\BA=\BA^{\star}+\BDelta$ and $m\geq n$. This estimator plays a central role in orthogonal group synchronization.

\paragraph{Low-rank matrix sensing.}
Beyond additive matrix perturbations, the same template applies to estimators driven by random linear measurements. Let $\A:\RR^{m\times n}\to\RR^N$ be a linear sensing operator. We observe $\by=\A(\BZ^{\star})+\beps$,  where $\BZ^{\star}$ is a rank-$k$ signal. To estimate $\BZ^{\star}$ from $\A$ and $\by$, it is natural to consider the factorized matrix LASSO:
\begin{equation}\label{eq:intro-sensing}
\min_{\BU,\BV}\quad f(\BU,\BV)
:=\frac{1}{2}\left\|\A(\BU\BV^{\top})-\by\right\|^2
+\frac{\lambda}{2}\Big(\|\BU\|_F^2+\|\BV\|_F^2\Big).
\end{equation}
Locally, we work on the balanced factor manifold $\{(\BU,\BV):\BU^{\top}\BU=\BV^{\top}\BV\succ0\}$ modulo a simultaneous orthogonal transformation. 

Although these four problems are usually analyzed by rather different tools in the existing literature, their objectives share the decomposition
\[
f=f^{\star}+f^{\BDelta},
\]
where $f^{\star}$ is a population or unperturbed objective with minimizer $\BX^{\star}$ and $f^{\BDelta}$ contains the perturbation. This common structure suggests the following question:
\begin{align*}
&\emph{Can one develop a general perturbation framework for manifold-constrained estimators}\\
&\quad \emph{that identifies the leading fluctuation and controls the residual explicitly at second order?}
\end{align*}

We answer this question through a one-step Riemannian Newton principle. Let
\[
\widehat{\BY}:=R_{\BX^{\star}}^{-1}(\widehat{\BX})\in T_{\BX^{\star}}\mathcal M
\]
denote the local tangent representation of the perturbed minimizer. Using the population Hessian, we define the Newton step at the population minimizer by
\[
\BY^{\star}:=-\left[\Hess f^{\star}(\BX^{\star})\right]^{-1}
\rgrad f(\BX^{\star}) = -\left[\Hess f^{\star}(\BX^{\star})\right]^{-1}
\rgrad f^{\BDelta}(\BX^{\star}), 
\]
where $\rgrad f^{\star}(\BX^{\star})=0$. For additive matrix perturbations, under the curvature and regularity conditions specified below, our master theorem gives a deterministic estimate of the form
\begin{equation}\label{eq:intro-newton-step}
\widehat{\BY}=\BY^{\star}+\BR,
\qquad
\|\BY^{\star}\|_F \leq C_0 \SNR^{-1},
\qquad 
\|\BR\|_F\leq C_{\rm loc}\SNR^{-2},
\end{equation}
where $C_0$ and $C_{\rm loc}$ may depend on the rank and conditioning of the signal. We make these dependences explicit in the applications. 

An interesting consequence of this framework is that the classical leading perturbation terms for eigenvectors, singular vectors, and polar factors admit a common interpretation through a single Riemannian Newton step. Moreover, the same argument provides
explicit nonasymptotic control of the approximation error. From this perspective, classical matrix perturbation theory can be understood through the local geometry of the underlying optimization problems. This observation naturally extends the scope of our analysis to a broader family of manifold-constrained estimators for which no explicit spectral representation is
available, as illustrated by low-rank matrix sensing.
Thus the leading error is obtained by applying the inverse population Hessian to the negative perturbation gradient. The one-step Newton point is used only as an analytical surrogate initialized at the unknown population minimizer. The deterministic nature of the bound makes it  suitable for high-dimensional inference.

\subsection{Related work}

Our framework applies to problems in which a hidden parameter on a manifold is recovered by minimizing a nonconvex objective. We briefly review the results most closely related to our analysis of eigenvectors, singular vectors, polar factors, and low-rank matrix sensing.

\paragraph{Classical matrix perturbation theory.}

Perturbation theory for eigenvalues, invariant subspaces, singular values, and singular subspaces has a long history. Foundational references include Kato's operator-theoretic framework, the Davis--Kahan theorem, Wedin's theorem, and the monograph of Stewart and Sun~\cite{K66,DK70,W72,SS90,S98}. Higher-order expansions have been developed for eigenvectors and spectral projectors~\cite{ED10,KL16,FWWZ19,X21}. In particular, Fan et al.~\cite[Lemma 8]{FWWZ19} give the same first-order term for the Procrustes-aligned eigenspace as in Theorem~\ref{thm:eigen}, with a Frobenius remainder of order $\sqrt{k}\SNR^{-2}$ where $\SNR$ depends on the spectral gap and noise strength. Applying their result to the symmetric dilation of $\BA$ also gives a common alignment of the left and right singular frames: the top eigenvectors are obtained by stacking the two frames. Our derivation identifies the corresponding Newton direction directly on the quotient manifold.

The first-order perturbation formulas for singular vectors and second-order expansions for the SVD and its truncation appear in~\cite{LLM08,V94,VCR21}. The perturbation bounds and conditioning for the polar decomposition have been studied in~\cite{H86,KL91,M93,L95}; see also~\cite{GL17} for the Fr\'echet derivative and~\cite{AJP20} for related Procrustes bounds.

\paragraph{Spectral inference and refined probabilistic analysis.}
In random matrix models, spectral analysis goes well beyond operator-norm stability. The distributions of sample eigenvalues and eigenvectors in spiked models, normal approximations for singular subspaces, and entrywise or blockwise eigenvector perturbation have been studied extensively~\cite{J01,BBP05,BN11,BDWW22,W15,KX16,X21,YCF24,AFWZ20,CCFM21}. The work~\cite{CTP19} studies Procrustes-aligned singular subspaces in the two-to-infinity norm. Leave-one-out arguments are particularly effective for entrywise and blockwise guarantees in community detection, synchronization, and related models~\cite{AFWZ20,DLS21,L22b}. Xie and Zhang~\cite{XZ25} derive an explicit second-order term in entrywise eigenvector expansions. For orthogonal group synchronization, Zhang~\cite{Z24} establishes exact minimax optimality of the spectral method under incomplete observations, while~\cite{ZL25} derive blockwise distributional approximations under complete observations.  Our deterministic expansion is complementary: it identifies the leading linear term via a single Riemannian Newton step before a noise distribution is imposed and leaves the model-specific probability estimates to a separate step.

\paragraph{Low-rank matrix recovery.}
Low-rank recovery from incomplete or indirect observations has been studied through nuclear-norm relaxation and nonconvex factorization. Convex methods provide exact-recovery, oracle, and minimax guarantees for matrix completion and matrix sensing~\cite{CR09,CT10,RFP10,CP11,NW11}, while nonconvex formulations have been analyzed from the viewpoints of recovery error, local convergence, and global landscape geometry~\cite{TBS+16,CW15,ZL15,WZG17,GJZ17,BNS16,CLC19}. Most of this literature addresses sample complexity, optimization, or estimation rates rather than a finite-sample linear representation of the factor estimator.
There is also a growing literature for the statistical inference in low-rank recovery. Examples include uncertainty quantification for noisy matrix completion~\cite{CFM+19}, limiting distributions for iterative hard thresholding~\cite{CK18}, and confidence regions for singular subspaces in matrix regression~\cite{X19}. The work~\cite{B24} uses a Riemannian formulation to establish asymptotic normality for generalized low-rank sensing with a positive semidefinite target. For symmetric Gaussian matrix sensing, the work~\cite{AV25} relates nonconvex and convex estimators to hard and soft thresholding, respectively, through the concentration of Lipschitz functions. Our matrix-sensing theorem gives a deterministic finite-sample expansion for the jointly aligned factors of a rectangular matrix under the restricted isometry property (RIP), with an explicit leading term and residual bound. Asymptotic or non-asymptotic distributional approximations can then be derived from the effective-noise term. The same general framework can be extended to derive the leading error term of the global minimizer for other low-rank matrix recovery problems.
%

\paragraph{One-step estimation and inference on manifolds.}
Classical one-step estimation approximates an estimator by a Newton or scoring correction and is central to asymptotic efficiency theory in Euclidean parameter spaces~\cite{H67,VDV20}. For smooth estimating equations in Euclidean space, Kuchibhotla~\cite[Theorem~2.2]{K18} gives a deterministic bound on the error of one Newton step. Riemannian optimization provides the geometric language of gradients, Hessians, and retractions on manifolds~\cite{AMS08,B23}. Recent works develop asymptotic efficiency and high-order inference directly on manifolds~\cite{HZ25,SLL25}.

\paragraph{Contributions.}
Our analysis relates the sensitivity of a matrix computation to the curvature of its variational formulation. In each eigendirection of the population Hessian, the Newton equation divides the corresponding component of the negative perturbation gradient by the curvature in that direction. The eigenvalue gaps in eigenvector perturbation and the sums and differences of singular values in SVD perturbation are precisely such curvatures. The same Newton equation identifies the leading perturbation even when the estimator has no closed-form spectral representation. To control the error, we compare the objective values at the empirical minimizer and the retracted Newton step. 
The main contributions of this paper are summarized as follows.
\begin{enumerate}
\item \emph{\bf A deterministic one-step Riemannian Newton theorem.}
We establish a non-asymptotic perturbation theorem for smooth manifold-constrained estimators. It compares the exact perturbed minimizer with one-step Newton iteration using the population Hessian and gives an explicit bound on the discrepancy. The theorem is deterministic and distribution-free, and applies to various statistical models. 

\item \emph{\bf Spectral and polar estimators.}
For eigenspaces, one Riemannian Newton step gives the leading perturbation of the aligned eigenvectors under deterministic perturbations. For the SVD, we consider the jointly aligned left and right singular vectors and identify three components in the leading error term: off-subspace motion, left-null-space motion, and the skew-symmetric component due to the alignment of the two frames. For the orthogonal polar factor, we combine the expansions of the left and right singular frames. We then use this result to derive a distributional expansion for orthogonal group synchronization with incomplete and noisy measurements. In these three problems, we bound the remainder at the $\SNR^{-2}$ scale, with explicit dependence on rank and conditioning. 

\item \emph{\bf A deterministic expansion for the matrix LASSO estimator.}
On the balanced factor quotient manifold, we derive an explicit leading term that depends on the effective noise and a non-asymptotic residual bound for the global minimizer of the factorized matrix LASSO. the result is deterministic under the restricted isometry property. Under the Gaussian sensing model, it yields a bias--fluctuation decomposition and error bounds for both the aligned factors and the recovered matrix.

\item \emph{\bf From perturbation theory to uncertainty quantification.}
The expansion separates a linear  leading error term from the nonlinear geometric residual. Once the former has been identified, concentration inequalities, Gaussian approximations, or central limit theorems can be inserted separately. This permits the same deterministic argument to be reused across observation models and noise distributions.
\end{enumerate}

We begin with two classical problems, eigenspace and singular subspace perturbation, to illustrate the main ideas of our framework in familiar settings. While several of the resulting perturbation formulas are known, their derivation from a common Riemannian Newton principle provides a~\emph{unified} perspective. We then turn to low-rank matrix sensing, where the estimator generally does not admit a closed-form expression and classical spectral perturbation arguments are no longer directly applicable.

\subsection{Organization}
Section~\ref{s:main} presents the master theorem and its applications to eigenspaces, jointly aligned singular frames, the rectangular polar factor, orthogonal group synchronization, and low-rank matrix sensing. Section~\ref{s:numerics} illustrates the main results numerically.
Section~\ref{s:proof} verifies the hypotheses of the master theorem for the eigenvector, singular vector, and matrix sensing problems. Appendices~\ref{s:eig-appendix}-\ref{sec:technical} collect the supporting proofs, the analysis of the polar factor and synchronization, and the probabilistic estimates.

\subsection{Notation}
Matrices are denoted by bold uppercase letters $\BX \in \reals^{m \times n}$, and vectors by bold lowercase letters $\bx \in \reals^{n}$. The standard Euclidean inner product is denoted by $\langle\BX,\BY\rangle:=\Tr(\BX^{\top}\BY)$ for matrices
(or $\langle\bx,\by\rangle:=\bx^{\top}\by$ for vectors)
of the same shape. We write $\I_{n}$ for the $n\times n$ identity matrix and $0 $ for a zero matrix of appropriate dimensions. We let $\be_i$ denote the $i$-th standard basis vector in the appropriate dimension, and $\BE_{ij}:=\be_{i}\be_{j}^{\top}$ the matrix with a $1$ in the $(i,j)$-entry and zeros elsewhere.

For any square matrix $\BX\in\reals^{k\times k}$, we define $\Sym(\BX):=\frac{1}{2}(\BX+\BX^{\top})$ (symmetric part) and $\Skew(\BX):=\frac{1}{2}(\BX-\BX^{\top})$ (skew-symmetric part). For a matrix $\BX\in\reals^{m\times n}$, its operator (spectral) norm $\|\BX\|$ is the largest singular value, its Frobenius norm is $\|\BX\|_F:=\sqrt{\Tr(\BX^{\top}\BX)}$, and its nuclear norm $\|\BX\|_{*}$ is the sum of singular values.
The Stiefel manifold is $\St(k,n):=\{\BU\in\reals^{n\times k}:\BU^{\top}\BU=\I_k\}$, the set of $n\times k$ matrices with orthonormal columns for $n\geq k$. The orthogonal group is $\Od(k):=\St(k,k)=\{\BQ\in\reals^{k\times k}:\BQ^{\top}\BQ= \BQ\BQ^{\top} =\I_k\}$. The Grassmann manifold $\Gr(k,n):=\St(k,n)/\Od(k)$ is the set of all $k$-dimensional linear subspaces of $\reals^{n}$, where each element is an equivalence class $[\BX]:=\{\BX\BQ:\BQ\in\Od(k)\}$ for $\BX\in\St(k,n)$. The polar factor of a  matrix of full column rank $\BX$ is
$\mathcal{P}(\BX):=\BX(\BX^{\top}\BX)^{-1/2}$,  and 
for a scalar $x\ne 0$, $\sign(x):=x/|x|$ is the special case of the polar factor.

Throughout the paper, the letters such as $C$, $C'$, and $c$ denote positive absolute constants whose values may change from line to line. Constants that are fixed and referred to later carry subscripts. For nonnegative quantities $a$ and $b$, we write $a\lesssim b$ if $a\leq Cb$ for an absolute constant $C>0$, $a\gtrsim b$ if $b\lesssim a$, and $a\asymp b$ if both $a\lesssim b$ and $a\gtrsim b$ hold.


\section{Main results}\label{s:main}

In this section, we introduce the general framework for deriving the leading perturbation of a global minimizer via one Riemannian Newton step. We then present the applications discussed above.

\subsection{Master theorem}\label{ss:framework}

The framework applies to estimators defined by minimizing a smooth perturbation of a population objective on a Riemannian manifold. Interested readers may refer to~\cite{AMS08,B23} for a complete introduction to Riemannian optimization.

\paragraph{Population and perturbed objectives.}
Let $\mathcal{M}$ be a Riemannian manifold
and $f^{\star}:\mathcal{M}\to\reals$ a smooth population objective with minimizer $\BX^{\star}\in\mathcal{M}$.
The observed data induce a perturbed objective of the form
\[
f(\BX) = f^{\star}(\BX) + f^{\BDelta}(\BX).
\]
The table below provides a list of $f^{\star}$, $f^{\BDelta}$, and ${\cal M}$ in several problems.
\begin{table}[ht!]
\centering
\caption{Objective decompositions $f=f^{\star}+f^{\BDelta}$ for four applications. }
\label{tab:special-cases}
\small
\setlength{\tabcolsep}{2pt}
\begin{tabular}{c|c|c|c|c}
\hline
\textbf{Problem} & \textbf{Data model} & $f^{\star}(\BX)$ & $f^{\BDelta}(\BX)$ & $\mathcal{M}$ \\
\hline
Eigenvector
& $\BA=\BA^{\star}+\BDelta$
& $-\frac{1}{2}\langle\BA^{\star},\BU\BU^{\top}\rangle$
& $-\frac{1}{2}\langle\BDelta,\BU\BU^{\top}\rangle$
& $\Gr(k,n)$ \\
\hline
Singular vector
& $\BA=\BA^{\star}+\BDelta$
& $-\langle\BA^{\star},\BU\BV^{\top}\rangle$
& $-\langle\BDelta,\BU\BV^{\top}\rangle$
& $(\St(k,m)\oplus\St(k,n))/\Od(k)$ \\
\hline
Procrustes
& $\BA=\BA^{\star}+\BDelta$
& $-\langle\BA^{\star},\BX\rangle$
& $-\langle\BDelta,\BX\rangle$
& $\St(n,m)$ \\ 
\hline
Matrix sensing
& $\by=\A(\BZ^{\star})+\beps$
& $\begin{aligned}
&\frac{1}{2}\|\BU\BV^{\top} - \BZ^{\star}\|_F^{2}\\ 
& ~+\frac{\lambda}{2}\|(\BU,\BV)\|_F^{2}
\end{aligned}$
& $\begin{aligned}
&\frac{1}{2}\|\A(\BU\BV^{\top}-\BZ^{\star})-\beps\|_F^{2} \\
& ~-\frac{1}{2}\|\BU\BV^{\top}-\BZ^{\star}\|_F^{2}
\end{aligned}$
& 
$\begin{aligned}
\{ (\BU,\BV): & \BU^{\top}\BU= \BV^{\top}\BV \} \\
& \text{modulo }\Od(k)
\end{aligned}$
 \\
\bottomrule
\end{tabular}
\end{table}

For additive matrix perturbations, $f^{\BDelta}$ is linear in $\BDelta$. Under the Gaussian sensing model~\eqref{eq:lr-gaussian-sensing}, $f^{\star}$ is the expected objective up to an additive constant. The empirical gradient at the population minimizer is linear in the effective noise $\BPhi_{\lambda}$ defined in Section~\ref{ss:lr}.
We study the deviation $\widehat{\BX}-\BX^{\star}$ for a perturbed minimizer
\[
\widehat{\BX}\in\argmin_{\BX\in\mathcal{M}}f(\BX).
\]

\paragraph{Gradient and Hessian decomposition.}
For $\BY\in T_{\BX}\mathcal M$, let $\gamma$ be any smooth curve on $\mathcal M$ with $\gamma(0)=\BX$ and $\dot\gamma(0)=\BY$. The Riemannian gradient is characterized by
\[
\lag \rgrad f(\BX),\BY\rag = \left.\frac{\diff}{\diff t} f(\gamma(t))\right|_{t=0}.
\]
Here $T_{\BX}{\cal M}$ denotes the tangent space of ${\cal M}$ at $\BX$. For a quotient manifold, we identify tangent vectors with their horizontal representatives, as detailed below for the SVD and low-rank matrix sensing.

Since $\BX^{\star}$ minimizes $f^{\star}$, the Riemannian gradient of $f^{\star}$ at $\BX^{\star}$ vanishes, and hence the Riemannian gradient of the perturbed objective at $\BX^{\star}$ is driven entirely by the gradient of the perturbation:
\[
\rgrad f(\BX^{\star}) = \rgrad f^{\BDelta}(\BX^{\star}).
\]
When $f^{\BDelta}$ is linear in $\BDelta$ (as in the first three examples above), this gradient is itself linear in $\BDelta$, which ultimately makes the leading term of our expansion a linear function of the noise.

The Riemannian Hessian of $f$ at $\BX^{\star}$ is a self-adjoint linear operator on $T_{\BX^{\star}}\mathcal{M}$ that decomposes additively as
\[
\Hess f(\BX^{\star}) = \Hess f^{\star}(\BX^{\star})+ \Hess f^{\BDelta}(\BX^{\star}),
\]
where $ \Hess f^{\star}(\BX^{\star})$ is the population Hessian and $\Hess f^{\BDelta}(\BX^{\star})$ is the Hessian perturbation.

Let $\|\Hess f^{\BDelta}(\BX^{\star})\|$ be the norm of the Hessian perturbation as an operator on the tangent space with its Riemannian metric. Suppose $\Hess f^{\star}(\BX^{\star})\succ 0$ and $\|\Hess f^{\BDelta}(\BX^{\star})\|<\lambda_{\min}(\Hess f^{\star}(\BX^{\star}))$. Then the full Hessian $\Hess f(\BX^{\star})$ is also positive definite on $T_{\BX^{\star}}{\cal M}$ and hence invertible on $T_{\BX^{\star}}\mathcal{M}$.

\paragraph{Pullback to the tangent space.}
Optimization on a manifold is often analyzed by
lifting the problem to the tangent space via a retraction.
Let $R_{\BX^{\star}}$ be a smooth retraction defined near the origin in $T_{\BX^{\star}}\mathcal M$, so that $R_{\BX^{\star}}(0)=\BX^{\star}$ and $\D R_{\BX^{\star}}(0)$ is the identity on the tangent space. We assume that the retraction is second order: for every tangent vector $\BY$, the curve $\gamma(t)=R_{\BX^{\star}}(t\BY)$ has zero covariant acceleration at $t=0$. On an embedded manifold, this means that the tangential component of $\gamma''(0)$ vanishes.
We write $\|\cdot\|_F$ for the norm induced by the Riemannian metric, which in our applications is the Frobenius norm of a tangent vector or its horizontal representative. In the matrix representations used below, the retraction satisfies
\[
\|R_{\BX^{\star}}(\BY)-\BX^{\star}-\BY\|_F
\leq C_{R}\|\BY\|_F^{2},~~~\BY \in T_{\BX^{\star}}{\cal M}
\]
for sufficiently small $\BY$ and some local constant $C_{R}>0$.

When $\widehat{\BX}$ is sufficiently close to $\BX^{\star}$, the inverse function theorem guarantees the existence of a unique tangent vector near the origin
\[
\widehat{\BY}\in T_{\BX^{\star}}\mathcal{M}
\quad\text{such that}\quad
R_{\BX^{\star}}(\widehat{\BY})=\widehat{\BX}.
\]
We call $\widehat{\BY}$ the \emph{pullback} of $\widehat{\BX}$.
The retracted objective
\begin{equation}\label{def:g}
g(\BY):=f(R_{\BX^{\star}}(\BY)), \qquad \BY\in \operatorname{dom}(R_{\BX^{\star}}),
\end{equation}
is a Euclidean function on the tangent space, and the second-order retraction ensures that its quadratic Taylor approximation at the origin is
\begin{equation}\label{def:gbar}
\bar{g}(\BY) := f(\BX^{\star}) +\langle \rgrad f^{\BDelta}(\BX^{\star}),\BY\rangle +\frac{1}{2}\langle\Hess f(\BX^{\star})[\BY],\BY\rangle.
\end{equation}
The residual
\begin{equation}\label{def:h}
h(\BY):=g(\BY)-\bar{g}(\BY)
\end{equation}
captures the higher-order deviation of the retracted objective from its quadratic approximation.

\paragraph{Population Newton direction.}
The leading term in the expansion of $\widehat{\BX}-\BX^{\star}$ is in fact the population Newton direction
\begin{equation}\label{def:Ystar}
\BY^{\star}:=-\left[\Hess f^{\star}(\BX^{\star})\right]^{-1}\rgrad f^{\BDelta}(\BX^{\star})
\end{equation}
under suitable regularity conditions.
It is linear in the perturbation gradient, i.e., linear in $\BDelta$ for additive matrix perturbations and in the effective noise $\BPhi_{\lambda}$ for matrix sensing. In the applications we compute $\BY^{\star}$ explicitly in the eigenbasis of $\Hess f^{\star}(\BX^{\star})$. At $\BY^{\star}$, the gradient of the empirical quadratic is $\Hess f^{\BDelta}(\BX^{\star})[\BY^{\star}]$. The master theorem uses this term in a direct comparison between $g(\widehat{\BY})$ and $g(\BY^{\star})$.

\begin{theorem}[Master theorem]\label{thm:master}
Suppose $\Hess f^{\star}(\BX^{\star})\succ 0$ and
$\Hess f(\BX^{\star})\succ 0$ on $T_{\BX^{\star}}\mathcal{M}$. Let $\|\cdot\|_{\mathrm{loc}}$ be a norm on this tangent space and let
\begin{equation}\label{eq:masterball}
\mathcal{B}_{r}:=\{\BY\in T_{\BX^{\star}}\mathcal{M}:\|\BY\|_{\mathrm{loc}}\leq r\}
\end{equation}
be contained in the domain of $R_{\BX^{\star}}$. Suppose that the following two assumptions hold.
\begin{enumerate}
\item[\rm (C1)] {\bf Localization.}
The pullback $\widehat{\BY}$ of the global minimizer $\widehat{\BX}$ and the population Newton step $\BY^{\star}$ satisfy
\begin{equation}\label{eq:masterC1}
\max\{\|\widehat{\BY}\|_{\mathrm{loc}},\|\BY^{\star}\|_{\mathrm{loc}}\}\leq r. \tag{C1}
\end{equation}
\item[\rm (C2)] {\bf Residual control.}
There exist $L(r),\eta(r)\geq 0$ that depend on $r$ such that for every $\BY\in\mathcal{B}_{r}$, 
\begin{equation}\label{eq:masterC2}
h(\BY^{\star})-h(\BY)\leq L(r)\|\BY-\BY^{\star}\|_F+\eta(r).  \tag{C2}
\end{equation}
\end{enumerate}
Then
\begin{equation}\label{eq:mastererror}
\|\widehat{\BY}-\BY^{\star}\|_F \leq \frac{2\Big(\|\Hess f^{\BDelta}(\BX^{\star})[\BY^{\star}]\|_F+L(r)\Big)} {\lambda_{\min}(\Hess f(\BX^{\star}))} + \sqrt{\frac{2\eta(r)}{\lambda_{\min}(\Hess f(\BX^{\star}))}}
\end{equation}
and, in the ambient matrix representation with $\widehat{\BX}=R_{\BX^{\star}}(\widehat{\BY})$,
\[
\widehat{\BX}=\BX^{\star}+\BY^{\star}+\BR
\]
with
\[
\|\BR\|_F \leq \|\widehat{\BY}-\BY^{\star}\|_F +\|R_{\BX^{\star}}(\widehat{\BY})-\BX^{\star}-\widehat{\BY}\|_F.
\]
\end{theorem}
The proof is straightforward. The main technical work lies in estimating $r$, $L(r)$, and $\eta(r)$ in each application.
\begin{proof}[\bf Proof of Theorem~\ref{thm:master}]
The global optimality of $\widehat{\BX}$ gives
$g(\widehat{\BY})\leq g(\BY^{\star})$. Then we have
\[
\bar{g}(\widehat{\BY}) - \bar{g}(\BY^{\star}) \leq h(\BY^{\star}) - h(\widehat{\BY}).
\]
Expanding the quadratic function $\bar{g}(\cdot)$ gives
\begin{align*}
& \bar{g}(\widehat{\BY}) - \bar{g}(\BY^{\star}) \\
& = \langle \rgrad f^{\BDelta}(\BX^{\star}),\widehat{\BY} \rangle +\frac{1}{2}\langle\Hess f(\BX^{\star})[\widehat{\BY}],\widehat{\BY}\rangle - \langle \rgrad f^{\BDelta}(\BX^{\star}),\BY^{\star}\rangle - \frac{1}{2}\langle\Hess f(\BX^{\star})[\BY^{\star}],\BY^{\star}\rangle \\
& = \frac{1}{2}\lag \Hess f(\BX^{\star})[\widehat{\BY} - \BY^{\star}], \widehat{\BY} - \BY^{\star}\rag + \lag \rgrad f^{\BDelta}(\BX^{\star}), \widehat{\BY}-\BY^{\star}\rag +  \lag \Hess f(\BX^{\star})[\BY^{\star}], \widehat{\BY} - \BY^{\star}\rag.
\end{align*}
In addition, the definition of $\BY^{\star}$ gives
\[
\rgrad f^{\BDelta}(\BX^{\star})+\Hess f(\BX^{\star})[\BY^{\star}]
=\Hess f^{\BDelta}(\BX^{\star})[\BY^{\star}]
\]
because $\BY^{\star}$ satisfies
\[
\Hess f(\BX^{\star})[\BY^{\star}] - \Hess f^{\BDelta}(\BX^{\star})[\BY^{\star}] = \Hess f^{\star}(\BX^{\star})[\BY^{\star}] = -\rgrad f^{\BDelta}(\BX^{\star}).
\]
Therefore, it holds that
\begin{align*}
\frac{1}{2}\langle\Hess f(\BX^{\star})[\widehat{\BY}-\BY^{\star}],\widehat{\BY}-\BY^{\star}\rangle
&\leq h(\BY^{\star})-h(\widehat{\BY})
   -\langle\Hess f^{\BDelta}(\BX^{\star})[\BY^{\star}],\widehat{\BY}-\BY^{\star}\rangle \\
&\leq \Big(\|\Hess f^{\BDelta}(\BX^{\star})[\BY^{\star}]\|_F+L(r)\Big)
       \|\widehat{\BY}-\BY^{\star}\|_F+\eta(r).
\end{align*}
The left-hand side is at least
$\lambda_{\min}(\Hess f(\BX^{\star}))\|\widehat{\BY}-\BY^{\star}\|_F^{2}/2$.
Solving the quadratic inequality gives the claimed bound.
The ambient bound follows from $\widehat{\BX}=R_{\BX^{\star}}(\widehat{\BY})$
and the triangle inequality.
\end{proof}

Condition~\eqref{eq:masterC1} is a first-order estimate for the global minimizer and the population Newton step. Condition~\eqref{eq:masterC2} can be verified
by bounding $|h(\BY)-h(\BY')|$ for pairs in $\mathcal{B}_{r}$, with $L(r)$ the coefficient of their distance and $\eta(r)$ an additive error. Both coefficients can be estimated at the radius provided by~\eqref{eq:masterC1}. The additive term is useful for quartic remainders. A bound on their magnitude gives an $\eta(r)$ of order $r^4$, which contributes at order $r^2$ when the curvature is bounded below.
The radius $r$ controls the size of the two points, while
$\Hess f^{\BDelta}(\BX^{\star})[\BY^{\star}]$ measures the effect of the Hessian perturbation on the Newton direction. In matrix sensing, the radius can shrink with the effective noise while the Hessian perturbation still contains a contribution from the measurement operator.

Table~\ref{tab:main-results} summarizes the main results, and Table~\ref{tab:master-theorem-inputs} lists the inputs to Theorem~\ref{thm:master}.
Here $k$ is the number of eigenvectors or singular-vector pairs and denotes the signal rank in matrix sensing. The factor $\sqrt{k}$ reflects the conversion from operator norm to Frobenius norm for matrices with $k$ columns.  In the sensing column, $\BPhi_{\lambda}$ is the effective noise in \eqref{def:Phi}, $s =\sqrt{\sigma_1^{\star}-\lambda}$, $\mu_{\min}^{\star}=\min\{\sigma^{\star}_{\min}, 2(\sigma^{\star}_{\min}-\lambda)\}$,  where $\sigma_{\min}^{\star}$ is the smallest nonzero singular value of the planted rank-$k$ signal $\BZ^{\star}$ in~\eqref{eq:Sigmastar}, and $\kappa=s^2/\mu_{\min}^{\star}$.
The constant $\delta_{2k}$ is the rank-$2k$ restricted isometry constant of $\A$, as defined in~\eqref{eq:lr-rip}.  

\begin{table}[ht!]
\centering
\small
\caption{Summary of the main results}
\begin{tabular}{c|c|c|c}
\hline
\textbf{Model}  & \textbf{Result} & {\bf Discussion} & Proof details \\
\hline
Eigenspaces & Theorem~\ref{thm:eigen} & Section~\ref{ss:proof-eig} & Appendix~\ref{s:eig-appendix}  \\
Joint SVD  & Theorem~\ref{thm:svd} & Section~\ref{ss:proof-svd} & Appendix~\ref{s:svd-appendix} \\
Polar factor & Theorem~\ref{thm:polar-perturb} & Section~\ref{ss:polar} & Appendix~\ref{ss:polar-appendix} \\
Synchronization & Theorems~\ref{thm:blockwise} and~\ref{thm:spectral-main} & Section~\ref{ss:polar} & Appendix~\ref{sec:proof-spectral}, Section~\ref{ss:polar} \\
Matrix sensing & Theorem~\ref{thm:lr-main} & Section~\ref{ss:proof_lowrank} & Appendix~\ref{s:lr-appendix} \\
\bottomrule
\end{tabular}
\label{tab:main-results}
\end{table}

\begin{table}[ht!]
\centering
\small
\caption{Inputs to Theorem~\ref{thm:master}. The last two rows give a lower and an upper bound, respectively. The sensing column refers to the local regime $\kappa(\sqrt{k}\SNR^{-1}+\delta_{2k})\leq c$ for a sufficiently small absolute constant $c$.}
\label{tab:master-theorem-inputs}
\setlength{\tabcolsep}{4pt}
\begin{tabular}{c|c|c|c}
\hline
& \textbf{Eigenspaces} & \textbf{Joint SVD} & \textbf{Matrix sensing} \\
\hline
$\SNR^{-1}$
& $\|\BDelta\|/(\lambda_k^{\star}-\lambda_{k+1}^{\star})$
& $\|\BDelta\|/(\sigma_k^{\star}-\sigma_{k+1}^{\star})$
& $\|\BPhi_{\lambda}\|/\mu_{\min}^{\star}$ \\
Localization norm & Operator norm & Stacked operator norm & Frobenius norm \\
$r$ & $3\sqrt{2}(\SNR-1)^{-1}$ & $16(\SNR-1)^{-1}$ & $Cs\sqrt{k} \SNR^{-1}$ \\
$L(r)$ & $4\|\BDelta\|\sqrt{k} r^2$ & $2\sqrt{2}\|\BDelta\|\sqrt{k} r^2$ & $\lesssim sr^2$ \\
$\eta(r)$ & $4\|\BA\|kr^4$ & $2\|\BA\|kr^4$ & $\lesssim \kappa r^3(r+s\delta_{2k})$ \\
$\lambda_{\min}(\Hess f(\BX^{\star}))$ & $(\lambda_k^{\star}-\lambda_{k+1}^{\star})(1-2\SNR^{-1})$ & $(\sigma_k^{\star}-\sigma_{k+1}^{\star})(1-2\SNR^{-1})$ & $\mu_{\min}^{\star}/2$ \\
$\|\Hess f^{\BDelta}(\BX^{\star})\|$ & $2\|\BDelta\|$ & $2\|\BDelta\|$
& $\mu_{\min}^{\star}(\SNR^{-1}+2\kappa\delta_{2k})$ \\
\hline
\end{tabular}
\end{table}

\subsection{Eigenvector perturbation}\label{ss:eig}
We consider the spiked model $\BA = \BA^{\star} + \BDelta$,
where $\BA^{\star}$ is the signal matrix and $\BDelta$ is a perturbation. The symmetric signal matrix has the eigendecomposition
\[
\BA^{\star} = \ls\BU^{\star}_{k} ,\BU^{\star}_{k,\perp}  \rs \begin{bmatrix}
	\BLambda^{\star}_{k} & 0  \\
	0  & \BLambda^{\star}_{k, \perp}
\end{bmatrix} \begin{bmatrix}
	\BU^{\star\top}_{k} \\\BU^{\star\top}_{k,\perp} 
\end{bmatrix}
\]
where $\BLambda^{\star}_{k} = \diag(\lambda^{\star}_{1}, \cdots, \lambda^{\star}_{k})$ and $\BLambda^{\star}_{k, \perp} = \diag(\lambda^{\star}_{k+1}, \cdots, \lambda^{\star}_{n})$, with $\lambda^{\star}_{1} \geq \cdots \geq \lambda^{\star}_{n}$. The corresponding eigenvectors form the columns of $\BU^{\star}_{k} = (\bu^{\star}_{1}, \cdots, \bu^{\star}_{k})$ and $\BU^{\star}_{k, \perp} = (\bu^{\star}_{k+1}, \cdots, \bu^{\star}_{n})\in\RR^{n\times (n-k)}$, respectively. 

\begin{theorem}[\bf Eigenspace perturbation under general noise]
\label{thm:eigen}
Let $1\leq k<n$ and let $\BA^{\star},\BDelta\in\reals^{n\times n}$ be symmetric, with $\lambda^{\star}_{k}>\lambda^{\star}_{k+1}$.  Let $\BU^{\star}_{k}=[\bu^{\star}_{1},\cdots,\bu^{\star}_{k}]\in\St(k,n)$ denote the top-$k$ eigenvectors of $\BA^{\star}$ corresponding to $\lambda^{\star}_{1},\ldots,\lambda^{\star}_{k}$, and let $\widehat{\BU}_{k}=[\widehat{\bu}_{1},\cdots,\widehat{\bu}_{k}]\in\St(k,n)$ denote the top-$k$ eigenvectors of $\BA=\BA^{\star}+\BDelta$. Define the signal-to-noise ratio and the parameter $\kappa$ by
\[
\SNR:=\frac{\lambda^{\star}_{k} - \lambda^{\star}_{k+1}}{\|\BDelta\|}, \qquad \kappa := \frac{\|\BA\|}{\lambda^{\star}_{k} - \lambda^{\star}_{k+1}}.
\]
In particular, if $\BDelta=0 $, then $\SNR=\infty$.
Assume $\SNR \geq 1 + 12\sqrt{2}$, and let
\[
\widehat{\BQ} := \argmin_{\BQ \in \Od(k)} \|\widehat{\BU}_{k}\BQ - \BU^{\star}_{k}\|_F =: \mathcal{P} \Big(\widehat{\BU}_{k}^{\top}\BU^{\star}_{k}\Big).
\]
Then
\begin{equation}\label{eq:thm-expansion}
\widehat{\BU}_{k}\widehat{\BQ} - \BU^{\star}_{k} = \sum_{i=1}^{n-k}\sum_{j=1}^{k} \frac{\bu^{\star\top}_{k+i}\BDelta \bu^{\star}_{j}}{\lambda^{\star}_{j}-\lambda^{\star}_{k+i}}\bu^{\star}_{k+i}\be_{j}^{\top}+ \BR,
\end{equation}
where the residual satisfies
\[
\|\BR\|_F
\lesssim
\sqrt{\kappa k} \SNR^{-2}.
\]
\end{theorem}

The leading term in the expansion~\eqref{eq:thm-expansion} is
\[
\BY^{\star} = -[\Hess f^{\star}(\BU^{\star}_k)]^{-1}\rgrad f(\BU_k^{\star}) = 
\sum_{i=1}^{n-k}\sum_{j=1}^{k} \frac{\bu^{\star\top}_{k+i}\BDelta \bu^{\star}_{j}}{\lambda^{\star}_{j}-\lambda^{\star}_{k+i}}\bu^{\star}_{k+i}\be_{j}^{\top}, 
\]
where we take $\BX = \BU$ in Theorem~\ref{thm:master}.
Higher-order perturbation expansions for eigenvectors and spectral projectors have been extensively studied~\cite{ED10,KL16,FWWZ19,X21}.
In particular, Fan et al.~\cite[Lemma~8]{FWWZ19}
obtain the same leading term as in~\eqref{eq:thm-expansion}, with a sharper residual bound of order $\sqrt{k}\SNR^{-2}$. Our analysis provides a geometric interpretation of this classical expansion by identifying the leading term with a single Riemannian
Newton step on the Grassmann manifold. The work~\cite{FWWZ19} employs the following columnwise representation.

\paragraph{Columnwise representation.}
For $1\leq j\leq k$, define
\[
\varphi_j(\BDelta):=\sum_{i=k+1}^{n}
\frac{\bu_i^{\star\top}\BDelta\bu_j^{\star}}{\lambda_j^{\star}-\lambda_i^{\star}}\bu_i^{\star}.
\]
Then~\eqref{eq:thm-expansion} can equivalently be written as
\[
(\widehat{\BU}_k\widehat{\BQ}-\BU_k^{\star})\be_j
=\varphi_j(\BDelta)+\BR\be_j,\qquad 1\leq j\leq k.
\]
The alignment $\widehat{\BQ}$ and residual $\BR$ are those in Theorem~\ref{thm:eigen}. Multiplying each identity on the right by $\be_j^{\top}$ and summing over $j$ recovers the full matrix expansion.

For the proof of Theorem~\ref{thm:eigen} here, Theorem~\ref{thm:master} applies in the Grassmann chart with the matrix operator norm for localization. The pullback $\widehat{\BY}$ and the population Newton step $\BY^{\star}$ lie in the ball of radius $r=3\sqrt{2}(\SNR-1)^{-1}$. The cubic part of the Taylor remainder gives $L(r)$ of order $\|\BDelta\|\sqrt{k} r^2$, and the quartic part gives $\eta(r)$ of order $\|\BA\|kr^4$. The curvature scale is the population eigengap, and the leading term in~\eqref{eq:thm-expansion} is the population Newton step.

The linear term in~\eqref{eq:thm-expansion} is horizontal at $\BU^{\star}_{k}$, i.e., $\BU_k^{\star\top}\BY^{\star} = 0$. The residual bound combines the directional Hessian perturbation, the Taylor remainder, and the polar retraction error. For a horizontal vector $\BY$, the retraction error in operator norm is
\[
\|{\cal P}(\BU_k^{\star}+\BY)-(\BU_k^{\star}+\BY)\| =\sqrt{1+\|\BY\|^2}-1 \leq \frac{1}{2}\|\BY\|^2.
\]

Compared to the classical Davis--Kahan $\sin\Theta$ bound
\[
\|\widehat{\BU}_{k}\widehat{\BQ} - \BU^{\star}_{k}\|_F \leq \frac{\sqrt{2} \|\BDelta\BU^{\star}_{k}\|_F}{\lambda^{\star}_{k}-\lambda^{\star}_{k+1} - \|\BDelta\|},
\]
the expansion~\eqref{eq:thm-expansion} requires a stronger signal-to-noise
condition ($\SNR\geq 1+12\sqrt{2}$ versus $\SNR>1$ for Davis--Kahan, though of the
same constant order), but is strictly more informative than a norm bound: it
characterizes the leading term of the eigenspace difference
$\widehat{\BU}_{k}\widehat{\BQ} - \BU^{\star}_{k}$, providing the entrywise structure of
the perturbation. This structure is what enables the distributional
characterizations developed under probabilistic models for $\BDelta$.

We now apply the expansion~\eqref{eq:thm-expansion} to Gaussian noise models, considering first a general variance profile: the noise $\BDelta\in\reals^{n\times n}$ is symmetric with independent entries $\Delta_{ij}\sim\mathcal{N}(0,\tau_{ij}^{2})$ for $i\geq j$ with $\tau_{ij}=\tau_{ji}\geq 0$, so that the noise level may vary from entry to entry. Heterogeneous noise of this type is studied in the recent work~\cite{LWW26}. The spectral norm of such noise is controlled by Lemma~\ref{lem:profile-noise}, deferred to Appendix~\ref{sec:technical}: with probability at least $1-n^{-2}$, it holds that $\|\BDelta\|\lesssim \tau_{\infty}+\tau_{\max}\sqrt{\log n}$, where
\begin{equation}\label{eq:Rmax}
\tau_{\infty}^2:=\max_{1\leq i\leq n}\sum_{j=1}^{n}\tau_{ij}^{2},
\qquad
\tau_{\max}^2:=\max_{1\leq i,j\leq n}\tau_{ij}^2.
\end{equation}

\begin{corollary}[Rank-1 symmetric signal, variance-profile noise]\label{cor:rank1-profile}
Let $\BA^{\star}=\lambda^{\star}\bu^{\star}\bu^{\star\top}\in\reals^{n\times n}$ with $n\geq 2$, $\lambda^{\star}>0$, and $\|\bu^{\star}\|=1$.
Let $\widehat{\bu}$ be a leading unit eigenvector of $\BA=\BA^{\star}+\BDelta$, where $\BDelta$ is symmetric with independent entries $\Delta_{ij}\sim\mathcal{N}(0,\tau_{ij}^{2})$ for $i\geq j$.
Suppose $\lambda^{\star}\gtrsim\tau_{\infty}+\tau_{\max}\sqrt{\log n}$ with a sufficiently large implied constant, where $\tau_{\infty}$ and $\tau_{\max}$ are as in~\eqref{eq:Rmax}.
In the sign alignment below, either sign may be chosen if the inner product is zero. Then
\begin{align}\label{eq:rank1-profile-main}
\sign(\bu^{\star\top}\widehat{\bu}) \widehat{\bu}-\bu^{\star}
= \frac{(\I_{n}-\bu^{\star}\bu^{\star\top})\BDelta\bu^{\star}}
{\lambda^{\star}}+\BR,
\end{align}
where with probability at least $1-n^{-2}$,

\[
\|\BR\|_F \lesssim \SNR^{-2},~~\SNR^{-1} := \frac{\tau_{\infty}+\tau_{\max}\sqrt{\log n}}{\lambda^{\star}}.
\]
The projected noise has the Gaussian law
\[
(\I_{n}-\bu^{\star}\bu^{\star\top})\BDelta\bu^{\star}
\sim\mathcal{N}\Big(0 , (\I_{n}-\bu^{\star}\bu^{\star\top}) 
\BGamma_{\bu^{\star}} (\I_{n}-\bu^{\star}\bu^{\star\top})\Big),
\]
where $\BGamma_{\bu^{\star}}$ has entries
\[
\Big(\BGamma_{\bu^{\star}}\Big)_{ii}:=\sum_{j=1}^{n}\tau_{ij}^{2}  (\bu^{\star})_{j}^{2},
\qquad \Big(\BGamma_{\bu^{\star}}\Big)_{i\ell}:=\tau_{i\ell}^{2} 
(\bu^{\star})_{i}(\bu^{\star})_{\ell},\quad i\neq \ell.
\]
In particular, if $\tau_{ii}^2 = 2\tau^2$ and $\tau_{ij} = \tau$ for $i\neq j$, then
\[
(\I_{n}-\bu^{\star}\bu^{\star\top})\BDelta\bu^{\star}
\sim\mathcal{N}\Big(0 ,\tau^2 (\I_{n}-\bu^{\star}\bu^{\star\top})\Big),~~~\|\BR\|_F \lesssim \frac{n\tau^2}{\lambda^{\star 2}}.
\]
Here $\tau_{\infty}^2=(n+1)\tau^2$ and $\tau_{\max}=\sqrt{2}\tau$.
\end{corollary}
For Gaussian orthogonal ensemble (GOE) noise with $\tau>0$, the coordinates of the leading term in any orthonormal basis of $(\bu^{\star})^\perp$ are independent $\mathcal{N}(0,\tau^2/(\lambda^{\star})^2)$ variables.

\begin{proof}[\bf Proof of Corollary~\ref{cor:rank1-profile}]
Let $E$ be the event $\|\BDelta\|\leq C(\tau_{\infty}+\tau_{\max}\sqrt{\log n})$ for the absolute constant $C$ in Lemma~\ref{lem:profile-noise}. Then $\Pr(E)\geq1-n^{-2}$. The signal eigengap is $\lambda^{\star}$. On $E$, it holds that
\[
\frac{\|\BDelta\|}{\lambda^{\star}} \leq \frac{C(\tau_{\infty}+\tau_{\max}\sqrt{\log n})}{\lambda^{\star}} \leq \frac{1}{1+12\sqrt{2}},
\]
where the last inequality holds once the implied constant in $\lambda^{\star}\gtrsim\tau_{\infty}+\tau_{\max}\sqrt{\log n}$ is sufficiently large. Applying Theorem~\ref{thm:eigen} with $k=1$ gives the leading term
\[
\sum_{j=2}^{n}\frac{\bu^{\star\top}_{j}\BDelta\bu^{\star}}
{\lambda^{\star}} \bu^{\star}_{j} =\frac{(\I_{n}-\bu^{\star}\bu^{\star\top})\BDelta\bu^{\star}}
{\lambda^{\star}}.
\]
For the residual, Weyl's inequality gives
$\kappa=\|\BA\|/\lambda^{\star}\leq1+\|\BDelta\|/\lambda^{\star}\lesssim1$, so
Theorem~\ref{thm:eigen} yields
\[
\|\BR\|_F \lesssim \frac{\sqrt{\kappa} \|\BDelta\|^{2}}{\lambda^{\star 2}}
 \lesssim \frac{(\tau_{\infty}+\tau_{\max}\sqrt{\log n})^2}{\lambda^{\star 2}}.
\]
For the distributional claim, since $\BDelta\bu^{\star}$ is a linear combination of Gaussian random variables, the coordinates
$(\BDelta\bu^{\star})_{i}=\sum_{j}\Delta_{ij}(\bu^{\star})_{j}$ are jointly Gaussian. By the independence of
$\{\Delta_{ij}:i\geq j\}$ and the symmetry $\Delta_{ij}=\Delta_{ji}$, for each $i$,
\[
\Var\Big((\BDelta\bu^{\star})_{i}\Big)
=\sum_{j=1}^{n}\Var(\Delta_{ij}) (\bu^{\star})_{j}^{2}
=\sum_{j=1}^{n}\tau_{ij}^{2} (\bu^{\star})_{j}^{2},
\]
while for $i\neq \ell$ the sums $(\BDelta\bu^{\star})_{i}$ and
$(\BDelta\bu^{\star})_{\ell}$ share exactly one random entry, $\Delta_{i\ell}=\Delta_{\ell i}$, so
\[
\Cov\Big((\BDelta\bu^{\star})_{i},(\BDelta\bu^{\star})_{\ell}\Big)
=\E\left[\Delta_{i\ell}(\bu^{\star})_{\ell}\cdot\Delta_{\ell i}(\bu^{\star})_{i}\right]
=\tau_{i\ell}^{2} (\bu^{\star})_{i}(\bu^{\star})_{\ell}.
\]
That is, $\Cov(\BDelta\bu^{\star})=\BGamma_{\bu^{\star}}$, and since linear images of Gaussian vectors are Gaussian, projecting by $\I_{n}-\bu^{\star}\bu^{\star\top}$ gives the stated law. For GOE noise, the entries of $\BGamma_{\bu^{\star}}$ give $\BGamma_{\bu^{\star}}=\tau^2(\I_n+\bu^{\star}\bu^{\star\top})$ since $\tau_{ii}^2 = 2\tau^2$ and $\tau_{ij}^2=\tau^2$ for $i\neq j$.

In particular, the projected noise has covariance $\tau^2(\I_n-\bu^{\star}\bu^{\star\top})$, which gives the stated independence in any orthonormal basis of $(\bu^{\star})^{\perp}$.
\end{proof}

\subsection{Singular vector perturbation}\label{ss:svd}

We now consider rectangular matrices $\BA^{\star}\in\reals^{m\times n}$ with $m\geq n$. The signal matrix has the singular value decomposition
\[
\BA^{\star} = [\BU^{\star}_{k}, \BU^{\star}_{k,\perp}]
\begin{bmatrix}
\BSigma^{\star}_{k} & 0  \\
0  & \BSigma^{\star}_{k,\perp} 
\end{bmatrix}
\begin{bmatrix}
\BV^{\star\top}_{k}\\
\BV^{\star\top}_{k,\perp}
\end{bmatrix},
\]
where $\BSigma^{\star}_{k}=\diag(\sigma^{\star}_{1},\cdots,\sigma^{\star}_{k})$ and $\BSigma^{\star}_{k,\perp}=\diag(\sigma^{\star}_{k+1},\cdots,\sigma^{\star}_{n})$, with $\sigma^{\star}_{1}\geq\cdots\geq\sigma^{\star}_{n}\geq 0$. The columns of $\BU^{\star}_{k}=[\bu^{\star}_{1},\cdots,\bu^{\star}_{k}]\in\St(k,m)$ and $\BV^{\star}_{k}=[\bv^{\star}_{1},\cdots,\bv^{\star}_{k}]\in\St(k,n)$ are the top $k$ left and right singular vectors, respectively. The blocks $\BU^{\star}_{k,\perp}$ and $\BV^{\star}_{k,\perp}$ contain the remaining $n-k$ pairs of singular vectors. When $m>n$, we complete the left singular basis by $\BU^{\star}_{\mathrm{null}}=[\bu_{n+1}^{\star},\cdots,\bu_m^{\star}]\in\St(m-n,m)$, whose columns belong to the null space of $\BA^{\star\top}$. 

Let $\widehat{\BU}_k$ and $\widehat{\BV}_k$ contain the top $k$ paired singular vectors of $\BA=\BA^{\star}+\BDelta$, and let $\widehat{\BQ}$ be a joint Procrustes alignment. If $\|\BDelta\|<\sigma_k^{\star}-\sigma_{k+1}^{\star}$, the Davis--Kahan theorem applied to the symmetric dilation implies that
\[
\left\|
\begin{bmatrix}
\widehat{\BU}_k \widehat{\BQ} - \BU_k^{\star} \\
\widehat{\BV}_k \widehat{\BQ} - \BV_k^{\star}
\end{bmatrix} \right\| 
\leq \frac{2}{\sigma^{\star}_k - \sigma^{\star}_{k+1} - \|\BDelta\|}
\left\| \begin{bmatrix}
0 & \BDelta \\
\BDelta^{\top} & 0
\end{bmatrix}  
\begin{bmatrix}
\BU_k^{\star} \\
\BV_k^{\star}
\end{bmatrix}  
 \right\| = \frac{2}{\sigma^{\star}_k - \sigma^{\star}_{k+1} - \|\BDelta\|} \left\| \begin{bmatrix}
\BDelta\BV_k^{\star} \\
\BDelta^{\top}\BU_k^{\star}
\end{bmatrix}  \right\|
\]
and the same bound holds in the Frobenius norm. When the cross-product below is nonsingular, the alignment is
\[
\widehat{\BQ} = \PP(\widehat{\BU}_k^{\top}\BU_k^{\star} + \widehat{\BV}_k^{\top}\BV_k^{\star} ).
\]
The preceding bounds imply that
\[
\begin{aligned}
\| (\widehat{\BU}_{k}\widehat{\BQ} -\BU^{\star}_{k}, 
\widehat{\BV}_{k}\widehat{\BQ} -\BV^{\star}_{k})  \| & \leq \frac{2\sqrt{2} \|\BDelta\| }{\sigma^{\star}_k - \sigma^{\star}_{k+1} - \|\BDelta\|}, \\
\| (\widehat{\BU}_{k}\widehat{\BQ} -\BU^{\star}_{k}, 
\widehat{\BV}_{k}\widehat{\BQ} -\BV^{\star}_{k})  \|_F & \leq \frac{2\sqrt{2k} \|\BDelta\| }{\sigma^{\star}_k - \sigma^{\star}_{k+1} - \|\BDelta\|}.
\end{aligned}
\]
The following result gives a linear expansion of the jointly aligned singular vectors, with a second-order remainder in the Frobenius norm.

\begin{theorem}[\bf Singular subspaces under general noise]
\label{thm:svd}
Let $\BA^{\star}\in\reals^{m\times n}$ with $m\geq n$, and let
$\widehat{\BU}_{k},\widehat{\BV}_{k}$ denote
the top-$k$ left and right singular vectors of $\BA=\BA^{\star}+\BDelta$.
Define the signal-to-noise ratio
\[
\SNR:=\frac{\sigma^{\star}_{k}-\sigma^{\star}_{k+1}}{\|\BDelta\|}.
\]
Assume $\SNR\geq 65$.
Let
\[
\widehat{\BQ}:=\PP(\widehat{\BU}_k^{\top}\BU_k^{\star} + \widehat{\BV}_k^{\top}\BV_k^{\star})\in\argmin_{\BQ\in\Od(k)} \left\|(\widehat{\BU}_{k}\BQ-\BU^{\star}_{k},\widehat{\BV}_{k}\BQ-\BV^{\star}_{k})\right\|_F
\]
be the joint Procrustes alignment. Then

\begin{equation}\label{eq:svd-thm-expansion}
\begin{aligned}
\widehat{\BU}_k \widehat{\BQ} - \BU_k^{\star}
&= \frac{1}{2}
\sum_{i=k+1}^{n}\sum_{j=1}^{k}\left( \frac{\bu^{\star\top}_{i}\BDelta\bv^{\star}_j+\bv^{\star\top}_{i}\BDelta^{\top}\bu^{\star}_{j}}{\sigma^{\star}_{j}-\sigma^{\star}_{i}}
+ \frac{\bu^{\star\top}_{i}\BDelta\bv^{\star}_j -\bv^{\star\top}_{i}\BDelta^{\top}\bu^{\star}_{j}} {\sigma^{\star}_{j}+\sigma^{\star}_{i}} \right) \bu^{\star}_{i}\be_{j}^{\top} \\
&\quad
+\sum_{i=n+1}^{m}\sum_{j=1}^{k} \frac{\bu_{i}^{\star\top}\BDelta\bv^{\star}_j} {\sigma^{\star}_{j}} \bu^{\star}_{i}\be_{j}^{\top} + \frac{1}{2}\sum_{1\leq i\neq j\leq k} \frac{\bu_{i}^{\star\top}\BDelta\bv_{j}^{\star} - \bv_{i}^{\star\top}\BDelta^{\top}\bu_j^{\star}} {\sigma^{\star}_{j}+\sigma^{\star}_{i}} \bu_i^{\star}\be_j^{\top} + \BR_{\BU},
\end{aligned}
\end{equation}
and
\begin{equation}\label{eq:svd-thm-expansion-W}
\begin{aligned}
\widehat{\BV}_k \widehat{\BQ} - \BV_k^{\star}
&= \frac{1}{2}
\sum_{i=k+1}^{n}\sum_{j=1}^{k}
\left( \frac{\bu^{\star\top}_{i}\BDelta\bv^{\star}_j
+\bv^{\star\top}_{i}\BDelta^{\top}\bu^{\star}_{j}}
{\sigma^{\star}_{j}-\sigma^{\star}_{i}}
-
\frac{\bu^{\star\top}_{i}\BDelta\bv^{\star}_j
-\bv^{\star\top}_{i}\BDelta^{\top}\bu^{\star}_{j}}
{\sigma^{\star}_{j}+\sigma^{\star}_{i}}\right)
\bv^{\star}_{i}\be_{j}^{\top} \\
&\quad - \frac{1}{2}\sum_{1\leq i\neq j\leq k}
\frac{\bu_{i}^{\star\top}\BDelta\bv_{j}^{\star} - \bv_{i}^{\star\top}\BDelta^{\top}\bu_j^{\star}  }
{\sigma^{\star}_{j}+\sigma^{\star}_{i}} \bv_i^{\star}\be_j^{\top} + \BR_{\BV}, 
\end{aligned}
\end{equation}
where
\begin{equation}\label{eq:svd-residual}
\BR=(\BR_{\BU},\BR_{\BV}),\quad\|\BR\|_F\lesssim \kappa\sqrt{k} \SNR^{-2},~~~\kappa = \frac{\sigma_1^{\star}}{\sigma_k^{\star}-\sigma_{k+1}^{\star}}.
\end{equation}
\end{theorem}

Second-order perturbation expansions for singular subspaces and the truncated SVD have been studied in~\cite{V94,VCR21,LLM08}. Here we derive the expansion directly from a single Riemannian Newton step on the product quotient manifold, where the sums and differences of singular values appearing in the
denominators are precisely the eigenvalues of the population Hessian. 

More precisely, we apply Theorem~\ref{thm:master} in the stacked operator norm with radius $r=16/(\SNR-1)$. The remainder has scales $L(r)\lesssim\|\BDelta\|\sqrt{k} r^2$ and $\eta(r)\lesssim\|\BA\|kr^4$, with the population singular gap as the curvature scale. The product polar chart gives the two components of the population Newton step together. Its representative differs from the jointly aligned pair by a common rotation whose operator-norm deviation from $\I_k$ is of order $r^2$.

\paragraph{A special case when $\rank(\BA^{\star}) = k.$}Suppose $\BA^{\star}$ has rank $k$. Then the expansions simplify to
\[
\begin{aligned}
\widehat{\BU}_k \widehat{\BQ} - \BU_k^{\star}
&=  (\I_m - \BU_k^{\star}\BU_k^{\star\top})
\sum_{j=1}^{k}
 \frac{\BDelta\bv^{\star}_j}{\sigma^{\star}_{j}} \be_{j}^{\top} 
+ \frac{1}{2}\sum_{1\leq i\neq j\leq k}
\frac{\bu_{i}^{\star\top}\BDelta\bv_{j}^{\star} - \bv_{i}^{\star\top}\BDelta^{\top}\bu_j^{\star}}
{\sigma^{\star}_{j}+\sigma^{\star}_{i}} \bu_i^{\star}\be_j^{\top} + \BR_{\BU}, \\
\widehat{\BV}_k \widehat{\BQ} - \BV_k^{\star}
&= 
(\I_n - \BV_k^{\star}\BV_k^{\star\top})\sum_{j=1}^{k} \frac{\BDelta^{\top}\bu^{\star}_{j}}{\sigma^{\star}_{j}}
\be_{j}^{\top} - \frac{1}{2}\sum_{1\leq i\neq j\leq k}
\frac{\bu_{i}^{\star\top}\BDelta\bv_{j}^{\star} - \bv_{i}^{\star\top}\BDelta^{\top}\bu_j^{\star}  }
{\sigma^{\star}_{j}+\sigma^{\star}_{i}} \bv_i^{\star}\be_j^{\top} + \BR_{\BV},
\end{aligned}
\]
where $\|\BR\|_F\lesssim\kappa\sqrt{k} \SNR^{-2}$ as in~\eqref{eq:svd-residual}.

The result~\eqref{eq:svd-thm-expansion}--\eqref{eq:svd-residual} is the singular vector analogue of the eigenvector expansion~\eqref{eq:thm-expansion}. It decomposes the aligned frames $(\widehat{\BU}_k\widehat{\BQ},\widehat{\BV}_k\widehat{\BQ})$ into three parts: the population singular vectors $(\BU^{\star}_{k},\BV^{\star}_{k})$, a leading-order correction linear in $\BDelta$, and second-order residuals $(\BR_{\BU},\BR_{\BV})$.
Several features distinguish the SVD expansion from the eigenvector case. The eigenvector expansion has a single family of terms with denominators $\lambda^{\star}_{j}-\lambda^{\star}_{i}$ for $j \leq k$ and $ i\geq k+1$. The perturbation expansion of the SVD has three different families:
off-subspace pairs (denominators $\sigma^{\star}_{j}\pm\sigma^{\star}_{i}$ for $1\leq j\leq k$ and $k+1\leq i\leq n$),
null-space directions (denominators $\sigma^{\star}_{j}$ for $1\leq j\leq k$ and $n+1\leq i\leq m$), and within-subspace skew pairs (denominators $\sigma^{\star}_{j}+\sigma^{\star}_{i}$ for distinct $1\leq i,j\leq k$). The within-subspace skew terms describe the relative rotation of the paired left and right singular frames.

In parallel with the eigenvector case, we first consider a general variance profile: the noise $\BDelta\in\reals^{m\times n}$ has independent entries $\Delta_{ij}\sim\mathcal{N}(0,\tau_{ij}^{2})$. The spectral norm of such noise is again controlled by Lemma~\ref{lem:profile-noise}: with probability at least
$1-(m+n)^{-2}$, $\|\BDelta\| \lesssim\tau_{\infty}+\tau_{\max}\sqrt{\log(m+n)}$, where
\begin{equation}\label{eq:Rmax-rect}
\tau_{\infty}^2:=\max\left\{\max_{1\leq i\leq m}\sum_{j=1}^{n}\tau_{ij}^{2},~\max_{1\leq j\leq n}\sum_{i=1}^{m}\tau_{ij}^{2}\right\}, \qquad \tau_{\max}:=\max_{i,j}\tau_{ij}.
\end{equation}

\begin{corollary}[Rank-1 signal, variance-profile noise]\label{cor:svd-rank1-profile}
Let $\BA^{\star}=\sigma^{\star}\bu^{\star}\bv^{\star\top}\in\reals^{m\times n}$ with $\sigma^{\star}>0$ and unit vectors $\bu^{\star}$ and $\bv^{\star}$. Let $\BA=\BA^{\star}+\BDelta$, where $\BDelta$ has independent entries $\Delta_{ij}\sim\mathcal{N}(0,\tau_{ij}^{2})$, and let $\tau_{\infty}$, $\tau_{\max}$ be as in~\eqref{eq:Rmax-rect}. Suppose that
$\sigma^{\star}\gtrsim\tau_{\infty}+\tau_{\max}\sqrt{\log(m+n)}$ with a sufficiently large
implied constant. Let $\widehat{\bu}$ and $\widehat{\bv}$ be the leading paired left and right singular vectors of $\BA$. Then, taking either sign if the argument of $\sign$ is zero,
\begin{equation}
\begin{aligned}\label{eq:svd-rank1-profile-main}
& \sign(\widehat{\bu}^{\top}\bu^{\star}
+\widehat{\bv}^{\top}\bv^{\star}) \widehat{\bu}-\bu^{\star} =\frac{(\I_{m}-\bu^{\star}\bu^{\star\top})\BDelta\bv^{\star}}{\sigma^{\star}}
+\BR_{U}, \\
& \sign(\widehat{\bu}^{\top}\bu^{\star} +\widehat{\bv}^{\top}\bv^{\star}) \widehat{\bv}-\bv^{\star} =\frac{(\I_{n}-\bv^{\star}\bv^{\star\top})\BDelta^{\top}\bu^{\star}}{\sigma^{\star}}
+\BR_{V},
\end{aligned}
\end{equation}
where with probability at least $1-(m+n)^{-2}$,
\[
\|(\BR_{U},\BR_{V})\|_F \lesssim
\frac{\tau_{\infty}^2+\tau_{\max}^{2}\log(m+n)}{\sigma^{\star2}}.
\]
Moreover, the numerators of the leading terms are Gaussian:
\begin{align*}
(\I_{m}-\bu^{\star}\bu^{\star\top})\BDelta\bv^{\star} & 
\sim\mathcal{N}\Big(0 , (\I_{m}-\bu^{\star}\bu^{\star\top}) \BGamma_{\bv^{\star}} (\I_{m}-\bu^{\star}\bu^{\star\top})\Big), \\
(\I_{n}-\bv^{\star}\bv^{\star\top})\BDelta^{\top}\bu^{\star} & \sim\mathcal{N}\Big(0 , (\I_{n}-\bv^{\star}\bv^{\star\top}) \BGamma_{\bu^{\star}} (\I_{n}-\bv^{\star}\bv^{\star\top})\Big),
\end{align*}
where $\BGamma_{\bv^{\star}}$ and $\BGamma_{\bu^{\star}}$ are the diagonal covariances before projection,
\[
\BGamma_{\bv^{\star}}:=\diag\Big(\sum_{j=1}^{n}\tau_{ij}^{2}  (\bv^{\star})_{j}^{2}\Big)_{1\leq i\leq m},
\qquad \BGamma_{\bu^{\star}}:=\diag\Big(\sum_{i=1}^{m}\tau_{ij}^{2} (\bu^{\star})_{i}^{2}\Big)_{1\leq j\leq n}.
\]
In particular, if $\tau_{ij} = \tau$ and $m\geq n$, then
\[
(\I_{m}-\bu^{\star}\bu^{\star\top})\BDelta\bv^{\star}
\sim\mathcal{N}\Big(0 , \tau^{2}(\I_{m}-\bu^{\star}\bu^{\star\top})\Big),
\qquad (\I_{n}-\bv^{\star}\bv^{\star\top})\BDelta^{\top}\bu^{\star}
\sim\mathcal{N}\Big(0 , \tau^{2}(\I_{n}-\bv^{\star}\bv^{\star\top})\Big),
\]
and $\|(\BR_U,\BR_V)\|_F\lesssim m\tau^{2}/\sigma^{\star2}$,
where $\tau_{\infty}^2=m\tau^{2}$ and $\tau_{\max}=\tau$.
\end{corollary}

\begin{proof}[\bf Proof of Corollary~\ref{cor:svd-rank1-profile}]
We work on the event of Lemma~\ref{lem:profile-noise}, which has probability at
least $1-(m+n)^{-2}$. On this event, we have $\|\BDelta\|\lesssim\tau_{\infty}+\tau_{\max}\sqrt{\log(m+n)}$. If $m<n$, apply Theorem~\ref{thm:svd} to the transposed problem and exchange the left and right conclusions. The rank-one gap is $\sigma^{\star}$, so
\[
\SNR=\frac{\sigma^{\star}}{\|\BDelta\|} \gtrsim \frac{\sigma^{\star}}{\tau_{\infty}+\tau_{\max}\sqrt{\log(m+n)}} \geq 65,
\]
where the last inequality holds once the implied constant in
$\sigma^{\star}\gtrsim\tau_{\infty}+\tau_{\max}\sqrt{\log(m+n)}$ is sufficiently large.
Hence Theorem~\ref{thm:svd} applies with $k=1$. Its joint Procrustes alignment is the sign in~\eqref{eq:svd-rank1-profile-main}, and the rank-1 case gives the stated leading terms with
\[
\|(\BR_{U},\BR_{V})\|_F \lesssim \Big(\frac{\|\BDelta\|}{\sigma^{\star}}\Big)^{2} \lesssim \frac{\tau_{\infty}^2+\tau_{\max}^{2}\log(m+n)}{\sigma^{\star2}}.
\]
For the distributional claim, the coordinates
$(\BDelta\bv^{\star})_{i}=\sum_{j}\Delta_{ij}(\bv^{\star})_{j}$ are jointly
Gaussian. Since all entries of $\BDelta$ are independent, distinct coordinates share no random entry, so they are independent with variances $\sum_{j}\tau_{ij}^{2}(\bv^{\star})_{j}^{2}$ and thus $\Cov(\BDelta\bv^{\star})=\BGamma_{\bv^{\star}}$ holds. Linear images of Gaussian vectors are Gaussian, and projecting by $\I_{m}-\bu^{\star}\bu^{\star\top}$ gives the stated law. The distributional claim for $\BDelta^{\top}\bu^{\star}$ follows by the same argument. In the homogeneous case
$\tau_{ij}\equiv\tau$ with $m\geq n$, we have $\tau_{\infty}^2=m\tau^{2}$ and $\tau_{\max}=\tau$, so that
$\tau_{\infty}+\tau_{\max}\sqrt{\log(m+n)}\asymp\sqrt{m} \tau$ and the residual bound becomes $m\tau^{2}/\sigma^{\star2}$. The covariances collapse to
$\BGamma_{\bv^{\star}}=\tau^{2}\I_{m}$ and $\BGamma_{\bu^{\star}}=\tau^{2}\I_{n}$, which gives the stated specialization.
\end{proof}


\subsection{Polar factor}\label{ss:polar}
For a full-column-rank matrix $\BA\in\RR^{m\times n}$ with $m\geq n$ and thin SVD $\BA=\BU\BSigma\BV^{\top}$, the polar factor is 
\[
\PP(\BA):=\BU\BV^{\top} = \BA\left(\BA^{\top}\BA\right)^{-1/2}.
\]
It is the closest matrix with orthonormal columns to $\BA$ in the Frobenius norm and equivalently admits the variational characterization
\begin{equation}\label{eq:sign-var}
\begin{aligned}
\PP(\BA) \in \argmin & \quad -\langle\BA,\BX\rangle \\
{\rm s.t.} &\quad \BX^{\top}\BX  = \I_n,~\BX\in\RR^{m\times n},
\end{aligned}
\end{equation}
whose minimizer is unique whenever $\BA$ has full column rank. If $\BA$ is rank deficient, we take $\PP(\BA)$ to be any fixed measurable choice of a minimizer in~\eqref{eq:sign-var}, obtained from a thin SVD. A common orthogonal transformation of the two singular frames leaves the polar factor unchanged, since $(\BU\BQ)(\BV\BQ)^{\top}=\BU\BV^{\top}$ for every $\BQ\in\Od(n)$. 

Consider the additive perturbation model
\[
\BA = \BA^{\star}+\BDelta\in\RR^{m\times n},\qquad m\geq n,
\]
where
$\BA^{\star} = \sum_{i=1}^n \sigma_i^{\star}\bu_i^{\star}\bv_i^{\star\top}
= \BU^{\star}\BSigma^{\star}\BV^{\star\top}$
is the SVD of the signal with $\sigma^{\star}_{\min}:=\sigma^{\star}_{n}>0$, and $\BDelta$ is an arbitrary
deterministic perturbation.

\begin{theorem}[\bf Second-order perturbation of the polar factor]\label{thm:polar-perturb}
Let $\BA= \BA^{\star}+\BDelta\in\RR^{m\times n}$ with $m\geq n$ be as above, and suppose that $\SNR:=\sigma_{\min}^{\star}/\|\BDelta\|\geq65$ (with $\SNR=\infty$ if $\BDelta=0$). 
\begin{enumerate}[(i)]
\item We have
\[
\begin{aligned}
\PP(\BA) - \PP(\BA^{\star})
&= (\I_m - \BU^{\star}\BU^{\star\top}) \BDelta\sum_{i=1}^n \frac{\bv_i^{\star}\bv_i^{\star\top}}{\sigma_i^{\star}} \\
&\quad + \sum_{1\leq i\neq j\leq n} \frac{\bu_{i}^{\star\top}\BDelta\bv_{j}^{\star} - \bv_{i}^{\star\top}\BDelta^{\top}\bu_j^{\star}}
{\sigma^{\star}_{j}+\sigma^{\star}_{i}} \bu_i^{\star}\bv_j^{\star\top} + \BR,
\end{aligned}
\]
where
\[
\|\BR\|_F \lesssim \kappa\sqrt{n}\SNR^{-2},
\qquad \kappa:=\frac{\sigma^{\star}_{1}}{\sigma^{\star}_{n}}.
\]
\item In particular, if $m=n$ and $\sigma_i^{\star}=\sigma^{\star}$ for all $1\leq i\leq n$, then 
\begin{equation}
\PP(\BA)-\PP(\BA^{\star}) = \frac{1}{\sigma^{\star}} \BU^{\star}\Skew(\BU^{\star\top} \BDelta \BV^{\star})\BV^{\star\top}
+ \BR, \qquad \|\BR\|_F\lesssim\sqrt{n}\SNR^{-2}.
\end{equation}
\end{enumerate}
\end{theorem}

Perturbation bounds for the polar factor have been extensively studied~\cite{H86,KL91,M93,L95}, and its Fr\'echet derivative is characterized in~\cite{GL17}. A second-order residual bound also
follows from~\cite{FWWZ19}, since $\PP(\BA)$ is twice the upper-right block of the spectral projector onto the positive eigenspace of the symmetric dilation of $\BA$. In our framework, the leading term is obtained by combining the two components of the Riemannian Newton step for the joint SVD with $k=n$.

The denominators in part~(i) are sums of singular values, so repeated singular values are allowed. For $m=n$, the linear term in part~(i) takes the form
\begin{equation}\label{eq:polar-coeff}
\big[\BU^{\star\top}\D\PP(\BA^{\star})[\BDelta]\BV^{\star}\big]_{ij}
=\frac{2\big[\Skew(\BU^{\star\top}\BDelta\BV^{\star})\big]_{ij}}
       {\sigma_i^{\star}+\sigma_j^{\star}},\qquad 1\leq i,j\leq n.
\end{equation}
In particular, if $\BA^{\star}=\sigma^{\star}\I_n$, the linear term is
$\Skew(\BDelta)/\sigma^{\star}$. Thus, for $\BA=\I_n+\tau\BG$ with $|\tau|\|\BG\|\leq1/65$, we have
\[
\PP\left(\I_{n}+\tau\BG\right) = \I_{n}+\frac{\tau}{2}\left(\BG-\BG^{\top}\right)+\BR, \qquad \|\BR\|_F\lesssim\sqrt{n}\tau^{2}\|\BG\|^{2},
\]
where the first-order term is the projection of the perturbation $\tau\BG$ onto the
skew-symmetric matrices, i.e., onto the tangent space of $\Od(n)$ at $\I_{n}$.

\paragraph{Blockwise perturbation in orthogonal group synchronization.}
One prominent example of the polar retraction is in the orthogonal group synchronization via spectral methods.
We wish to recover $\BZ_1,\cdots,\BZ_n\in\Od(d)$ from noisy measurements of their relative orthogonal transformations. Let $\BZ=[\BZ_1^{\top},\cdots,\BZ_n^{\top}]^{\top}$. For $1\leq i<j\leq n$, we observe
\begin{equation}\label{eq:imcomplete1}
\BC_{ij}=\xi_{ij}(\BZ_i\BZ_j^{\top}+\sigma\BW_{ij}),\qquad
\BC_{ji}=\BC_{ij}^{\top},
\end{equation}
where the $\xi_{ij}$ are independent Bernoulli random variables with parameter $\theta\in(0,1]$, and the $\BW_{ij}$ are independent $d\times d$ standard Gaussian matrices, independent of the measurement pattern. We set $\xi_{ji}=\xi_{ij}$ and $\BW_{ji}=\BW_{ij}^{\top}$ for $i<j$. We take $\BC_{ii}=\theta\I_d$, since adding
$\theta\I_{nd}$ to the matrix with zero diagonal blocks preserves its eigenvectors.
Then $\BC\in\RR^{nd\times nd}$ satisfies
\begin{equation}\label{def:delta}
\BC=\theta\BZ\BZ^{\top}+\BDelta,\qquad
\BDelta_{ij}=(\xi_{ij}-\theta)\BZ_i\BZ_j^{\top}+\sigma\xi_{ij}\BW_{ij}, \quad \forall i\neq j,\qquad \BDelta_{ii}=0.
\end{equation}

The spectral relaxation is
\begin{equation}\label{eq:ogs-spectral}
\min_{\BS\in\RR^{nd\times d}} -\lag\BC,\BS\BS^{\top}\rag
\qquad {\rm s.t.}\qquad \BS^{\top}\BS=n\I_d.
\end{equation}
Let $\BSeig$ consist of the top $d$ eigenvectors of $\BC$, scaled so that $\BSeigt\BSeig=n\I_d$. Thus $\BSeig$ solves~\eqref{eq:ogs-spectral} and satisfies
\begin{equation}\label{eq:sync-eigenpairs}
\BC\BSeig=\BSeig\BLambda,\qquad
\BLambda=\diag(\lambda_1,\cdots,\lambda_d),\qquad
\BQ=\PP(\BZ^{\top}\BSeig), 
\end{equation}
where $\BQ$ minimizes $\|\BSeig-\BZ\BQ\|_F$ over $\Od(d)$. Rounding each $d\times d$ block of $\BSeig$ by its polar factor gives the spectral estimator
\begin{equation}\label{eq:Pn}
\BZeig := \PP_n(\BSeig),\qquad \BZeig_i=\PP(\BSeig_i),\qquad 1\leq i\leq n.
\end{equation}

The only nonzero eigenvalue of $\E\BC$ is $n\theta$,  with multiplicity $d$. To control all $n$ blocks simultaneously, we define
\begin{equation}\label{eq:loo-snr}
\SNR^{-1}:=\frac{\sqrt{\log n}+\sigma(\sqrt{d}+\sqrt{\log n})}{\sqrt{n\theta}}.
\end{equation}
The first term accounts for random sampling and the second for Gaussian noise. We assume
\begin{equation}\label{eq:loo-assumption}
\theta \gtrsim \frac{\log n}{n},\qquad \SNR\gtrsim 1,
\end{equation}
with sufficiently large absolute constants. Lemma~\ref{lem:Delta} gives the corresponding bounds on $\BDelta$ and its block rows.

\paragraph{A second-order approximation to the eigenvectors.}
Whenever $\BLambda$ is invertible,~\eqref{eq:sync-eigenpairs} gives
\[
\BSeig-\BC\BZ\BQ\BLambda^{-1} = \BC(\BSeig-\BZ\BQ)\BLambda^{-1}.
\]
The following result shows that one power step from $\BZ\BQ$, with each column scaled by the reciprocal of its empirical eigenvalue, approximates $\BSeig$ to second order in every block.

\begin{theorem}[Second-order approximation by one power iteration]\label{thm:blockwise}
Suppose $2\leq d\leq n$ and~\eqref{eq:loo-assumption} holds. Then, with probability at least $1-O(n^{-1})$,
\begin{equation}\label{eq:Si-linear}
\max_{1\leq i\leq n}
\left\|\BSeig_i-[\BC\BZ\BQ\BLambda^{-1}]_i\right\| \lesssim \SNR^{-2}.
\end{equation}
On the same event,
\begin{equation}\label{eq:blockwise-main}
\|\BLambda-n\theta\I_d\|\lesssim n\theta\SNR^{-1},\qquad
\max_i\frac{\|[\BDelta\BZ]_i\|}{n\theta} \lesssim \SNR^{-1}.
\end{equation}
\end{theorem}

We prove Theorem~\ref{thm:blockwise} in Appendix~\ref{sec:proof-spectral}.
To apply Theorem~\ref{thm:polar-perturb}(ii) at $\I_d$, we align the $i$-th block with $\BZ_i\BQ$ and define
\begin{equation}\label{eq:sync-polar-data}
\BA_i:=\BSeig_i\BQ^{\top}\BZ_i^{\top},\qquad
\BDelta_i:=\frac{1}{n\theta}[\BDelta\BZ]_i\BZ_i^{\top}.
\end{equation}
Here $[\BDelta\BZ]_i=[\BDelta]_{i:}\BZ=[\BDelta]_{:i}^{\top}\BZ$, where $[\BDelta]_{i:}$ and $[\BDelta]_{:i}$ denote the $i$-th block row and column of $\BDelta$, respectively. Since $\BZ^{\top}\BZ=n\I_d$, the aligned power iterate satisfies
\[
[\BC\BZ\BQ\BLambda^{-1}]_i\BQ^{\top}\BZ_i^{\top}
=\BZ_i\BQ(n\theta\BLambda^{-1})\BQ^{\top}\BZ_i^{\top}
 +[\BDelta\BZ]_i\BQ\BLambda^{-1}\BQ^{\top}\BZ_i^{\top}.
\]
Replacing $\BLambda^{-1}$ by $(n\theta)^{-1}\I_d$ in the noise term costs at most
\[
\frac{\|[\BDelta\BZ]_i\|}{n\theta}
\|n\theta\BLambda^{-1}-\I_d\|\lesssim\SNR^{-2}
\]
in operator norm by~\eqref{eq:blockwise-main}. Together
with~\eqref{eq:Si-linear}, this gives
\begin{equation}\label{eq:sync-unrounded-linear}
\max_i\left\|\BA_i-\I_d
 -\BZ_i\BQ(n\theta\BLambda^{-1}-\I_d)\BQ^{\top}\BZ_i^{\top}
 -\BDelta_i\right\|\lesssim\SNR^{-2}.
\end{equation}
The eigenvalue correction is symmetric, so by
Theorem~\ref{thm:polar-perturb}(ii) only $\Skew(\BDelta_i)$ contributes
to the first-order error after rounding.

\begin{theorem}[Distribution of the spectral estimator]\label{thm:spectral-main}
Suppose $2\leq d\leq n$ and~\eqref{eq:loo-assumption} holds. Let $N_i=\sum_{j\neq i}\xi_{ij}$ be the observed degree of vertex $i$. There exist matrices $\BG_i\in\RR^{d\times d}$, each with
i.i.d.~$\mathcal N(0,1)$ entries conditional on the measurement pattern, such that for all $1\leq i\leq n$,
\begin{equation}\label{eq:main_spectral}
\BZeig_i=\left(\I_d+\frac{\sigma\sqrt{N_i}}{2n\theta}
                    (\BG_i-\BG_i^{\top})\right)\BZ_i\BQ+\BR_i.
\end{equation}
With probability at least $1-O(n^{-1})$, the residuals satisfy
\[
\max_{1\leq i\leq n}\|\BR_i\|_F \lesssim \sqrt{d} \SNR^{-2}.
\]
\end{theorem}

Right multiplication by $\BQ^{\top}\BZ_i^{\top}$ gives the aligned error
\[
\BZeig_i\BQ^{\top}\BZ_i^{\top}-\I_d
=\frac{\sigma\sqrt{N_i}}{2n\theta}(\BG_i-\BG_i^{\top})
+\BR_i\BQ^{\top}\BZ_i^{\top}.
\]
Each $\BG_i$ is independent of the measurement pattern. The matrices $\BG_i$ need not be independent across vertices because two vertices can share an observed edge.
The degree $N_i$ determines the conditional Gaussian scale in~\eqref{eq:main_spectral}. 

For $\theta=1$ and any $d\geq2$, we have $N_i=n-1$, and the leading coefficient is $\sigma\sqrt{n-1}/(2n)$ as in~\cite[Theorem~2.2]{ZL25}. Since the sampling fluctuation vanishes, we can replace~\eqref{eq:loo-snr} throughout the proof by $\SNR^{-1}=\sigma(\sqrt{d}+\sqrt{\log n})/\sqrt{n}$, as in~\cite[Eq.~(5.3)]{L22b}. Thus, for a sufficiently small absolute constant $c>0$ and $\sigma\leq c\sqrt{n}/(\sqrt d+\sqrt{\log n})$, we obtain with probability at least $1-O(n^{-1})$ that
\[
\max_i\|\BR_i\|_F\lesssim \frac{\sigma^2\sqrt{d}}{n}(\sqrt{d}+\sqrt{\log n})^2, 
\]
which improves the remainder bound in~\cite[Theorem~2.2]{ZL25} by a factor of $\sqrt d$ when the condition numbers of the block Gram matrices are bounded. To compare the alignments, note that~\cite{ZL25} uses $\BQ^{\rm eig}=\PP(\BZ^{\top}\BZeig)$ after rounding. The linear terms in $n^{-1}\BZ^{\top}\BZeig$ cancel, since
\[
\sum_{i=1}^n \BZ_i^{\top}\Skew\big([\BDelta\BZ]_i\BZ_i^{\top}\big)\BZ_i
=\Skew(\BZ^{\top}\BDelta\BZ)=0.
\]
Thus, by~\eqref{eq:sign-var} and~\eqref{eq:Zi-final} below, $\|\BQ^{\rm eig}-\BQ\|_F\leq 2\|n^{-1}\BZ^{\top}\BZeig-\BQ\|_F\leq 2\max_i\|\BR_i\|_F$. Therefore, replacing $\BQ$ by $\BQ^{\rm eig}$ in the aligned error  preserves the order of the remainder.

\begin{proof}[\bf Proof of Theorem~\ref{thm:spectral-main}]
On the event in Theorem~\ref{thm:blockwise},
\eqref{eq:blockwise-main} and~\eqref{eq:sync-unrounded-linear} give $\max_i\|\BA_i-\I_d\|\lesssim\SNR^{-1}$. For a sufficiently large constant in~\eqref{eq:loo-assumption}, this bound is at most $1/65$.
In particular, every $\BA_i$ is nonsingular. By orthogonal equivariance, $\PP(\BA_i)=\BZeig_i\BQ^{\top}\BZ_i^{\top}$ in~\eqref{eq:sync-polar-data}. Applying
Theorem~\ref{thm:polar-perturb}(ii) at $\I_d$ gives
\begin{equation}\label{eq:sync-polar-taylor}
\max_i\left\|\PP(\BA_i)-\I_d-\Skew(\BA_i-\I_d)\right\|_F
\lesssim\sqrt d\SNR^{-2}.
\end{equation}
The eigenvalue correction in~\eqref{eq:sync-unrounded-linear} is symmetric. Taking the skew-symmetric part and using $\|\Skew(\BX)\|_F\leq\sqrt d\|\BX\|$ for $\BX\in\RR^{d\times d}$ gives $\max_i\|\Skew(\BA_i-\I_d)-\Skew(\BDelta_i)\|_F\lesssim\sqrt d\SNR^{-2}$. Together with~\eqref{eq:sync-polar-data} and~\eqref{eq:sync-polar-taylor}, this yields
\begin{equation}\label{eq:Zi-final}
\max_i\left\|\BZeig_i\BQ^{\top}\BZ_i^{\top}-\I_d
-\frac{1}{n\theta}\Skew\big([\BDelta\BZ]_i\BZ_i^{\top}\big)\right\|_F \lesssim\sqrt d\SNR^{-2}.
\end{equation}

By~\eqref{def:delta}, for every $i$ we have
\begin{equation}\label{eq:skew-dist}
\begin{aligned}
[\BDelta\BZ]_i\BZ_i^{\top}
& = \big(N_i-(n-1)\theta\big)\I_d +\sigma\sum_{j\neq i}\xi_{ij}\BW_{ij}\BZ_j\BZ_i^{\top}\\
& = \big(N_i-(n-1)\theta\big)\I_d+\sigma\sqrt{N_i}\BG_i.
\end{aligned}
\end{equation}
Here, for $N_i>0$, we take $\BG_i=N_i^{-1/2}\sum_{j\neq i}\xi_{ij}\BW_{ij}\BZ_j\BZ_i^{\top}$. Conditional on the measurement pattern, the summands corresponding to observed edges are independent standard Gaussian matrices by orthogonal invariance. If $N_i=0$, we may take $\BG_i$ to be an independent standard Gaussian matrix.
Taking the skew-symmetric part of~\eqref{eq:skew-dist} removes the degree fluctuation. Substituting
into~\eqref{eq:Zi-final} and multiplying on the right by $\BZ_i\BQ$ proves~\eqref{eq:main_spectral} with the claimed remainder bound.
\end{proof}

\subsection{Low-rank matrix sensing}\label{ss:lr}

The general framework of Section~\ref{ss:framework} applies to arbitrary linear measurement ensembles. In this section, we illustrate the framework in the simplest yet nontrivial setting, where the measurement operator is nearly isometric on low-rank matrices. Without loss of generality, let $m\geq n$ and $\BZ^{\star}\in\RR^{m\times n}$ be the ground-truth signal of rank $k\leq n$, with the singular value decomposition
\[
\BZ^{\star}=\BU^{\star}\BSigma^{\star}\BV^{\star\top},
\qquad \BU^{\star}\in\St(k,m),\quad \BV^{\star}\in\St(k,n),
\]
where $\BU^{\star}=[\bu^{\star}_{1},\cdots,\bu^{\star}_{k}]$, 
$\BV^{\star}=[\bv^{\star}_{1},\cdots,\bv^{\star}_{k}]$ and
\begin{equation}\label{eq:Sigmastar}
\BSigma^{\star}=\diag(\sigma^{\star}_{1}, \cdots, \sigma^{\star}_{k})
\end{equation}
collects the nonzero singular values $\sigma^{\star}_{1}\geq\cdots\geq\sigma^{\star}_{k} > 0$. We write $\sigma^{\star}_{\min}:=\sigma^{\star}_{k}$ for the smallest signal singular value and $\sigma^{\star}_{\max}:=\sigma^{\star}_{1}$ for
the largest.

The measurements are obtained through a linear measurement operator $\A:\RR^{m\times n}\to\RR^{N}$ with adjoint $\A^*:\RR^{N}\to\RR^{m\times n}$, i.e., 
\begin{equation}\label{eq:li-measurements}
\by=\A(\BZ^{\star})+\beps\in\RR^{N},
\end{equation}
where $\beps\in\RR^{N}$ is additive noise and $N$ is the number of measurements. In many applications, the linear operator $\A$ is random. A canonical example, treated in Corollary~\ref{cor:lr-gaussian}, is the \emph{Gaussian sensing model}: for
$1\leq i\leq N$,
\begin{align}\label{eq:lr-gaussian-sensing}
[\A(\BZ)]_{i}=\frac{1}{\sqrt{N}}\lag \BG_{i},\BZ\rag,
\qquad
\A^*(\bz)=\frac{1}{\sqrt{N}}\sum_{i=1}^{N} z_{i} \BG_{i},
\end{align}
where all entries of $\BG_{1},\cdots,\BG_{N}\in\RR^{m\times n}$ are independent standard Gaussians. The noise entries $\eps_{i}\sim\mathcal{N}(0,\tau_{\eps}^{2}/N)$ are independent of one another and of the sensing matrices. The $1/\sqrt{N}$ normalization makes $\A$ an isometry in expectation, i.e.,  $\E[\A^*\A(\BZ)]=\BZ$ for any $\BZ\in\RR^{m\times n}$.

To recover $\BZ^{\star}$ from $(\A,\by)$,  we consider the nuclear-norm regularized least squares estimator with rank at most $k$ and regularization parameter $\lambda>0$:
\begin{equation}\label{eq:lr-lasso}
\widehat{\BZ}\in\argmin~
\frac{1}{2}\|\A(\BZ-\BZ^{\star})-\beps\|_F^{2}+\lambda\|\BZ\|_{*},~~\rank(\BZ)\leq k,~~\BZ\in\RR^{m\times n}.
\end{equation}
Following the low-rank factorization of Burer and Monteiro~\cite{BM03,BM05} and its use in nuclear-norm minimization~\cite[Section~5.3]{RFP10}, we write $\BZ=\BU\BV^{\top}$ with $\BU\in\RR^{m\times k}$ and $\BV\in\RR^{n\times k}$. By the variational characterization of the nuclear norm,
\[
\|\BZ\|_{*}=\min_{\BU\BV^{\top}=\BZ}\frac{1}{2}\Big(\|\BU\|_F^{2}+\|\BV\|_F^{2}\Big),
\]
so~\eqref{eq:lr-lasso} is equivalent to the smooth nonconvex problem
\begin{equation}\label{eq:lr-obj}
\min_{\BU\in\RR^{m\times k}, \BV\in\RR^{n\times k}}~
f(\BU,\BV) :=\frac{1}{2}\| \A(\BU\BV^{\top} - \BZ^{\star}) - \beps\|_F^2 + \frac{\lambda}{2}\Big(\|\BU\|_F^2 + \|\BV\|_F^2\Big).
\end{equation}
We write $\BX=(\BU,\BV)$ for the pair of factors and $\BZ=\BU\BV^{\top}$ for their product, and denote an empirical global minimizer by $\widehat{\BX}=(\widehat{\BU},\widehat{\BV})\in\argmin f(\BU,\BV)$. The first-order optimality conditions of~\eqref{eq:lr-obj} force every minimizer to be balanced, i.e., $\widehat{\BU}^{\top}\widehat{\BU}=\widehat{\BV}^{\top}\widehat{\BV}$. The variational characterization gives the same optimal value for~\eqref{eq:lr-obj} and~\eqref{eq:lr-lasso} with $\widehat{\BU}\widehat{\BV}^{\top}=\widehat{\BZ}$. All full-rank balanced pairs form the smooth manifold
\begin{equation}\label{eq:lr-manifold}
\overline{\cal M}:=\left\{(\BU,\BV)\in\RR^{m\times k}\times\RR^{n\times k}:\BU^{\top}\BU=\BV^{\top}\BV\succ 0\right\}.
\end{equation}
Since $f(\BU,\BV)$ is invariant under the right $\Od(k)$-action $(\BU,\BV)\mapsto(\BU\BQ,\BV\BQ)$, we use the quotient manifold
\begin{equation}\label{eq:lr-manifold2}
{\cal M}:=\overline{\cal M}/\Od(k)
\end{equation}
for the local analysis at the full-rank population minimizer. 

\paragraph{Population minimizer.}
In the random-measurement model, we assume $\E\A^*\A={\rm Id}$ and $\E\A^*(\beps)=0 $. We define $f^{\star}$ as the expectation of $f$ over the data, with the additive constant $\frac{1}{2}\E\|\beps\|_F^2$ removed. We quantify how close $\A$ is to an isometry on low-rank matrices through the restricted isometry property (RIP):
\begin{definition}[\bf Restricted isometry property]
For a positive integer $r$, $\delta_{r}\geq 0$ is the smallest constant such that
\begin{equation}\label{eq:lr-rip}
\Big| \|\A(\BX)\|_F^{2}-\|\BX\|_F^{2} \Big|\leq \delta_{r} \|\BX\|_F^{2}~~\text{for all }\BX\in\RR^{m\times n}\text{ with }\rank(\BX)\leq r.
\end{equation}
\end{definition}

With these assumptions, the population objective is
\[
f^{\star}(\BU,\BV):=\frac{1}{2}\|\BU\BV^{\top}-\BZ^{\star}\|_F^{2} +\frac{\lambda}{2}\Big(\|\BU\|_F^{2}+\|\BV\|_F^{2}\Big),
\]
whose balanced minimizer is obtained by soft-thresholding the singular values. Let $\sigma_{\lambda,i}^{\star}:=(\sigma_i^{\star}-\lambda)_{+}$, $\BSigma_{\lambda}^{\star}:=\diag(\sigma_{\lambda,1}^{\star},\ldots,\sigma_{\lambda,k}^{\star})$ and  $\sigma_{\lambda,\min}^{\star}=\sigma_{\lambda,k}^{\star}$. Then a balanced minimizer is
\begin{equation}\label{eq:lr-Xstar}
\BX^{\star}_{\lambda}:=\Big(\BU^{\star}\BSigma_{\lambda}^{\star 1/2},\BV^{\star}\BSigma_{\lambda}^{\star 1/2}\Big),~~~\|\BX_{\lambda}^{\star}\|_F^2 = 2 \|\BSigma_{\lambda}^{\star 1/2}\|_F^2
\end{equation}
with corresponding thresholded signal
\[
\BZ^{\star}_{\lambda}:=\BU^{\star}\BSigma_{\lambda}^{\star}\BV^{\star\top} = \argmin_{\BZ}\frac{1}{2}\|\BZ-\BZ^{\star}\|_F^{2}+\lambda\|\BZ\|_{*}.
\] 
We assume $\lambda\leq\sigma^{\star}_{\min}/2$, so all $k$ singular values remain positive and $\BSigma_{\lambda}^{\star} = \BSigma^{\star}-\lambda\I_k$. The pair $\BX^{\star}_{\lambda}$ is the
population target of the estimator, and our goal is a non-asymptotic second-order expansion of
the deviation
\[
\widehat{\BX}\widehat{\BQ}-\BX^{\star}_{\lambda},\qquad
\widehat{\BQ}:=\PP(\widehat{\BX}^{\top}\BX^{\star}_{\lambda})\in\Od(k), 
\]
where $\widehat{\BQ}$ is the Procrustes alignment of $\widehat{\BX}$ to $\BX^{\star}_{\lambda}$. If the cross-product is singular, we take any orthogonal polar factor.

\paragraph{Effective noise and signal-to-noise ratio.}
Before presenting the main result, we define the effective noise
\begin{equation}\label{def:Phi}
\begin{aligned}
\BPhi_{\lambda} & := \A^*\A(\BZ^{\star}_{\lambda}-\BZ^{\star}) - (\BZ^{\star}_{\lambda}-\BZ^{\star}) - \A^*(\beps) \\
& = - \lambda\left(\A^*\A - {\rm Id}\right)(\BU^{\star}\BV^{\star\top}) - \A^*(\beps) \in \RR^{m\times n},
\end{aligned}
\end{equation}
where $\BZ^{\star}_{\lambda}-\BZ^{\star}=-\lambda\BU^{\star}\BV^{\star\top}$ and $\lambda < \sigma_k^{\star}$. Note that $\BPhi_{\lambda}$ combines the design fluctuation $(\A^*\A-{\rm Id})(\BZ^{\star}_{\lambda}-\BZ^{\star})$ with the noise term $-\A^*(\beps)$. We measure the signal strength by
\[
\mu^{\star}_{\min}:=\min\{\sigma^{\star}_{\min}, 2(\sigma^{\star}_{\min}-\lambda)\}
\]
where $\sigma^{\star}_{\min}$ is the smallest nonzero singular value of $\BZ^{\star}$. In particular, it holds that
\[
\mu^{\star}_{\min} =\sigma^{\star}_{\min},~~{\rm if}~~\lambda\leq\frac{\sigma^{\star}_{\min}}{2}.
\]
The value $\mu^{\star}_{\min}$ is a lower bound for the smallest eigenvalue of the population Riemannian Hessian
$\Hess f^{\star}(\BX^{\star}_{\lambda})$ on the horizontal space. We define the inverse signal-to-noise ratio and the conditioning parameter as
\[
\SNR^{-1}:=\frac{\|\BPhi_{\lambda}\|}{\mu^{\star}_{\min}},
\qquad \kappa:=\frac{\|\BSigma_{\lambda}^{\star}\|}{\mu^{\star}_{\min}}=\frac{\sigma^{\star}_{\max}-\lambda}{\sigma^{\star}_{\min}}\geq\frac{1}{2}.
\]

Now we present the main result for the high-order perturbation of the matrix LASSO estimator.
\begin{theorem}[Second-order expansion for low-rank factorization]\label{thm:lr-main}
Let $\widehat{\BX}=(\widehat{\BU},\widehat{\BV})$ be a global minimizer of the factorized objective~\eqref{eq:lr-obj} with regularization $0 < \lambda \leq \sigma^{\star}_{\min}/2$, and let $\BX^{\star}_{\lambda}$ be the population minimizer in~\eqref{eq:lr-Xstar} with effective noise $\BPhi_{\lambda}$ of~\eqref{def:Phi}. Suppose $\A$ satisfies the restricted isometry property~\eqref{eq:lr-rip} for all matrices of rank at most $2k$ with $\delta_{2k}\leq 1/2$ and $\SNR^{-1}+2\kappa\delta_{2k}<1$. Let
\[
\widehat{\BQ}:=\PP(\widehat{\BX}^{\top}\BX^{\star}_{\lambda}) \in\argmin_{\BQ\in\Od(k)}\left\|\widehat{\BX}\BQ-\BX^{\star}_{\lambda}\right\|_F
\]
be the Procrustes alignment. Then
\begin{equation}\label{eq:lr-expansion}
\begin{aligned}
& \widehat{\BU}\widehat{\BQ}-\BU^{\star}\BSigma_{\lambda}^{\star 1/2}={\cal J}_{\lambda,U}(\BPhi_{\lambda})+\BR_U, \qquad \widehat{\BV}\widehat{\BQ}-\BV^{\star}\BSigma_{\lambda}^{\star 1/2}={\cal J}_{\lambda,V}(\BPhi_{\lambda})+\BR_V, \\
& \widehat{\BZ} = \BZ^{\star}_{\lambda} + \BU^{\star}\BSigma_{\lambda}^{\star 1/2} {\cal J}_{\lambda, V}(\BPhi_{\lambda})^{\top} +  {\cal J}_{\lambda, U}(\BPhi_{\lambda}) \BSigma_{\lambda}^{\star 1/2}\BV^{\star\top}+ \BR_{\BZ},
\end{aligned}
\end{equation}
where ${\cal J}_{\lambda}=({\cal J}_{\lambda,U},{\cal J}_{\lambda,V}):\RR^{m\times n}\to{\cal H}_{\BX^{\star}_{\lambda}}$ is the linear map
\[
{\cal J}_{\lambda}(\BPhi):= ({\cal J}_{\lambda,U}(\BPhi), {\cal J}_{\lambda,V}(\BPhi)) = -\left[\Hess f^{\star}(\BX^{\star}_{\lambda})\right]^{-1} \Big(\BPhi \BV^{\star}\BSigma_{\lambda}^{\star 1/2}, \BPhi^{\top}\BU^{\star}\BSigma_{\lambda}^{\star 1/2}\Big),
\]
with 
\begin{equation}\label{eq:lr-cor-J}
\begin{aligned}
{\cal J}_{\lambda,U}(\BPhi)&=-(\I_m-\BU^{\star}\BU^{\star\top}) \BPhi \BV^{\star}\BSigma^{\star-1}\BSigma_{\lambda}^{\star 1/2}\\
&\quad-\BU^{\star}\Big(\BS_{\lambda}\odot\Sym(\BU^{\star\top}\BPhi\BV^{\star})+\BS_0\odot\Skew(\BU^{\star\top}\BPhi\BV^{\star})\Big)\BSigma_{\lambda}^{\star 1/2},\\
{\cal J}_{\lambda,V}(\BPhi)&=-(\I_n-\BV^{\star}\BV^{\star\top}) \BPhi^{\top}\BU^{\star}\BSigma^{\star-1}\BSigma_{\lambda}^{\star 1/2} \\
&\quad-\BV^{\star}\Big(\BS_{\lambda}\odot\Sym(\BU^{\star\top}\BPhi\BV^{\star})-\BS_0\odot\Skew(\BU^{\star\top}\BPhi\BV^{\star})\Big)\BSigma_{\lambda}^{\star 1/2}
\end{aligned}
\end{equation}
and
\[
\|{\cal J}_{\lambda}(\BPhi)\| \leq \frac{\sqrt{2}\| \BSigma_{\lambda}^{\star 1/2} \|\|\BPhi\|}{\mu_{\min}^{\star}}
\]
following from Lemma~\ref{lem:lr-newton-step}.
Here $\odot$ denotes the Hadamard product and
\[
(\BS_{\lambda})_{ij}:=\frac{1}{\sigma_i^{\star}+\sigma_j^{\star}-2\lambda},\qquad (\BS_0)_{ij}=\frac{1}{\sigma_i^{\star}+\sigma_j^{\star}},\qquad 1\leq i,j\leq k.
\]
The residuals $\BR=(\BR_U,\BR_V)$ and $\BR_{\BZ}$ satisfy
\begin{equation}\label{eq:lr-residual}
\begin{aligned}
\|\BR\|_F & \lesssim \kappa \|\BSigma_{\lambda}^{\star 1/2}\| \sqrt{k} \SNR^{-1}\Big(\sqrt{k} \SNR^{-1}+\kappa\delta_{2k}\Big), \qquad \kappa=\frac{\| \BSigma_{\lambda}^{\star}\|}{\mu^{\star}_{\min}}, \\
\|\BR_{\BZ}\|_F & \lesssim \kappa \|\BSigma_{\lambda}^{\star}\| \sqrt{k} \SNR^{-1}\Big(\sqrt{k} \SNR^{-1}+\kappa\delta_{2k}\Big).
\end{aligned}
\end{equation}
\end{theorem}

Related distributional characterizations of low-rank estimators have been studied in~\cite{CFM+19,B24,AV25}. In particular, Chen et al.~\cite{CFM+19} derive non-asymptotic distributional approximations for the debiased factors in noisy matrix completion, while Bastani~\cite{B24} establishes asymptotic normality for generalized low-rank matrix sensing with a positive semidefinite target via Riemannian geometry. Here we obtain a deterministic, non-asymptotic expansion of the jointly aligned factors of the rectangular matrix LASSO estimator under the RIP. As in the eigenvector and singular vector problems,
the leading term is precisely a single Riemannian Newton step. An additional feature of matrix sensing is that the sensing operator also perturbs the curvature of the objective, giving rise to the term proportional to $\delta_{2k}\SNR^{-1}$ in the residual bound~\eqref{eq:lr-residual}.

For the proof, when $\kappa(\sqrt{k}\SNR^{-1}+\delta_{2k})$ is sufficiently small, we prove Theorem~\ref{thm:lr-main} by applying Theorem~\ref{thm:master} at $\BX^{\star}_{\lambda}$. We take $\|\cdot\|_{\rm loc} =\|\cdot\|_F$ and $r\lesssim \|\BSigma_{\lambda}^{\star 1/2}\|\sqrt{k} \SNR^{-1}$. On this ball, we can take $L(r)\lesssim\|\BSigma_{\lambda}^{\star 1/2}\|r^2$ and $\eta(r)\lesssim\kappa r^3(r+\|\BSigma_{\lambda}^{\star 1/2}\|\delta_{2k})$. Theorem~\ref{thm:lr-main} is deterministic: apart from the RIP and the stated bound on the effective noise, we impose no distributional assumptions on $\A$ or $\beps$. Although we only consider operators satisfying the RIP here, the framework applies to a more general family of low-rank matrix recovery problems.

\paragraph{Decomposition of the leading term.} 

By linearity, we have
\[
\begin{aligned}
\widehat{\BX}\widehat{\BQ} - \BX_{\lambda}^{\star} & = {\cal J}_{\lambda}(\BPhi_{\lambda}) + \BR  = - \lambda {\cal J}_{\lambda}\Big((\A^*\A - {\rm Id})(\BU^{\star}\BV^{\star\top})\Big) - {\cal J}_{\lambda}(\A^*(\beps)) + \BR 
\end{aligned}
\]
where the first term is the design fluctuation induced by regularization and the second is due to the additive noise. Under Gaussian sensing model, both terms are centered. When the target is $\BX_0^{\star}$, the
deterministic regularization bias is $\BX_{\lambda}^{\star}-\BX_0^{\star}$.

\paragraph{A special example as $\lambda\rightarrow 0$.}
As $\lambda\downarrow 0$, the two linear maps in~\eqref{eq:lr-cor-J} converge to
\[
\begin{aligned}
{\cal J}_{0,U}(\BPhi)&=-(\I_m-\BU^{\star}\BU^{\star\top}) \BPhi \BV^{\star}\BSigma^{\star-1/2} -\BU^{\star}\Big(\BS_0\odot (\BU^{\star\top}\BPhi\BV^{\star})\Big)\BSigma^{\star 1/2},\\
{\cal J}_{0,V}(\BPhi)&=-(\I_n-\BV^{\star}\BV^{\star\top}) \BPhi^{\top}\BU^{\star}\BSigma^{\star-1/2} -\BV^{\star}\Big(\BS_0\odot(\BV^{\star\top}\BPhi^{\top}\BU^{\star})\Big)\BSigma^{\star 1/2}.
\end{aligned}
\]

Let $\widehat{\BZ}_0$ be any limit point of the corresponding products as $\lambda\downarrow0$. Such a limit point exists by Lemma~\ref{lem:lr-first-order} and minimizes~\eqref{eq:lr-lasso} at $\lambda=0$ by continuity. Passing to the limit along the same subsequence gives
\begin{equation}\label{eq:ZZlead}
\begin{aligned}
\widehat{\BZ}_0 - \BZ^{\star} & = \BU^{\star} \BU^{\star\top}\A^*(\beps) (\I_n - \BV^{\star}\BV^{\star\top}) + (\I_m-\BU^{\star}\BU^{\star\top}) \A^*(\beps)\BV^{\star}\BV^{\star\top} \\
& \quad + \BU^{\star}\BSigma^{\star} \Big(\BS_0\odot(\BU^{\star\top}\A^*(\beps)\BV^{\star})\Big)\BV^{\star\top} + \BU^{\star} \Big(\BS_0\odot(\BU^{\star\top}\A^*(\beps)\BV^{\star})\Big)\BSigma^{\star}\BV^{\star\top} + \BR_{\BZ} \\
&  = \BU^{\star} \BU^{\star\top}\A^*(\beps) + (\I_m-\BU^{\star}\BU^{\star\top}) \A^*(\beps)\BV^{\star}\BV^{\star\top}  + \BR_{\BZ}, 
\end{aligned}
\end{equation}
where $\BPhi_0 = -\A^*(\beps)$ and $\BSigma^{\star} \Big(\BS_0\odot(\BU^{\star\top}\A^*(\beps)\BV^{\star})\Big) +  \Big(\BS_0\odot(\BU^{\star\top}\A^*(\beps)\BV^{\star})\Big)\BSigma^{\star} = \BU^{\star\top}\A^*(\beps)\BV^{\star}$.

\paragraph{A rank-one example.}

Let $\BZ^{\star}=\sigma^{\star}\bu^{\star}\bv^{\star\top}$ with unit singular vectors and $\BZ^{\star}_{\lambda} = (\sigma^{\star}-\lambda)\bu^{\star}\bv^{\star\top}$. For $k=1$, the effective noise in~\eqref{def:Phi} is
\[
\BPhi_{\lambda}=-\lambda(\A^*\A-{\rm Id})(\bu^{\star}\bv^{\star\top})-\A^*(\beps).
\]
In~\eqref{eq:lr-cor-J}, the skew-symmetric part vanishes and $\BS_{\lambda} = \BSigma_{\lambda}^{\star -1}/2 =1/[2(\sigma^{\star}-\lambda)]$ for $k=1$. In addition, it holds that
\[
\BSigma_{\lambda}^{\star 1/2} \BSigma^{\star -1} = \frac{\sqrt{\sigma^{\star} -\lambda } }{\sigma^{\star}}.
\]

Thus the two aligned factors in~\eqref{eq:lr-expansion} satisfy
\[
\begin{aligned}
\widehat{\BU}\widehat{\BQ}&=\sqrt{\sigma^{\star}-\lambda}\,\bu^{\star}
-\frac{\sqrt{\sigma^{\star}-\lambda}}{\sigma^{\star}}(\I_m-\bu^{\star}\bu^{\star\top})\BPhi_{\lambda}\bv^{\star}
-\frac{\bu^{\star}\bu^{\star\top}\BPhi_{\lambda}\bv^{\star}}{2\sqrt{\sigma^{\star}-\lambda}} +\BR_U,\\
\widehat{\BV}\widehat{\BQ} & =\sqrt{\sigma^{\star}-\lambda}\,\bv^{\star}
-\frac{\sqrt{\sigma^{\star}-\lambda}}{\sigma^{\star}}(\I_n-\bv^{\star}\bv^{\star\top})\BPhi_{\lambda}^{\top}\bu^{\star}
-\frac{\bv^{\star}\bv^{\star\top}\BPhi_{\lambda}^{\top}\bu^{\star}}{2\sqrt{\sigma^{\star}-\lambda}}+\BR_V .
\end{aligned}
\]

\paragraph{Gaussian sensing.}
We now specialize to the Gaussian sensing model~\eqref{eq:lr-gaussian-sensing}. It suffices to estimate $\SNR$ and $\delta_{2k}$ and we begin with $\|\BPhi_{\lambda}\|$ in~\eqref{def:Phi}.

\begin{lemma}[Effective noise under Gaussian sensing]\label{lem:lr-Qlambda}
In the Gaussian sensing model~\eqref{eq:lr-gaussian-sensing}, fix $\gamma\geq1$ and let
\[
\rho_{N}:=\sqrt{\frac{k(m+n)}{N}}\Big(1+\gamma\log(N+m+n)\Big).
\]
Then, with probability at least $1 - (N+m+n)^{-\gamma}$,
\begin{equation}\label{eq:lr-Qlambda-bound}
\left\|(\A^*\A-{\rm Id})(\BU^{\star}\BV^{\star\top})\right\| \lesssim \rho_N, \quad
\left\|\A^*(\beps)\right\| \lesssim \frac{\tau_{\eps}\rho_N}{\sqrt{k}}.
\end{equation}
Hence $\|\BPhi_{\lambda}\|\lesssim(\lambda+\tau_{\eps}/\sqrt{k})\rho_N$ and thus
\[
\SNR^{-1}\lesssim \frac{(\lambda+\tau_{\eps}/\sqrt{k})\rho_N}{\mu_{\min}^{\star}}
\]
holds under the Gaussian sensing model.
\end{lemma}

Appendix~\ref{ss:lr-Qlambda-proof} gives the proof of Lemma~\ref{lem:lr-Qlambda}. The following standard RIP estimate holds for both Gaussian and Bernoulli sensing matrices with the same $1/\sqrt{N}$ normalization~\cite{RFP10,CP11,LMPV17}.

\begin{theorem}[{Restricted isometry of nearly isometric ensembles,~\cite[Corollary 1.5]{LMPV17} and \cite[Theorem 2.3]{CP11}}]\label{thm:rip}
Suppose $\A(\cdot)$ satisfies $\A(\BZ) = \{N^{-1/2}\lag \BG_i, \BZ\rag\}_{i=1}^N$ where all entries of $\BG_1,\ldots,\BG_N\in\RR^{m\times n}$ are independent and are either all standard normal or all Rademacher. There are absolute constants $c_0,c_1>0$ such that, for $0<\delta<1$ and $1\leq r\leq\min\{m,n\}$, if $N\geq c_0\delta^{-2}r(m+n)$, then with probability at least $1-e^{-c_1\delta^2N}$,
\[
(1-\delta)\|\BX\|_F^2\leq\|\A(\BX)\|_F^2\leq(1+\delta)\|\BX\|_F^2
\qquad\text{for every $\BX$ with $\rank(\BX)\leq r$.}
\]
Thus $\delta_r(\A)\leq\delta$. Taking $r=\min\{2k,n\}$ gives $\delta_{2k}\leq\delta$ with the same probability whenever $N\gtrsim\delta^{-2}k(m+n)$.
\end{theorem}

With Lemma~\ref{lem:lr-Qlambda} and Theorem~\ref{thm:rip}, we can establish the following result.

\begin{corollary}[Second-order expansion under Gaussian matrix sensing]\label{cor:lr-gaussian}
Consider the Gaussian sensing model~\eqref{eq:lr-gaussian-sensing} and fix $0<\lambda\leq\sigma^{\star}_{\min}/2$. Let $\widehat{\BX}=(\widehat{\BU},\widehat{\BV})$ be a global minimizer of~\eqref{eq:lr-obj} and
$\widehat{\BQ}=\PP(\widehat{\BX}^{\top}\BX^{\star}_{\lambda})\in\Od(k)$. 
For any $\gamma\geq 1$,
suppose the number of measurements satisfies
\begin{equation}\label{eq:lr-cor-cond}
N \gtrsim \max \left\{  \kappa^{3}  ,\left(\frac{\sqrt{k}\lambda+\tau_{\eps}}{\mu^{\star}_{\min}}\right)^{2}\right\}  k(m+n)\Big(1+\gamma\log(N+m+n)\Big)^{2},
\end{equation}
with a sufficiently large absolute constant, i.e., $\max\left\{ \kappa^{3/2},  \frac{\sqrt{k}\lambda+\tau_{\eps}}{\mu^{\star}_{\min}} \right\}  \rho_N \leq c$ for a sufficiently small absolute constant $c>0$.
Then with probability at least $1-(N+m+n)^{-\gamma}-e^{-c k(m+n)}$,  we have
\[
\delta_{2k}\lesssim \sqrt{\frac{k(m+n)}{N}},\quad \kappa\delta_{2k}<\frac{1}{4},~~~~\sqrt{k} \SNR^{-1}\leq\frac{1}{2},~~~~\sqrt{k} \SNR^{-1} + 2\kappa\delta_{2k} < 1.
\]
These bounds verify the assumptions of Theorem~\ref{thm:lr-main}. The aligned factors admit the expansion
\begin{align}\label{eq:lr-cor-expansion}
\begin{aligned}
\widehat{\BX}\widehat{\BQ} - \BX_{\lambda}^{\star}=-\lambda {\cal J}_{\lambda}\Big((\A^*\A-{\rm Id})(\BU^{\star}\BV^{\star\top})\Big) - {\cal J}_{\lambda}\Big(\A^*(\beps)\Big) + \BR
\end{aligned}
\end{align}
where
\begin{equation}\label{eq:lr-cor-bias-fluct}
\begin{aligned}
\left\|{\cal J}_{\lambda}\Big((\A^*\A-{\rm Id})(\BU^{\star}\BV^{\star\top})\Big)\right\| \lesssim \frac{\|\BSigma_{\lambda}^{\star 1/2}\|}{\mu^{\star}_{\min}}\rho_N,~~~
\left\|{\cal J}_{\lambda}\Big(\A^*(\beps)\Big)\right\| \lesssim \frac{\|\BSigma_{\lambda}^{\star 1/2}\|}{\mu^{\star}_{\min}}\frac{\tau_{\eps}\rho_N}{\sqrt{k}}
\end{aligned}
\end{equation}
and
\[
\|{\cal J}_{\lambda}(\BPhi_{\lambda})\| \lesssim \frac{\|\BSigma_{\lambda}^{\star 1/2}\| (\lambda + \tau_{\eps}/\sqrt{k}) }{\mu_{\min}^{\star}}\rho_N,~~~~\|{\cal J}_{\lambda}(\BPhi_{\lambda})\|_F \lesssim \frac{\|\BSigma_{\lambda}^{\star 1/2}\| (\sqrt{k}\lambda + \tau_{\eps} ) }{\mu_{\min}^{\star}}\rho_N
\]
with $\sqrt{k}\SNR^{-1}\lesssim(\sqrt{k}\lambda+\tau_{\eps})\rho_N/\mu^{\star}_{\min}$.
Substituting these estimates into~\eqref{eq:lr-residual}, we find that the residual $\BR=(\BR_U,\BR_V)$ satisfies
\begin{equation}\label{eq:lr-cor-residual}
\begin{aligned}
\|\BR\|_F  \lesssim \frac{\kappa\|\BSigma_{\lambda}^{\star 1/2}\|(\sqrt{k}\lambda+\tau_{\eps})}{\mu^{\star}_{\min}} \left(\frac{\sqrt{k}\lambda+\tau_{\eps} }{\mu^{\star}_{\min}}+\kappa \right) \rho_N^2.
\end{aligned}
\end{equation}
In particular, this bound is of smaller order than the preceding Frobenius bound for $ {\cal J}_{\lambda}(\BPhi_{\lambda})$ if $\kappa\big((\sqrt{k}\lambda+\tau_{\eps})/\mu_{\min}^{\star}+\kappa\big)\rho_N=o(1)$. Under~\eqref{eq:lr-cor-cond} alone, the first-order estimates give
\begin{equation}\label{eq:lr-classical-factor}
\left\|\widehat{\BX}\widehat{\BQ} - \BX_{\lambda}^{\star} \right\|_F  \lesssim  \|\BSigma_{\lambda}^{\star 1/2}\| \frac{(\sqrt{k}\lambda +\tau_{\eps})\rho_N}{\mu_{\min}^{\star}},~~~\|\widehat{\BZ} - \BZ_{\lambda}^{\star}\|_F\lesssim \kappa (\sqrt{k}\lambda +\tau_{\eps})\rho_N.
\end{equation}

Let $\BX^{\star}:=\BX_0^{\star}=(\BU^{\star}\BSigma^{\star 1/2},\BV^{\star}\BSigma^{\star 1/2})$. If $\sqrt{k}\lambda\lesssim\sqrt{\kappa}\,\tau_{\eps}\rho_N$, then
\begin{align}\label{eq:lr_bias_error}
\left\|\widehat{\BX}\widehat{\BQ} - \BX^{\star} \right\|_F \lesssim \frac{\kappa^{1/2}\tau_{\eps}\rho_N }{\sqrt{\mu^{\star}_{\min}}},~~~~\left\|\widehat{\BZ}-\BZ^{\star}\right\|_F  \lesssim \kappa \tau_{\eps} \rho_N 
\end{align}
since $\|\BX^{\star}_{\lambda} - \BX^{\star}\|_F \leq \sqrt{2k}\lambda/\sqrt{\mu^{\star}_{\min}}$ and $\|\BZ_{\lambda}^{\star} - \BZ^{\star}\|_F = \sqrt{k}\lambda$. The matrix bound in~\eqref{eq:lr_bias_error} also holds under $\sqrt{k}\lambda\lesssim\kappa\tau_{\eps}\rho_N$.
\end{corollary}

\paragraph{Directional variance.}
Under Gaussian sensing, for fixed $\lambda$ and any deterministic test pair $\BY$, we have
\[
\begin{aligned}
&\lag \BY, {\cal J}_{\lambda}(\BPhi_{\lambda})\rag   = \lag \BPhi_{\lambda}, {\cal J}_{\lambda}^*(\BY) \rag  = - \lag  \lambda\left(\A^*\A - {\rm Id}\right)(\BU^{\star}\BV^{\star\top}) + \A^*(\beps), {\cal J}_{\lambda}^*(\BY) \rag \\
&~~ = - \frac{\lambda}{N} \sum_{i=1}^N \left(\lag \BG_i, \BU^{\star}\BV^{\star\top}\rag  \lag \BG_i, {\cal J}_{\lambda}^*(\BY)\rag - \lag\BU^{\star}\BV^{\star\top},  {\cal J}_{\lambda}^*(\BY) \rag\right) - \frac{1}{\sqrt{N}}\sum_{i=1}^N \eps_i \lag \BG_i, {\cal J}_{\lambda}^*(\BY)\rag.
\end{aligned}
\]
The two sums are uncorrelated since the noise is independent of the design and centered. By the Gaussian fourth-moment identity, the variance of $\lag \BY,{\cal J}_{\lambda}(\BPhi_{\lambda})\rag$ is
\[
\frac{\lambda^2}{N} \left( k\| {\cal J}^*_{\lambda}(\BY) \|_F^2 + \lag \BU^{\star}\BV^{\star\top}, {\cal J}^*_{\lambda}(\BY) \rag^2 \right) + \frac{\tau_{\eps}^2 \|{\cal J}^*_{\lambda}(\BY)\|_F^2}{N}.
\]
When this variance is positive, the standardized scalar leading term is asymptotically standard normal as $N\to\infty$. Indeed, combining the two terms with the same index gives a centered product of jointly Gaussian variables whose fourth moment is bounded by an absolute constant times its squared variance. The claim follows from the central limit theorem. To obtain the same Gaussian
approximation for the aligned estimator in direction $\BY$, it suffices that $\lag\BY,\BR\rag$ be negligible in probability relative to the standard deviation of $\lag\BY,{\cal J}_{\lambda}(\BPhi_{\lambda})\rag$.

\paragraph{Comparison with classical rates.}
At $\lambda=0$,~\eqref{eq:ZZlead} shows that the leading term of $\widehat{\BZ}_0 - \BZ^{\star}$ is the orthogonal projection of $\A^*(\beps)$ onto the tangent space of the rank-$k$ matrices at $\BZ^{\star}$. This space has dimension $k(m+n-k)$, and $\A^*(\beps)$ has variance $\tau_{\eps}^2/N$ in each unit Frobenius direction. Thus the projection has root mean square Frobenius norm $\tau_{\eps}\sqrt{k(m+n-k)/N}$, which is the classical minimax rate for matrix recovery~\cite{CP11,NW11}. For $0<\lambda\leq\sigma_{\min}^{\star}/2$, the shrinkage bias $\|\BZ_{\lambda}^{\star}-\BZ^{\star}\|_F=\sqrt{k}\lambda$ is negligible relative to this scale when $\lambda=o(\tau_{\eps}\sqrt{(m+n-k)/N})$.  Since $\|\BX_{\lambda}^{\star}-\BX_0^{\star}\|_F\leq\sqrt{2k}\lambda/\sqrt{\sigma_k^{\star}}$, the same condition allows us to center the aligned factors at $\BX_0^{\star}$. We thus recover the matrix rate above and the aligned-factor rate $\tau_{\eps}\sqrt{k(m+n)/(N\sigma_k^{\star})}$ of~\cite[Corollary~5.9]{WZG17}, up to the conditioning and logarithmic factors in~\eqref{eq:lr-classical-factor}.

\section{Numerics}\label{s:numerics}

\begin{figure}[ht!]
\centering
\begin{minipage}{0.48\textwidth}
\includegraphics[width=\linewidth]{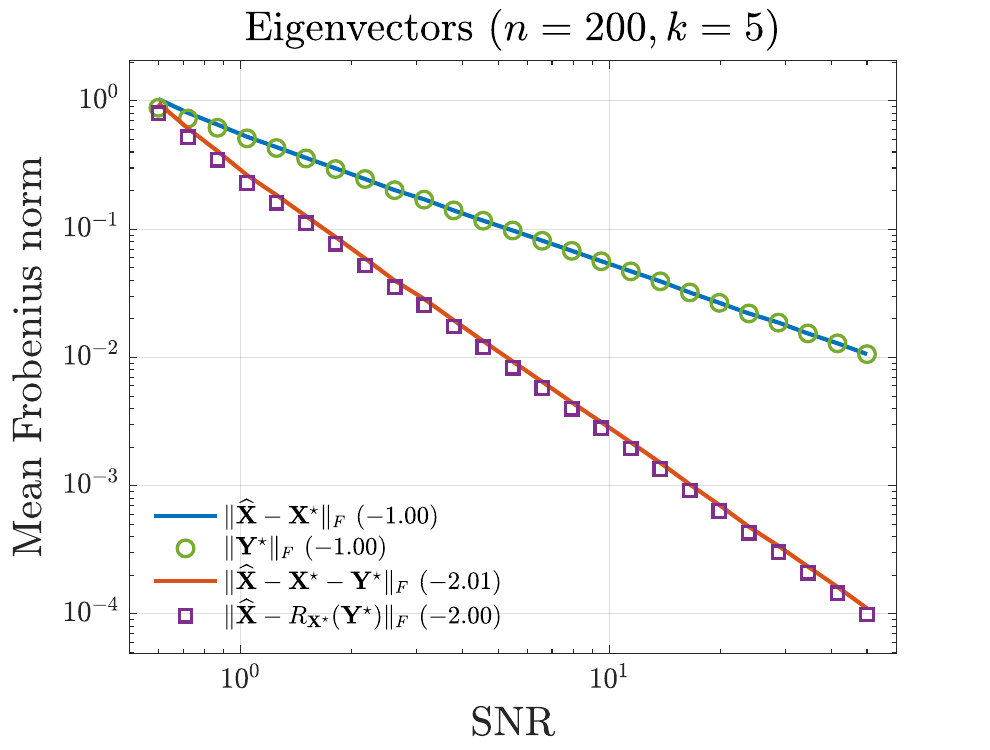}
\end{minipage}\hfill
\begin{minipage}{0.48\textwidth}
\includegraphics[width=\linewidth]{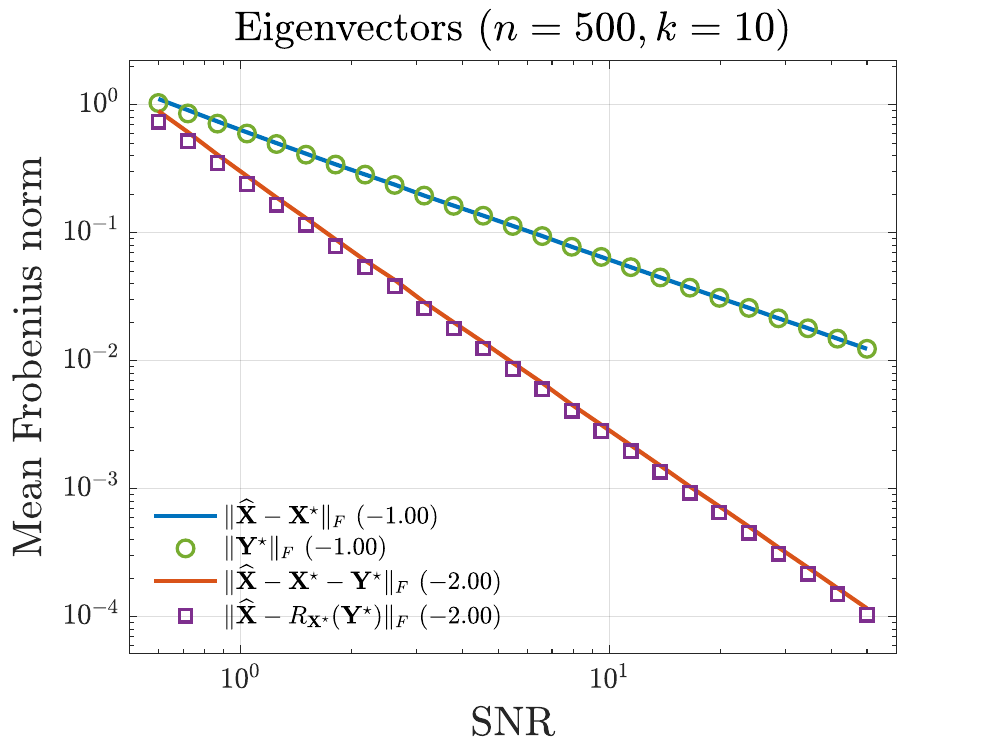}
\end{minipage}
\caption{Eigenvectors: high-order term. The blue line and green circles show the empirical error and the norm of the Newton direction. The red line and purple squares show the errors of the linear and retracted approximations respectively.}
\label{fig:num-eig}
\end{figure}

\begin{figure}[ht!]
\centering
\begin{minipage}{0.48\textwidth}
\includegraphics[width=\linewidth]{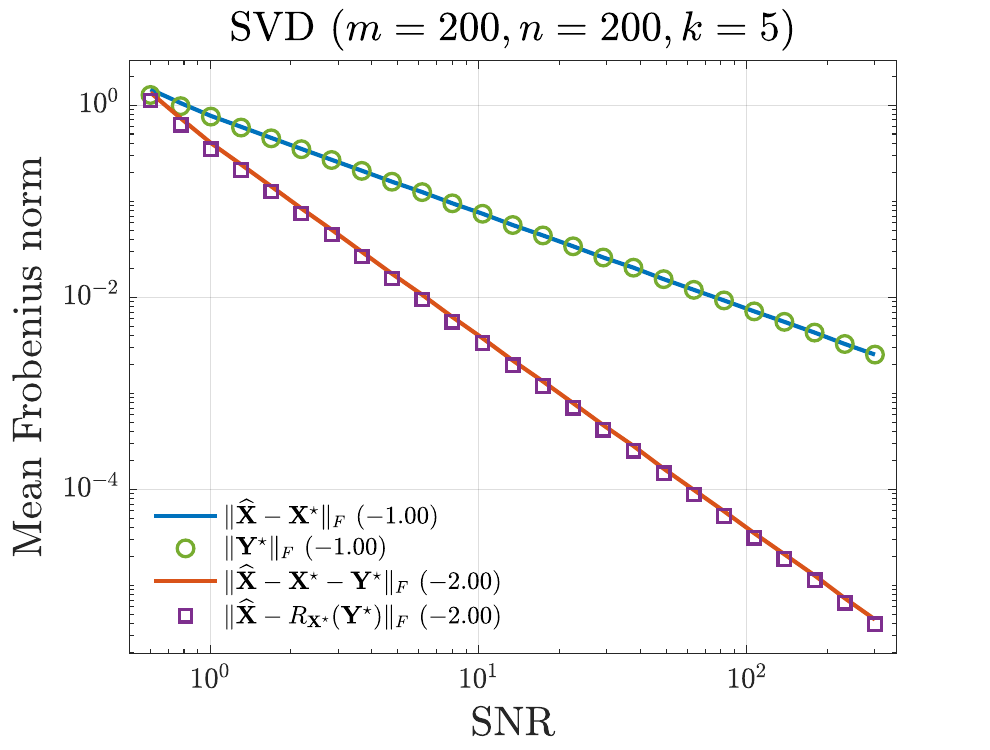}
\end{minipage}\hfill
\begin{minipage}{0.48\textwidth}
\includegraphics[width=\linewidth]{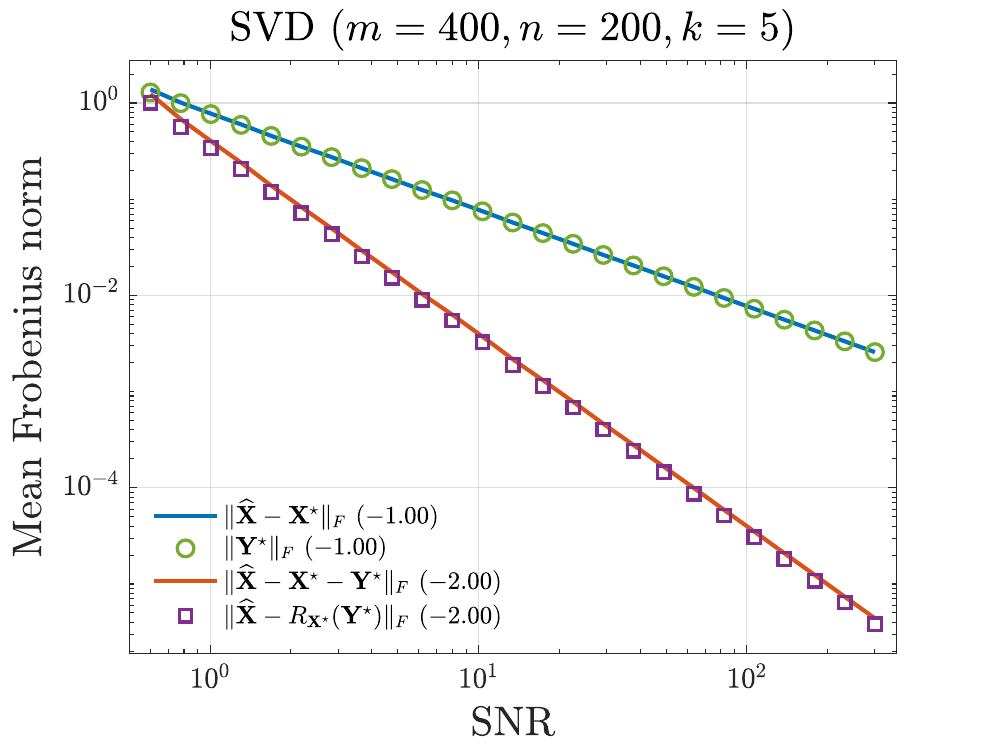}
\end{minipage}
\caption{Jointly aligned singular vectors for square (left) and rectangular (right) matrices. The blue line and green circles show the empirical error and the norm of the Newton direction. The red line and purple squares show the errors of the linear and retracted approximations, respectively.}
\label{fig:num-svd}
\end{figure}

\begin{figure}[ht!]
\centering
\begin{minipage}{0.48\textwidth}
\includegraphics[width=\linewidth]{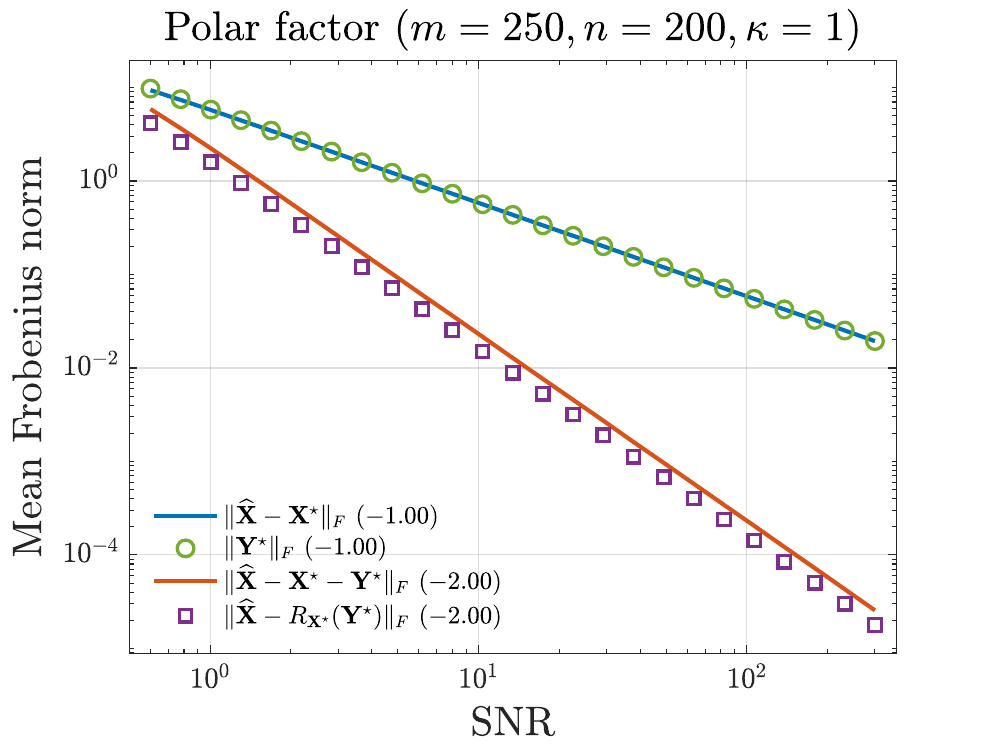}
\end{minipage}\hfill
\begin{minipage}{0.48\textwidth}
\includegraphics[width=\linewidth]{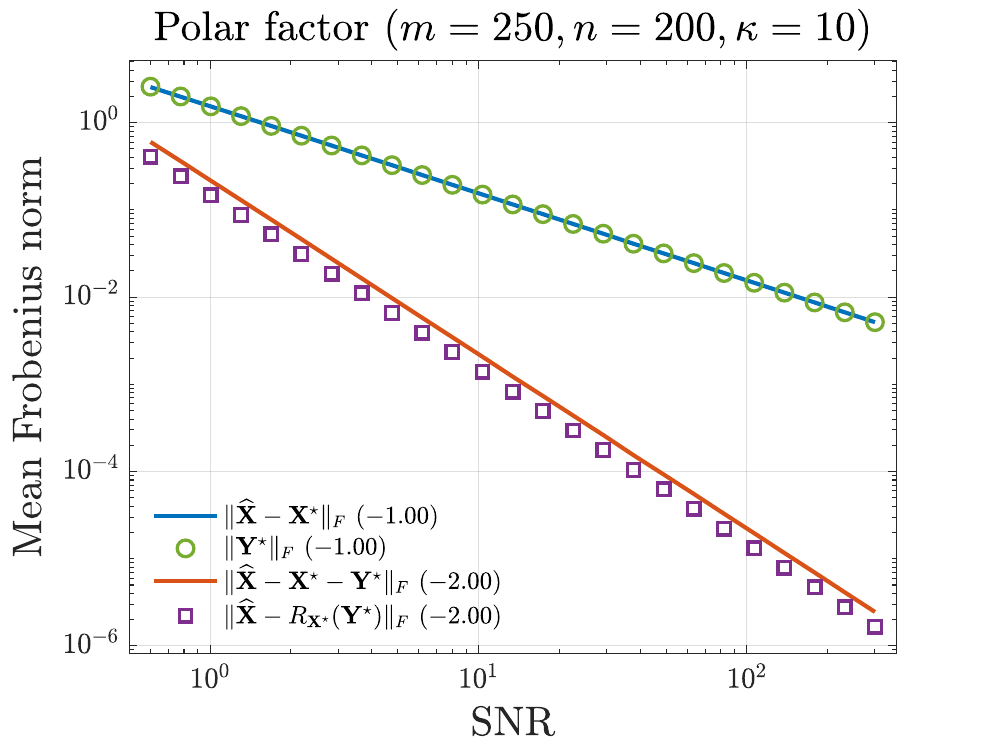}
\end{minipage}
\caption{Polar factors with $\kappa=1$ (left) and $\kappa=10$ (right). The circles show the norm of the polar derivative. The slopes of both approximation errors are close to $-2$ even when all singular values coincide.}
\label{fig:num-polar}
\end{figure}

We now verify the second-order expansions of
Section~\ref{s:main} numerically. Figures~\ref{fig:num-eig}, \ref{fig:num-svd},  and~\ref{fig:num-polar} compare the empirical estimator $\widehat{\BX}$ with the linear approximation $\BX^{\star}+\BY^{\star}$ and the retracted iterate $R_{\BX^{\star}}(\BY^{\star})$. We use the aligned representative of $\widehat{\BX}$ for eigenvectors and singular vectors. In each panel, we fix the signal and vary $\SNR$ over $25$ logarithmically spaced values. The grid includes values below the sufficient $\SNR$ thresholds in the theorems.
At each grid point we draw $50$ independent noise matrices and rescale each one so that $\|\BDelta\|=\SNR^{-1}$. We plot the sample means of
\[
\|\widehat{\BX}-\BX^{\star}\|_F,\qquad
\|\BY^{\star}\|_F,\qquad
\|\widehat{\BX}-\BX^{\star}-\BY^{\star}\|_F,\qquad
\|\widehat{\BX}-R_{\BX^{\star}}(\BY^{\star})\|_F.
\]
For each curve, we fit a line to the log--log plot over the largest $13$ values of $\SNR$ by least squares and report its slope in parentheses. In all six panels, the empirical error and the norm of the leading term nearly coincide at high $\SNR$. Both have slopes close to $-1$, whereas the residual errors have slopes close to $-2$.

\paragraph{Eigenvectors under general noise.}
Figure~\ref{fig:num-eig} illustrates Theorem~\ref{thm:eigen} for $(n,k)=(200,5)$ and $(500,10)$. The rank-$k$ signal $\BA^{\star}$ has a uniformly random eigenbasis and nonzero eigenvalues linearly spaced from $10$ down to $1$ and $\lambda_k^{\star}-\lambda_{k+1}^{\star}=1$. We use symmetric Gaussian noise, vary $\SNR$ over $[0.6,50]$,  and take
\[
\BX^{\star}=\BU_k^{\star},\qquad
\widehat{\BX}=\widehat{\BU}_k\widehat{\BQ},\qquad
\widehat{\BQ}=\PP(\widehat{\BU}_k^{\top}\BU_k^{\star}).
\]
The population Newton direction $\BY^{\star}$ is the linear term in~\eqref{eq:thm-expansion}, and the retracted iterate is $\PP(\BU_k^{\star}+\BY^{\star})$.

\paragraph{Singular subspaces.}
The two panels of Figure~\ref{fig:num-svd} repeat the experiment for Theorem~\ref{thm:svd} in the square case $m=n=200$ and the rectangular case $(m,n)=(400,200)$, with $k=5$. In both cases the signal has rank $k$, with singular values linearly spaced from $10$ down to $1$. We draw the left and right singular frames independently and uniformly from their Stiefel manifolds. The noise has i.i.d.~standard Gaussian entries, and $\SNR$ ranges from $0.6$ to $300$. We use a common alignment for the two empirical frames,
\[
\BX^{\star}=\begin{bmatrix}\BU_k^{\star}\\ \BV_k^{\star}\end{bmatrix},
\qquad
\widehat{\BX}=\begin{bmatrix}\widehat{\BU}_k\\ \widehat{\BV}_k\end{bmatrix}
\widehat{\BQ},\qquad
\widehat{\BQ}=\PP\big(\widehat{\BU}_k^{\top}\BU_k^{\star}
+\widehat{\BV}_k^{\top}\BV_k^{\star}\big).
\]
We stack the linear terms in~\eqref{eq:svd-thm-expansion}
and~\eqref{eq:svd-thm-expansion-W} to obtain the population Newton direction $\BY^{\star}$. The product polar retraction acts separately on the two blocks of $\BX^{\star}+\BY^{\star}$.

\paragraph{Polar factor.}
Figure~\ref{fig:num-polar} treats Theorem~\ref{thm:polar-perturb} with $(m,n)=(250,200)$. The signal has full column rank and singular values linearly spaced from $\kappa$ down to $1$. We use the same Gaussian noise model and $\SNR$ grid as in the SVD experiment. To isolate the effect of the singular values, we use the same singular frames and noise realizations for $\kappa=1$ and $\kappa=10$. Here $\BX^{\star}=\PP(\BA^{\star})$ and $\widehat{\BX}=\PP(\BA^{\star}+\BDelta)$ require no alignment. We take $\BY^{\star}=\D\PP(\BA^{\star})[\BDelta]$ from Theorem~\ref{thm:polar-perturb}(i) and compare $\BX^{\star}+\BY^{\star}$ and $\PP(\BX^{\star}+\BY^{\star})$ with $\widehat{\BX}$. For both spectra, retraction reduces the mean approximation error at every grid point while preserving its second-order decay.

\begin{figure}[ht!]
\centering
\begin{minipage}{0.48\textwidth}
\includegraphics[width=\linewidth]{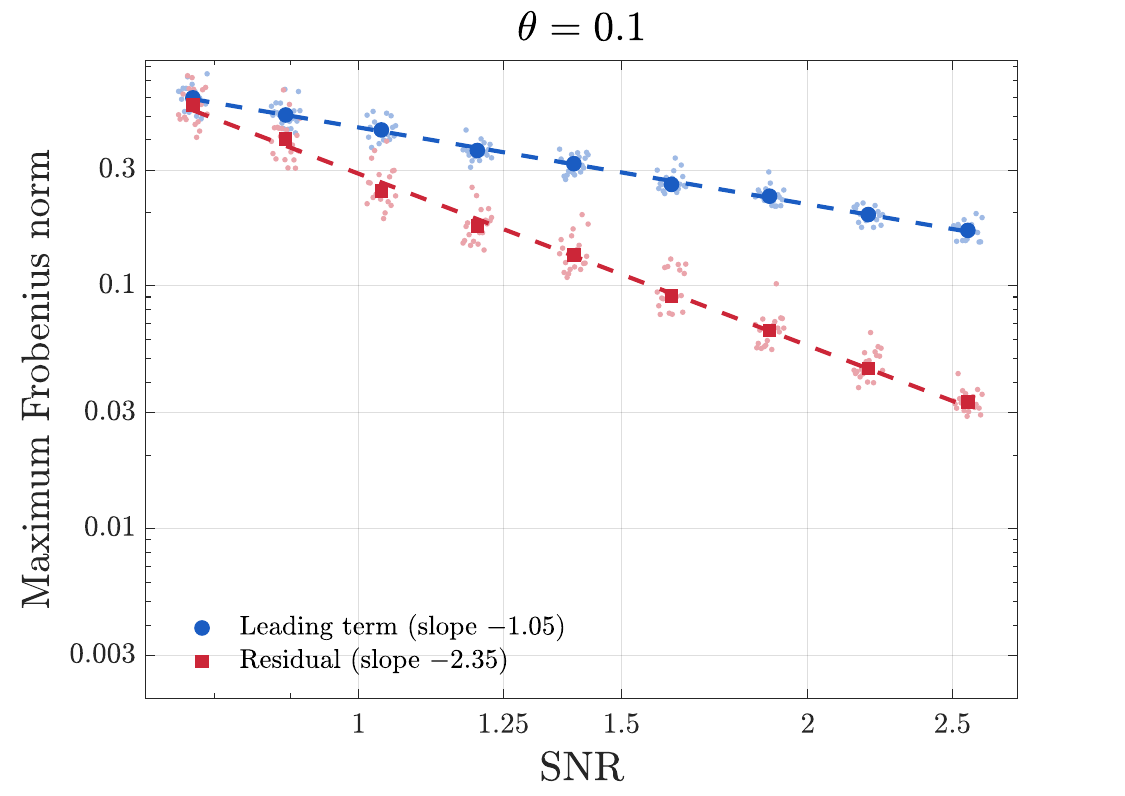}
\end{minipage}
\hfill
\begin{minipage}{0.48\textwidth}
\includegraphics[width=\linewidth]{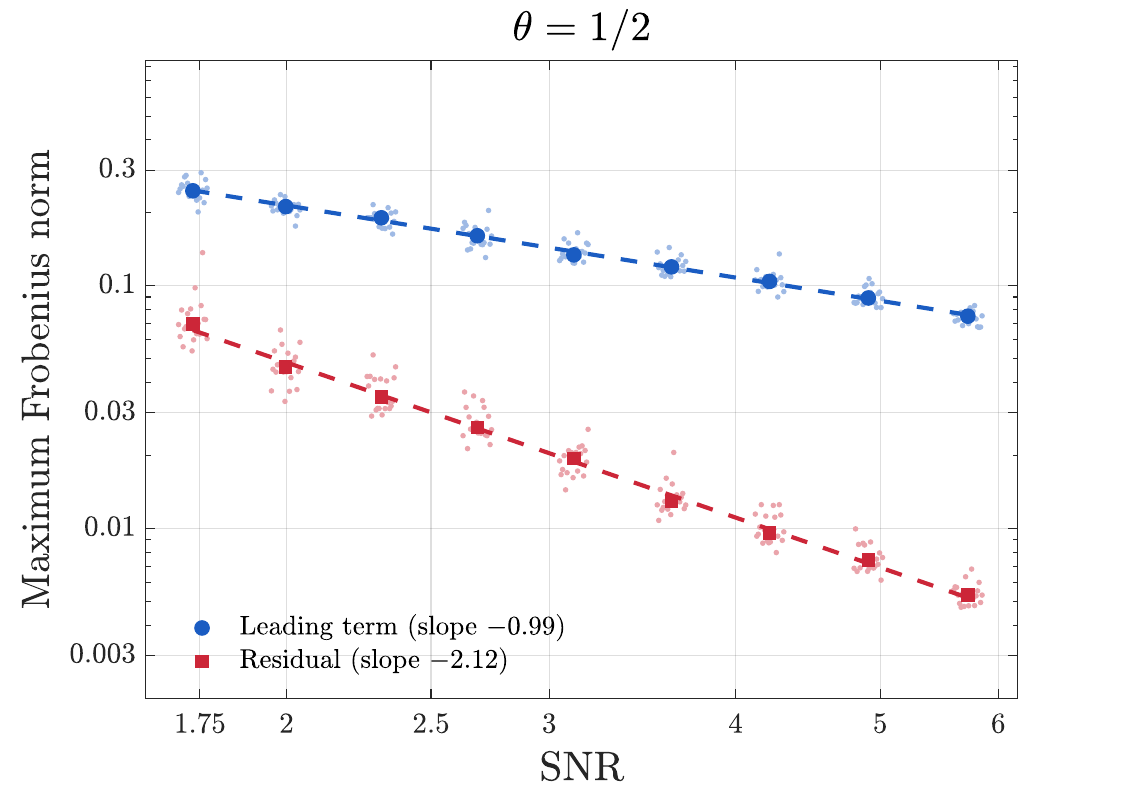}
\end{minipage}
\caption{Orthogonal group synchronization with $\sigma = 0.5$, $100\leq n\leq1600$, $d=3$, and fixed sampling probabilities $\theta=0.1$ (left) and $\theta=0.5$ (right). At each $\SNR$, the light dots show the leading term $\max_{1\leq i\leq n}\|\BY_i^{\star}\|_F$ (blue) and the second-order residual $\max_{1\leq i\leq n}\|\BR_i\|_F$ (red) in each trial, with a slight horizontal offset for visibility.}
\label{fig:num-sync}
\end{figure}

\paragraph{Orthogonal group synchronization.}
We illustrate the blockwise expansion in Theorem~\ref{thm:spectral-main} with $d=3$.
We draw $\BZ_1,\ldots,\BZ_n$ independently from the Haar measure on $\Od(d)$ and generate the measurements in~\eqref{eq:imcomplete1} as
\[
\BC_{ij}=\xi_{ij}\big(\BZ_i\BZ_j^{\top}+\sigma\BW_{ij}\big),\qquad \BC_{ji}=\BC_{ij}^{\top}\quad\forall i<j,\qquad \BC_{ii}=\theta\I_d.
\]
For $i<j$, the $\xi_{ij}$ are independent $\mathrm{Bernoulli}(\theta)$ variables and the $\BW_{ij}$ have independent standard Gaussian entries. We draw the signal, sampling pattern, and noise independently. We use the same $\BZ_i$ and $\BW_{ij}$ in both panels of Figure~\ref{fig:num-sync}. For each $i<j$, we draw a uniform random variable on $[0,1]$ once and observe the edge if this draw is less than $\theta$. Thus the denser graph contains all the edges of the sparser graph.

In each trial, we use a single realization of $\BC$ for all $n$ group elements. Let $\BSeig$ contain the top $d$ eigenvectors of $\BC$, scaled so that $\BSeigt\BSeig=n\I_d$. With the common alignment
$\BQ=\PP(\BZ^{\top}\BSeig)$ and $\BZeig_i=\PP(\BSeig_i)$, we compute the leading term and the residual in~\eqref{eq:main_spectral} as
\[
\BY_i^{\star}=\frac{1}{n\theta}
\Skew\big([\BC\BZ]_i\BZ_i^{\top}\big)\BZ_i\BQ,\qquad
\BR_i=\BZeig_i-\BZ_i\BQ-\BY_i^{\star},\qquad 1\leq i\leq n.
\]
The signal contributes a scalar multiple of $\I_d$ to
$[\BC\BZ]_i\BZ_i^{\top}$ and hence drops out of $\BY_i^{\star}$.

We fix $\theta=0.1$ and $\theta=0.5$ in the left and right panels, respectively. In both panels, we set $\sigma=0.5$, vary $n$ from $100$ to $1600$, and compute the corresponding $\SNR$ using~\eqref{eq:loo-snr}. Figure~\ref{fig:num-sync} shows $\max_i\|\BY_i^{\star}\|_F$ and $\max_i\|\BR_i\|_F$ for each of $20$ trials.

\paragraph{Low-rank matrix sensing.}
We consider the Gaussian model~\eqref{eq:lr-gaussian-sensing} with $m=n=50$, $k=2$, and nonzero singular values $2$ and $1$. We fix $\tau_{\eps}=0.25$ and $\lambda=10^{-3}$, and vary $N$ over $15$ logarithmically spaced integers from $500$ to $2500$. At each $N$, we draw $10$ independent realizations of the sensing matrices and noise.

We initialize the factors by thresholding the singular values of $\A^*(\by)$ and numerically minimize~\eqref{eq:lr-obj} by alternating least squares followed by Newton refinement. In every trial, the gradient norm is below $10^{-10}$. Using~\eqref{def:Phi} and~\eqref{eq:lr-cor-J}, we compute the analogue of the residual in Theorem~\ref{thm:lr-main} with a common alignment for both factors,
\[
  \BR=\widehat{\BX}\widehat{\BQ}-\BX_{\lambda}^{\star}
      -\mathcal{J}_{\lambda}(\BPhi_{\lambda}),
  \qquad
  \widehat{\BQ}=\PP(\widehat{\BX}^{\top}\BX_{\lambda}^{\star}).
\]

\begin{figure}[ht!]
\centering
\begin{minipage}{0.49\textwidth}
\includegraphics[width=\linewidth]{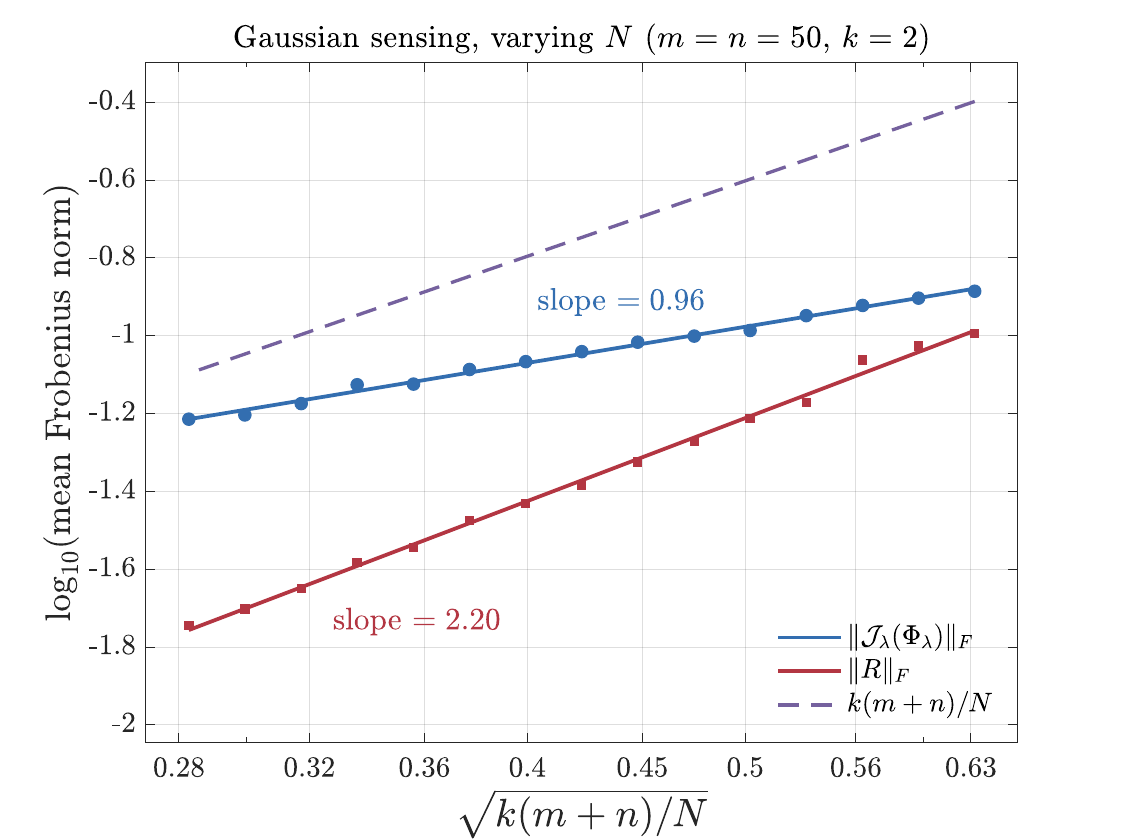}
\end{minipage}\hfill
\begin{minipage}{0.49\textwidth}
\includegraphics[width=\linewidth]{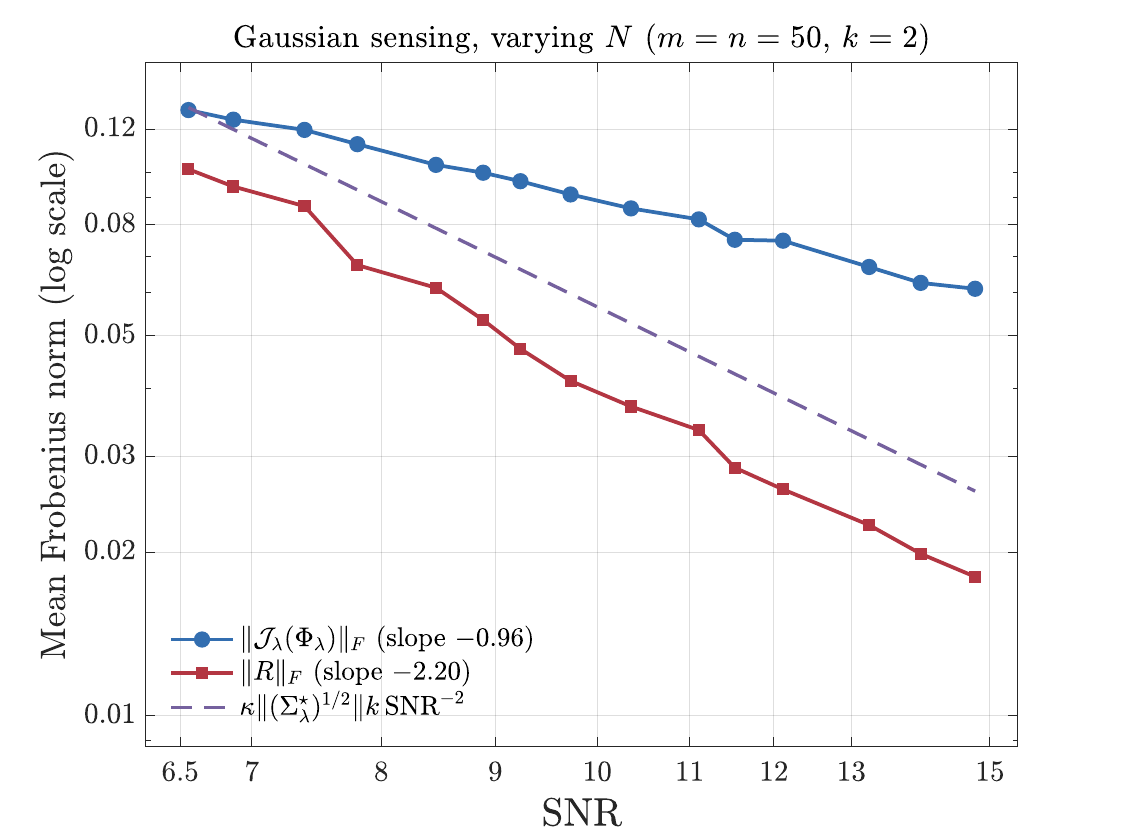}
\end{minipage}
\caption{Gaussian matrix sensing with fixed $\tau_{\eps}$ and $\lambda$. Circles and squares show the sample means of
$\|\mathcal{J}_{\lambda}(\BPhi_{\lambda})\|_F$ and $\|\BR\|_F$, respectively.
The left panel displays the base-$10$ logarithm of each mean against
$\sqrt{k(m+n)/N}$ on a logarithmic horizontal axis.
The dashed curves show the reference rates
$k(m+n)/N$ (left) and a constant multiple of $\SNR^{-2}$ (right).}
\label{fig:num-lowrank-gauss}
\label{fig:num-lowrank}
\end{figure}

Up to logarithmic factors, Corollary~\ref{cor:lr-gaussian} bounds the leading term and the residual by quantities of order $\sqrt{k(m+n)/N}$ and $k(m+n)/N$, respectively. In Figure~\ref{fig:num-lowrank-gauss} (left), the log--log slopes indicated in the plot are $0.96$ and $2.20$.
The right panel plots the same means against the average realized $\SNR=\sigma_{\min}^{\star}/\|\BPhi_{\lambda}\|$ at each $N$. The fitted slopes are $-0.96$ and $-2.20$, which reflect the first-order leading term and second-order approximation error.

\section{Proofs of the main results}\label{s:proof}
\subsection{Proof of Theorem~\ref{thm:eigen}: eigenvector perturbation}\label{ss:proof-eig}

Theorem~\ref{thm:eigen} follows from Theorem~\ref{thm:master}. We first present the supporting lemmas and then use them to complete the proof. More precisely, we will use $\|\cdot\|$ as $\|\cdot\|_{\rm loc}$ and $r = 3\sqrt{2}(\SNR - 1)^{-1}$ in~\eqref{eq:masterball}, where $\SNR = (\lambda_k^{\star} - \lambda_{k+1}^{\star})/\|\BDelta\|$. We first compute the Riemannian gradient and Hessian in Lemmas~\ref{lem:eig-gradhess} and~\ref{lem:Hessian-eigenvalue}. Then Lemmas~\ref{lem:newton-eig} and~\ref{lem:Yhat-svd-eig} give $\BY^{\star}$ and $\widehat{\BY}$ and bound their operator norms, as required in~\eqref{eq:masterC1} of Theorem~\ref{thm:master}. Lemma~\ref{lem:g-expansion-eig} gives~\eqref{eq:masterC2} by controlling the residual function. Appendix~\ref{s:eig-appendix} gives the supporting proofs.

We present the quotient geometry and retraction identities used in the eigenspace proof. The top-$k$ eigenvector problem for the perturbed matrix $\BA$ can be formulated as an optimization problem over the Grassmann manifold,
\[
\begin{aligned}
\min & \quad f([\BU]) := -\frac{1}{2}\langle \BA, \BU\BU^{\top} \rangle \\
{\rm s.t.} & \quad [\BU] \in \Gr(k,n),
\end{aligned}
\]
where the Grassmann manifold $\Gr(k,n)$ denotes the set of all $k$-dimensional linear subspaces of $\mathbb{R}^n$. Each Grassmann point is an equivalence class
\[
[\BU] := \{\BU\BQ : \BQ \in \Od(k)\}, \qquad \BU \in \St(k,n),
\]
and the objective takes the same value at all representatives, i.e.,
\[
f([\BU]) = f(\BU) = f(\BU\BQ) = -\frac{1}{2}\langle \BA, \BU\BU^{\top}\rangle
\]
since $\BU\BU^{\top}$ is invariant under the transformation $\BU\mapsto\BU\BQ$ for any $\BQ\in\Od(k)$. Note that $\Gr(k,n)$ can be viewed as the quotient manifold
$\Gr(k,n)=\St(k,n)/\Od(k)$, and throughout this section, we will denote
\[
\BX := \BU \in \St(k,n),\qquad \BX\in[\BX],
\]
i.e., $\BX$ is a representative of $[\BX]$.

\paragraph{Tangent space and horizontal representation.}
We next consider the tangent space of $\Gr(k,n)$ at $[\BX]$. since $\Gr(k,n)$ is the quotient of the Stiefel manifold by the orthogonal group, $T_{[\BX]}\Gr(k,n)$ is isomorphic to the horizontal subspace of the Stiefel tangent space at $\BX$. The latter tangent space, denoted by $T_{\BX}(\St(k,n))$, admits the orthogonal decomposition
\[
T_{\BX}(\St(k,n)) =
\underbrace{\{\BY\in\mathbb{R}^{n\times k}:\BX^{\top}\BY=0\}}_{\text{horizontal space~} {\cal H}_{\BX}}
\oplus
\underbrace{\{\BX\BOmega:\BOmega^{\top}=-\BOmega\}}_{\text{vertical space~} T_{\BX}^{\rm V}(\St(k,n))},
\]
where the vertical space $T_{\BX}^{\rm V}(\St(k,n))$ corresponds to infinitesimal rotations within the equivalence class $[\BX]$, and the horizontal space ${\cal H}_{\BX}$ captures directions that change the underlying subspace. An important consequence is the following identification:
\begin{equation}\label{eq:grassiso}
T_{[\BX]}\Gr(k,n) \cong T_{\BX}(\St(k,n))/T_{\BX}^{\rm V}(\St(k,n)) \cong {\cal H}_{\BX}.
\end{equation}
For a fixed representative $\BX$, each Grassmann tangent vector admits a \emph{unique} horizontal representative. To avoid too much notation, we write a matrix $\BY\in\RR^{n\times k}$ as
\[
\BY\in T_{[\BX]}\Gr(k,n)
\]
if $\BX^{\top}\BY = 0$. Moreover, the orthogonal projection from $\mathbb{R}^{n\times k}$ onto
${\cal H}_{\BX}$ and $T_{[\BX]}\Gr(k,n)$ is given by
\begin{equation}\label{def:projhx-eig}
\Proj_{\BX}(\BY) := (\BI - \BX\BX^{\top}) \BY,~~~\Proj_{[\BX]}(\BY) := (\BI - \BX\BX^{\top}) \BY,~~\BX\in [\BX].
\end{equation}
In particular, at the canonical representative $\BU^{\star}_{k}$, each Grassmann tangent vector at $[\BU^{\star}_k]$ has a unique matrix representative in the horizontal space
\[
{\cal H}_{\BU^{\star}_{k}} := \left\{\BY\in\reals^{n\times k}:\BU_k^{\star\top}\BY=0 \right\},
\]
which we use throughout the argument. We can see that ${\cal H}_{\BU_k^{\star}} = {\cal H}_{\BU_k^{\star}\BQ}$ is independent of the choice of the representative $\BU_k^{\star}\BQ$ for $\BQ\in\Od(k)$.

We consider the polar retraction based at $[\BX]$: for any Stiefel representative $\BX\in[\BX]$ and any horizontal representative $\BY\in T_{[\BX]}\Gr(k,n)$, the representative $R_{\BX}(\BY)$ of $R_{[\BX]}(\BY)$ is given by
\[
R_{\BX}(\BY) = \PP(\BX+\BY),~~~R_{\BX\BQ}(\BY\BQ) = \PP(\BX+\BY)\BQ = R_{\BX}(\BY)\BQ
\]
for any orthogonal matrix $\BQ\in \Od(k)$, where $\mathcal{P}(\BM) := \BM(\BM^{\top}\BM)^{-1/2}$ denotes the polar factor of a full-column-rank matrix $\BM$. This implies that the retraction is independent of the choice of orthonormal representative. Therefore, the retraction on the Grassmannian is well defined and
\[
R_{[\BX]}(\BY) := [R_{\BX}(\BY)] = \left[\mathcal{P}(\BX + \BY)\right] = \Span(\PP(\BX+\BY)).
\]

\paragraph{Pullback of $f$ and its quadratic approximation.}
Let $\BU_k^{\star}$ have as its columns the top $k$ eigenvectors of $\BA^{\star}$ satisfying $\BA^{\star}\BU_k^{\star}=\BU_k^{\star}\BLambda_k^{\star}$. For the empirical minimizer $\widehat{\BU}_k$, we choose the empirical representative closest to $\BU_k^{\star}$:
\begin{align}\label{eq: choice of basis}
\widehat{\BQ} := \mathcal{P}(\widehat{\BU}_k^{\top}\BU^{\star}_{k}), \qquad \widehat{\BU}_k\widehat{\BQ}\in\argmin_{\BU\in[\widehat{\BU}_k]}\|\BU-\BU_k^{\star}\|_F.
\end{align}
At $\BX^{\star} := \BU_k^{\star}$, the polar retraction is $R_{\BU_k^{\star}}(\BY)=(\BU_k^{\star}+\BY)(\I_k+\BY^{\top}\BY)^{-1/2}$. Thus the pullback~\eqref{def:g} in Theorem~\ref{thm:master} is
\[
g(\BY)=-\frac{1}{2}\big\langle\BA,R_{\BU_k^{\star}}(\BY)R_{\BU_k^{\star}}(\BY)^{\top}\big\rangle, 
\]
where $\BU_k^{\star\top}\BY = 0$ for $\BY \in {\cal H}_{\BU_k^{\star}}.$

\begin{lemma}[Riemannian gradient and Hessian]\label{lem:eig-gradhess}
For $f(\BX) = -\frac{1}{2}\lag \BA,\BX\BX^{\top}\rag$, the Riemannian gradient is
given by
\begin{equation}\label{eq:rgrad-eig}
\rgrad f(\BX)
= \Proj_{\BX}(-\BA\BX)
= -(\BI - \BX\BX^{\top})\BA\BX \in {\cal H}_{\BX},
\qquad\forall \BX\in[\BX].
\end{equation}
In particular, the gradient evaluated at $\BU^{\star}_{k}$, the top-$k$
eigenvectors of $\BA^{\star}$ satisfying
$\BA^{\star}\BU^{\star}_{k}=\BU^{\star}_{k}\BLambda^{\star}_{k}$, is given by
\[
\rgrad f(\BU^{\star}_{k}) = - (\I_n - \BU^{\star}_{k}\BU_k^{\star\top})\BDelta \BU^{\star}_{k} \in  {\cal H}_{\BU^{\star}_{k}}.
\]
The Riemannian Hessian is a self-adjoint operator on the tangent space:
for any horizontal representative $\BY\in T_{[\BX]}\Gr(k,n)$,
\begin{equation}\label{def:hesseig}
\Hess f(\BX)[\BY]
=
\Proj_{\BX} \left( -\BA\BY + \BY\BX^{\top}\BA\BX \right).
\end{equation}
At $\BU^{\star}_{k}$, the Hessian admits the signal--noise decomposition
\[
\Hess f(\BU^{\star}_{k}) = \Hess f^{\star}(\BU^{\star}_{k})  + \Hess f^{\BDelta}(\BU^{\star}_{k}),
\]
where
\begin{align*}
\Hess f^{\star}(\BU^{\star}_{k})[\BY]
&= (\I_n - \BU^{\star}_{k}\BU^{\star\top}_{k})
\Big(-\BA^{\star}\BY + \BY\BLambda^{\star}_{k}\Big), \\
\Hess f^{\BDelta}(\BU^{\star}_{k})[\BY]
&= (\I_n - \BU^{\star}_{k}\BU^{\star\top}_{k})
\Big(-\BDelta\BY + \BY\BU^{\star\top}_{k}\BDelta\BU^{\star}_{k}\Big).
\end{align*}
\end{lemma}

By the definition of $\bar{g}$ in~\eqref{def:gbar}, it holds that
\begin{equation}\label{def:barg_eig}
\begin{aligned}
\bar{g}(\BY)& =-  \frac{1}{2}\lag \BU^{\star}_{k}, \BA \BU^{\star}_{k} \rag - \lag \BA \BU^{\star}_{k}, \BY\rag + \frac{1}{2} \lag -\BA\BY + \BY\BU^{\star\top}_{k}\BA\BU^{\star}_{k}, \BY\rag  \\
& = -\frac{1}{2}\big\langle\BA,(\BU^{\star}_{k}+\BY)(\BU^{\star}_{k}+\BY)^{\top}-\BU^{\star}_{k}\BY^{\top}\BY\BU^{\star\top}_{k}\big\rangle.
\end{aligned}
\end{equation}
The residual $h(\BY)=g(\BY)-\bar{g}(\BY)$ is estimated in~\eqref{eq:h-bound-eig} to verify~\eqref{eq:masterC2}.
The spectral properties of $\Hess f(\BU^{\star}_{k})$ and
$\Hess f^{\star}(\BU^{\star}_{k})$ are given in Lemma~\ref{lem:Hessian-eigenvalue}. We will use them to compute the population Newton direction $\BY^{\star}$ in~\eqref{def:Ystar}.

\begin{lemma}[Eigenvalues of the population Hessian]\label{lem:Hessian-eigenvalue}
Let $(\lambda^{\star}_{i}, \bu^{\star}_{i})$, $1\leq i\leq n$, be the eigenvalues and eigenvectors of $\BA^{\star}$, with
$\lambda^{\star}_{1}\geq\cdots\geq\lambda^{\star}_{n}$, and let $\{\be_{j}\}_{j=1}^{k}$ be the canonical basis of $\RR^{k}$. Here $\BE_{ij}\in\RR^{(n-k)\times k}$ denotes the corresponding matrix unit. The population Hessian $\Hess f^{\star}(\BU^{\star}_{k})$, restricted to ${\cal H}_{\BU^{\star}_{k}}$, has the following eigenpairs: 
\begin{equation}\label{eq:hessian-eigen}
\BU^{\star}_{k,\perp}\BE_{ij} = \bu^{\star}_{k+i}\be_{j}^{\top}
\quad{\rm with}\quad
\lambda^{\star}_{j}-\lambda^{\star}_{k+i},
\qquad
1\leq i\leq n-k, 1\leq j\leq k.
\end{equation}
The eigenvectors form an orthonormal basis of ${\cal H}_{\BU^{\star}_{k}}$, whose dimension equals $(n-k)k$.
In particular, the smallest eigenvalue of $\Hess f^{\star}(\BU^{\star}_{k})$ is
\[
\lambda_{\min}(\Hess f^{\star}(\BU^{\star}_{k}))
= \lambda^{\star}_{k}-\lambda^{\star}_{k+1},
\]
and the largest eigenvalue is $\lambda_{\max}(\Hess f^{\star}(\BU^{\star}_{k}))=\lambda^{\star}_{1}-\lambda^{\star}_{n}$. Moreover, the operator norm of $\Hess f^{\BDelta}(\BU^{\star}_{k})$ and the
smallest eigenvalue of the full Hessian $\Hess f(\BU^{\star}_{k})$ satisfy
\begin{equation}\label{eq:lambdamin_eig}
\begin{aligned}
& \left\|\Hess f^{\BDelta}(\BU^{\star}_{k})\right\| \leq 2\|\BDelta\|, \\
& \lambda_{\min}(\Hess f(\BU^{\star}_{k}))
\geq \lambda^{\star}_{k}-\lambda^{\star}_{k+1}-2\|\BDelta\| = (\lambda^{\star}_{k}-\lambda^{\star}_{k+1})(1-2\SNR^{-1}).
\end{aligned}
\end{equation}
\end{lemma}

\begin{lemma}[Population Newton direction]\label{lem:newton-eig}
Suppose $\lambda_k^{\star}>\lambda_{k+1}^{\star}$. Then
\[
\BY^{\star}=-[\Hess f^{\star}(\BU_k^{\star})]^{-1}\rgrad f(\BU_k^{\star})
\]
has the expansion
\begin{equation}\label{eq:Newton-explicit-eig}
\BY^{\star} = \sum_{i=1}^{n-k}\sum_{j=1}^{k}
\frac{\bu^{\star\top}_{k+i}\BDelta\bu^{\star}_{j}} {\lambda^{\star}_{j}-\lambda^{\star}_{k+i}} \bu^{\star}_{k+i}\be_{j}^{\top} \in {\cal H}_{\BU^{\star}_{k}}.
\end{equation}
Moreover, $\|\BY^{\star}\|\leq\SNR^{-1}$ in matrix operator norm.
\end{lemma}
Lemma~\ref{lem:newton-eig} establishes the explicit form of $\BY^{\star}$ and also provides an upper bound on $\|\BY^{\star}\|$, as required in~\eqref{eq:masterC1}.


\begin{lemma}[Inverse retraction and first-order bound]\label{lem:Yhat-svd-eig}
Let $\BU^{\star}_k\in\St(k,n)$ be the top-$k$ eigenvectors of $\BA^{\star}$ and $\widehat{\BU}_k\in\St(k,n)$ the top-$k$ eigenvectors of $\BA=\BA^{\star}+\BDelta$. In particular, we use $\widehat{\BU}_k$ to denote the representative aligned by Procrustes matching as in~\eqref{eq: choice of basis}, so that $\widehat{\BU}_k^{\top}\BU^{\star}_k\succeq 0$. Then we have
\[
\widehat{\BU}_k^{\top}\BU^{\star}_k
= \I_k - \frac{1}{2}(\widehat{\BU}_k-\BU^{\star}_k)^{\top}(\widehat{\BU}_k-\BU^{\star}_k),
\qquad
\lambda_{\min}(\widehat{\BU}_k^{\top}\BU^{\star}_k)
= 1 - \frac{1}{2}\|\widehat{\BU}_k-\BU^{\star}_k\|^{2}.
\]
Under $\SNR > 1$, Davis--Kahan gives $\|\widehat{\BU}_k-\BU_k^{\star}\|\leq \sqrt{2}(\SNR-1)^{-1}$ and the second identity gives $\lambda_{\min}(\widehat{\BU}_k^{\top}\BU_k^{\star})\geq 1-(\SNR-1)^{-2}$. 
If $\SNR\geq 1+12\sqrt{2}$, then $\widehat{\BU}_k^{\top}\BU^{\star}_k$ is invertible and the pullback $\widehat{\BY} \in \mathcal{H}_{\BU^{\star}_{k}}$ of $\widehat{\BU}_k$ has the explicit form
\begin{equation}\label{eq:Yhat-closed-form-eig}
\widehat{\BY}
:= \widehat{\BU}_k(\widehat{\BU}_k^{\top}\BU^{\star}_{k})^{-1}-\BU^{\star}_{k} \in {\cal H}_{\BU^{\star}_{k}},
\qquad R_{\BU^{\star}_{k}}(\widehat{\BY})=\widehat{\BU}_k,
\end{equation}
with spectral norm bound
\[
\|\widehat{\BY}\| \leq 2(\SNR-1)^{-1} < \frac{1}{4}.
\]

\end{lemma}
Together with Lemma~\ref{lem:newton-eig}, this verifies~\eqref{eq:masterC1} with $r = 3\sqrt{2}(\SNR-1)^{-1} \leq 1/4$ and $\|\cdot\|_{\rm loc} = \|\cdot\|$ in~\eqref{eq:masterball}. For the proof of Theorem~\ref{thm:eigen}, it remains to establish~\eqref{eq:masterC2}.

\begin{lemma}[Residual control]\label{lem:g-expansion-eig}
Let
\[
h(\BY) = g(\BY) - \bar{g}(\BY)
\]
be the difference between $g(\BY)$ and the local second-order approximation
$\bar{g}(\BY)$ defined in~\eqref{def:barg_eig}.
Then for any horizontal vector $\BY\in{\cal H}_{\BU^{\star}_{k}}$ with
$\|\BY\|\leq 1/4$,
\begin{equation}\label{def:heig}
h(\BY)
=
\frac{1}{2}\left\langle \BDelta, 
\BU^{\star}_{k}\BY^{\top}\BY\BY^{\top}
+\BY\BY^{\top}\BY\BU^{\star\top}_{k}
\right\rangle
+ E_{\BY},
\qquad
|E_{\BY}| \leq \|\BA\| \|\BY\|^{2}\|\BY\|_F^{2}.
\end{equation}
Moreover, for any horizontal vectors $\BY,\BY'\in{\cal H}_{\BU^{\star}_{k}}$
with $\|\BY\|,\|\BY'\|\leq 1/4$,
\begin{equation}\label{eq:h-bound-eig}
\begin{aligned}
|h(\BY) - h(\BY')|
&\leq \|\BDelta\|(\|\BY\|+\|\BY'\|)(\|\BY\|_F+\|\BY'\|_F)\|\BY-\BY'\|_F\\
&\qquad + 2\|\BA\|\max\left\{\|\BY\|^{2}\|\BY\|_F^{2}, \|\BY'\|^{2}\|\BY'\|_F^{2}\right\}.
\end{aligned}
\end{equation}
\end{lemma}

\begin{proof}[\bf Proof of Theorem~\ref{thm:eigen}]
Use the matrix operator norm for $\|\cdot\|_{\mathrm{loc}}$ in
Theorem~\ref{thm:master}. Lemmas~\ref{lem:newton-eig}
and~\ref{lem:Yhat-svd-eig} give
\[
\max\{\|\widehat{\BY}\|,\|\BY^{\star}\|\}
\leq r:= 3\sqrt{2}(\SNR - 1)^{-1}\leq\frac{1}{4},
\qquad
R_{\BU_k^{\star}}(\widehat{\BY})=\widehat{\BU}_k\widehat{\BQ}, 
\]
which identifies ${\cal B}_r =\{\BY\in {\cal H}_{\BU_k^{\star}}: \|\BY\| \leq r\}$.
On ${\cal B}_r$, we have $\|\BY\|_F\leq\sqrt{k} r$, so~\eqref{eq:h-bound-eig} in Lemma~\ref{lem:g-expansion-eig} gives
\[
L(r)=4\|\BDelta\|\sqrt{k} r^2,\qquad \eta(r)=4\|\BA\|kr^4
\]
and thus
\[
|h(\BY) - h(\BY')| \leq L(r) \|\BY - \BY'\|_F + \eta(r),\qquad \BY,\BY'\in\mathcal{B}_r.
\]
By~\eqref{eq:lambdamin_eig} and $\|\BY^{\star}\|_F\leq\sqrt{k} \SNR^{-1}$,
\[
\begin{aligned}
\lambda_{\min}(\Hess f(\BU_k^{\star}))
&\geq(\lambda_k^{\star}-\lambda_{k+1}^{\star})(1-2\SNR^{-1}),\\
\|\Hess f^{\BDelta}(\BU_k^{\star})[\BY^{\star}]\|_F
&\leq \|\Hess f^{\BDelta}(\BU_k^{\star})\| \|\BY^{\star}\|_F \leq 2\|\BDelta\|\sqrt{k} \SNR^{-1}.
\end{aligned}
\]
Substitution into~\eqref{eq:mastererror} in Theorem~\ref{thm:master} yields
\begin{align*}
& \|\widehat{\BY}-\BY^{\star}\|_F \\
& \leq \frac{4 \sqrt{k}\SNR^{-1}\Big( \SNR^{-1} + 2r^2 \Big)} { 1 - 2\SNR^{-1} } + \sqrt{\frac{8\kappa k}{1-2\SNR^{-1}}} r^2 \\
& \lesssim (1+\sqrt{\kappa})\sqrt{k}\SNR^{-2}\lesssim \sqrt{\kappa k}\SNR^{-2}
\end{align*}
where $r\lesssim\SNR^{-1}$ and $\kappa = \|\BA\|/(\lambda_k^{\star} - \lambda_{k+1}^{\star})\geq 1/2-\SNR^{-1}$ since $\lambda_k^{\star} - \lambda_{k+1}^{\star}\leq 2\|\BA^{\star}\|$.

For the polar retraction, $\BU_k^{\star}+\widehat{\BY}$ has Gram matrix
$\I_k+\widehat{\BY}^{\top}\widehat{\BY}$, and hence
\[
\begin{aligned}
\| \widehat{\BU}_k\widehat{\BQ} - \BU_k^{\star} - \widehat{\BY} \|_F 
&= \|R_{\BU_k^{\star}}(\widehat{\BY})-(\BU_k^{\star}+\widehat{\BY})\|_F \\
& = \left\| (\BU_k^{\star} + \widehat{\BY})(\I_k + \widehat{\BY}^{\top}\widehat{\BY})^{-1/2} \left( (\I_k +\widehat{\BY}^{\top}\widehat{\BY})^{1/2}  - \I_k \right) \right\|_F\\
& = \|(\I_k+\widehat{\BY}^{\top}\widehat{\BY})^{1/2}-\I_k\|_F \\
& \leq \| \widehat{\BY}^{\top}\widehat{\BY} \|_F \leq \|\widehat{\BY}\|\|\widehat{\BY}\|_F  \lesssim \sqrt{k}\SNR^{-2}.
\end{aligned}
\]
Therefore, we have
\[
\widehat{\BU}_k\widehat{\BQ} = \BU_k^{\star} + \BY^{\star} + \BR, 
\]
where
\[
\begin{aligned}
\|\BR\|_F & = \|\widehat{\BU}_k\widehat{\BQ}  - (\BU_k^{\star} + \BY^{\star})\|_F \\
& \leq \|\widehat{\BU}_k\widehat{\BQ}  - (\BU_k^{\star} + \widehat{\BY})\|_F + \|  \widehat{\BY} -\BY^{\star}\|_F \lesssim \sqrt{\kappa k} \SNR^{-2}.
\end{aligned}
\]
The expression for $\BY^{\star}$ in~\eqref{eq:Newton-explicit-eig} gives~\eqref{eq:thm-expansion}.
\end{proof}

\subsection{Proof of Theorem~\ref{thm:svd}: singular vector perturbation}\label{ss:proof-svd}

The proof of Theorem~\ref{thm:svd} follows the same argument as that of Theorem~\ref{thm:eigen}. We first present the supporting lemmas and then apply Theorem~\ref{thm:master}. In~\eqref{eq:masterball}, we take $\|\cdot\|_{\rm loc}$ to be the operator norm of the vertically stacked pair and set $r=16(\SNR-1)^{-1}$, where $\SNR=(\sigma_k^{\star}-\sigma_{k+1}^{\star})/\|\BDelta\|$. Lemma~\ref{lem:svd-gradhess} gives the Riemannian gradient and Hessian, and Lemma~\ref{lem:Hessian-eigenvalue-product} gives the curvature and Hessian perturbation bounds. Lemmas~\ref{lem:newton-svd} and~\ref{lem:Yhat-svd} give the population Newton direction $\BY^{\star}$ and the horizontal coordinate $\widehat{\BY}$ of the empirical minimizer, respectively. The Sylvester equation for $\BY^{\star}$ and the bound on $\widehat{\BY}$ in Lemma~\ref{lem:Yhat-svd} yield~\eqref{eq:masterC1}, which requires more work here than in the eigenvector case. Lemma~\ref{lem:g-expansion-svd} gives~\eqref{eq:masterC2} by controlling the residual function. Appendix~\ref{s:svd-appendix} gives the supporting proofs.

We first discuss the horizontal space and projection used in the joint singular-frame proof. The top-$k$ singular vector problem for the perturbed matrix $\BA=\BA^{\star}+\BDelta\in\RR^{m\times n}$
can be formulated as an optimization problem over the product quotient manifold
\[
\mathcal{M}=(\St(k,m)\times\St(k,n))/\Od(k).
\]
The equivalence class of $(\BU,\BV)$ under the action of $\BQ\in\Od(k)$ is
\[
[(\BU,\BV)] := \{(\BU\BQ,\BV\BQ):\BQ\in\Od(k)\}.
\]
All representatives in this class give the same product $\BU\BV^{\top}$ and hence the same objective value. We consider
\begin{equation}\label{def:svdobj}
\min_{[(\BU,\BV)]\in\mathcal{M}} f(\BU,\BV) := -\langle\BA,\BU\BV^{\top}\rangle.
\end{equation}
Throughout this section, we will denote
\[
\BX := (\BU,\BV)\in [\BX] \subseteq \St(k,m)\times\St(k,n),
\]
i.e., $\BX$ is a representative in $[\BX]$. Moreover, for any $\BX = (\BU,\BV)$ or $\BY = (\BY_{\BU}, \BY_{\BV})$, we use the operator norms of the vertically stacked pairs:
\[
\|\BX\| :=  \left\|  \begin{bmatrix}
\BU \\ \BV
\end{bmatrix}
\right\|, ~~~
\|\BY\| := 
\left\|  \begin{bmatrix}
\BY_{\BU} \\ \BY_{\BV}
\end{bmatrix}
\right\|.
\]

\paragraph{Tangent space of ${\cal M}$ and its horizontal representation.}
The Stiefel manifold $\St(k,m)=\{\BU\in\reals^{m\times k}:
\BU^{\top}\BU=\I_k\}$ has tangent space at $\BU$
\[
T_{\BU}\St(k,m) =
\{\BY_{\BU}\in\RR^{m\times k}:\BU^{\top}\BY_{\BU}\in\mathfrak{so}(k)\},
\]
where $\mathfrak{so}(k)=\{\BOmega\in\reals^{k\times k}:
\BOmega+\BOmega^{\top}=0 \}$ is the space of skew-symmetric matrices. Similarly, for $\BV\in\St(k,n)$,
\[
T_{\BV}\St(k,n) =
\{\BY_{\BV}\in\RR^{n\times k}:\BV^{\top}\BY_{\BV}\in\mathfrak{so}(k)\}.
\]
The tangent space of the quotient manifold at $[\BX]$ has a canonical horizontal representation
\[
T_{[\BX]}{\cal M}
\cong {\cal H}_{\BX} :=
\{(\BY_{\BU},\BY_{\BV}): 
\BU^{\top}\BY_{\BU}\in\mathfrak{so}(k),~
\BV^{\top}\BY_{\BV}\in\mathfrak{so}(k),~
\BU^{\top}\BY_{\BU}+\BV^{\top}\BY_{\BV}=0\},
\]
equipped with the product metric
\[
\langle\BY,\BY'\rangle =
\Tr(\BY_{\BU}^{\top}\BY_{\BU}')+\Tr(\BY_{\BV}^{\top}\BY_{\BV}'),
\]
where $\BY := (\BY_{\BU},\BY_{\BV})$ and $\BY' := (\BY_{\BU}',\BY_{\BV}')$. Note that a common rotation has velocity $(\BU\BOmega,\BV\BOmega)$ for $\BOmega\in\mathfrak{so}(k)$. A tangent pair is horizontal if it is orthogonal to all such vertical tangent vectors, i.e.,
\[
\lag\BY_{\BU},\BU\BOmega\rag+\lag\BY_{\BV},\BV\BOmega\rag=0,
\qquad \forall\,\BOmega\in\mathfrak{so}(k).
\]
Since $\BU^{\top}\BY_{\BU}+\BV^{\top}\BY_{\BV}$ is skew-symmetric, this condition implies that $\BU^{\top}\BY_{\BU}+\BV^{\top}\BY_{\BV}=0$.
At the chosen representative $\BX$, every tangent vector to the quotient has a unique representative in ${\cal H}_{\BX}$. The dimension of ${\cal H}_{\BX}$ is
\[
\dim({\cal H}_{\BX})=(m-k)k+(n-k)k+\frac{k(k-1)}{2}.
\]

For $\bxi=(\bxi_{\BU},\bxi_{\BV})\in\RR^{m\times k}\oplus\RR^{n\times k}$, the componentwise tangent projections are
\[
\Proj_{T_{\BU}\St(k,m)}(\bxi_{\BU})
=\bxi_{\BU}-\BU\Sym(\BU^{\top}\bxi_{\BU}),\qquad
\Proj_{T_{\BV}\St(k,n)}(\bxi_{\BV})
=\bxi_{\BV}-\BV\Sym(\BV^{\top}\bxi_{\BV}),
\]
and the projection onto the horizontal representation ${\cal H}_{\BX}$ at $\BX=(\BU,\BV)$ is
\begin{equation}\label{def:projhx}
\begin{aligned}
\Proj_{{\cal H}_{\BX}}(\bxi)
&:=\Big(
\bxi_{\BU}-\BU\Sym(\BU^{\top}\bxi_{\BU})
-\frac{1}{2}\BU\Skew(\BU^{\top}\bxi_{\BU}+\BV^{\top}\bxi_{\BV}),\\
&\qquad\quad
\bxi_{\BV}-\BV\Sym(\BV^{\top}\bxi_{\BV})
-\frac{1}{2}\BV\Skew(\BU^{\top}\bxi_{\BU}+\BV^{\top}\bxi_{\BV})
\Big).
\end{aligned}
\end{equation}
By writing $\BY=(\BY_{\BU},\BY_{\BV})= \Proj_{{\cal H}_{\BX}}(\bxi)$, we have
\[
\BU^{\top}\BY_{\BU}
=\frac{1}{2}\Skew(\BU^{\top}\bxi_{\BU}-\BV^{\top}\bxi_{\BV}),
\qquad
\BV^{\top}\BY_{\BV}
=-\BU^{\top}\BY_{\BU},
\]
and thus $\Proj_{{\cal H}_{\BX}}(\bxi)\in{\cal H}_{\BX}$. For any $\BY\in {\cal H}_{\BX}$, we use the retraction
\[
R_{\BX}(\BY) := (\PP(\BU+\BY_{\BU}), \PP(\BV+\BY_{\BV})). 
\]

\paragraph{Pullback of $f$ and its quadratic approximation.}
In~\eqref{def:svdobj}, we let $\BX^{\star}=(\BU_k^{\star},\BV_k^{\star})$ consist of the top $k$ left and right singular vectors of $\BA^{\star}$, and let $\widehat{\BX}=(\widehat{\BU}_k,\widehat{\BV}_k)$ represent the global minimizer of~\eqref{def:svdobj}, i.e.,  the corresponding singular vector pair for $\BA$. As in the eigenvector case, we choose the representative $\widehat{\BX}\widehat{\BQ}$ closest to $\BX^{\star}$. Here the two frames are aligned by a common rotation
\[
\widehat{\BQ}:=\PP(\widehat{\BU}_k^{\top}\BU_k^{\star}+\widehat{\BV}_k^{\top}\BV_k^{\star})
\in\argmin_{\BQ\in\Od(k)}
\|(\widehat{\BU}_k\BQ-\BU_k^{\star},\widehat{\BV}_k\BQ-\BV_k^{\star})\|_F.
\]

At $\BX^{\star}=(\BU_k^{\star},\BV_k^{\star})$, the product polar retraction is $R_{\BX^{\star}}(\BY)=(\PP(\BU_k^{\star}+\BY_{\BU}),\PP(\BV_k^{\star}+\BY_{\BV}))$ where $\BY\in {\cal H}_{\BX^{\star}}$. For the empirical horizontal coordinate, Lemma~\ref{lem:Yhat-svd} shows that there exists $\widehat{\BY}$ such that $R_{\BX^{\star}}(\widehat{\BY})=\widehat{\BX}\widehat{\BQ}\BQ^{\star}$ with $\|\BQ^{\star}-\I_k\|\leq 20(\SNR-1)^{-2}$, but we do not have a closed form for $\widehat{\BY}$. Thus the additional common rotation contributes only a second-order error term to the aligned expansion.

The pullback~\eqref{def:g} at $\BX^{\star}$ is
\[
g(\BY)=-\big\langle\BA,\PP(\BU_k^{\star}+\BY_{\BU})\PP(\BV_k^{\star}+\BY_{\BV})^{\top}\big\rangle,
\qquad \BY\in{\cal H}_{\BX^{\star}}.
\]
To compute $\bar{g}(\BY)$, we need the Riemannian gradient and Hessian of $f$ at $\BX^{\star}$.

\begin{lemma}[Riemannian gradient and Hessian]\label{lem:svd-gradhess}
For $f(\BU,\BV) = -\lag \BA,\BU\BV^{\top}\rag$, the Riemannian gradient is given by
\begin{equation}\label{eq:rgrad}
\begin{aligned}
\rgrad_{\BU}f(\BX)  = -\BA\BV+\BU\Sym(\BU^{\top}\BA\BV), ~~
\rgrad_{\BV}f(\BX) = -\BA^{\top}\BU+\BV\Sym(\BU^{\top}\BA\BV)
\end{aligned}
\end{equation}
where $\BX=(\BU,\BV)$ represents $[\BX]\in{\cal M}$.
In particular, at $\BX^{\star}=(\BU_k^{\star},\BV_k^{\star})$, the gradient is given by
\begin{equation}\label{eq:rgrad-pop}
\begin{aligned}
\rgrad_{\BU}f(\BX^{\star}) & =
-\BDelta \BV_k^{\star} + \BU_k^{\star}\Sym(\BU_k^{\star\top}\BDelta\BV_k^{\star})  = \Proj_{T_{\BU_k^{\star}}\St(k,m)} (-\BDelta \BV_k^{\star}) , \\
\rgrad_{\BV}f(\BX^{\star})
& =
-\BDelta^{\top}\BU_k^{\star}+\BV_k^{\star}\Sym(\BU^{\star\top}_{k}\BDelta\BV^{\star}_{k}) =
\Proj_{T_{\BV_k^{\star}}\St(k,n)} (-\BDelta^{\top} \BU_k^{\star}) .
\end{aligned}
\end{equation}
The Riemannian Hessian is a self-adjoint operator on the tangent space ${\cal H}_{\BX}$:
\begin{equation}\label{def:hesssvd} 
\begin{aligned}
\Hess f(\BX)[\BY] & = \Proj_{{\cal H}_{\BX}}\Big(
 -\BA\BY_{\BV} + \BU \Sym ( \BY_{\BU}^{\top}\BA\BV + \BU^{\top}\BA\BY_{\BV} ) + \BY_{\BU}\Sym(\BU^{\top}\BA\BV), 
 \\
 &\qquad -\BA^{\top}\BY_{\BU} + \BV \Sym ( \BY_{\BU}^{\top}\BA\BV + \BU^{\top}\BA\BY_{\BV} ) + \BY_{\BV}\Sym(\BU^{\top}\BA\BV)  \Big)
\end{aligned}
\end{equation}
for any horizontal representative $\BY\in{\cal H}_{\BX}$.
At $\BX^{\star}$, the Hessian is decomposed into two parts:
\[
\Hess f(\BX^{\star}) = \Hess f^{\star}(\BX^{\star})  + \Hess f^{\BDelta}(\BX^{\star})
\]
where
\begin{align*}
\Hess f^{\star}(\BX^{\star})[\BY] & = \Big( -\BA^{\star}\BY_{\BV}  + \BY_{\BU}\BSigma_k^{\star} , -\BA^{\star\top}\BY_{\BU}  + \BY_{\BV}\BSigma_k^{\star} \Big), \\
\Hess f^{\BDelta}(\BX^{\star})[\BY]
 & = \Proj_{{\cal H}_{\BX^{\star}}}\Big(-\BDelta\BY_{\BV}+\BY_{\BU}\Sym(\BU_k^{\star\top}\BDelta\BV_k^{\star}), -\BDelta^{\top}\BY_{\BU}+\BY_{\BV}\Sym(\BU_k^{\star\top}\BDelta\BV_k^{\star})\Big).
\end{align*}
\end{lemma}
Lemma~\ref{lem:Hessian-eigenvalue-product} below gives the spectral properties of $\Hess f(\BX^{\star})$ and $\Hess f^{\star}(\BX^{\star})$, which we use to compute $\BY^{\star}$ explicitly.

Since $(\BU+\BY_{\BU})^{\top}(\BU+\BY_{\BU})=\I_k+\BY_{\BU}^{\top}\BY_{\BU}$ and the same identity holds for $\BV$, the quadratic approximation of $g$ is
\begin{equation}\label{def:barg_svd}
\begin{aligned}
\bar{g}(\BY) & = - \lag \BA, \BU_k^{\star}\BV_k^{\star\top}\rag - \lag \BA\BV_k^{\star} - \BU_k^{\star}\Sym(\BU_k^{\star\top}\BA\BV_k^{\star}), \BY_{\BU}\rag \\ 
& \qquad - \lag \BA^{\top}\BU_k^{\star} - \BV_k^{\star}\Sym(\BU_k^{\star\top}\BA\BV_k^{\star}), \BY_{\BV}\rag \\
& \quad + \frac{1}{2} \lag -\BA\BY_{\BV} + \BU_k^{\star} \Sym ( \BY_{\BU}^{\top}\BA\BV_k^{\star} + \BU_k^{\star\top}\BA\BY_{\BV} ) + \BY_{\BU}\Sym(\BU_k^{\star\top}\BA\BV_k^{\star}), \BY_{\BU}\rag
 \\
 &\quad + \frac{1}{2}\lag -\BA^{\top}\BY_{\BU} + \BV_k^{\star} \Sym ( \BY_{\BU}^{\top}\BA\BV_k^{\star} + \BU_k^{\star\top}\BA\BY_{\BV} ) + \BY_{\BV}\Sym(\BU_k^{\star\top}\BA\BV_k^{\star}), \BY_{\BV}\rag   \\
 & = - \lag \BA, (\BU_k^{\star} + \BY_{\BU})(\BV_k^{\star} + \BY_{\BV})^{\top}\rag  + \frac{1}{2} \lag \BA, \BU_k^{\star}(\BY_{\BU}^{\top}\BY_{\BU} + \BY_{\BV}^{\top}\BY_{\BV})\BV_k^{\star\top}\rag, 
\end{aligned}
\end{equation}
where several terms vanish because $\BU_k^{\star\top}\BY_{\BU}$ and $\BV_k^{\star\top}\BY_{\BV}$ are skew-symmetric. Lemma~\ref{lem:g-expansion-svd} estimates $h(\BY)=g(\BY)-\bar{g}(\BY)$ to verify~\eqref{eq:masterC2} in Theorem~\ref{thm:master}.

\begin{lemma}[Eigenvalues of the population Hessian]\label{lem:Hessian-eigenvalue-product}
Without loss of generality, assume $m\geq n$. Let $(\bu_i^{\star},\bv_i^{\star},\sigma_i^{\star})$, $1\leq i\leq n$, be the singular triplets of $\BA^{\star}$, and let $\{\bu_i^{\star}\}_{i=n+1}^m$ be the remaining $m-n$ left singular vectors. Let $\{\be_j\}_{j=1}^k$ be the canonical basis of $\RR^k$.

The Hessian of $f^{\star}$ at $\BX^{\star},$ i.e., $\Hess f^{\star}(\BX^{\star})$, has eigenvectors and eigenvalues as follows:
\begin{center}
\captionsetup{hypcap=false}\captionof{table}{Eigenpairs of the population Hessian
$\Hess f^{\star}(\BX^{\star})$ on the horizontal space ${\cal H}_{\BX^{\star}}$.}
\label{tab:svd-hess-eig}
\begin{tabular}{c|c|c} \hline
{\rm Eigenvector} $(\BY_{\BU}, \BY_{\BV})$ & {\rm Eigenvalue} & {\rm Dimension} \\
\hline
$\frac{1}{\sqrt{2}}(\bu^{\star}_{i}\be_j^{\top},  -\bv^{\star}_{i}\be_j^{\top}),~~k+1\leq i\leq n,~1\leq j\leq k$ & $\sigma_j^{\star} + \sigma_i^{\star}$ & $(n-k)k$ \\
\hline
$\frac{1}{\sqrt{2}}(\bu^{\star}_{i}\be_j^{\top},  \bv^{\star}_{i}\be_j^{\top}),~~k+1\leq i\leq n,~1\leq j\leq k$ & $\sigma_j^{\star} - \sigma_i^{\star}$ & $(n-k)k$ \\
\hline
$(\bu^{\star}_{i}\be_j^{\top},  0),~~n+1\leq i\leq m,~1\leq j\leq k$ & $\sigma_j^{\star}$ & $(m-n)k$ \\
\hline
$ (\BU_k^{\star}\Skew(\BE_{ji}),  -\BV_k^{\star}\Skew(\BE_{ji})),~~1\leq j<i\leq k$ & $\sigma_i^{\star} + \sigma_j^{\star}$ & $k(k-1)/2$ \\
\hline
\end{tabular}
\end{center}
where $\Skew(\BE_{ji})=\frac{1}{2}(\be_{j}\be_i^{\top}-\be_i\be_{j}^{\top})$.
The listed vectors form an orthonormal basis of ${\cal H}_{\BX^{\star}}$ of dimension $(n+m-2k)k + k(k-1)/2$. The smallest eigenvalue is $\sigma_k^{\star}-\sigma_{k+1}^{\star}$ if $k<n$, $\sigma_k^{\star}$ if $k=n<m$, and $\sigma_{k-1}^{\star}+\sigma_k^{\star}$ if $m=n=k\geq 2$. The largest eigenvalue is $\sigma_1^{\star}+\sigma_2^{\star}$ whenever the horizontal space is nonzero.
Moreover, the operator norm of $\Hess f^{\BDelta}(\BX^{\star})$  and the smallest eigenvalue of $\Hess f(\BX^{\star})$ satisfy
\begin{equation}\label{eq:lambdamin_svd}
\|\Hess f^{\BDelta}(\BX^{\star})\|\leq 2\|\BDelta\|, ~~~~ \lambda_{\min}(\Hess f(\BX^{\star})) \geq
\sigma^{\star}_{k}-\sigma^{\star}_{k+1}-2\|\BDelta\|.
\end{equation}
\end{lemma}

The product quotient adds relative within-subspace rotations to the off-subspace directions of the Grassmannian.
For  $\SNR>2$, Lemma~\ref{lem:Hessian-eigenvalue-product} implies that the Hessian is invertible on ${\cal H}_{\BX^{\star}}$, and thus the Newton equation $\Hess f(\BX^{\star})[\BY] = -\rgrad f(\BX^{\star})$ admits a unique solution.
Moreover, the Newton direction can be accurately approximated by replacing the empirical Hessian with the population Hessian, as shown $\Hess f^{\star}(\BX^{\star})$ in Lemma~\ref{lem:newton-svd}.

\begin{lemma}[Explicit form of the Newton step]\label{lem:newton-svd}
Consider the Riemannian Newton step at $[(\BU^{\star}_{k},\BV^{\star}_{k})] \in \mathcal{M}$ with canonical representative $(\BU^{\star}_{k},\BV^{\star}_{k}) \in \St(k, m)\times\St(k, n)$. Assume $m\geq n$ and $\SNR > 2$. Then $\Hess f(\BX^{\star})$ is invertible. Define
\[
\widetilde{\BY} = -\Hess f(\BX^{\star})^{-1}\rgrad f(\BX^{\star}),~~~\BY^{\star} = - \Hess f^{\star}(\BX^{\star})^{-1}\rgrad f(\BX^{\star}).
\]
Then $\widetilde{\BY},\BY^{\star}\in{\cal H}_{\BX^{\star}}$, and $\BY^{\star} = (\BY^{\star}_{\BU},\BY^{\star}_{\BV})$ admits the following closed-form expression:
\begin{equation}\label{eq:Newton-explicit}
\begin{aligned}
\BY^{\star}_{\BU}
&=
\sum_{i=k+1}^{n}\sum_{j=1}^{k}
\left( \frac{\bu^{\star\top}_{i}\BDelta\bv^{\star}_j +\bv^{\star\top}_{i}\BDelta^{\top}\bu^{\star}_{j}}{2(\sigma^{\star}_{j}-\sigma^{\star}_{i})} + \frac{\bu^{\star\top}_{i}\BDelta\bv^{\star}_j -\bv^{\star\top}_{i}\BDelta^{\top}\bu^{\star}_{j}} {2(\sigma^{\star}_{j}+\sigma^{\star}_{i})} \right) \bu^{\star}_{i}\be_{j}^{\top}
\\
&\quad
+\sum_{i=n+1}^{m}\sum_{j=1}^{k} \frac{\bu_{i}^{\star\top}\BDelta\bv^{\star}_j}{\sigma^{\star}_{j}}\bu^{\star}_{i}\be_{j}^{\top}
+ \sum_{1\leq i\neq j\leq k}\frac{\bu_{i}^{\star\top}\BDelta\bv_{j}^{\star} - \bv_{i}^{\star\top}\BDelta^{\top}\bu_j^{\star}}
{2(\sigma^{\star}_{j}+\sigma^{\star}_{i})} \bu_i^{\star}\be_j^{\top}, 
\\ 
\BY^{\star}_{\BV}
&=
\sum_{i=k+1}^{n}\sum_{j=1}^{k}\left( \frac{\bu^{\star\top}_{i}\BDelta\bv^{\star}_j+\bv^{\star\top}_{i}\BDelta^{\top}\bu^{\star}_{j}}{2(\sigma^{\star}_{j}-\sigma^{\star}_{i})}
- \frac{\bu^{\star\top}_{i}\BDelta\bv^{\star}_j -\bv^{\star\top}_{i}\BDelta^{\top}\bu^{\star}_{j}} {2(\sigma^{\star}_{j}+\sigma^{\star}_{i})}\right) \bv^{\star}_{i}\be_{j}^{\top}
\\
&\quad - \sum_{1\leq i\neq j\leq k} \frac{\bu_{i}^{\star\top}\BDelta\bv_{j}^{\star} - \bv_{i}^{\star\top}\BDelta^{\top}\bu_j^{\star}  } {2(\sigma^{\star}_{j}+\sigma^{\star}_{i})} \bv_i^{\star}\be_j^{\top},
\end{aligned}
\end{equation}
with
\[
\|\BY^{\star}\|\leq\sqrt{2} \SNR^{-1},~~~
\|\widetilde{\BY}-\BY^{\star}\|_F\leq\frac{2\sqrt{2k} \SNR^{-2}}{1-2\SNR^{-1}},~~~
\|\widetilde{\BY}\|_F\leq\frac{\sqrt{2k} \SNR^{-1}}{1-2\SNR^{-1}}.
\]
\end{lemma}
Lemma~\ref{lem:newton-svd} establishes the explicit form of $\BY^{\star}$ in the singular vector decomposition and also provides an upper bound on $\|\BY^{\star}\|$, as required in~\eqref{eq:masterC1}.

\begin{lemma}[Inverse retraction and first-order bound]
\label{lem:Yhat-svd}
Let $(\BU_{k}^{\star}, \BV_{k}^{\star}) \in \St(k,m) \times \St(k,n)$
and $(\widehat{\BU}_{k}, \widehat{\BV}_{k}) \in \St(k,m) \times \St(k,n)$.
Suppose 
\begin{equation}\label{eq:delta-def}
\min_{\BQ\in\Od(k)} \left\|
\begin{bmatrix}
\widehat{\BU}_{k} \BQ - \BU_{k}^{\star} \\
\widehat{\BV}_{k} \BQ - \BV_{k}^{\star}
\end{bmatrix}
 \right\| \leq 2\sqrt{2}(\SNR-1)^{-1},~~~\widehat{\BQ} = \PP(\widehat{\BU}_{k}^{\top}\BU^{\star}_{k} + \widehat{\BV}_{k}^{\top}\BV^{\star}_{k}).
\end{equation}

If $\SNR\geq 40\sqrt{2}+1$, then there is a unique pair consisting of a rotation $\BQ^{\star}\in\Od(k)$ and a horizontal tangent vector $(\widehat{\BY}_{\BU}, \widehat{\BY}_{\BV}) \in \mathcal{H}_{\BX^{\star}}$ satisfying the bounds below and $R_{\BX^{\star}}(\widehat{\BY}) = \widehat{\BX}\widehat{\BQ}\BQ^{\star}$, i.e.,
\begin{align}
& \PP(\BU_{k}^{\star} + \widehat{\BY}_{\BU}) = \widehat{\BU}_{k}\widehat{\BQ}\BQ^{\star},~
\PP(\BV_{k}^{\star} + \widehat{\BY}_{\BV}) = \widehat{\BV}_{k}\widehat{\BQ}\BQ^{\star}, \label{eq:retraction-eq} \\
& \BU_{k}^{\star\top}\widehat{\BY}_{\BU} + \BV_{k}^{\star\top}\widehat{\BY}_{\BV} = 0, \label{eq:retraction-eq2}
\end{align}
where
\begin{align*}
\|\BQ^{\star} - \I_k\| \leq 20(\SNR-1)^{-2},~~~
\|\widehat{\BY}\| \leq 16 (\SNR-1)^{-1},~~~
\|\widehat{\BY}\|_F \leq 16\sqrt{k}(\SNR-1)^{-1}.
\end{align*}
\end{lemma}

Lemma~\ref{lem:Yhat-svd} establishes the existence and properties of the inverse retraction. In the Grassmannian case $\Gr(k,n)=\St(k,n)/\Od(k)$, the alignment is determined directly by a single polar factor (Lemma~\ref{lem:Yhat-svd-eig}). On the product quotient $(\St(k,m)\times\St(k,n))/\Od(k)$, we need a common rotation that makes the pair of tangent vectors horizontal.

Combining Lemmas~\ref{lem:newton-svd} with~\ref{lem:Yhat-svd}, we verify~\eqref{eq:masterC1} with $\|\cdot\|_{\rm loc}=\|\cdot\|$ and $r=16(\SNR-1)^{-1}$. It remains to verify~\eqref{eq:masterC2}.

\begin{lemma}[Residual control]\label{lem:g-expansion-svd}
Let
\[
h(\BY) = g(\BY) - \bar{g}(\BY) 
\]
be the difference between $g(\BY)$ and the local second-order approximation $\bar{g}(\BY)$ defined in~\eqref{def:barg_svd}. Then for any horizontal vector
$\BY\in {\cal H}_{\BX^{\star}}$ with $\left\|\BY\right\|\leq 1/4$, 
\begin{equation}\label{def:hsvd}
h(\BY) = \frac{1}{2}\langle \BU_k^{\star\top}\BDelta\BY_{\BV} + \BY_{\BU}^{\top}\BDelta\BV_k^{\star}, \BY^{\top}\BY \rangle + E_{\BY},~~|E_{\BY}| \leq \|\BA\| \|\BY\|^2\|\BY\|_F^2.
\end{equation}
Moreover, for any horizontal vectors $\BY $, $\BY'\in\mathcal{H}_{\BX^{\star}}$
with $\left\|\BY\right\|, \left\|\BY'\right\|\leq 1/4$, it holds that
\begin{equation}\label{eq:h-bound-svd}
\begin{aligned}
|h(\BY) - h(\BY')|
& \leq \frac{1}{\sqrt{2}}\|\BDelta\|(\|\BY\| + \|\BY'\|)(\|\BY\|_F + \|\BY'\|_F)\|\BY -\BY'\|_F \\
& \qquad + 2\|\BA\| \max\{ \|\BY\|^2\|\BY\|_F^2, \|\BY'\|^2\|\BY'\|_F^2 \}. 
\end{aligned}
\end{equation}
\end{lemma}

\begin{proof}[\bf Proof of Theorem~\ref{thm:svd}]
We use the operator norm of the stacked pair for $\|\cdot\|_{\mathrm{loc}}$ in Theorem~\ref{thm:master}, and let $\BX^{\star}=(\BU_k^{\star},\BV_k^{\star})$ and $\widehat{\BX}=(\widehat{\BU}_k,\widehat{\BV}_k)$. Lemmas~\ref{lem:newton-svd} and~\ref{lem:Yhat-svd} give
\[
\|\BY^{\star}\| \leq 2\SNR^{-1},~~~~
R_{\BX^{\star}}(\widehat{\BY})=\widehat{\BX}\widehat{\BQ}\BQ^{\star},\qquad \|\widehat{\BY}\|\leq r:=16(\SNR-1)^{-1}\leq\frac{1}{4}
\]
where ${\cal B}_r = \{ \BY \in{\cal H}_{\BX^{\star}}: \|\BY\| \leq r \}$. On ${\cal B}_r$, we have $\|\BY\|_F\leq\sqrt{k}r$ and Lemma~\ref{lem:g-expansion-svd} implies that for every $\BY,\BY'\in{\cal B}_r$,
\[
|h(\BY)-h(\BY')|\leq L(r)\|\BY-\BY'\|_F+\eta(r),\qquad
L(r)=2\sqrt{2}\|\BDelta\|\sqrt{k}r^2,\quad \eta(r) = 2\|\BA\|kr^4.
\]
By~\eqref{eq:lambdamin_svd} and $\|\BY^{\star}\|_F\leq\sqrt{2k}\SNR^{-1}$,
\begin{equation}\label{eq:svd-strong-convexity}
\begin{aligned}
\lambda_{\min}(\Hess f(\BX^{\star}))
&\geq(\sigma_k^{\star}-\sigma_{k+1}^{\star})(1-2\SNR^{-1}),\\
\|\Hess f^{\BDelta}(\BX^{\star})[\BY^{\star}]\|_F
&\leq 2\|\BDelta\|\|\BY^{\star}\|_F\leq 2\sqrt{2k}\|\BDelta\|\SNR^{-1}.
\end{aligned}
\end{equation}
Substituting these bounds into~\eqref{eq:mastererror} of Theorem~\ref{thm:master} yields
\[
\|\widehat{\BY}-\BY^{\star}\|_F
\leq \frac{4\sqrt{2k}\SNR^{-1}(\SNR^{-1}+r^2)}{1-2\SNR^{-1}}
+2r^2\sqrt{\frac{k(\kappa+\SNR^{-1})}{1-2\SNR^{-1}}}
\lesssim \sqrt{\kappa k}\SNR^{-2},
\]
where we used $\|\BA\|/(\sigma_k^{\star}-\sigma_{k+1}^{\star})\leq\kappa+\SNR^{-1}$, $\kappa\geq 1$, and $r=16/(\SNR-1)$.

For the product polar retraction, we follow the same argument as in the eigenvector case and obtain
\[
\begin{aligned}
& \|R_{\BX^{\star}}(\widehat{\BY})-(\BX^{\star}+\widehat{\BY})\|_F \\
& = \sqrt{ \| (\I_k + \widehat{\BY}_{\BU}^{\top}\widehat{\BY}_{\BU})^{1/2} - \I_k \|_F^2 + \| (\I_k + \widehat{\BY}_{\BV}^{\top}\widehat{\BY}_{\BV})^{1/2} - \I_k \|_F^2  }  \\
& \leq \sqrt{ \|\widehat{\BY}_{\BU}^{\top}\widehat{\BY}_{\BU}\|_F^2 +\| \widehat{\BY}_{\BV}^{\top}\widehat{\BY}_{\BV} \|_F^2 } \leq \| \widehat{\BY}^{\top}\widehat{\BY} \|_F\\
& \leq \|\widehat{\BY}\|\|\widehat{\BY}\|_F \leq \sqrt{k}r^2 \lesssim \sqrt{k}\SNR^{-2}.
\end{aligned}
\]
Note that $\widehat{\BX}\widehat{\BQ}\BQ^{\star} = R_{\BX^{\star}}(\widehat{\BY})$, and thus 
\[
\|\widehat{\BX}\widehat{\BQ}-R_{\BX^{\star}}(\widehat{\BY})\|_F
= \| \widehat{\BX}\widehat{\BQ} (\I_k - \BQ^{\star}) \|_F=\sqrt{2}\|\BQ^{\star}-\I_k\|_F\leq 20\sqrt{2k} (\SNR-1)^{-2}
\]
where both blocks of $\widehat{\BX}\widehat{\BQ}$ have orthonormal columns and the bound on $\|\BQ^{\star}-\I_k\|_F$ follows from Lemma~\ref{lem:Yhat-svd}.

Therefore, we have $\widehat{\BX}\widehat{\BQ}=\BX^{\star}+\BY^{\star}+\BR$ with
\[
\begin{aligned}
\|\BR\|_F & = \|\widehat{\BX}\widehat{\BQ} - (\BX^{\star}+\BY^{\star}) \|_F \\
& \leq \|\widehat{\BX}\widehat{\BQ} -R_{\BX^{\star}}(\widehat{\BY}) \|_F + \|R_{\BX^{\star}}(\widehat{\BY}) - (\BX^{\star}+\widehat{\BY})\|_F + \| \widehat{\BY} - \BY^{\star} \|_F \\
& \leq 20\sqrt{2k} (\SNR-1)^{-2}+\sqrt{k}r^2+\|\widehat{\BY}-\BY^{\star}\|_F
\lesssim\sqrt{\kappa k}\SNR^{-2}.
\end{aligned}
\]
Since $\kappa\geq 1$, this implies the stated residual bound. The two components of $\BY^{\star}$ in~\eqref{eq:Newton-explicit} give~\eqref{eq:svd-thm-expansion}--\eqref{eq:svd-residual}.
\end{proof}

\subsection{Proof of Theorem~\ref{thm:lr-main}: low-rank matrix sensing}\label{ss:proof_lowrank}

The proof of Theorem~\ref{thm:lr-main} also uses the master theorem (Theorem~\ref{thm:master}). We discuss the manifold and the retraction in Lemma~\ref{lem:lr-retraction}, compute the Riemannian gradient and Hessian in Lemma~\ref{lem:lr-grad-hess}, and give the spectral decomposition of the population Hessian in Lemma~\ref{lem:lr-hess-eigen}.
We will use $\|\cdot\|_{\rm loc} = \|\cdot\|_F$ and determine $r$ using Lemmas~\ref{lem:lr-newton-step} and~\ref{lem:lr-first-order}.  More precisely, Lemma~\ref{lem:lr-newton-step} bounds the population Newton direction and Lemma~\ref{lem:lr-first-order} bounds the aligned factor error between the empirical and population global minimizers. These estimates give~\eqref{eq:masterC1} of Theorem~\ref{thm:master} in the Frobenius norm, and Lemma~\ref{lem:lr-g-expansion} supports~\eqref{eq:masterC2}.  Appendix~\ref{s:lr-appendix} proves the supporting lemmas.

Recall that the objective 
\[
f(\BU,\BV) := \frac{1}{2} \|\A(\BU\BV^{\top}- \BZ^{\star})-\beps\|_F^2 + \frac{\lambda}{2}(\|\BU\|_F^2+\|\BV\|_F^2)
\]
is invariant under the right action $(\BU,\BV)\mapsto(\BU\BQ,\BV\BQ)$, $\BQ\in\Od(k)$, and every minimizer of~\eqref{eq:lr-obj} is balanced, i.e., $\BU^{\top}\BU=\BV^{\top}\BV$. 
Throughout, we use the notation of Section~\ref{ss:lr}. In particular, we know that
\[
\BX^{\star}_{\lambda}=(\BU^{\star}\BSigma_{\lambda}^{\star 1/2},\BV^{\star}\BSigma_{\lambda}^{\star 1/2}),~~\BSigma_{\lambda}^{\star}=\BSigma^{\star}-\lambda\I_k,~~\sigma_{\lambda,i}^{\star}=\sigma^{\star}_{i}-\lambda
\]
 is the population minimizer~\eqref{eq:lr-Xstar}. The matrix $\BPhi_{\lambda}$ is the effective noise~\eqref{def:Phi}, and $\mu^{\star}_{\min}=\min\{\sigma^{\star}_{\min}, 2(\sigma^{\star}_{\min}-\lambda)\}$. Finally, $\SNR=\mu^{\star}_{\min}/\|\BPhi_{\lambda}\|$, $\kappa=\|\BSigma_{\lambda}^{\star}\|/\mu^{\star}_{\min}$, and $\delta_{2k}$ is the restricted isometry constant of $\A$ in~\eqref{eq:lr-rip}. A simple fact is that
\[
\mu_{\min}^{\star} \leq 2\sigma_{\lambda,\min}^{\star} = 2(\sigma_{\min}^{\star} - \lambda).
\]
We fix the canonical representative $\BX^{\star}_{\lambda}$ and align the global minimizer $\widehat{\BX} = (\widehat{\BU}, \widehat{\BV})$ to $\BX^{\star}_{\lambda}$ by the Procrustes rotation $\widehat{\BQ}=\PP(\widehat{\BX}^{\top}\BX^{\star}_{\lambda})\in\Od(k)$. The analysis of the aligned error $\widehat{\BX}\widehat{\BQ}-\BX^{\star}_{\lambda}$ relies on the orthogonal decomposition of the ambient space $\RR^{m\times k}\oplus\RR^{n\times k}$, which we now describe.

\paragraph{Tangent space of ${\cal M}$ and its horizontal representation.}
Consider $\BX=(\BU,\BV)\in\overline{\cal M}$ in~\eqref{eq:lr-manifold} where $\BU$ and $\BV$ are of full column rank $k$. Linearizing the balance condition $\BU^{\top}\BU=\BV^{\top}\BV$ gives the tangent space
\[
T_{\BX}\overline{\cal M}\cong\left\{(\BY_{\BU},\BY_{\BV})\in\RR^{m\times k}\oplus\RR^{n\times k}:
\Sym(\BU^{\top}\BY_{\BU})=\Sym(\BV^{\top}\BY_{\BV})\right\}.
\]
It can be orthogonally decomposed as
\[
T_{\BX}\overline{\cal M}\cong{\cal H}_{\BX}\oplus{\cal V}_{\BX},
\]
where the vertical space
\[
{\cal V}_{\BX}:=\{\BX\BOmega := (\BU\BOmega,\BV\BOmega):\BOmega\in\mathfrak{so}(k)\},
\]
of dimension $k(k-1)/2$ is tangent to the $\Od(k)$-action, and the
horizontal space ${\cal H}_{\BX}$ is its orthogonal complement in $T_{\BX}\overline{\cal M}$: $\BY \in T_{\BX}\overline{\cal M}$ is horizontal when $\lag\BY_{\BU},\BU\BOmega\rag+\lag\BY_{\BV},\BV\BOmega\rag=0$ for every $\BOmega\in\mathfrak{so}(k)$, i.e.,  $\BY\perp {\cal V}_{\BX}$ or equivalently, $\Skew(\BX^{\top}\BY) = \Skew(\BU^{\top}\BY_{\BU}+\BV^{\top}\BY_{\BV}) =0 $. Hence the quotient tangent space $T_{[\BX]}{\cal M}$ admits the horizontal representation
\begin{equation}\label{eq:lr-Hspace}
\begin{aligned}
&T_{[\BX]}{\cal M}\cong{\cal H}_{\BX} \\
&:=\left\{(\BY_{\BU},\BY_{\BV}):\Sym(\BU^{\top}\BY_{\BU})=\Sym(\BV^{\top}\BY_{\BV}),
\Skew(\BU^{\top}\BY_{\BU}+\BV^{\top}\BY_{\BV})=0 \right\},
\end{aligned}
\end{equation}
equipped with the product metric $\lag\BY,\BY'\rag=\Tr(\BY_{\BU}^{\top}\BY_{\BU}')+\Tr(\BY_{\BV}^{\top}\BY_{\BV}')$, of
dimension $(m-k)k+(n-k)k+k^{2}=(m+n)k-k^{2}$. The orthogonal complement of the tangent space in the ambient space is the \emph{normal space}
\[
{\cal N}_{\BX}:=\left\{(\BU\BC, -\BV\BC):\BC=\BC^{\top}\in\RR^{k\times k}\right\},
\]
of dimension $k(k+1)/2$. At the base pair, a normal increment $(\BU\BC,-\BV\BC)$ changes the product only quadratically:
\[
\BU (\I_k + \BC)(\I_k - \BC)\BV^{\top} = \BU (\I_k - \BC^2)
\BV^{\top}.
\]
Altogether, we have
\[
\RR^{m\times k}\oplus\RR^{n\times k}
\cong T_{\BX}\overline{\cal M}\oplus{\cal N}_{\BX}
\cong{\cal H}_{\BX}\oplus{\cal V}_{\BX}\oplus{\cal N}_{\BX},
\]
with dimension
\[
(m+n)k=\left[(m+n)k-k^{2}\right]+\frac{k(k-1)}{2}+\frac{k(k+1)}{2}.
\]

The three components play different roles in the analysis. The Procrustes alignment cancels the vertical component of the error exactly: by the first-order optimality of $\widehat{\BQ}$ that aligns $\widehat{\BX}$ with $\BX_{\lambda}^{\star}$, we know that $\Skew\Big(\BX^{\star\top}_{\lambda}\widehat{\BX}\widehat{\BQ}\Big)=0 $ and thus the aligned error $\widehat{\BX}\widehat{\BQ} - \BX^{\star}_{\lambda}$ is orthogonal to ${\cal V}_{\BX^{\star}_{\lambda}}$, i.e., 
\[
\begin{aligned}
\lag \widehat{\BX}\widehat{\BQ} - \BX^{\star}_{\lambda}, (\BU^{\star}\BSigma_{\lambda}^{\star 1/2}\BOmega, \BV^{\star}\BSigma_{\lambda}^{\star 1/2}\BOmega)\rag = \lag \BX_{\lambda}^{\star\top} (\widehat{\BX}\widehat{\BQ} - \BX^{\star}_{\lambda}), \BOmega\rag = 0
\end{aligned}
\]
where $(\BU^{\star}\BSigma_{\lambda}^{\star 1/2}\BOmega, \BV^{\star}\BSigma_{\lambda}^{\star 1/2}\BOmega) \in \mathcal{V}_{\BX_{\lambda}^{\star}}$ for any skew-symmetric $\BOmega\in\RR^{k\times k}$ and $\BX_{\lambda}^{\star\top} (\widehat{\BX}\widehat{\BQ} - \BX^{\star}_{\lambda})$ is symmetric.

\paragraph{Retraction, the pullback of $f$, and its quadratic approximation.}
From the discussion above, we know that the analysis of $\widehat{\BX}\widehat{\BQ}-\BX^{\star}_{\lambda}$ takes place on ${\cal H}_{\BX^{\star}_{\lambda}}\oplus{\cal N}_{\BX^{\star}_{\lambda}}$. Moreover, this decomposition is crucial to the characterization of the retraction operator. The matrix sensing problem fits into the general framework of
Theorem~\ref{thm:master} through a retraction onto the balanced manifold. Given $\BX^{\star}_{\lambda}\in \overline{{\cal M}}$ and $\BY = (\BY_{\BU}, \BY_{\BV})\in {\cal H}_{\BX_{\lambda}^{\star}}$, we define the retraction locally by
\begin{equation}\label{eq:lr-retraction}
\begin{aligned}
R_{\BX^{\star}_{\lambda}}(\BY) & :=\BX^{\star}_{\lambda}+\BY+\BY_{\cal N}(\BY)\\
&~~ = (\BU^{\star}\BSigma_{\lambda}^{\star 1/2} (\I_k + \BC(\BY))+ \BY_{\BU} ,  \BV^{\star}\BSigma_{\lambda}^{\star 1/2}(\I_k - \BC(\BY)) + \BY_{\BV} ), \\
\BY_{\cal N}(\BY) & :=\Big(\BU^{\star}\BSigma_{\lambda}^{\star 1/2}\BC(\BY), -\BV^{\star}\BSigma_{\lambda}^{\star 1/2}\BC(\BY)\Big)
\in{\cal N}_{\BX^{\star}_{\lambda}},
\end{aligned}
\end{equation}
where $\BC(\BY)\in\RR^{k\times k}$ is the symmetric solution of the Lyapunov equation 
\begin{equation}\label{eq:lr-lyapunov}
\BM\BC+\BC\BM=\BY_{\BV}^{\top}\BY_{\BV}-\BY_{\BU}^{\top}\BY_{\BU},
\qquad
\BM:=2\BSigma_{\lambda}^{\star}+\BX^{\star\top}_{\lambda}\BY
\end{equation}
and $\BY_{\cal N}(\BY)$ is the corresponding normal correction. The normal correction restores the balance condition, since $\BX_{\lambda}^{\star}+\BY$ need not lie on $\overline{\cal M}$. The matrix $\BX^{\star\top}_{\lambda}\BY$ is symmetric by horizontality, as shown in~\eqref{eq:lr-Hspace}. The next lemma establishes the existence of $\BC(\BY)$ when $\|\BX_{\lambda}^{\star\top}\BY\|\leq \sigma_{\lambda,\min}^{\star}$ and characterizes the normal correction. We will also use it to establish the existence of $\widehat{\BY}$ in~\eqref{eq:masterC1}.

\begin{lemma}[\bf Retraction via the Lyapunov equation]\label{lem:lr-retraction}
Suppose $\BY=(\BY_{\BU},\BY_{\BV})\in{\cal H}_{\BX^{\star}_{\lambda}}$ satisfies
\begin{equation}\label{eq:lr-retraction-small}
\left\|\BX^{\star\top}_{\lambda}\BY\right\|\leq  \sigma_{\lambda,\min}^{\star}
\end{equation}
where $\sigma_{\lambda,\min}^{\star} = \sigma_{\min}^{\star} - \lambda > 0$ is the smallest eigenvalue of $\BSigma_{\lambda}^{\star}$.
Then it holds that 
\[
\BM := 2\BSigma_{\lambda}^{\star} + \BX_{\lambda}^{\star\top}\BY \succeq \sigma_{\lambda,\min}^{\star}\I_k,
\] 
the Lyapunov equation~\eqref{eq:lr-lyapunov} has a unique symmetric solution $\BC(\BY)$, and the retraction satisfies
\[
R_{\BX^{\star}_{\lambda}}(\BY) = \BX_{\lambda}^{\star}+\BY+\BY_{\cal N}(\BY)\in\overline{\cal M}.
\]
 Moreover, the normal correction $\BY_{\cal N}(\BY) = (\BU^{\star}\BSigma_{\lambda}^{\star 1/2}\BC(\BY), -\BV^{\star}\BSigma_{\lambda}^{\star 1/2}\BC(\BY))$ satisfies
\begin{equation}\label{eq:lr-YN-bound}
\begin{aligned}
&  \BC(0)=0, ~~\left\|\BC(\BY)\right\|\leq\frac{\left\|\BY\right\|^{2}}{2\sigma_{\lambda,\min}^{\star}},~~\|\BC(\BY)\|_F \leq \frac{\left\|\BY\right\|\|\BY\|_F}{2\sigma_{\lambda,\min}^{\star}},   \\
& \BY_{\cal N}(0) = 0,~~\left\|\BY_{\cal N}(\BY)\right\|\leq\frac{\|\BSigma_{\lambda}^{\star 1/2}\| \left\|\BY\right\|^{2}}{\sqrt{2} \sigma_{\lambda,\min}^{\star}},~~\|\BY_{\cal N}(\BY)\|_F\leq\frac{\|\BSigma_{\lambda}^{\star 1/2}\| \left\|\BY\right\| \|\BY\|_F}{\sqrt{2}\sigma_{\lambda,\min}^{\star}}, \\
& {\rm D}\BC(0)[\BY] = 0, ~~~{\rm D}\BY_{\cal N}(0)[\BY] = 0,  \\
& {\rm D}^2 \BC(0)[\BY,\BZ] = \BK,~~~ 
{\rm D}^2 \BY_{\cal N}(0)[\BY,\BZ] = \begin{bmatrix}
\BU^{\star}\BSigma_{\lambda}^{\star 1/2} \\
-\BV^{\star}\BSigma_{\lambda}^{\star 1/2}
\end{bmatrix}{\rm D}^2 \BC(0)[\BY,\BZ]\in {\cal N}_{\BX_{\lambda}^{\star}}, 
\end{aligned}
\end{equation}
where $\BZ=(\BZ_U,\BZ_V)$ is any other horizontal direction,
\[
{\rm D}\BC(0)[\BY] = \frac{\pa }{\pa t} \BC(t\BY)\Big|_{t=0},~~~~{\rm D}^2 \BC(0)[\BY,\BZ] = \frac{\pa^2}{\pa s\pa t} \BC(s\BZ+ t\BY)\Big|_{s=t=0}
\]
and
$\BK$ solves 
\[
\BSigma_{\lambda}^{\star}\BK + \BK \BSigma_{\lambda}^{\star} = -\frac{1}{2}\left( \BZ_U^{\top}\BY_{\BU} + \BY_{\BU}^{\top}\BZ_U - \BZ_V^{\top}\BY_{\BV} - \BY_{\BV}^{\top}\BZ_V\right).
\]
In particular, $R_{\BX^{\star}_{\lambda}}(0 )=\BX^{\star}_{\lambda}$,
\[
{\rm D}R_{\BX_{\lambda}^{\star}}( 0)[\BY] = \BY,~~\BY\in {\cal H}_{\BX_{\lambda}^{\star}}
\] 
and ${\rm D}^2R_{\BX^{\star}_{\lambda}}(0)[\BY,\BY]$ is in the normal space ${\cal N}_{\BX_{\lambda}^{\star}}$. Moreover, it holds that
\[
\| R_{\BX^{\star}_{\lambda}}(\BY) - (\BX^{\star}_{\lambda} + \BY) \| \leq \frac{\|\BSigma_{\lambda}^{\star 1/2}\|\|\BY\|^2}{\sqrt{2}\sigma_{\lambda,\min}^{\star}},~~~\| R_{\BX^{\star}_{\lambda}}(\BY) - (\BX^{\star}_{\lambda} + \BY) \|_F \leq \frac{\|\BSigma_{\lambda}^{\star 1/2}\|\|\BY\|\|\BY\|_F }{\sqrt{2}\sigma_{\lambda,\min}^{\star}}.
\]
The induced quotient retraction is second order since the projection of ${\rm D}^2R_{\BX^{\star}_{\lambda}}(0)[\BY,\BY]$ onto the tangent space $T_{\BX_{\lambda}^{\star}}\overline{\cal M}$ equals 0.

Conversely, let $\widehat{\BX}$ be balanced and set $\widehat{\BQ}=\PP(\widehat{\BX}^{\top}\BX^{\star}_{\lambda})$. Then
\[
\widehat{\BX}\widehat{\BQ}-\BX^{\star}_{\lambda} \in {\cal H}_{\BX_{\lambda}^{\star}} \oplus {\cal N}_{\BX_{\lambda}^{\star}}.
\]
Let $\widehat{\BY}$ be the horizontal component of
$\widehat{\BX}\widehat{\BQ}-\BX^{\star}_{\lambda}$. If
$\left\|\BX^{\star\top}_{\lambda}\widehat{\BY}\right\|\leq \sigma_{\lambda,\min}^{\star}$, then
\begin{equation}\label{eq:lr-retraction-inverse}
\widehat{\BX}\widehat{\BQ}=R_{\BX^{\star}_{\lambda}}(\widehat{\BY}).
\end{equation}
\end{lemma}

With this retraction, we define the pullback of $f$ in~\eqref{eq:lr-obj} by
\[
g(\BY) = f(R_{\BX_{\lambda}^{\star}}(\BY)) = f(\BX_{\lambda}^{\star} + \BY + \BY_{\mathcal{N}}(\BY)),\qquad
\forall \BY\in {\cal H}_{\BX_{\lambda}^{\star}},\quad \|\BX_{\lambda}^{\star\top}\BY\|\leq \sigma_{\lambda,\min}^{\star}
\]
where Lemma~\ref{lem:lr-retraction} implies $\BY_{\cal N}(\BY)\in {\cal N}_{\BX_{\lambda}^{\star}}$ exists if $\|\BX_{\lambda}^{\star\top}\BY\| \leq \sigma_{\lambda,\min}^{\star}$. 
To define $\bar{g}(\BY)$, we compute the Riemannian gradient and Hessian of $f$ at $\BX_{\lambda}^{\star}$ in Lemma~\ref{lem:lr-grad-hess}.

\begin{lemma}[Riemannian gradient and Hessian]\label{lem:lr-grad-hess}
The Euclidean gradient of $f$ defined in~\eqref{eq:lr-obj} is
\begin{equation}\label{eq:lr-rgrad}
\begin{aligned}
&\rgrad f(\BX)= \nabla f(\BX) \\
 &~~~=\Big(\A^* \Big(\A(\BU\BV^{\top}-\BZ^{\star})-\beps\Big)\BV+\lambda\BU,
\left[\A^* \Big(\A(\BU\BV^{\top}-\BZ^{\star})-\beps\Big)\right]^{\top}\BU+\lambda\BV\Big),
\end{aligned}
\end{equation}
which is horizontal at any $\BX = (\BU,\BV) \in \overline{\cal M}$, i.e., $\nabla f(\BX)\in{\cal H}_{\BX}$. In particular, at $\BX^{\star}_{\lambda}=(\BU^{\star}\BSigma_{\lambda}^{\star 1/2},\BV^{\star}\BSigma_{\lambda}^{\star 1/2})$, it holds that
\begin{equation}\label{eq:lr-rgrad-pop}
\rgrad f(\BX^{\star}_{\lambda}) = \nabla  f(\BX^{\star}_{\lambda})=\Big(\BPhi_{\lambda} \BV^{\star}\BSigma_{\lambda}^{\star 1/2},
\BPhi_{\lambda}^{\top}\BU^{\star}\BSigma_{\lambda}^{\star 1/2}\Big),
\end{equation}
where $\BPhi_{\lambda}=\A^*\A(\BZ^{\star}_{\lambda}-\BZ^{\star})-(\BZ^{\star}_{\lambda}-\BZ^{\star})-\A^*(\beps)$.

The Hessian of $f$ at $\BX^{\star}_{\lambda}$ is the self-adjoint operator $\nabla^{2} f(\BX^{\star}_{\lambda})$ on $\RR^{m\times k}\oplus\RR^{n\times k}$ given by
\begin{equation}\label{eq:lr-hess}
\begin{aligned}
& \nabla^{2} f(\BX^{\star}_{\lambda})[\BY] =\Big( \A^*\A(\BY_{\BU} \BSigma_{\lambda}^{\star 1/2}\BV^{\star\top} + \BU^{\star} \BSigma_{\lambda}^{\star 1/2}\BY_{\BV}^{\top})\BV^{\star} \BSigma_{\lambda}^{\star 1/2} +\Big( \BPhi_{\lambda}+\BZ_{\lambda}^{\star} - \BZ^{\star}\Big) \BY_{\BV}+\lambda\BY_{\BU}, \\
& \qquad \qquad \left(\A^*\A(\BY_{\BU} \BSigma_{\lambda}^{\star 1/2}\BV^{\star\top} + \BU^{\star} \BSigma_{\lambda}^{\star 1/2}\BY_{\BV}^{\top})\right)^{\top} \BU^{\star} \BSigma_{\lambda}^{\star 1/2}  +\Big( \BPhi_{\lambda}+\BZ_{\lambda}^{\star} - \BZ^{\star}\Big)^{\top}\BY_{\BU}+\lambda\BY_{\BV}\Big)
\end{aligned}
\end{equation}
for any $\BY=(\BY_{\BU},\BY_{\BV}) \in \RR^{m\times k}\oplus\RR^{n\times k}$. The Hessian is decomposed into two parts:
\[
\nabla^{2} f(\BX^{\star}_{\lambda})=\nabla^{2} f^{\star}(\BX^{\star}_{\lambda})+\nabla^{2} f^{\BDelta}(\BX^{\star}_{\lambda})
\]
where
\begin{equation}\label{eq:lr_hess_decomp}
\begin{aligned}
& \nabla^{2} f^{\star}(\BX^{\star}_{\lambda})[\BY] = \Big( (\BY_{\BU} \BSigma_{\lambda}^{\star 1/2}\BV^{\star\top} + \BU^{\star} \BSigma_{\lambda}^{\star 1/2}\BY_{\BV}^{\top})\BV^{\star} \BSigma_{\lambda}^{\star 1/2}  + (\BZ_{\lambda}^{\star} - \BZ^{\star}) \BY_{\BV}+\lambda\BY_{\BU}, \\
& \qquad \qquad \left[\BY_{\BU} \BSigma_{\lambda}^{\star 1/2}\BV^{\star\top} + \BU^{\star} \BSigma_{\lambda}^{\star 1/2}\BY_{\BV}^{\top}\right]^{\top} \BU^{\star} \BSigma_{\lambda}^{\star 1/2}  +\left[ \BZ_{\lambda}^{\star} - \BZ^{\star} \right]^{\top}\BY_{\BU}+\lambda\BY_{\BV} \Big), \\
	&\nabla^{2} f^{\BDelta}(\BX^{\star}_{\lambda})[\BY] =\Big( (\A^*\A - {\rm Id})(\BY_{\BU} \BSigma_{\lambda}^{\star 1/2}\BV^{\star\top} + \BU^{\star} \BSigma_{\lambda}^{\star 1/2}\BY_{\BV}^{\top})\BV^{\star} \BSigma_{\lambda}^{\star 1/2} + \BPhi_{\lambda}\BY_{\BV}, \\
	&  \qquad \qquad \quad \left[(\A^*\A - {\rm Id})(\BY_{\BU} \BSigma_{\lambda}^{\star 1/2}\BV^{\star\top} + \BU^{\star} \BSigma_{\lambda}^{\star 1/2}\BY_{\BV}^{\top})\right]^{\top} \BU^{\star} \BSigma_{\lambda}^{\star 1/2} + \BPhi_{\lambda}^{\top}\BY_{\BU} \Big),
\end{aligned}
\end{equation}
where $\BZ_{\lambda}^{\star} = \BU^{\star}\BSigma_{\lambda}^{\star}\BV^{\star\top}$ and $\BZ^{\star} = \BU^{\star}\BSigma^{\star}\BV^{\star\top}$.
The Riemannian Hessians of $f$, $f^{\star}$ and $f^{\BDelta}$ at $\BX_{\lambda}^{\star}$ are the restrictions of the corresponding Euclidean Hessian bilinear forms to the horizontal space $ {\cal H}_{\BX_{\lambda}^{\star}}$.
\end{lemma}

With Lemma~\ref{lem:lr-grad-hess}, we define
\begin{equation}\label{eq:lr-barg}
\bar{g}(\BY):=f(\BX^{\star}_{\lambda})+\lag \rgrad f(\BX^{\star}_{\lambda}), \BY\rag+\frac{1}{2}\left\lag \BY,\Hess f(\BX^{\star}_{\lambda})[\BY]\right\rag,~~\forall \BY\in {\cal H}_{\BX_{\lambda}^{\star}}
\end{equation}
where $\Hess f(\BX_{\lambda}^{\star})$ is the Riemannian Hessian of $f$ at $\BX^{\star}_{\lambda}$. 
To simplify the analysis, we also use the Euclidean objective along ambient increments and its second-order Taylor approximation:
\begin{equation}\label{eq:lr-barg-E}
\begin{aligned}
g^{\rm E}(\BY)& :=f(\BX^{\star}_{\lambda}+\BY), ~~\forall \BY\in\RR^{m\times k}\oplus\RR^{n\times k}, \\
\bar{g}^{\rm E}(\BY)&:=f(\BX^{\star}_{\lambda})+\lag \nabla f(\BX^{\star}_{\lambda}), \BY\rag+\frac{1}{2}\left\lag \BY, \nabla^{2} f(\BX^{\star}_{\lambda})[\BY]\right\rag,
\end{aligned}
\end{equation}
where $\nabla^2 f$ is the Hessian of $f$ in the Euclidean space.
Some simple but useful relations hold:
\begin{equation}\label{eq:g_lowrank}
\begin{aligned}
g(\BY) & = g^{\rm E}(\BY+\BY_{\cal N}(\BY)),~~~\forall \BY\in {\cal H}_{\BX_{\lambda}^{\star}}~ {\rm s.t.}~ \|\BX_{\lambda}^{\star\top}\BY\|\leq \sigma_{\lambda,\min}^{\star}, \\
\bar{g}(\BY) & = \bar{g}^{\rm E}(\BY),~~\forall \BY\in {\cal H}_{\BX_{\lambda}^{\star}}
\end{aligned}
\end{equation}
The first identity follows from the definitions of $g$ and $R_{\BX_{\lambda}^{\star}}$. The second follows from
\[
\rgrad f(\BX^{\star}_{\lambda}) = \nabla f(\BX^{\star}_{\lambda}),~~\Hess f(\BX^{\star}_{\lambda}):= 
\nabla^{2}f(\BX^{\star}_{\lambda})\big|_{{\cal H}_{\BX^{\star}_{\lambda}}}.
\]
Here the restriction denotes the ambient Hessian bilinear form on horizontal directions. As an operator on the horizontal space, its output is projected onto ${\cal H}_{\BX_{\lambda}^{\star}}$.

The following lemma gives the eigendecomposition of the ambient population Hessian, its restriction to the horizontal space, and a perturbation bound for the empirical Hessian.

\begin{lemma}[Eigenvalues of the population Hessians $\nabla^2 f^{\star}(\BX^{\star}_{\lambda})$ and $\Hess f^{\star}(\BX^{\star}_{\lambda})$]\label{lem:lr-hess-eigen}
The population Hessian $\nabla^{2}f^{\star}(\BX^{\star}_{\lambda})$ admits the eigendecomposition on the ambient space $\RR^{m\times k}\oplus\RR^{n\times k}\cong{\cal H}_{\BX^{\star}_{\lambda}}\oplus{\cal V}_{\BX^{\star}_{\lambda}}\oplus{\cal N}_{\BX^{\star}_{\lambda}}$ given by the following table:
\begin{center}
\captionsetup{hypcap=false}\captionof{table}{Eigenpairs of the population Hessian
$\nabla^{2}f^{\star}(\BX^{\star}_{\lambda})$ in~\eqref{eq:lr_hess_decomp} on the ambient space $\RR^{m\times k}\oplus\RR^{n\times k}$.}
\label{tab:lr-hess-eig}
\setlength{\tabcolsep}{4pt}\begin{tabular}{@{}c|c|c|c@{}} \hline
{\rm Subspace} & {\rm Eigenvector} $(\BY_{\BU}, \BY_{\BV})$ & {\rm Eigenvalue} & {\rm Dimension} \\
\hline
${\cal H}$, off-space ($U$),~$1\leq i\leq k$ & $(\bvarphi \be_i^{\top},  0),~~\BU^{\star\top}\bvarphi = 0,~\|\bvarphi\|_{2}=1$ & $\sigma_i^{\star}$ & $k(m - k)$ \\
\hline
${\cal H}$, off-space ($V$),~$1\leq i\leq k$ & $(0,  \bpsi \be_i^{\top}),~~\BV^{\star\top}\bpsi = 0,~\|\bpsi\|_{2}=1$ & $\sigma_i^{\star}$ & $k(n - k)$ \\
\hline
${\cal H}$, in-space (sym, $i=j$) & $\frac{1}{\sqrt{2}}\Big(\BU^{\star}\be_i\be_i^{\top},~ \BV^{\star}\be_i\be_i^{\top}\Big)$ & $2(\sigma_i^{\star} - \lambda)$ & $k$ \\
\hline
${\cal H}$, in-space (sym, $i<j$) & \begin{tabular}{@{}c@{}}$\frac{1}{\sqrt{2(\sigma_{\lambda,i}^{\star}+\sigma_{\lambda,j}^{\star})}}\Big(\BU^{\star}
(\be_i\be_j^{\top}+\be_j\be_i^{\top})\BSigma_{\lambda}^{\star 1/2},$\\[2pt]$\BV^{\star}(\be_i\be_j^{\top}+\be_j\be_i^{\top})\BSigma_{\lambda}^{\star 1/2}\Big)$\end{tabular} & $\sigma_i^{\star} + \sigma_j^{\star} - 2\lambda$ & $k(k-1)/2$ \\
\hline
${\cal H}$, in-space (skew, $i<j$) & \begin{tabular}{@{}c@{}}$\frac{1}{\sqrt{2(\sigma_{\lambda,i}^{\star}+\sigma_{\lambda,j}^{\star})}}\Big(\BU^{\star}(\be_i\be_j^{\top}-\be_j\be_i^{\top})\BSigma_{\lambda}^{\star 1/2},$\\[2pt]$-\BV^{\star}(\be_i\be_j^{\top}-\be_j\be_i^{\top})\BSigma_{\lambda}^{\star 1/2}\Big)$\end{tabular} & $\sigma_i^{\star} + \sigma_j^{\star} $ & $k(k-1)/2$ \\
\hline
${\cal V}$, vertical ($i<j$) & \begin{tabular}{@{}c@{}}$\frac{1}{\sqrt{2(\sigma_{\lambda,i}^{\star}+\sigma_{\lambda,j}^{\star})}}\Big(\BU^{\star}\BSigma_{\lambda}^{\star 1/2}(\be_i\be_j^{\top}-\be_j\be_i^{\top}),$\\[2pt]$\BV^{\star}\BSigma_{\lambda}^{\star 1/2}(\be_i\be_j^{\top}-\be_j\be_i^{\top})\Big)$\end{tabular} & $0$ & $k(k-1)/2$ \\
\hline
${\cal N}$, normal ($i=j$) & $\frac{1}{\sqrt{2}}\Big(\BU^{\star}\be_i\be_i^{\top},  -\BV^{\star}\be_i\be_i^{\top}\Big)$ & $2\lambda$ & $k$ \\
\hline
${\cal N}$, normal ($i<j$) & \begin{tabular}{@{}c@{}}$\frac{1}{\sqrt{2(\sigma_{\lambda,i}^{\star}+\sigma_{\lambda,j}^{\star})}}\Big(\BU^{\star}\BSigma_{\lambda}^{\star 1/2}(\be_i\be_j^{\top}+\be_j\be_i^{\top}),$\\[2pt]$-\BV^{\star}\BSigma_{\lambda}^{\star 1/2}(\be_i\be_j^{\top}+\be_j\be_i^{\top})\Big)$\end{tabular} & $2\lambda$ & $k(k-1)/2$ \\
\hline
\end{tabular}
\end{center}
Using the Frobenius-induced norm for the ambient Hessian, we obtain
\begin{equation}\label{eq:lr-theta}
\begin{aligned}
\|\nabla^{2}f^{\BDelta}(\BX^{\star}_{\lambda})\| & \leq 2\delta_{2k}\|\BSigma_{\lambda}^{\star}\|+\|\BPhi_{\lambda}\| = \mu^{\star}_{\min} (\SNR^{-1}+2\kappa\delta_{2k}), \\
\lambda_{\min}\Big(\Hess f(\BX^{\star}_{\lambda})\Big) & \geq \mu^{\star}_{\min} - (2\delta_{2k}\|\BSigma_{\lambda}^{\star}\|+\|\BPhi_{\lambda}\|) = \mu^{\star}_{\min}(1-(\SNR^{-1}+2\kappa\delta_{2k})),
\end{aligned}
\end{equation}
where $\nabla^{2}f^{\BDelta}(\BX^{\star}_{\lambda})$ is defined in~\eqref{eq:lr_hess_decomp}, $\|\BPhi_{\lambda}\|=\mu^{\star}_{\min}\SNR^{-1}$ and $\|\BSigma_{\lambda}^{\star}\|=\kappa\mu^{\star}_{\min}$.

\end{lemma}

As shown in the proof, the first five families span ${\cal H}_{\BX^{\star}_{\lambda}}$, which is of dimension $(m+n)k-k^{2}$, the eight families are mutually orthogonal with total dimension $(m+n)k$, and each listed eigenvector has unit Frobenius norm. With $\bvarphi$ and $\bpsi$ ranging over orthonormal bases of the orthogonal complements of the column spaces of $\BU^{\star}$ and $\BV^{\star}$ respectively, they form an orthonormal eigenbasis of the ambient space. In particular, for $m>k$ and $k\geq2$, the extreme eigenvalues are
\[
\begin{aligned}
\lambda_{\min}\Big(\Hess f^{\star}(\BX^{\star}_{\lambda})\Big)
&=\min\{\sigma^{\star}_{\min}, 2(\sigma^{\star}_{\min}-\lambda)\}=\mu^{\star}_{\min},\\
\lambda_{\max}\Big(\nabla^{2}f^{\star}(\BX^{\star}_{\lambda})\Big)&= \max \lc 2(\sigma^{\star}_{\max} - \lambda), \sigma^{\star}_1+\sigma^{\star}_2 \rc \leq 2\sigma^{\star}_{\max} .
\end{aligned}
\]

By Lemma~\ref{lem:lr-hess-eigen}, if $\SNR^{-1}+2\kappa\delta_{2k}<1$, the empirical Hessian is positive definite on the horizontal space. We may compute the Newton step with either Hessian.

\begin{lemma}[Explicit form of the population Newton direction]\label{lem:lr-newton-step}
The population Newton direction at $\BX^{\star}_{\lambda}$ is
\begin{equation}\label{eq:lr-newton}
\BY^{\star}=-\Hess f^{\star}(\BX^{\star}_{\lambda})^{-1}\nabla f(\BX^{\star}_{\lambda})
\in{\cal H}_{\BX^{\star}_{\lambda}}.
\end{equation}
It admits the closed form
\begin{equation}\label{eq:lr-pop-newton}
\begin{aligned}
\BY^{\star} & = {\cal J}_{\lambda}(\BPhi_{\lambda})=\Big({\cal J}_{\lambda,U}(\BPhi_{\lambda}),{\cal J}_{\lambda,V}(\BPhi_{\lambda})\Big)\\
&  =  -
\begin{bmatrix}
(\I_m-\BU^{\star}\BU^{\star\top})\BPhi_{\lambda}\BV^{\star} \\
(\I_n-\BV^{\star}\BV^{\star\top})\BPhi_{\lambda}^{\top}\BU^{\star}
\end{bmatrix}\BSigma^{\star -1}  \BSigma_{\lambda}^{\star 1/2} \\
&\quad  - 
\begin{bmatrix}
 \BU^{\star}  \\
  \BV^{\star} 
  \end{bmatrix} (\BS_{\lambda}  \odot (\Sym(\BU^{\star\top}\BPhi_{\lambda}\BV^{\star})) ) \BSigma_{\lambda}^{\star 1/2}  - \begin{bmatrix}
 \BU^{\star} \\
  -\BV^{\star}
  \end{bmatrix} (\BS_0 \odot (\Skew(\BU^{\star\top}\BPhi_{\lambda}\BV^{\star}))) \BSigma_{\lambda}^{\star 1/2}
\end{aligned}
\end{equation}
with ${\cal J}_{\lambda}$ defined in~\eqref{eq:lr-cor-J}. Moreover,~\eqref{eq:lr-pop-newton} implies 
\begin{equation}\label{eq:J_oper}
\|{\cal J}_{\lambda}(\BPhi)\| \leq \frac{\sqrt{2}\|\BSigma^{\star 1/2}_{\lambda}\| \|\BPhi\|}{\mu_{\min}^{\star}}
\end{equation}
and thus setting $\BPhi = \BPhi_{\lambda}$, we obtain
\[
\|\BY^{\star}\|\leq \sqrt{2}\|\BSigma_{\lambda}^{\star 1/2}\|\SNR^{-1},
\qquad
\|\BY^{\star}\|_F\leq \sqrt{2k}\|\BSigma_{\lambda}^{\star 1/2}\|\SNR^{-1}.
\]
\end{lemma}

With Lemma~\ref{lem:lr-newton-step}, it remains to show the existence of $\widehat{\BY}\in {\cal H}_{\BX_{\lambda}^{\star}}$ and control its norm to fulfill~\eqref{eq:masterC1} in Theorem~\ref{thm:master}. This is an application of Lemma~\ref{lem:lr-retraction} along with the bound on $\|\widehat{\BZ} - \BZ_{\lambda}^{\star}\|_F$. 

\begin{lemma}[Inverse retraction and first-order bound]\label{lem:lr-first-order}
Suppose the assumptions of Theorem~\ref{thm:lr-main} hold. Let $\widehat{\BX}=(\widehat{\BU},\widehat{\BV})$ be a global minimizer of~\eqref{eq:lr-obj} with $\widehat{\BZ}=\widehat{\BU}\widehat{\BV}^{\top}$ and let $\widehat{\BY}$ be the horizontal projection of the aligned error,
\[
\widehat{\BY}:=\PP_{{\cal H}_{\BX_{\lambda}^{\star}}}\Big(\widehat{\BX}\widehat{\BQ}-\BX^{\star}_{\lambda}\Big),
\qquad
\widehat{\BQ}:=\PP\Big(\widehat{\BX}^{\top}\BX^{\star}_{\lambda}\Big).
\]
The matrix estimate and the full aligned factor error satisfy
\[
\|\widehat{\BZ}-\BZ_{\lambda}^{\star}\|_F
\leq \frac{2\sqrt{2k}\|\BPhi_{\lambda}\|}{1-\delta_{2k}},
\]
and
\[
\|\widehat{\BY}\|_F
\leq \|\widehat{\BX}\widehat{\BQ}-\BX_{\lambda}^{\star}\|_F \leq \frac{4\sqrt{k}\|\BPhi_{\lambda}\|}
{\sqrt{(\sqrt{2}-1)\sigma_{\lambda,\min}^{\star}} (1-\delta_{2k})}
\lesssim \sqrt{\mu_{\min}^{\star}k} \SNR^{-1},
\]
where the last inequality uses $\delta_{2k}\leq 1/2$ and
$\mu_{\min}^{\star}\leq 2\sigma_{\lambda,\min}^{\star}$. 

If $\SNR \gtrsim \sqrt{\kappa k}$ with a sufficiently large absolute constant, then $\|\BX_{\lambda}^{\star\top}\widehat{\BY}\|\leq \sigma_{\lambda,\min}^{\star}$ and
Lemma~\ref{lem:lr-retraction} identifies the normal component as $\BY_{\cal N}(\widehat{\BY})$ with
\begin{equation}\label{eq:lr-normal-bound}
\|\BY_{\cal N}(\widehat{\BY})\|_F\leq\frac{\|\BSigma_{\lambda}^{\star 1/2}\| \|\widehat{\BY}\|_F^{2}}{\sigma_{\lambda,\min}^{\star}}
\lesssim  \|\BSigma_{\lambda}^{\star 1/2}\| k \SNR^{-2} 
\end{equation}
where $\mu_{\min}^{\star}/\sigma_{\lambda,\min}^{\star}\leq 2$ for $\lambda \leq \sigma_{\min}^{\star}/2$.
\end{lemma}

Combining Lemmas~\ref{lem:lr-newton-step} and~\ref{lem:lr-first-order}, we take $\|\cdot\|_{\rm loc}=\|\cdot\|_F$ and use the ball
\[
{\cal B}_r := \{\BY\in {\cal H}_{\BX_{\lambda}^{\star}}: \|\BY\|_F \leq r\},\qquad r:=C \|\BSigma_{\lambda}^{\star 1/2}\| \sqrt{k}\SNR^{-1},
\]
for a sufficiently large absolute constant $C$. This verifies~\eqref{eq:masterC1} when $\SNR\gtrsim\kappa\sqrt{k}$.

Next we verify~\eqref{eq:masterC2}. We first bound the ambient Taylor remainder $h^{\rm E}=g^{\rm E}-\bar{g}^{\rm E}$, defined using~\eqref{eq:lr-barg-E}, and then estimate $h=g-\bar{g}$.
\begin{lemma}[Residual control]\label{lem:lr-g-expansion}
Suppose $\delta_{2k}\leq 1/2$. Let
\[
h^{\rm E}(\BY) = g^{\rm E}(\BY) - \bar{g}^{\rm E}(\BY)
\]
be the difference between $g^{\rm E}(\BY) = f(\BX^{\star}_{\lambda}+\BY)$ and its local second-order approximation $\bar{g}^{\rm E}(\BY)$ at $\BY=0$ in~\eqref{eq:lr-barg-E}. For any $\BY\in\RR^{m\times k}\oplus\RR^{n\times k}$, the residual is exact and equals
\begin{equation}\label{def:hlr}
h^{\rm E}(\BY) = \left\lag  \A\left( \BY_{\BU}\BSigma_{\lambda}^{\star 1/2}\BV^{\star\top} +\BU^{\star} \BSigma_{\lambda}^{\star 1/2}\BY_{\BV}^{\top} \right),  \A(\BY_{\BU}\BY_{\BV}^{\top})  \right\rag + \frac{1}{2} \|\A(\BY_{\BU}\BY_{\BV}^{\top})\|_F^2.
\end{equation}
Then for any $\BY,\BY'\in\RR^{m\times k}\oplus\RR^{n\times k}$, it holds that
\begin{equation}\label{eq:h-bound-lr}
\begin{aligned}
|h^{\rm E}(\BY) - h^{\rm E}(\BY')| & \leq (3\sqrt{2} \|\BSigma_{\lambda}^{\star 1/2}\|   + r) r^2 \|\BY - \BY'\|_F, 
\end{aligned}
\end{equation}
where $\|\BY\|_F\vee\|\BY'\|_F \leq r$.

Let ${\cal B}_r$ be the closed Frobenius ball of radius $r$ centered at the origin in ${\cal H}_{\BX_{\lambda}^{\star}}$.
We take $r=C\|\BSigma_{\lambda}^{\star 1/2}\|\sqrt{k}\SNR^{-1}$ as above, and suppose that $\kappa\sqrt{k}\SNR^{-1}$ is sufficiently small for ${\cal B}_r$ to lie in the domain~\eqref{eq:lr-retraction-small}. For $\BY,\BY'\in{\cal B}_r$, the remainder satisfies
\[
h(\BY) = h^{\rm E}(\BY + \BY_{\cal N}(\BY)) +  \lag \BY_{\cal N}(\BY), \nabla^2 f(\BX_{\lambda}^{\star})[\BY]\rag + \frac{1}{2}\lag \BY_{\cal N}(\BY), \nabla^2 f(\BX_{\lambda}^{\star})[\BY_{\cal N}(\BY)]\rag
\]
and
\[
|h(\BY) - h(\BY')| \lesssim L(r)\|\BY - \BY'\|_F + \eta(r)
\]
where
\[
L(r) \lesssim \|\BSigma_{\lambda}^{\star 1/2}\| r^2,~~~ \eta(r) \lesssim \kappa  (r + 2\|\BSigma_{\lambda}^{\star 1/2}\|\delta_{2k})r^3.
\]
\end{lemma}

We are now ready to prove the theorem.
\begin{proof}[\bf Proof of Theorem~\ref{thm:lr-main}]

We first consider the case $\kappa(\sqrt{k}\SNR^{-1}+\delta_{2k})\leq c$ for a sufficiently small absolute constant $c>0$. Since $\kappa\geq 1/2$, this gives $\sqrt{k}\SNR^{-1}+2\kappa\delta_{2k}\leq 2c$.

We choose $\|\cdot\|_{\mathrm{loc}}=\|\cdot\|_F$. For a sufficiently large absolute constant $C$, Lemmas~\ref{lem:lr-newton-step} and~\ref{lem:lr-first-order} imply that
\begin{equation}\label{eq:lr-M-bound}
\max\{\|\widehat{\BY}\|_F,\|\BY^{\star}\|_F\}
\leq r:=C\|\BSigma_{\lambda}^{\star 1/2}\|\sqrt{k} \SNR^{-1}.
\end{equation}
For every $\BY\in{\cal B}_r$, we have $\|\BX_{\lambda}^{\star\top}\BY\|\leq\sqrt{2}\|\BSigma_{\lambda}^{\star 1/2}\|r\leq\sqrt{2}Cc\mu_{\min}^{\star}\leq\sigma_{\lambda,\min}^{\star}$ by choosing $c$ sufficiently small after fixing $C$. Thus Lemma~\ref{lem:lr-retraction} applies throughout ${\cal B}_r$.

By Lemma~\ref{lem:lr-g-expansion} and the choice of $r$, we may take
\[
\begin{aligned}
L(r) & \lesssim \|\BSigma_{\lambda}^{\star 1/2}\|r^2 \lesssim \|\BSigma_{\lambda}^{\star 1/2}\|^3 k\SNR^{-2}, \\
\eta(r) & \lesssim \kappa r^3(r+\|\BSigma_{\lambda}^{\star 1/2}\|\delta_{2k}) \lesssim \kappa \|\BSigma_{\lambda}^{\star 1/2}\|^4 k^{3/2}\SNR^{-3} (\sqrt{k}\SNR^{-1}+ 2\delta_{2k}).
\end{aligned}
\]
By~\eqref{eq:lr-theta}, $\lambda_{\min}(\Hess f(\BX_{\lambda}^{\star}))\geq \mu_{\min}^{\star}/2$ holds for $2c<1/2$, and the Frobenius-induced Hessian bound gives
\begin{equation}\label{eq:lr-compare}
\|\Hess f^{\BDelta}(\BX_{\lambda}^{\star})[\BY^{\star}]\|_F \leq \mu_{\min}^{\star}(\SNR^{-1}+2\kappa\delta_{2k})
 \|\BY^{\star}\|_F.
\end{equation}
Applying~\eqref{eq:mastererror} in Theorem~\ref{thm:master} gives:
\[
\begin{aligned}
\|\widehat{\BY}-\BY^{\star}\|_F & \lesssim  \frac{2\Big(\mu_{\min}^{\star}(\SNR^{-1}+2\kappa\delta_{2k})r  +\|\BSigma_{\lambda}^{\star 1/2}\| r^2 \Big)} {\mu_{\min}^{\star}} + \sqrt{\frac{2\kappa r^3(r + \|\BSigma_{\lambda}^{\star 1/2}\| \delta_{2k})}{ \mu_{\min}^{\star} }} \\
& \lesssim  \|\BSigma_{\lambda}^{\star 1/2}\|\sqrt{k} \SNR^{-1} (\SNR^{-1}+2\kappa\delta_{2k}) + \kappa\|\BSigma_{\lambda}^{\star 1/2}\|\sqrt{k} \SNR^{-1}  (\sqrt{k}\SNR^{-1}+\delta_{2k})  \\
& \lesssim  \kappa\|\BSigma_{\lambda}^{\star 1/2}\|\sqrt{k} \SNR^{-1}  (\sqrt{k}\SNR^{-1}+\delta_{2k})
\end{aligned}
\]
where we used $\sqrt{ab}\leq(a+b)/2$ for $a=\sqrt{k}\SNR^{-1}$ and $b=\sqrt{k}\SNR^{-1}+\delta_{2k}$, and the Newton step $\BY^{\star}$ is defined in~\eqref{eq:lr-pop-newton}.

Then we have
\[
\begin{aligned}
\|\BR\|_F & = \|\widehat{\BX}\widehat{\BQ} - (\BX_{\lambda}^{\star} + \BY^{\star})\|_F \leq \|  \widehat{\BY}-  \BY^{\star}\|_F  + \|\BY_{\cal N}(\widehat{\BY})\|_F \\
& \lesssim \kappa\|\BSigma_{\lambda}^{\star 1/2}\|\sqrt{k} \SNR^{-1}  (\sqrt{k}\SNR^{-1}+\delta_{2k})
\end{aligned}
\]
where $\widehat{\BX}\widehat{\BQ} = R_{\BX^{\star}_{\lambda}}(\widehat{\BY}) = \BX_{\lambda}^{\star} +\widehat{\BY} + \BY_{\cal N}(\widehat{\BY})$ and 
\[
\|\BY_{\cal N}(\widehat{\BY})\|_F \lesssim \|\BSigma_{\lambda}^{\star 1/2}\| k\SNR^{-2}.
\]
This gives~\eqref{eq:lr-expansion} and~\eqref{eq:lr-residual}. The estimation of $\|\BR_{\BZ}\|$, i.e., the second order residual of $\widehat{\BZ}$ follows directly by multiplying the $U$- and $V$-part of $\widehat{\BX}$. 
\end{proof}

\appendix 

\section{Proof of Theorem~\ref{thm:eigen}: eigenvector perturbation}\label{s:eig-appendix}

\subsection{Proof of Lemma~\ref{lem:eig-gradhess}}
 
\begin{proof}[\bf Proof of Lemma~\ref{lem:eig-gradhess}]
We compute the Riemannian gradient and the Riemannian Hessian of the objective $f(\BX)=-\frac{1}{2}\langle\BA,\BX\BX^{\top}\rangle$ on the Grassmann manifold $\Gr(k,n)=\St(k,n)/\Od(k)$, working at a Stiefel representative $\BX\in[\BX]$ and verifying that the gradient and Hessian transform equivariantly under changes of representative via the identification $T_{[\BX]}\Gr(k,n)\cong{\cal H}_{\BX}$ in~\eqref{eq:grassiso}.

\paragraph{Riemannian gradient.}
The objective $f([\BX])=-\frac{1}{2}\langle\BA,\BX\BX^{\top}\rangle$ is well
defined on $\Gr(k,n)$ since $\BX\BX^{\top}$ is invariant under
$\BX\mapsto\BX\BQ$ for any $\BQ\in\Od(k)$.
The Euclidean gradient of $\BX\mapsto-\frac{1}{2}\langle\BA,\BX\BX^{\top}\rangle$
is $-\BA\BX$, and the Riemannian gradient is its orthogonal projection onto the
horizontal space ${\cal H}_{\BX}$:
\[
\rgrad f(\BX)
= \Proj_{\BX}(-\BA\BX)
= -(\I_n-\BX\BX^{\top})\BA\BX \in {\cal H}_{\BX},
\qquad\forall \BX\in[\BX].
\]
For any orthogonal matrix $\BQ\in\Od(k)$, it is straightforward to verify that
\[
\rgrad f(\BX\BQ) = -(\I_n - \BX\BX^{\top})\BA\BX\BQ = \rgrad f(\BX)\BQ,
\]
and thus $\rgrad f(\BX)$ is the horizontal representative of $\rgrad f([\BX])$ under the identification $T_{[\BX]}\Gr(k,n)\cong {\cal H}_{\BX}$.
 
We now evaluate the gradient at $\BU^{\star}_{k}$, the top-$k$ eigenvectors of $\BA^{\star}$ satisfying $\BA^{\star}\BU^{\star}_{k}=\BU^{\star}_{k}\BLambda^{\star}_{k}$,
and decompose $\BA=\BA^{\star}+\BDelta$.
Since $(\BI-\BU^{\star}_{k}\BU^{\star\top}_{k})\BA^{\star}\BU^{\star}_{k} =(\BI-\BU^{\star}_{k}\BU^{\star\top}_{k})\BU^{\star}_{k}\BLambda^{\star}_{k}=0 $, it holds that
\[
\rgrad f(\BU^{\star}_{k})
= -(\I_n - \BU^{\star}_{k}\BU^{\star\top}_{k}) (\BA^{\star} + \BDelta)\BU^{\star}_{k} = -(\I_n - \BU^{\star}_{k}\BU^{\star\top}_{k})
\BDelta \BU^{\star}_{k}  \in {\cal H}_{\BU^{\star}_{k}}.
\]
 
\medskip
\noindent\textbf{Riemannian Hessian.}
The Riemannian Hessian $\Hess f([\BX])$ is a self-adjoint linear operator on
$T_{[\BX]}\Gr(k,n)$.
For any Stiefel representative $\BX\in [\BX]$ and horizontal representative $\BY\in T_{[\BX]}\Gr(k,n)$, differentiating the gradient along $\BY$ and projecting onto the horizontal space yields
\[
\Hess f(\BX)[\BY] = \Proj_{\BX} \left( -\BA\BY + \BY\BX^{\top}\BA\BX \right).
\]
For any $\BQ\in\Od(k)$, it holds that
\[
\Hess f(\BX\BQ)[\BY\BQ] = \Hess f(\BX)[\BY]\BQ,
\]
so $\Hess f(\BX)[\BY]$ is a horizontal representative of $\Hess f([\BX])$ acting
on the horizontal representative $\BY$ under~\eqref{eq:grassiso}.
 
\medskip
\noindent\textbf{Signal--noise decomposition at $\BU^{\star}_{k}$.}
For $\BY \in T_{[\BU^{\star}_k]}\Gr(k,n)$, substituting $\BA=\BA^{\star}+\BDelta$
into the Hessian operator gives the decomposition
\begin{equation}\label{eq:Hessian-operator}
\begin{aligned}
\Hess f(\BU^{\star}_{k})[\BY]
&= \Proj_{\BU^{\star}_{k}}
\left( -(\BA^{\star} + \BDelta)\BY + \BY \BU^{\star\top}_{k}(\BA^{\star} + \BDelta)\BU^{\star}_{k} \right) \\
&= \underbrace{\Proj_{\BU^{\star}_{k}}\left(-\BA^{\star}\BY + \BY\BU_k^{\star\top}\BA^{\star}\BU_k^{\star} \right)}_{\Hess f^{\star}(\BU_k^{\star})[\BY]}
+ \underbrace{\Proj_{\BU^{\star}_{k}} \left( -\BDelta\BY + \BY\BU^{\star\top}_{k}\BDelta\BU^{\star}_{k} \right)}_{\Hess f^{\BDelta}(\BU_k^{\star})[\BY]}.
\end{aligned}
\end{equation}
Using $\BU_k^{\star\top}\BA^{\star}\BU_k^{\star}=\BLambda^{\star}_{k}$ and
$\Proj_{\BU^{\star}_{k}}(\cdot)=(\I_n-\BU^{\star}_{k}\BU^{\star\top}_{k})(\cdot)$,
the signal part simplifies to
\begin{align*}
\Hess f^{\star}(\BU^{\star}_{k})[\BY]
&=
\Proj_{\BU^{\star}_{k}} \left( -\BA^{\star}\BY + \BY\BLambda^{\star}_{k}\right) \\
&= -(\I_n - \BU^{\star}_{k}\BU^{\star\top}_{k})\BA^{\star}(\I_n - \BU^{\star}_{k}\BU^{\star\top}_{k})\BY
+ (\I_n - \BU^{\star}_{k}\BU^{\star\top}_{k})\BY\BLambda^{\star}_{k},
\end{align*}
where we used $(\I_n-\BU^{\star}_{k}\BU^{\star\top}_{k})\BA^{\star}\BU^{\star}_{k}=0 $
to insert the projector. Hence
\begin{align*}
\Hess f^{\star}(\BU^{\star}_{k})[\BY]
&= (\I_n - \BU^{\star}_{k}\BU^{\star\top}_{k})
\Big(-\BA^{\star}\BY + \BY\BLambda^{\star}_{k}\Big), \\
\Hess f^{\BDelta}(\BU^{\star}_{k})[\BY]
&= (\I_n - \BU^{\star}_{k}\BU^{\star\top}_{k})
\Big(-\BDelta\BY + \BY\BU^{\star\top}_{k}\BDelta\BU^{\star}_{k}\Big),
\end{align*}
which establishes the signal--noise decomposition
$\Hess f(\BU^{\star}_{k}) = \Hess f^{\star}(\BU^{\star}_{k})  + \Hess f^{\BDelta}(\BU^{\star}_{k})$
stated in Lemma~\ref{lem:eig-gradhess}.
\end{proof}

\subsection{Proof of Lemma~\ref{lem:Hessian-eigenvalue}}\label{ss:Hessian-eigenvalue}
\begin{proof}[\bf Proof of Lemma~\ref{lem:Hessian-eigenvalue}]
We choose the representative $\BU_k^{\star}$ such that $\BU_k^{\star\top}\BA^{\star}\BU_k^{\star}=\BLambda_k^{\star}$. By Lemma~\ref{lem:eig-gradhess}, the Hessian admits the following decomposition:
\begin{align*}
\Hess f^{\star}(\BU^{\star}_{k})[\BY] & = (\I_n - \BU^{\star}_{k}\BU^{\star\top}_{k})
\left(-\BA^{\star}\BY + \BY\BLambda^{\star}_k\right), \\
\Hess f^{\BDelta}(\BU^{\star}_{k})[\BY] & = (\I_n - \BU^{\star}_{k}\BU^{\star\top}_{k})
\left(-\BDelta\BY + \BY\BU^{\star\top}_{k}\BDelta\BU^{\star}_{k}\right).
\end{align*}

Consider $\BU^{\star}_{k,\perp}\BE_{ij} = \bu^{\star}_{k+i}\be_{j}^{\top}$ for $1 \leq i \leq n-k$ and $1 \leq j \leq k$ in~\eqref{eq:hessian-eigen}. These matrices lie in ${\cal H}_{\BU_k^{\star}}$ because
\[
(\I_n - \BU_k^{\star}\BU_k^{\star\top})(\BU^{\star}_{k,\perp}\BE_{ij}) = \BU^{\star}_{k,\perp}\BE_{ij}.
\]
Therefore, for $\BU_k^{\star}\in [\BU_k^{\star}]$ such that $\BU_k^{\star\top}\BA^{\star}\BU_k^{\star} = \BLambda_k^{\star}$, we can see that $\BU^{\star}_{k,\perp}\BE_{ij}$ is an eigenvector of $\Hess f^{\star}(\BU_k^{\star})$ because 
\begin{align*}
\Hess f^{\star}(\BU^{\star}_{k})[\BU^{\star}_{k,\perp}\BE_{ij}]
& =
 (\I_n - \BU^{\star}_{k}\BU^{\star\top}_{k})
\left(-\BA^{\star}\BU^{\star}_{k,\perp}\BE_{ij} + \BU^{\star}_{k,\perp}\BE_{ij}\BLambda^{\star}_{k}\right) \\
&= (\lambda_j^{\star}-\lambda_{k+i}^{\star}) \BU^{\star}_{k,\perp}\BE_{ij}, 
\end{align*}
where the eigendecomposition of $\BA^{\star}$ implies
\[
\BU^{\star}_{k,\perp}\BE_{ij}\BLambda^{\star}_{k} = \lambda^{\star}_{j}\BU^{\star}_{k,\perp}\BE_{ij},
\qquad
\BA^{\star}\BU^{\star}_{k,\perp}\BE_{ij} = \lambda^{\star}_{k+i}\BU^{\star}_{k,\perp}\BE_{ij}.
\]
Thus $\Hess f^{\star}(\BU_k^{\star})$ has eigenpairs
$\left( \lambda^{\star}_{j}-\lambda^{\star}_{k+i}, \BU^{\star}_{k,\perp}\BE_{ij}\right)$ for $1\leq i\leq n-k$ and $1\leq j\leq k$. The Hessian equivariance gives, for any $\BQ\in\Od(k)$,
\begin{align*}
\Hess f^{\star}(\BU_k^{\star}\BQ)[\BU_{k,\perp}^{\star}\BE_{ij}\BQ] 
& = \Hess f^{\star}(\BU_k^{\star})[\BU_{k,\perp}^{\star}\BE_{ij}]\BQ=(\lambda_j^{\star}-\lambda_{k+i}^{\star})\BU_{k,\perp}^{\star}\BE_{ij}\BQ.
\end{align*}
Since the matrices $\bu_{k+i}^{\star}\be_j^{\top}$ form an orthonormal basis of $\mathcal{H}_{\BU_k^{\star}}$, this gives the full spectrum. Therefore, the eigenvalues are independent of the chosen frame.

Next, we control the perturbation term. By construction, for any $\BU_k^{\star}$, it holds that
\[
\|\Hess f^{\BDelta}(\BU^{\star}_{k})\| \leq 2\left\|\BDelta\right\|.
\]
Applying Weyl's inequality to $\Hess f([\BU_k^{\star}])$ yields
\[
\lambda_{\min}(\Hess f([\BU_k^{\star}])) \geq
\lambda_{\min}(\Hess f^{\star}([\BU_k^{\star}])) - 2\left\|\BDelta\right\|
= \lambda^{\star}_{k}-\lambda^{\star}_{k+1}-2\left\|\BDelta\right\|.
\]
This establishes the invertibility of $\Hess f([\BU_k^{\star}])$ on the tangent space provided that $2\left\|\BDelta\right\| < \lambda^{\star}_k - \lambda^{\star}_{k+1}$, i.e., $\SNR > 2.$
\end{proof}

\subsection{Proof of Lemma~\ref{lem:newton-eig}}
\begin{proof}[\bf Proof of Lemma~\ref{lem:newton-eig}]
The population Newton step $\BY^{\star}$ is the horizontal solution of
\[
(\I_n - \BU^{\star}_{k}\BU^{\star\top}_{k})
\Big(-\BA^{\star}\BY + \BY\BLambda^{\star}_{k}\Big) = (\I_n - \BU_k^{\star}\BU_k^{\star\top})\BDelta\BU_k^{\star}.
\]
since $\I_n - \BU^{\star}_{k}\BU^{\star\top}_{k} = \BU_{k,\perp}^{\star}\BU_{k,\perp}^{\star\top}$, left-multiplying both sides by $\BU_{k,\perp}^{\star\top}$ gives
\[
(\BU_{k,\perp}^{\star\top}\BY^{\star})\BLambda_k^{\star}
-\BLambda_{k,\perp}^{\star}(\BU_{k,\perp}^{\star\top}\BY^{\star})
=\BU_{k,\perp}^{\star\top}\BDelta\BU_k^{\star}.
\]
Solving entrywise gives~\eqref{eq:Newton-explicit-eig}. The same solution
admits the integral representation
\[
\BU_{k,\perp}^{\star\top}\BY^{\star}
=\int_0^\infty e^{t\BLambda_{k,\perp}^{\star}}
\BU_{k,\perp}^{\star\top}\BDelta\BU_k^{\star}
e^{-t\BLambda_k^{\star}} \mathrm dt, 
\]
which can be verified by integration by parts.
Taking matrix operator norms in the integral gives
$\|\BY^{\star}\|\leq \|\BDelta\|/(\lambda_k^{\star}-\lambda_{k+1}^{\star})$.
\end{proof}

\subsection{Proof of Lemma~\ref{lem:Yhat-svd-eig}}
\begin{proof}[\bf Proof of Lemma~\ref{lem:Yhat-svd-eig}]
By Procrustes alignment, $\widehat{\BU}_k^{\top}\BU^{\star}_k$ is symmetric positive semidefinite. Using $\widehat{\BU}_k^{\top}\widehat{\BU}_k = \BU^{\star\top}_k\BU^{\star}_k = \I_k$
together with the symmetry of $\widehat{\BU}_k^{\top}\BU^{\star}_k$,
\[
(\widehat{\BU}_k-\BU^{\star}_k)^{\top}(\widehat{\BU}_k-\BU^{\star}_k)
= 2\I_k - \widehat{\BU}_k^{\top}\BU^{\star}_k - \BU^{\star\top}_k\widehat{\BU}_k = 2\I_k - 2\widehat{\BU}_k^{\top}\BU^{\star}_k,
\]
giving the stated expression for $\widehat{\BU}_k^{\top}\BU^{\star}_k$ and
\[
\| \widehat{\BU}_k^{\top}\BU^{\star}_k - \I_k \| = \frac{1}{2} \|\widehat{\BU}_k-\BU^{\star}_k\|^{2}.
\]

The Davis--Kahan bound gives
\[
\|\widehat{\BU}_k - \BU^{\star}_k\|
\leq \frac{\sqrt{2} \|\BDelta\|}{\lambda^{\star}_{k} - \lambda^{\star}_{k+1} - \|\BDelta\|} = \sqrt{2}(\SNR-1)^{-1}
\]
provided $\SNR > 1$. The condition
\[
\frac{\sqrt{2} \SNR^{-1}}{1-\SNR^{-1}} \leq \frac{1}{12}
\quad\Longleftrightarrow\quad
\SNR \geq 1 + 12\sqrt{2}
\]
yields $\|\widehat{\BU}_k - \BU^{\star}_k\| \leq 1/12$ and hence
\[
\| \widehat{\BU}_k^{\top}\BU^{\star}_k-\I_k\| \leq (\SNR-1)^{-2},~~~\| (\widehat{\BU}_k^{\top}\BU^{\star}_k)^{-1}-\I_k\| \leq \frac{(\SNR-1)^{-2}}{1-(\SNR-1)^{-2}}
\] 
and $\widehat{\BU}_k^{\top}\BU^{\star}_k$ is invertible.

With $\widehat{\BU}_k^{\top}\BU^{\star}_k$ invertible, $\widehat{\BY}= \widehat{\BU}_k(\widehat{\BU}_k^{\top}\BU^{\star}_{k})^{-1}-\BU^{\star}_{k}$
in~\eqref{eq:Yhat-closed-form-eig} is well defined. Since $\widehat{\BU}_k^{\top}\BU^{\star}_k$ is symmetric positive definite, we have
\[
\BU^{\star\top}_k\widehat{\BY}
= \BU^{\star\top}_k\widehat{\BU}_k(\widehat{\BU}_k^{\top}\BU^{\star}_k)^{-1} - \I_k= 0,~~~
R_{\BU^{\star}_{k}}(\widehat{\BY}) = \PP( \widehat{\BU}_k(\widehat{\BU}_k^{\top}\BU^{\star}_{k})^{-1} ) = \widehat{\BU}_k.
\]
This completes the argument for~\eqref{eq:Yhat-closed-form-eig}.
For $\|\widehat{\BY}\|$, we have
\[
\begin{aligned}
\|\widehat{\BY}\|
& \leq \|\widehat{\BU}_k - \BU^{\star}_{k}\|\cdot\|(\widehat{\BU}_k^{\top}\BU^{\star}_{k})^{-1}\| + \|(\widehat{\BU}_k^{\top}\BU^{\star}_{k})^{-1} - \I_k\| \\
& \leq \frac{\sqrt{2}(\SNR-1)^{-1}}{1-(\SNR-1)^{-2}} + \frac{(\SNR-1)^{-2}}{1-(\SNR-1)^{-2}} \leq 2(\SNR-1)^{-1}.
\end{aligned}
\]
\end{proof}

\subsection{Proof of Lemma~\ref{lem:g-expansion-eig}}

\begin{proof}[\bf Proof of Lemma~\ref{lem:g-expansion-eig}]

Note that 
\[
R_{\BU_k^{\star}}(\BY) = (\BU_k^{\star}+\BY)(\I_k + \BY^{\top}\BY)^{-1/2}
\]
since $\BY\in {\cal H}_{\BU_k^{\star}}$. Then 
\[
\begin{aligned}
R_{\BU_k^{\star}}(\BY)R_{\BU_k^{\star}}(\BY)^{\top} 
& = (\BU_k^{\star}+\BY)(\I_k + \BY^{\top}\BY)^{-1}(\BU_k^{\star}+\BY)^{\top} \\
&=(\BU_k^{\star}+\BY)(\I_k-\BY^{\top}\BY)(\BU_k^{\star}+\BY)^{\top} +R_{\BU_k^{\star}}(\BY)(\BY^{\top}\BY)^2
       R_{\BU_k^{\star}}(\BY)^{\top}.
\end{aligned}
\]
Since $R_{\BU_k^{\star}}(\BY)$ has orthonormal columns, the second term is positive semidefinite with trace
$\|\BY^{\top}\BY\|^2_F$. Note that $g(\BY) = -\frac{1}{2}\lag \BA, R_{\BU_k^{\star}}(\BY)R_{\BU_k^{\star}}(\BY)^{\top} \rag$, and thus the second-order approximation $\bar{g}(\BY)$ consists of all the terms up to degree two. As a result, $h(\BY)$ equals
\[
\begin{aligned}
h(\BY) & = \frac{1}{2}\lag \BA, \BY \BY^{\top}\BY \BU_k^{\star\top} + \BU_k^{\star} \BY^{\top}\BY\BY^{\top}\rag + \underbrace{ \frac{1}{2}\lag \BA, (\BY\BY^{\top})^2 - R_{\BU_k^{\star}}(\BY)(\BY^{\top}\BY)^2 R_{\BU_k^{\star}}(\BY)^{\top} \rag }_{E_{\BY}} \\
& = \lag \BU_k^{\star\top}\BDelta\BY, \BY^{\top}\BY\rag + E_{\BY}, 
\end{aligned}
\]
where we used $\BY^{\top}\BA\BU_k^{\star} = \BY^{\top}\BDelta\BU_k^{\star}$. Both matrices in the difference defining $E_{\BY}$ are positive semidefinite with trace $\|\BY^{\top}\BY\|_F^2$. Therefore, it holds
\[
|E_{\BY}| \leq \|\BA\|\|\BY^{\top}\BY\|_F^2 \leq \|\BA\|\|\BY\|^2\|\BY\|_F^2,
\]
which proves~\eqref{def:heig}.

\medskip
\noindent\textbf{Lipschitz-type bound on $h$.}
Let $\BY,\BY'\in{\cal H}_{\BU^{\star}_{k}}$ with
$\|\BY\|,\|\BY'\|\leq 1/4$ and we write
\[
T_{3}(\BY):=\lag \BU_k^{\star\top}\BDelta\BY,\BY^{\top}\BY\rag,
\]
so that $h(\BY)=T_{3}(\BY)+E_{\BY}$. By splitting the difference, we have
\begin{align*}
T_{3}(\BY)-T_{3}(\BY')
&= \underbrace{\lag \BU_k^{\star\top}\BDelta\BY,\BY^{\top}\BY-\BY'^{\top}\BY'\rag}_{\rm I}
+ \underbrace{\lag \BU_k^{\star\top}\BDelta(\BY-\BY'),\BY'^{\top}\BY'\rag}_{\rm II}.
\end{align*}
For~${\rm I}$, the Cauchy--Schwarz inequality gives
\[
|{\rm I}| \leq \|\BU_k^{\star\top}\BDelta\BY\|_F \|\BY^{\top}\BY-\BY'^{\top}\BY'\|_F \leq \|\BDelta\| \|\BY\|_F(\|\BY\|+\|\BY'\|)\|\BY-\BY'\|_F, 
\]
where $\|\BU_k^{\star\top}\BDelta\BY\|_F\leq\|\BDelta\| \|\BY\|_F$ and 
\[
\|\BY^{\top}\BY-\BY'^{\top}\BY'\|_F
\leq \|(\BY-\BY')^{\top}\BY\|_F+\|\BY'^{\top}(\BY-\BY')\|_F
\leq (\|\BY\|+\|\BY'\|)\|\BY-\BY'\|_F.
\]

For~${\rm II}$, we have
\[
|{\rm II}|
\leq \|\BU_k^{\star\top}\BDelta(\BY-\BY')\|_F \|\BY'^{\top}\BY'\|_F
\leq \|\BDelta\| \|\BY'\| \|\BY'\|_F \|\BY-\BY'\|_F.
\]
Therefore, we have
\[
|T_{3}(\BY)-T_{3}(\BY')|
\leq \|\BDelta\|(\|\BY\|+\|\BY'\|)(\|\BY\|_F+\|\BY'\|_F)\|\BY-\BY'\|_F.
\]
For the remainder, by the bound on $|E_{\BY}|$ established above, we have
\begin{align*}
|E_{\BY}-E_{\BY'}|
&\leq |E_{\BY}|+|E_{\BY'}| \\
&\leq \|\BA\|\Big(\|\BY\|^{2}\|\BY\|_F^{2}+\|\BY'\|^{2}\|\BY'\|_F^{2}\Big) \\
&\leq 2\|\BA\|\max\left\{\|\BY\|^{2}\|\BY\|_F^{2}, \|\BY'\|^{2}\|\BY'\|_F^{2}\right\}.
\end{align*}
Combining these estimates gives~\eqref{eq:h-bound-eig}.
\end{proof}

\section{Proof of Theorem~\ref{thm:svd}: singular vector perturbation}\label{s:svd-appendix}

\subsection{Proof of Lemma~\ref{lem:svd-gradhess}}

\begin{proof}[\bf Proof of Lemma~\ref{lem:svd-gradhess}]
We compute the Riemannian gradient and the Riemannian Hessian of the objective
$f(\BU,\BV)=-\langle\BA,\BU\BV^{\top}\rangle$ on $\mathcal{M}$.
For any $(\BU,\BV)\in \St(k,m)\times\St(k,n)$, the Riemannian gradient is
\[
\begin{aligned}
\rgrad_{\BU}f(\BU,\BV) & = -\BA\BV+\BU\Sym(\BU^{\top}\BA\BV)\in T_{\BU}\St(k,m), \\
\rgrad_{\BV}f(\BU,\BV) & = -\BA^{\top}\BU+\BV\Sym(\BU^{\top}\BA\BV)\in T_{\BV}\St(k,n), 
\end{aligned}
\]
where $\BU^{\top}\rgrad_{\BU}f(\BU,\BV) + \BV^{\top}\rgrad_{\BV}f(\BU,\BV) =0$, i.e., $(\rgrad_{\BU}f(\BU,\BV), \rgrad_{\BV}f(\BU,\BV))\in {\cal H}_{\BX}.$

Let $(\BU_{k}^{\star},\BV_{k}^{\star})$ be the top-$k$ left and right singular vectors such that $\BSigma_{k}^{\star} = \BU_{k}^{\star\top}\BA^{\star}\BV_{k}^{\star}$.
We evaluate the Riemannian gradient at $\BX^{\star}:= (\BU^{\star}_{k},\BV^{\star}_{k})$
and decompose $\BA=\BA^{\star}+\BDelta$. 
Then
\[
\begin{aligned}
\rgrad_{\BU}f(\BX^{\star}) & =
-\BDelta \BV_{k}^{\star} + \BU_{k}^{\star}\Sym(\BU_{k}^{\star\top}\BDelta\BV_{k}^{\star}) \\
& = -(\I_{m}-\BU^{\star}_{k}\BU^{\star\top}_{k})
\BDelta\BV^{\star}_{k}
-\BU^{\star}_{k}\Skew(\BU^{\star\top}_{k}\BDelta\BV^{\star}_{k}) = \Proj_{T_{\BU_k^{\star}}\St(k,m)}(-\BDelta \BV_{k}^{\star}), \\
\rgrad_{\BV}f(\BX^{\star})
& =
-\BDelta^{\top}\BU_{k}^{\star}+\BV_{k}^{\star}\Sym(\BU^{\star\top}_{k}\BDelta\BV^{\star}_{k}) \\
& = -(\I_{n}-\BV^{\star}_{k}\BV^{\star\top}_{k})
\BDelta^{\top}\BU^{\star}_{k}
+\BV^{\star}_{k}\Skew(\BU^{\star\top}_{k}\BDelta\BV^{\star}_{k}) = \Proj_{T_{\BV_k^{\star}}\St(k,n)}( -\BDelta^{\top} \BU_{k}^{\star}),
\end{aligned}
\]
where $\BU_{k}^{\star\top}\BA^{\star}\BV_{k}^{\star} = \BSigma_{k}^{\star}.$

We compute the Hessian on ${\cal H}_{\BX}$ by differentiating the ambient extension of the gradient given by the same formula:
\begin{align*}
& \lim_{t\rightarrow 0}\frac{1}{t} (\rgrad_{\BU}f(\BX+t\BY) - \rgrad_{\BU}f(\BX)) \\
& ~~=  -\BA \BY_{\BV} +\lim_{t\rightarrow 0}\frac{1}{t} ((\BU+t\BY_{\BU}) \Sym( (\BU+t\BY_{\BU})^{\top}\BA(\BV+t\BY_{\BV})) - \BU\Sym( \BU^{\top}\BA\BV )) \\
& ~~= -\BA\BY_{\BV} + \BU \Sym ( \BY_{\BU}^{\top}\BA\BV + \BU^{\top}\BA\BY_{\BV} ) + \BY_{\BU}\Sym(\BU^{\top}\BA\BV), \\
& \lim_{t\rightarrow 0}\frac{1}{t} (\rgrad_{\BV}f(\BX+t\BY) - \rgrad_{\BV}f(\BX)) \\
& ~~= -\BA^{\top}\BY_{\BU} + \BV \Sym ( \BY_{\BU}^{\top}\BA\BV + \BU^{\top}\BA\BY_{\BV} ) + \BY_{\BV}\Sym(\BU^{\top}\BA\BV) 
\end{align*}
where $\BY\in {\cal H}_{\BX}.$
Therefore, the Hessian is
\begin{align*}
\Hess f(\BX)[\BY] & = \Proj_{{\cal H}_{\BX}}\Big(
 -\BA\BY_{\BV} + \BU \Sym ( \BY_{\BU}^{\top}\BA\BV + \BU^{\top}\BA\BY_{\BV} ) + \BY_{\BU}\Sym(\BU^{\top}\BA\BV), 
 \\
 &\qquad -\BA^{\top}\BY_{\BU} + \BV \Sym ( \BY_{\BU}^{\top}\BA\BV + \BU^{\top}\BA\BY_{\BV} ) + \BY_{\BV}\Sym(\BU^{\top}\BA\BV) \Big)
\end{align*}
where $\Proj_{{\cal H}_{\BX}}(\cdot)$ is defined in~\eqref{def:projhx}.


At $\BX = \BX^{\star}$, the Hessian can be decomposed into two parts:
\begin{align*}
\Hess f^{\star}(\BX^{\star})[\BY] & = \Proj_{{\cal H}_{\BX^{\star}}} \Big(
 -\BA^{\star}\BY_{\BV}  + \BU^{\star}_{k} \Sym ( \BY_{\BU}^{\top}\BU_{k}^{\star}\BSigma_{k}^{\star} + \BSigma_{k}^{\star}\BV^{\star\top}_{k}\BY_{\BV} ) + \BY_{\BU}\BSigma_{k}^{\star} , \\
 &\qquad -\BA^{\star\top}\BY_{\BU} + \BV_{k}^{\star}\Sym(\BY_{\BU}^{\top}\BU_{k}^{\star}\BSigma_{k}^{\star} + \BSigma_{k}^{\star}\BV_{k}^{\star\top}\BY_{\BV})
 + \BY_{\BV}\BSigma_{k}^{\star} \Big) \\
 & = \Proj_{{\cal H}_{\BX^{\star}}} \Big(
 -\BA^{\star}\BY_{\BV}  + \BY_{\BU}\BSigma_{k}^{\star} , -\BA^{\star\top}\BY_{\BU}  + \BY_{\BV}\BSigma_{k}^{\star} \Big) \\
  & = \Big( -\BA^{\star}\BY_{\BV}  + \BY_{\BU}\BSigma_{k}^{\star} , -\BA^{\star\top}\BY_{\BU}  + \BY_{\BV}\BSigma_{k}^{\star} \Big) \\
  & = \BY \BSigma_k^{\star} - 
  \begin{bmatrix}
  0 & \BA^{\star} \\
  \BA^{\star\top} & 0 
  \end{bmatrix} \BY
\end{align*}
where
\begin{align*}
&  \BU_{k}^{\star\top}(-\BA^{\star}\BY_{\BV}  + \BY_{\BU}\BSigma_{k}^{\star}) = -\BSigma_{k}^{\star}\BV_{k}^{\star\top}\BY_{\BV}  + \BU_{k}^{\star\top}\BY_{\BU}\BSigma_{k}^{\star}, \\
 &  \BV_{k}^{\star\top}(-\BA^{\star\top}\BY_{\BU}  + \BY_{\BV}\BSigma_{k}^{\star})  = -\BSigma_{k}^{\star}\BU_{k}^{\star\top}\BY_{\BU} 
 + \BV_{k}^{\star\top}\BY_{\BV}\BSigma_{k}^{\star},
\end{align*}
and hence
\begin{align*}
& \Sym(\BU_{k}^{\star\top}(-\BA^{\star}\BY_{\BV}  + \BY_{\BU}\BSigma_{k}^{\star})) = 0,~~ \Sym(\BV_{k}^{\star\top}(-\BA^{\star\top}\BY_{\BU}  + \BY_{\BV}\BSigma_{k}^{\star}) ) = 0, \\
& \Skew( \BU_{k}^{\star\top}(-\BA^{\star}\BY_{\BV}  + \BY_{\BU}\BSigma_{k}^{\star})+ \BV_{k}^{\star\top}(-\BA^{\star\top}\BY_{\BU}  + \BY_{\BV}\BSigma_{k}^{\star}) ) = 0.
\end{align*}
Here we used $\BU_k^{\star\top}\BY_{\BU}+\BV_k^{\star\top}\BY_{\BV}=0$ and the skew-symmetry of both terms.

In addition, we have
\begin{align*}
& \Hess f^{\BDelta}(\BX^{\star})[\BY] \\
& = \Proj_{{\cal H}_{\BX^{\star}}}\Big(-\BDelta\BY_{\BV} + \BU_{k}^{\star} \Sym ( \BY_{\BU}^{\top}\BDelta\BV_{k}^{\star}  + \BU_{k}^{\star\top}\BDelta\BY_{\BV} ) + \BY_{\BU}\Sym(\BU_{k}^{\star\top}\BDelta\BV_{k}^{\star} ), 
 \\
 &\qquad -\BDelta^{\top}\BY_{\BU} + \BV_{k}^{\star}  \Sym ( \BY_{\BU}^{\top}\BDelta\BV_{k}^{\star} + \BU_{k}^{\star\top}\BDelta\BY_{\BV} ) + \BY_{\BV}\Sym(\BU_{k}^{\star\top}\BDelta\BV_{k}^{\star}) 
 \Big) \\
 & = \Proj_{{\cal H}_{\BX^{\star}}}\Big(-\BDelta\BY_{\BV}+\BY_{\BU}\Sym(\BU_k^{\star\top}\BDelta\BV_k^{\star}), -\BDelta^{\top}\BY_{\BU}+\BY_{\BV}\Sym(\BU_k^{\star\top}\BDelta\BV_k^{\star})\Big)
\end{align*}
because 
\[
\Proj_{{\cal H}_{\BX^{\star}}}\Big( \BU_{k}^{\star} \Sym ( \BY_{\BU}^{\top}\BDelta\BV_{k}^{\star}  + \BU_{k}^{\star\top}\BDelta\BY_{\BV} ),   \BV_{k}^{\star}  \Sym ( \BY_{\BU}^{\top}\BDelta\BV_{k}^{\star} + \BU_{k}^{\star\top}\BDelta\BY_{\BV} )\Big) = 0.
\]
\end{proof}

\subsection{Proof of Lemma~\ref{lem:Hessian-eigenvalue-product}}
\begin{proof}[\bf Proof of Lemma~\ref{lem:Hessian-eigenvalue-product}]
We will focus on
\begin{align*}
\Hess f^{\star}(\BX^{\star})[\BY] & = \Big(
 -\BA^{\star}\BY_{\BV}  + \BY_{\BU}\BSigma_{k}^{\star} , -\BA^{\star\top}\BY_{\BU}  + \BY_{\BV}\BSigma_{k}^{\star} \Big).
\end{align*}
There are four types of eigenpairs of $\Hess f^{\star}(\BX^{\star})$.

\noindent{\bf Case 1:}
For 
\[
\BY = \frac{1}{\sqrt{2}}(\bu_i^{\star}\be_j^{\top}, -\bv_i^{\star}\be_j^{\top}) 
\]
where $k+1\leq i\leq n$ and $1\leq j\leq k$, we note that
\[
\BU_{k}^{\star\top}\bu_i^{\star}\be_j^{\top} = 0,~~\BV_k^{\star\top}\bv_i^{\star}\be_j^{\top} = 0
\]
and thus $\BY \in {\cal H}_{\BX^{\star}}.$
Also
\[
\BA^{\star}\bv_i^{\star}\be_j^{\top} = \sigma_i^{\star}\bu_i^{\star}\be_j^{\top},~~~\BSigma_{k}^{\star}\be_j = \sigma_j^{\star}\be_j 
\]
and thus it holds that
\begin{align*}
\Hess f^{\star}(\BX^{\star})[\BY] & = \frac{1}{\sqrt{2}}\Big(
 \BA^{\star}\bv_i^{\star}\be_j^{\top}   + \bu_i^{\star}\be_j^{\top}\BSigma_{k}^{\star} ,  -\BA^{\star\top}\bu_i^{\star}\be_j^{\top}  - \bv_i^{\star}\be_j^{\top} \BSigma_{k}^{\star}  \Big) \\
 & = \frac{1}{\sqrt{2}}
 \Big( \sigma_i^{\star}\bu_i^{\star}\be_j^{\top}   + \sigma_j^{\star}\bu_i^{\star}\be_j^{\top} ,  -\sigma_i^{\star}\bv_i^{\star}\be_j^{\top}  - \sigma_j^{\star}\bv_i^{\star}\be_j^{\top}  \Big) \\
 & = \frac{1}{\sqrt{2}}(\sigma_i^{\star} + \sigma_j^{\star}) \Big(
\bu_i^{\star}\be_j^{\top}, -\bv_i^{\star}\be_j^{\top}\Big) = (\sigma_{i}^{\star} + \sigma_{j}^{\star})\BY
\end{align*}
so the eigenvalue is $\sigma^{\star}_{i}+\sigma^{\star}_{j}$. The dimension is $k(n-k).$

\noindent{\bf Case 2:} For the same indices, we set
\[
\BY = \frac{1}{\sqrt{2}}(\bu^{\star}_{i}\be_j^{\top}, \bv^{\star}_{i}\be_j^{\top}),
\]
which belongs to ${\cal H}_{\BX^{\star}}$ as in Case~1. Then
\begin{align*}
\Hess f^{\star}(\BX^{\star})[\BY] & = \frac{1}{\sqrt{2}}
\Big(- \BA^{\star}\bv_i^{\star}\be_j^{\top}   + \bu_i^{\star}\be_j^{\top}\BSigma_{k}^{\star} ,  -\BA^{\star\top}\bu_i^{\star}\be_j^{\top}  + \bv_i^{\star}\be_j^{\top}\BSigma_{k}^{\star}  \Big) \\
 & = \frac{1}{\sqrt{2}} (\sigma_j^{\star} - \sigma_i^{\star}) \left( \bu_i^{\star}\be_j^{\top}, \bv_i^{\star}\be_j^{\top}\right) = (\sigma_j^{\star} - \sigma_i^{\star}) \BY
\end{align*}
so the eigenvalue is $\sigma^{\star}_{j}-\sigma^{\star}_{i}$.  The dimension is $k(n-k).$

\noindent{\bf Case 3:} Consider
\[
\BY = (\bu_i^{\star}\be_j^{\top}, 0)\in {\cal H}_{\BX^{\star}},~~\forall n+1\leq i\leq m,~1\leq j\leq k,
\]
where horizontality follows from $\BU_k^{\star\top}\bu_i^{\star}=0$. Next, we verify the eigenvalue:
\begin{align*}
 \Hess f^{\star}(\BX^{\star})[\BY] & = \Big( \bu_i^{\star}\be_j^{\top}\BSigma_{k}^{\star} ,  -\BA^{\star\top}\bu_i^{\star}\be_j^{\top}  \Big)  = \Big( \sigma_j^{\star} \bu_i^{\star}\be_j^{\top}, 0 \Big)
\end{align*}
where $\BA^{\star\top}\bu_i^{\star} = 0$ for $n+1\leq i\leq m.$ Therefore, the eigenvalue is $\sigma_j^{\star}$.

\noindent{\bf Case 4:} 
For $1\leq j<i\leq k$, consider
\[
\BY = \left( \BU_{k}^{\star}\Skew(\BE_{ji}), -\BV_{k}^{\star}\Skew(\BE_{ji} ) \right) \in {\cal H}_{\BX^{\star}}.
\]
Note that $\BA^{\star}\BV_{k}^{\star} = \BU_{k}^{\star}\BSigma_{k}^{\star}$. Then
\begin{align*}
& \Hess f^{\star}(\BX^{\star})[\BY] \\
& = \Big( \BU_{k}^{\star}\BSigma_{k}^{\star}\Skew(\BE_{ji}) + \BU_{k}^{\star}\Skew(\BE_{ji})\BSigma_{k}^{\star}, -\BV_{k}^{\star}\BSigma_{k}^{\star}\Skew(\BE_{ji}) - \BV_{k}^{\star} \Skew(\BE_{ji})\BSigma_{k}^{\star} \Big) \\
& = (\sigma^{\star}_j + \sigma^{\star}_{i})  \left( \BU_{k}^{\star}\Skew(\BE_{ji}), -\BV_{k}^{\star}\Skew(\BE_{ji} ) \right)
\end{align*}
where 
\[
\BSigma_{k}^{\star} \Skew(\BE_{ji}) = \frac{\sigma_j^{\star}\BE_{ji} - \sigma_{i}^{\star}\BE_{i j}}{2},~~~\Skew(\BE_{ji})\BSigma_{k}^{\star} = \frac{\sigma_i^{\star}\BE_{ji} - \sigma_j^{\star}\BE_{ij}}{2}.
\]
The eigenvalues are $\sigma_{j}^{\star} + \sigma_{i}^{\star}$.

The total number of eigenvectors in the four cases is
\[
(m+n-2k)k+\frac{k(k-1)}{2} = \dim {\cal H}_{\BX^{\star}},
\]
so these mutually orthonormal vectors form a basis of ${\cal H}_{\BX^{\star}}.$  The smallest eigenvalue of $\Hess f^{\star}(\BX^{\star})$ satisfies
\[
\lambda_{\min}(\Hess f^{\star}(\BX^{\star}))\geq\sigma^{\star}_{k}-\sigma^{\star}_{k+1}.
\]

By the definition of $\Hess f^{\BDelta}(\BX^{\star})$, it holds that
\begin{align*}
\|\Hess f^{\BDelta}(\BX^{\star})[\BY]\|_F^2 & \leq \| -\BDelta \BY_{\BV} + \BY_{\BU}\Sym(\BU_k^{\star\top}\BDelta\BV_k^{\star}) \|_F^2 \\ 
& \quad + \|-\BDelta^{\top} \BY_{\BU} + \BY_{\BV}\Sym(\BU_k^{\star\top}\BDelta\BV_k^{\star})\|_F^2 \\
& \leq 4 \|\BDelta\|^2 \|\BY\|_F^2.
\end{align*}
This implies that $\|\Hess f^{\BDelta}(\BX^{\star})\| \leq 2\|\BDelta\|.$
By Weyl's inequality, the smallest eigenvalue of $\Hess f(\BX^{\star})$ is
\begin{align*}
\lambda_{\min}(\Hess f(\BX^{\star}))
& = \lambda_{\min}(\Hess f^{\star}(\BX^{\star}) + \Hess f^{\BDelta}(\BX^{\star})) \\
& \geq \lambda_{\min}(\Hess f^{\star}(\BX^{\star}))-\|\Hess f^{\BDelta}(\BX^{\star})\|  \geq (\sigma^{\star}_{k}-\sigma^{\star}_{k+1})-2\|\BDelta\|.
\end{align*}
This justifies the result~\eqref{eq:lambdamin_svd}.
\end{proof}


\subsection{Proof of Lemma~\ref{lem:newton-svd}}

\begin{proof}[\bf Proof of Lemma~\ref{lem:newton-svd}]
To compute $\BY^{\star}$, we solve
\[
\Hess f^{\star}(\BX^{\star})[\BY^{\star}]
=-\rgrad f(\BX^{\star})
\]
in the orthonormal eigenbasis of Table~\ref{tab:svd-hess-eig}.
The positive singular gap $\sigma_k^{\star}-\sigma_{k+1}^{\star}$
ensures that the population Hessian is invertible on
${\cal H}_{\BX^{\star}}$.

By~\eqref{eq:rgrad-pop}, the two components of $-\rgrad f(\BX^{\star})$
are the orthogonal tangent projections of $\BDelta\BV_k^{\star}$ and
$\BDelta^{\top}\BU_k^{\star}$, respectively, i.e., 
\[
\begin{aligned}
 & - \rgrad f(\BX^{\star}) = \left(\Proj_{T_{\BU_k^{\star}}\St(k,m)} (\BDelta \BV_{k}^{\star}),~  \Proj_{T_{\BV_k^{\star}}\St(k,n)} (\BDelta^{\top} \BU_{k}^{\star})\right)  \\
& ~~~= \Big((\I_{m}-\BU^{\star}_{k}\BU^{\star\top}_{k})
\BDelta\BV^{\star}_{k} + \BU^{\star}_{k}\Skew(\BU^{\star\top}_{k}\BDelta\BV^{\star}_{k}), 
(\I_{n}-\BV^{\star}_{k}\BV^{\star\top}_{k}) \BDelta^{\top}\BU^{\star}_{k} - \BV^{\star}_{k}\Skew(\BU^{\star\top}_{k}\BDelta\BV^{\star}_{k}) \Big).
\end{aligned}
\]

\noindent{\bf Cases 1 and 2:} For $k+1\leq i\leq n$ and $1\leq j\leq k$, the inner products with the paired eigenvectors are 
\[
\begin{aligned}
\left\langle-\rgrad f(\BX^{\star}),
\frac{1}{\sqrt{2}}\big(\bu_i^{\star}\be_j^{\top}, \pm\bv_i^{\star}\be_j^{\top}\big)\right\rangle 
& = \frac{1}{\sqrt{2}}\left( \bu_i^{\star\top}\BDelta\BV_k^{\star}\be_j
\pm\bv_i^{\star\top}\BDelta^{\top}\BU_k^{\star}\be_j\right) \\ 
& =\frac{\bu_i^{\star\top}\BDelta\bv_j^{\star}
\pm\bv_i^{\star\top}\BDelta^{\top}\bu_j^{\star}}{\sqrt{2}}.
\end{aligned}
\]
The plus sign corresponds to the eigenvalue $\sigma_j^{\star}-\sigma_i^{\star}$ and the minus sign to $\sigma_j^{\star}+\sigma_i^{\star}$.

\noindent{\bf Case 3:} For $n+1\leq i\leq m$ and $1\leq j\leq k$, the eigenvalue is $\sigma_j^{\star}$ and
\[
\big\langle-\rgrad f(\BX^{\star}), (\bu_i^{\star}\be_j^{\top},\bzero)\big\rangle
= \bu_i^{\star\top}\BDelta\BV_k^{\star}\be_j
= \bu_i^{\star\top}\BDelta\bv_j^{\star}.
\]

\noindent{\bf Case 4:} Finally, for $1\leq j<i\leq k$, recall that $\Skew(\BE_{ji}) = (\be_j\be_i^{\top} -\be_i\be_j^{\top})/2$. For the corresponding eigenvalue $\sigma_j^{\star}+\sigma_i^{\star}$, the coefficient is
\[
\begin{aligned}
&\big\langle-\rgrad f(\BX^{\star}), (\BU_k^{\star}\Skew(\BE_{ji}),-\BV_k^{\star}\Skew(\BE_{ji}))\big\rangle \\ 
& \quad =\big\langle
\BU_k^{\star\top}\BDelta\BV_k^{\star} -\BV_k^{\star\top}\BDelta^{\top}\BU_k^{\star},\Skew(\BE_{ji})\big\rangle \\ & \quad = \bu_j^{\star\top}\BDelta\bv_i^{\star} -\bv_j^{\star\top}\BDelta^{\top}\bu_i^{\star},
\end{aligned}
\]
where the last equality uses the skew-symmetry of the matrix paired with $\Skew(\BE_{ji})$. Dividing each coefficient by its eigenvalue and summing the corresponding eigenvectors gives~\eqref{eq:Newton-explicit}.

In the stacked form, the population Newton equation is
\[
\BY^{\star}\BSigma_k^{\star}
-\begin{bmatrix}
0 & \BA^{\star}\\
\BA^{\star\top} & 0
\end{bmatrix}
\BY^{\star} =-\rgrad f(\BX^{\star}).
\]
Its solution admits the integral representation
\[
\BY^{\star}
=-\int_0^\infty
\exp\!\left(t\begin{bmatrix}
0 & \BA^{\star}\\
\BA^{\star\top} & 0
\end{bmatrix}\right)
\rgrad f(\BX^{\star}) \exp(-t\BSigma_k^{\star})\,{\rm d}t.
\]
By horizontality, the columns of $\rgrad f(\BX^{\star})$
are orthogonal to the columns of
$\frac{1}{\sqrt{2}}\begin{bmatrix}\BU_k^{\star}\\ \BV_k^{\star}\end{bmatrix}$,
which are the top $k$ eigenvectors of the symmetric dilation.
On their orthogonal complement, the first exponential has operator norm at most $e^{t\sigma_{k+1}^{\star}}$, while the second has operator norm $e^{-t\sigma_k^{\star}}$. Thus the integrand decays to zero, and integrating its derivative verifies the Newton equation.

By~\eqref{eq:rgrad-pop}, the stacked gradient is the orthogonal projection of $-(\BDelta\BV_k^{\star},\BDelta^{\top}\BU_k^{\star})$ onto the orthogonal complement of the stacked singular frame.
Thus $\|\rgrad f(\BX^{\star})\|\leq\sqrt{2}\|\BDelta\|$,  and the integral gives
\[
\|\BY^{\star}\|
\leq \|\rgrad f(\BX^{\star})\|
\int_0^\infty e^{-t(\sigma_k^{\star}-\sigma_{k+1}^{\star})}\,{\rm d}t
\leq \frac{\sqrt{2}\|\BDelta\|}
{\sigma_k^{\star}-\sigma_{k+1}^{\star}}
=\sqrt{2}\,\SNR^{-1}.
\]

The resolvent identity gives
\[
\Hess f^{\star}(\BX^{\star})^{-1}-\Hess f(\BX^{\star})^{-1}=\Hess f^{\star}(\BX^{\star})^{-1}\Hess f^{\BDelta}(\BX^{\star})\Hess f(\BX^{\star})^{-1}.
\]
Taking induced Frobenius norms gives the stated bound on $\|\widetilde{\BY}-\BY^{\star}\|_F$:
\[
\|\widetilde{\BY} - \BY^{\star}\|_F \leq \frac{2\sqrt{2k}\|\BDelta\|^2 }{(\sigma_k^{\star}-\sigma_{k+1}^{\star})^2(1-2\SNR^{-1})} = \frac{2\sqrt{2k}\SNR^{-2}}{(1-2\SNR^{-1})}.
\]
Applying the empirical inverse directly to the gradient gives the bound on $\|\widetilde{\BY}\|_F$.
\end{proof}

\subsection{Proof of Lemma~\ref{lem:Yhat-svd}}
The proof of Lemma~\ref{lem:Yhat-svd} relies on the following supporting lemma.
\begin{lemma}\label{lem:lya}
Let ${\cal L}_{\BX}(\BK) := \BX\BK + \BK \BX^{\top}$ where $\Real(\lambda_i(\BX)) > 0$ for all $i$. Then the following results hold.

\begin{enumerate}
\item The inverse of ${\cal L}_{\BX}$ is given by
\begin{equation}\label{eq:sigma-def}
{\cal L}_{\BX}^{-1}(\BK) = \int_0^{\infty} e^{-t\BX}  \BK e^{-t\BX^{\top}} \diff t
\end{equation}
where
\begin{equation}\label{eq:Linverseop}
\| {\cal L}_{\BX}^{-1}\|_{{\rm op}\rightarrow {\rm op}} = \sup_{\BK\ne 0}\frac{\|{\cal L}_{\BX}^{-1}(\BK)\|}{\|\BK\|} \leq \frac{1}{2\lambda_{\min}(\Sym(\BX))},~~~{\rm if}~~\Sym(\BX)\succ 0.
\end{equation}
In particular, we know
\[
\BX {\cal L}_{\BX}^{-1}(\I_k) - \frac{1}{2}\I_k
\]
is skew-symmetric.

\item Let $\BX=\I_k+\BPhi$ with $\|\BPhi\|\leq\delta\leq 1/10$. Then
\[
\begin{aligned}
& \|2{\cal L}_{\I_k + \BPhi}^{-1}(\I_k) - (\I_k - \Sym(\BPhi) + \Sym(\BPhi \Sym(\BPhi)) )\| \leq \frac{2\delta^3}{1-\delta}, \\
& \|2{\cal L}_{\I_k + \BPhi}^{-1}(\I_k) - \I_k\| \leq \frac{5\delta}{4},~~~~{\cal L}_{\I_k}^{-1}(\I_k)  = \frac{\I_k}{2},
\end{aligned}
\]
and
\begin{equation}\label{eq:XSigma-expansion}
(\I_k + \BPhi) {\cal L}_{\I_k +\BPhi}^{-1}(2\I_k) - \I_k
= \Skew(\BPhi) - \Skew(\BPhi \Sym(\BPhi)) + \BR(\BPhi),
\quad \|\BR(\BPhi)\| \leq \frac{7\delta^3}{2(1 - \delta)}.
\end{equation}

\item Let $\BX (\BOmega) = (\I_k + \BPhi) e^{\BOmega}$ where $\|\BOmega\| \leq \delta$ and $\BOmega\in \mathfrak{so}(k)$, and $\BPhi$ is fixed with $\|\BPhi\| \leq \delta \leq 1/10$. Then
\[
\|\BX(\BOmega)\| \leq 1 + 2\delta, \qquad \BX(\BOmega){\cal L}_{\BX(\BOmega)}^{-1}(\I_k) - \frac{\I_k}{2}\in\mathfrak{so}(k),
\]
and for any $\BH\in\mathfrak{so}(k)$, 
\begin{equation}\label{eq:DXs-deviation}
\begin{aligned}
& \|{\rm D}\BX(\BOmega)[\BH] - \BH\| \leq 2\delta\|\BH\|, \\
& \|{\rm D} {\cal L}_{\BX(\BOmega)}^{-1}(\I_k)[\BH]\| \leq \frac{2\delta\|\BH\|}{1-2\delta}, \\
& \left\|{\rm D}( \BX(\BOmega) {\cal L}^{-1}_{\BX(\BOmega)}(\I_k) )[\BH] - \frac{\BH}{2}\right\| \leq 5\delta\|\BH\|.
\end{aligned}
\end{equation}

%
%
\end{enumerate}
\end{lemma}

\begin{proof}
\noindent{\bf Part I: }
Since all eigenvalues of $\BX$ have positive real parts, the integral in~\eqref{eq:sigma-def} converges, and integration by parts verifies the inverse formula. For $\Sym(\BX)\succ 0$, we have
\[
\|e^{-t\BX}\| \leq e^{-t \lambda_{\min}(\Sym(\BX))}
\]
and then we have
\[
\|{\cal L}_{\BX}^{-1}(\BK) \| \leq \int_0^{\infty} \|e^{-t\BX}\|^2 \diff t\cdot \|\BK\| \leq \frac{\|\BK\|}{2\lambda_{\min}(\Sym(\BX))}.
\]
The fact that  $2\BX {\cal L}_{\BX}^{-1}(\I_k) - \I_k$ is skew-symmetric follows directly from the definition of ${\cal L}_{\BX}^{-1}(\I_k)$:
\[
\BX{\cal L}_{\BX}^{-1}(\I_k) + {\cal L}_{\BX}^{-1}(\I_k)\BX^{\top} = \I_k.
\]

\noindent{\bf Part II: }
By letting $\BX = \BK= \I_k$ in~\eqref{eq:sigma-def}, we have
\[
{\cal L}_{\I_k}^{-1}(\I_k) = \I_k/2.
\]
Let $\BX = \I_k + \BPhi$ with $\|\BPhi\| < 1$. Then $\Real(\lambda_i(\BX)) > 0$ and thus the inverse ${\cal L}_{\BX}^{-1}$ is well defined. 

Expanding the exponentials in~\eqref{eq:sigma-def} with $\BX = \I_k + \BPhi$ and integrating term by term gives
\begin{equation}\label{eq:sigma-expansion}
	\begin{aligned}
2{\cal L}_{\I_k +\BPhi}^{-1}(\I_k) & = 2\int_0^{\infty} e^{-2t}\exp(-\BPhi t)\exp(-\BPhi^{\top} t)\diff t\\
& =  2\int_0^{\infty} e^{-2t} \sum_{i,j=0}^{\infty} t^{i+j}\frac{(-1)^{i+j}\BPhi^i (\BPhi^{\top})^j}{i!j!}\diff t \\
& =  \I_k - \Sym(\BPhi) + \Sym(\BPhi \Sym(\BPhi)) + \widetilde{\BR}(\BPhi),
\qquad \|\widetilde{\BR}(\BPhi)\| \leq \frac{2\|\BPhi\|^3}{1-\|\BPhi\|}.
\end{aligned}
\end{equation}
In particular, it holds that
\begin{equation}\label{eq:Linverse}
\begin{aligned}
& \|2{\cal L}_{\I_k +\BPhi}^{-1}(\I_k) - \I_k\| \leq \|\BPhi\| + \|\BPhi\|^2 + \frac{2\|\BPhi\|^3}{1-\|\BPhi\|} \leq \frac{5}{4}\|\BPhi\| \leq \frac{5\delta}{4}, \\
& \|{\cal L}_{\I_k +\BPhi}^{-1}(\I_k)\| \leq \frac{1}{2}\left( 1+ \frac{5\delta}{4}\right)
\end{aligned}
\end{equation}
for $\|\BPhi\| \leq \delta \leq 1/10$.
Multiplying~\eqref{eq:sigma-expansion} by $(\I_k + \BPhi)$ and using the identity
$\Sym(\BPhi \Sym(\BPhi)) - \BPhi \Sym(\BPhi) = -\Skew(\BPhi \Sym(\BPhi))$ gives
\begin{equation*}
(\I_k + \BPhi) {\cal L}_{\I_k +\BPhi}^{-1}(2\I_k) - \I_k
= \Skew(\BPhi) - \Skew(\BPhi \Sym(\BPhi)) + \BR(\BPhi),
\quad \|\BR(\BPhi)\| \leq \frac{7\|\BPhi\|^3}{2(1 - \|\BPhi\|)}.
\end{equation*}

\noindent{\bf Part III:}
For any differentiable function $F$ on $\mathfrak{so}(k)$, ${\rm D}F(\BOmega)[\BH]$ for $\BH \in \mathfrak{so}(k)$ is defined by 
\[
{\rm D}F(\BOmega)[\BH] = \lim_{t\rightarrow 0} \frac{F(\BOmega + t\BH) - F(\BOmega)}{t}.
\]
Note that $\BX(\BOmega) = (\I_k + \BPhi)e^{\BOmega}$, and 
we need to find the Fr\'{e}chet derivative of $\BX(\BOmega)$, ${\cal L}_{\BX(\BOmega)}^{-1}(\I_k)$, and $\BX(\BOmega){\cal L}_{\BX(\BOmega)}^{-1}(\I_k)$. Here ${\cal L}_{\BX(\BOmega)}^{-1}(\I_k)$ is well defined because 
\begin{equation}\label{eq:Xomega}
\|\BX(\BOmega) - \I_k\| \leq \|\BPhi\| + \|\BOmega\| \leq 2\delta < 1,~~~\|e^{\BOmega} - \I_k\| \leq \|\BOmega\|.
\end{equation}


For ${\rm D}\BX (\BOmega)[\BH]$, the chain rule gives
\begin{equation}\label{eq:DXs}
{\rm D}\BX(\BOmega)[\BH] = (\I_k + \BPhi) {\rm D}e^{\BOmega}[\BH],
\end{equation}
where the Fr\'{e}chet derivative of the matrix exponential is
\begin{equation}\label{eq:Dexp}
{\rm D}e^{\BOmega}[\BH] = \int_0^1 e^{(1-t)\BOmega} \BH e^{t\BOmega} \diff t
\end{equation}
which follows from differentiating $e^{(1-t)\BOmega} e^{t(\BOmega+\BH)}$ w.r.t. $t$:
\[
\frac{\diff}{\diff t}e^{(1-t)\BOmega} e^{t(\BOmega+\BH)} =-e^{(1-t)\BOmega} \BOmega e^{t(\BOmega+\BH)}  + e^{(1-t)\BOmega} (\BOmega + \BH)e^{t(\BOmega+\BH)} = e^{(1-t)\BOmega}  \BH e^{t(\BOmega+\BH)}.
\]
Then integrating in $t$, replacing $\BH$ by $s\BH$, dividing by $s$ and letting $s$ tend to zero gives~\eqref{eq:Dexp}. Since $e^{t\BOmega} \in \Od(k)$, we have
$\|{\rm D}e^{\BOmega}[\BH]\| \leq \|\BH\|$.
For the deviation from $\BH$:
\begin{align*}
{\rm D}e^{\BOmega}[\BH] - \BH
&= \int_0^1 \Big(e^{(1-t)\BOmega} \BH e^{t\BOmega} - \BH\Big) \diff t \notag \\
&= \int_0^1 \Big((e^{(1-t)\BOmega} - \I_k) \BH e^{t\BOmega}
+ \BH (e^{t\BOmega} - \I_k)\Big) \diff t.
\end{align*}
Using $\|e^{\BOmega} - \I_k\| \leq \|\BOmega\|$
and $\|e^{t\BOmega}\| = 1$, we have
\begin{equation}\label{eq:Dexp-deviation}
\|{\rm D}e^{\BOmega}[\BH] - \BH\|
\leq \int_0^1 ((1-t)+t) \diff t \|\BOmega\|\|\BH\| =  \|\BOmega\|\|\BH\|.
\end{equation}
Combining~\eqref{eq:DXs} and~\eqref{eq:Dexp-deviation}, we obtain the first bound in~\eqref{eq:DXs-deviation}:
\[
\begin{aligned}
\|{\rm D}\BX (\BOmega)[\BH] - \BH\|
& \leq \|\BPhi \| \|{\rm D}e^{\BOmega}[\BH]\| + \|{\rm D}e^{\BOmega}[\BH] - \BH\| \\
& \leq \delta \|\BH\| + \|\BOmega\| \|\BH\| \leq 2\delta \|\BH\|
\end{aligned}
\]
for any $\|\BOmega\| \leq \delta.$

We proceed with ${\cal L}_{\BX(\BOmega)}^{-1}(\I_k)$. By definition, it holds that
\[
\BX(\BOmega) {\cal L}_{\BX(\BOmega)}^{-1}(\I_k) + {\cal L}_{\BX(\BOmega)}^{-1}(\I_k) \BX(\BOmega)^{\top} = \I_k.
\]
Differentiating it with respect to $\BOmega$ in the direction $\BH$ gives
\begin{equation}\label{eq:lyapunov-diff}
\begin{aligned}
& \BX(\BOmega) {\rm D} {\cal L}_{\BX(\BOmega)}^{-1}(\I_k) [\BH] + {\rm D}{\cal L}_{\BX(\BOmega)}^{-1}(\I_k) [\BH] \BX(\BOmega)^{\top} \\
&~~ = -{\rm D}\BX(\BOmega)[\BH] {\cal L}_{\BX(\BOmega)}^{-1}(\I_k) - {\cal L}_{\BX(\BOmega)}^{-1}(\I_k) ({\rm D}\BX(\BOmega)[\BH])^{\top}.
\end{aligned}
\end{equation}
This is a Lyapunov equation in the unknown ${\rm D} {\cal L}_{\BX(\BOmega)}^{-1}(\I_k)[\BH]$: 
\[
{\cal L}_{\BX(\BOmega)}({\rm D} {\cal L}_{\BX(\BOmega)}^{-1}(\I_k)[\BH]) =  -{\rm D}\BX(\BOmega)[\BH] {\cal L}_{\BX(\BOmega)}^{-1}(\I_k) - {\cal L}_{\BX(\BOmega)}^{-1}(\I_k)
({\rm D}\BX(\BOmega)[\BH])^{\top}.
\]
Note that~\eqref{eq:Xomega} implies 
\[
\lambda_{\min}(\Sym(\BX(\BOmega))) \geq 1-2\delta,~~~\|\BX(\BOmega) - \I_k\| \leq 2\delta.
\]
For the derivative bound we also need to control the symmetric part more precisely. Since $e^{\BOmega}$ is orthogonal, we have
\[
\begin{aligned}
\|\Sym(\BX(\BOmega))-\I_k\| & = \| \Sym( (\I_k+\BPhi)e^{\BOmega} ) - \I_k \| \\
& \leq \|\BPhi\| + \|\Sym(e^{\BOmega}) - \I_k\| \\
& \leq\|\BPhi\|+\frac{1}{2}\|e^{\BOmega}-\I_k\|^2
\leq\delta+\frac{1}{2}\delta^2
\end{aligned}
\]
where $e^{\BOmega} + e^{\BOmega^{\top}} -2 \I_k = -(e^{\BOmega}-\I_k) (e^{\BOmega}-\I_k)^{\top}.$
Applying~\eqref{eq:Linverseop} to ${\cal L}_{\BX(\BOmega)}(2{\cal L}_{\BX(\BOmega)}^{-1}(\I_k)-\I_k)=2(\I_k-\Sym(\BX(\BOmega)))$
gives
\begin{equation}\label{eq:svd-lyap-symmetric}
\|2{\cal L}_{\BX(\BOmega)}^{-1}(\I_k)-\I_k\|
\leq\frac{\delta+\delta^2/2}{1-\delta-\delta^2/2}\leq\frac{5\delta}{4},\qquad \delta\leq 1/10.
\end{equation}
Applying~\eqref{eq:Linverseop} to~\eqref{eq:lyapunov-diff} now gives
\begin{equation}\label{eq:DLinverse}
\|{\rm D} {\cal L}_{\BX(\BOmega)}^{-1}(\I_k)[\BH]\| \leq \frac{\|{\rm D}\BX(\BOmega)[\BH] {\cal L}_{\BX(\BOmega)}^{-1}(\I_k) + 
{\cal L}_{\BX(\BOmega)}^{-1}(\I_k) ({\rm D}\BX(\BOmega)[\BH])^{\top}\|}{2(1-2\delta)}\leq \frac{2\delta\|\BH\|}{1-2\delta}
\end{equation}
where
\begin{align*}
& \|{\rm D}\BX(\BOmega)[\BH] {\cal L}_{\BX(\BOmega)}^{-1}(\I_k) + 
{\cal L}_{\BX(\BOmega)}^{-1}(\I_k) ({\rm D}\BX(\BOmega)[\BH])^{\top}\| \\
& \leq \| ({\rm D}\BX(\BOmega)[\BH] - \BH){\cal L}_{\BX(\BOmega)}^{-1}(\I_k) +  {\cal L}_{\BX(\BOmega)}^{-1}(\I_k) ({\rm D}\BX(\BOmega)[\BH] - \BH)^{\top}\| \\
& \qquad + \frac{1}{2} \|   \BH( 2{\cal L}_{\BX(\BOmega)}^{-1}(\I_k) - \I_k) + ({\cal L}_{\BX(\BOmega)}^{-1}(2\I_k) - \I_k)\BH^{\top} \| \\
& \leq 2\|{\rm D}\BX(\BOmega)[\BH] - \BH\| \| {\cal L}^{-1}_{\BX(\BOmega)}(\I_k)\| + \| 2{\cal L}_{\BX(\BOmega)}^{-1}(\I_k) - \I_k \|\|\BH\| \\
& \leq 4\delta \|\BH\| \cdot \frac{1}{2}\left(1 + \frac{5\delta}{4}\right) + \frac{5\delta}{4} \|\BH\| \leq 4\delta\|\BH\|
\end{align*}
by the first bound in~\eqref{eq:DXs-deviation},~\eqref{eq:svd-lyap-symmetric} and the skew-symmetry of $\BH$.

Finally, we can estimate ${\rm D} (\BX(\BOmega){\cal L}_{\BX(\BOmega)}^{-1}(\I_k))[\BH]$. The product rule gives
\[
{\rm D}(\BX(\BOmega){\cal L}_{\BX(\BOmega)}^{-1}(\I_k) )[\BH]
= {\rm D}\BX(\BOmega)[\BH] {\cal L}_{\BX(\BOmega)}^{-1}(\I_k) + \BX(\BOmega) {\rm D}{\cal L}_{\BX(\BOmega)}^{-1}(\I_k)[\BH].
\]
Then
\begin{align*}
& \left\|{\rm D}(\BX(\BOmega){\cal L}_{\BX(\BOmega)}^{-1}(\I_k)) [\BH] - \frac{\BH}{2}\right\| \\
& \leq \left\| \left({\rm D}\BX(\BOmega)[\BH]- \BH\right) {\cal L}_{\BX(\BOmega)}^{-1}(\I_k) + \frac{\BH}{2} \left( {\cal L}_{\BX(\BOmega)}^{-1}(2\I_k) - \I_k\right)\right\| + \|\BX(\BOmega) {\rm D}{\cal L}_{\BX(\BOmega)}^{-1}(\I_k)[\BH]\| \\
& \leq 2\delta \|\BH\|\cdot \frac{1}{2}\left( 1+ \frac{5\delta}{4}\right) + \frac{\|\BH\|}{2}\cdot \frac{5\delta}{4} + (1+2\delta) \cdot \frac{2\delta\|\BH\|}{1-2\delta} \\
& \leq 5\delta\|\BH\|, 
\end{align*}
where we used~\eqref{eq:DXs-deviation},~\eqref{eq:svd-lyap-symmetric},~\eqref{eq:DLinverse} and $\delta\leq 1/10$.
\end{proof}

\begin{proof}[\bf Proof of Lemma~\ref{lem:Yhat-svd}]
The Davis-Kahan theorem implies that
\begin{align*}
\left\|
\begin{bmatrix}
\widehat{\BU}_{k} \widehat{\BQ} - \BU_{k}^{\star} \\
\widehat{\BV}_{k} \widehat{\BQ} - \BV_{k}^{\star}
\end{bmatrix} \right\| 
& \leq \frac{2}{\sigma^{\star}_{k} - \sigma^{\star}_{k+1} - \|\BDelta\|}
\left\| \begin{bmatrix}
0 & \BDelta \\
\BDelta^{\top} & 0
\end{bmatrix}  
\begin{bmatrix}
\BU_{k}^{\star} \\
\BV_{k}^{\star}
\end{bmatrix}  
 \right\| = \frac{2}{\sigma^{\star}_{k} - \sigma^{\star}_{k+1} - \|\BDelta\|} \left\| \begin{bmatrix}
\BDelta\BV_{k}^{\star} \\
\BDelta^{\top}\BU_{k}^{\star}
\end{bmatrix}  \right\| \\
& \leq \frac{2\sqrt{\|\BDelta\BV_{k}^{\star}\|^2 + \|\BDelta^{\top}\BU_{k}^{\star}\|^2}}{ \sigma^{\star}_{k} - \sigma^{\star}_{k+1} - \|\BDelta\|  } \leq \frac{2\sqrt{2}\|\BDelta\|}{\sigma^{\star}_{k} - \sigma^{\star}_{k+1} - \|\BDelta\|}
\end{align*}
and this also works under Frobenius norm where
$\widehat{\BQ} = \PP(\widehat{\BU}_{k}^{\top}\BU_{k}^{\star} + \widehat{\BV}_{k}^{\top}\BV_{k}^{\star} ).$
This implies that
\[
\left\|(\widehat{\BU}_{k}\widehat{\BQ} -\BU^{\star}_{k}, 
\widehat{\BV}_{k}\widehat{\BQ}-\BV^{\star}_{k})\right\|
\leq \frac{2\sqrt{2}}{\SNR -1},~~~
\left\|(\widehat{\BU}_{k}\widehat{\BQ} -\BU^{\star}_{k}, 
\widehat{\BV}_{k}\widehat{\BQ}-\BV^{\star}_{k})\right\|_F
\leq \frac{2\sqrt{2k}}{\SNR -1}.
\]

For simplicity, we absorb $\widehat{\BQ}$ into both empirical frames and set
\[
\delta = \frac{2\sqrt{2}}{\SNR-1} \leq \frac{1}{20} \qquad\text{since }~~\SNR \geq 40\sqrt{2} +1.
\]
We claim there exists a horizontal tangent vector $\widehat{\BY} = (\widehat{\BY}_{\BU}, \widehat{\BY}_{\BV}) \in {\cal H}_{\BX^{\star}}$ such that 
\[
R_{\BU^{\star}_{k}}(\widehat{\BY}_{\BU})=\widehat{\BU}_{k}\BQ^{\star},~~~~R_{\BV^{\star}_{k}}(\widehat{\BY}_{\BV})=\widehat{\BV}_{k}\BQ^{\star}, ~~~~
\BU_{k}^{\star\top}\widehat{\BY}_{\BU} + \BV_{k}^{\star\top}\widehat{\BY}_{\BV}= 0
\] 
for some $\BQ^{\star}\in\Od(k)$, with
\begin{equation}\label{eq:Qstar}
\|\BQ^{\star} - \I_k\| \leq \frac{5\delta^2}{2}= \frac{20}{(\SNR-1)^2},~~~~\max\{ \|\widehat{\BY}_{\BU}\|,\|\widehat{\BY}_{\BV}\| \} \leq 4\delta = \frac{8\sqrt{2}}{\SNR-1}.
\end{equation}
It follows from~\eqref{eq:Qstar} that the stacked pair satisfies
\[
\|\widehat{\BY}\| \leq \frac{16}{\SNR-1},~~~~\|\widehat{\BY}\|_F \leq \frac{16\sqrt{k}}{\SNR-1}.
\]

%
It remains to prove~\eqref{eq:Qstar} along with the existence of $\widehat{\BY}$ and $\BQ^{\star}.$ The proof proceeds in a few steps: we first construct the tangent vector that satisfies~\eqref{eq:retraction-eq}, and then use the contraction mapping theorem to argue the existence of an orthogonal matrix $\BQ^{\star}$ such that~\eqref{eq:retraction-eq2} also holds. 

We parametrize the orthogonal matrices near $\I_k$ by $\BQ(\BOmega)=e^{\BOmega}$ with $\BOmega\in\mathfrak{so}(k)$. Since $e^{t\BOmega}$ is orthogonal for real $t$,
\[
\|e^{\BOmega}-\I_k\|=\left\|\int_0^1 e^{t\BOmega}\BOmega \diff t\right\|\leq\|\BOmega\|.
\]
First, the solution to~\eqref{eq:retraction-eq} has an explicit form via the Lyapunov equation. We restrict $\BOmega$ to the set
\[
{\cal B}:= \{\BOmega\in \mathfrak{so}(k) : \|\BOmega\| \leq \delta\}
\]
where $\delta\leq 1/20.$


\medskip
\noindent\textbf{Step~1: Parametrizing tangent vectors via the Lyapunov equation.}

Define
\begin{equation}\label{eq:X-parametrized}
\BX_{\BU}(\BOmega) := \BU_{k}^{\star\top}\widehat{\BU}_{k} e^{\BOmega},
\qquad
\BX_{\BV}(\BOmega) := \BV_{k}^{\star\top}\widehat{\BV}_{k} e^{\BOmega}.
\end{equation}
Let $\BPhi_{\BU} = \BU_{k}^{\star\top}\widehat{\BU}_{k}  - \I_k$ and $\BPhi_{\BV} = \BV_{k}^{\star\top}\widehat{\BV}_{k}  - \I_k$. Then
\[
\BX_{\BU}(\BOmega) = (\I_k + \BPhi_{\BU}) e^{\BOmega},~~\BX_{\BV}(\BOmega) = (\I_k + \BPhi_{\BV}) e^{\BOmega}
\]
and $\max\{ \|\BPhi_{\BU}\|, \|\BPhi_{\BV}\| \}\leq \delta.$
Thus
\begin{equation}\label{eq:Xs-bound}
\|\BX_{\BU}(\BOmega) - \I_k\|
\leq \|\BPhi_{\BU}\| +  \|\BOmega\|
\leq \delta + \|\BOmega\| \leq  2\delta,~~~\|\BX_{\BV}(\BOmega) - \I_k\| \leq \delta + \|\BOmega\| \leq 2\delta
\end{equation}
for all $\BOmega\in {\cal B}.$ This implies that 
\[
\Real(\lambda_i(\BX_{\BU}(\BOmega))) \geq 1-2\delta,~~~\Real(\lambda_i(\BX_{\BV}(\BOmega))) \geq 1-2\delta
\]
for every $\BOmega\in{\cal B}$.
Thus both inverse Lyapunov operators are well defined by~\eqref{eq:sigma-def}.

For each $\BOmega\in{\cal B}$, define
\begin{equation}\label{eq:Y-parametrized}
\begin{aligned}
\BY_{\BU}(\BOmega) & := 2\widehat{\BU}_{k} e^{\BOmega} {\cal L}_{\BX_{\BU}(\BOmega)}^{-1}(\I_k) - \BU_{k}^{\star}, \\
\BY_{\BV}(\BOmega) & := 2\widehat{\BV}_{k} e^{\BOmega} {\cal L}_{\BX_{\BV}(\BOmega)}^{-1}(\I_k) - \BV_{k}^{\star}.
\end{aligned}
\end{equation}
These vectors belong to $T_{\BU_{k}^{\star}}\St(k,m)$ and $T_{\BV_{k}^{\star}}\St(k,n)$, respectively:
\begin{equation}\label{eq:stiefel-check}
\BU_{k}^{\star\top}\BY_{\BU}(\BOmega)
= 2\BU_{k}^{\star\top}\widehat{\BU}_{k} e^{\BOmega} {\cal L}_{\BX_{\BU}(\BOmega)}^{-1}(\I_k) - \I_k
= 2\BX_{\BU}(\BOmega) {\cal L}_{\BX_{\BU}(\BOmega)}^{-1}(\I_k) - \I_k\in \mathfrak{so}(k),
\end{equation}
and so is $\BV_{k}^{\star\top}\BY_{\BV}(\BOmega)$ for $\BOmega\in {\cal B}$. 
By~\eqref{eq:sigma-def}, both ${\cal L}_{\BX_{\BU}(\BOmega)}^{-1}(\I_k)$ and ${\cal L}_{\BX_{\BV}(\BOmega)}^{-1}(\I_k)$ are positive definite. Thus the polar factors of $\BU_k^{\star}+\BY_{\BU}(\BOmega)$ and $\BV_k^{\star}+\BY_{\BV}(\BOmega)$ are $\widehat{\BU}_ke^{\BOmega}$ and $\widehat{\BV}_ke^{\BOmega}$,  respectively. It remains to find $\BOmega\in{\cal B}$ such that $\BU_k^{\star\top} \BY_{\BU}(\BOmega)+\BV_k^{\star\top}\BY_{\BV}(\BOmega)=0$ which is completed by using the contraction mapping theorem.

\medskip
\noindent\textbf{Step~2: The horizontal constraint.}
Both $\BU_{k}^{\star\top}\BY_{\BU}(\BOmega)$ and $\BV_{k}^{\star\top}\BY_{\BV}(\BOmega)$
are skew-symmetric for $\BOmega\in{\cal B}$ by Step~1.
The horizontal condition holds if and only if
\begin{equation}\label{eq:F-def}
F(\BOmega) := 2\BX_{\BU}(\BOmega) {\cal L}_{\BX_{\BU}(\BOmega)}^{-1}(\I_k) - \I_k
+ 2\BX_{\BV}(\BOmega) {\cal L}_{\BX_{\BV}(\BOmega)}^{-1}(\I_k) - \I_k = 0.
\end{equation}
Since each summand is skew-symmetric, $F$ maps ${\cal B}$ into $\mathfrak{so}(k)$. In particular, applying~\eqref{eq:XSigma-expansion} to~\eqref{eq:F-def} with $\BOmega = 0$, we have
\begin{align*}
\| F(0) \| & =\| (\I_k + \BPhi_{\BU}){\cal L}_{\I_k + \BPhi_{\BU}}^{-1}(2\I_k) + (\I_k + \BPhi_{\BV}){\cal L}_{\I_k + \BPhi_{\BV}}^{-1}(2\I_k) - 2\I_k \| \\
& = \|\Skew(\BPhi_{\BU}+\BPhi_{\BV})- \Skew(\BPhi_{\BU}\Sym(\BPhi_{\BU}) + \BPhi_{\BV}\Sym(\BPhi_{\BV}))+\BR(\BPhi_{\BU})+\BR(\BPhi_{\BV})\|  \\
& \leq 2\delta^2 + \frac{7\delta^3}{1-\delta} \leq \frac{2\delta^2+5\delta^3}{1-\delta} \leq \frac{5\delta^2}{2}
\end{align*}
where $\Skew(\BPhi_{\BU}+ \BPhi_{\BV}) = 0$ by the joint Procrustes alignment and $\delta\leq 1/20.$ 
To show that there exists a solution $\BOmega^{\star}$ such that $F(\BOmega^{\star}) = 0$, we will argue that
\begin{equation}\label{eq:G-def}
G(\BOmega) := \BOmega - \frac{1}{2} F(\BOmega)
\end{equation}
is a contraction on ${\cal B}$ in the operator norm.

We first show that
\begin{equation}\label{eq:DG-bound}
\sup_{\BOmega\in{\cal B}}\|{\rm D}F(\BOmega)-2{\rm Id}\|_{\rm op}\leq 20\delta,~~~\sup_{\BOmega\in{\cal B}}\|{\rm D}G(\BOmega)\|_{\rm op}\leq 10\delta,
\end{equation}
where $\delta \leq 1/20$. This directly follows from~\eqref{eq:DXs-deviation} with $\BX(\BOmega) = \BX_{\BU}(\BOmega)$ and $\BX_{\BV}(\BOmega)$. This gives:
\[
\left\|{\rm D}( \BX_{\BU}(\BOmega) {\cal L}^{-1}_{\BX_{\BU}(\BOmega)}(\I_k) )[\BH] - \frac{\BH}{2}\right\| \leq 5\delta\|\BH\|,~~~\left\|{\rm D}( \BX_{\BV}(\BOmega) {\cal L}^{-1}_{\BX_{\BV}(\BOmega)}(\I_k) )[\BH] - \frac{\BH}{2}\right\| \leq 5\delta\|\BH\|
\]
and the definition of $F$ in~\eqref{eq:F-def} yields
\[
\| {\rm D}F(\BOmega)[\BH] - 2\BH \| \leq 20\delta \|\BH\|,~~~\forall \|\BOmega\| \leq \delta.
\]
We now verify that $G$ is a contraction and maps ${\cal B}$ into itself.

Consider
\begin{equation}\label{eq:contraction}
\begin{aligned}
\|G(\BOmega) - G(\BOmega')\| & = \left\| \int_0^1 \frac{\diff}{\diff t}G(\BOmega' + t(\BOmega - \BOmega')) \diff t\right\| \\
& = \left\| \int_0^1 {\rm D} G(\BOmega' + t(\BOmega - \BOmega'))[\BOmega - \BOmega'] \diff t\right\| \\
& \leq \int_0^1 \left\| {\rm D} G(\BOmega' + t(\BOmega - \BOmega')) \right\|_{{\rm op}\rightarrow {\rm op}}  \diff t \cdot \|\BOmega - \BOmega'\| \\
& \leq 10\delta \|\BOmega - \BOmega'\|
\end{aligned}
\end{equation}
for $\BOmega,\BOmega'\in{\cal B}$, where $\delta\leq 1/20$.

It remains to show that $G$ maps ${\cal B}$ into itself. At $\BOmega = 0 $, we have $\|G(0 )\| = \frac{1}{2}\|F(0 )\| \leq 5\delta^2/4$.
For any $\BOmega \in \mathcal{B}$, the mean value theorem gives

\begin{equation}\label{eq:self-map}
\begin{aligned}
\|G(\BOmega)\|
& \leq \|G(0 )\| + \sup_{\BOmega'\in \mathcal{B}}\|{\rm D}G(\BOmega')\|_{\mathrm{op}}\cdot \|\BOmega\| \\
& = \frac{1}{2} \|F(0)\| + \sup_{\BOmega'\in \mathcal{B}}\|{\rm D}G(\BOmega')\|_{\mathrm{op}}\cdot \|\BOmega\| \\
& \leq  \frac{5\delta^2}{4} + 10\delta^2 = 11.25\delta^2 \leq \delta 
\end{aligned}
\end{equation}
provided $\delta \leq 1/20$.

The space $(\mathcal{B}, \|\cdot\|)$ is a closed subset of the
finite-dimensional normed space $\mathfrak{so}(k)$, hence complete. By~\eqref{eq:contraction} and~\eqref{eq:self-map}, $G : \mathcal{B} \to \mathcal{B}$ is a contraction.
The Banach fixed-point theorem yields a unique $\BOmega^{\star} \in \mathcal{B}$ with
\[
G(\BOmega^{\star}) = \BOmega^{\star}
\quad\Longleftrightarrow\quad
F(\BOmega^{\star}) = 0 .
\]
Moreover, it holds that
\begin{equation}\label{eq:omega-bound}
\|\BOmega^{\star}\|\leq\frac{\|G(0 )\|}{1-10\delta}
\leq\frac{5\delta^2}{4(1-10\delta)}\leq\frac{5\delta^2}{2},~~~~\delta\leq \frac{1}{20}.
\end{equation}
As a result, we can set $\BQ^{\star} = \exp(\BOmega^{\star})\in \Od(k)$ and it satisfies
\[
\|\BQ^{\star} - \I_k\| \leq \|\BOmega^{\star}\| \leq \frac{5\delta^2}{2} = 20(\SNR-1)^{-2}.
\]
We set
\begin{align*}
\widehat{\BY}_{\BU}:= \BY_{\BU}(\BOmega^{\star}) = 2\widehat{\BU}_{k} e^{\BOmega^{\star}} {\cal L}_{\BX_{\BU}(\BOmega^{\star})}^{-1}(\I_k) - \BU_{k}^{\star},  \\
\widehat{\BY}_{\BV}:=  \BY_{\BV}(\BOmega^{\star}) = 2\widehat{\BV}_{k} e^{\BOmega^{\star}} {\cal L}_{\BX_{\BV}(\BOmega^{\star})}^{-1}(\I_k) - \BV_{k}^{\star},
\end{align*}
where ${\cal L}_{\BX}^{-1}(\cdot)$ is given in~\eqref{eq:sigma-def} and~\eqref{eq:Y-parametrized}. 
From~\eqref{eq:Y-parametrized}, we have
$\widehat{\BY}_{\BU} = \widehat{\BU}_{k} e^{\BOmega^{\star}} {\cal L}_{\BX_{\BU}(\BOmega^{\star})}^{-1}(2\I_k) - \BU_{k}^{\star}$, and it holds that
\begin{equation}\label{eq:Y-final-bound}
\begin{aligned}
\|\widehat{\BY}_{\BU}\|
&  \leq \|\widehat{\BU}_{k} e^{\BOmega^{\star}}\| \cdot \|2{\cal L}_{\BX_{\BU}(\BOmega^{\star})}^{-1}(\I_k) - \I_k\|
+ \|\widehat{\BU}_{k} - \BU_{k}^{\star}\| + \| \widehat{\BU}_{k}(e^{\BOmega^{\star}} - \I_k)\|\\
& 
\leq \frac{5}{4}\cdot 2\delta + \delta + \frac{5\delta^2}{2} \leq 4\delta = 8\sqrt{2}(\SNR-1)^{-1}.
\end{aligned}
\end{equation}
The same bound also applies to $\widehat{\BY}_{\BV}.$
\end{proof}

\subsection{Proof of Lemma~\ref{lem:g-expansion-svd}}

\begin{proof}[\bf Proof of Lemma~\ref{lem:g-expansion-svd}]
Since $\BY\in{\cal H}_{\BX^{\star}}$, the polar retraction formula gives
\[
\begin{aligned}
R_{\BU_k^{\star}}(\BY_{\BU})R_{\BV_k^{\star}}(\BY_{\BV})^{\top}
&=(\BU_k^{\star}+\BY_{\BU}) (\I_k+\BY_{\BU}^{\top}\BY_{\BU})^{-1/2} (\I_k+\BY_{\BV}^{\top}\BY_{\BV})^{-1/2}
(\BV_k^{\star}+\BY_{\BV})^{\top}.
\end{aligned}
\]

By Taylor's theorem applied to the eigenvalues of $\BY_{\BU}^{\top}\BY_{\BU}$, it holds that
\[
0 \preceq (\I_k+\BY_{\BU}^{\top}\BY_{\BU})^{-1/2}
-\I_k+\frac{1}{2}\BY_{\BU}^{\top}\BY_{\BU}
\preceq \frac{3}{8}(\BY_{\BU}^{\top}\BY_{\BU})^2,
\]
and the same holds for $\BY_{\BV}$ because $(1+x)^{-1/2}$ is convex for $x\geq 0$ and its second derivative is bounded by $3/4$. In particular, we also have
\[
0\preceq \I_k-(\I_k+\BY_{\BU}^{\top}\BY_{\BU})^{-1/2}
\preceq \frac{1}{2}\BY_{\BU}^{\top}\BY_{\BU}.
\]

Using $\BY^{\top}\BY=\BY_{\BU}^{\top}\BY_{\BU}+\BY_{\BV}^{\top}\BY_{\BV}$,
we expand the remainder as
\[
\begin{aligned}
& (\I_k+\BY_{\BU}^{\top}\BY_{\BU})^{-1/2} (\I_k+\BY_{\BV}^{\top}\BY_{\BV})^{-1/2} -\I_k+\frac{1}{2}\BY^{\top}\BY\\
&=\left((\I_k+\BY_{\BU}^{\top}\BY_{\BU})^{-1/2}
        -\I_k+\frac{1}{2}\BY_{\BU}^{\top}\BY_{\BU}\right)
 +\left((\I_k+\BY_{\BV}^{\top}\BY_{\BV})^{-1/2}
        -\I_k+\frac{1}{2}\BY_{\BV}^{\top}\BY_{\BV}\right)\\
&\quad+
 \left(\I_k-(\I_k+\BY_{\BU}^{\top}\BY_{\BU})^{-1/2}\right)
 \left(\I_k-(\I_k+\BY_{\BV}^{\top}\BY_{\BV})^{-1/2}\right).
\end{aligned}
\]
The first two terms are positive semidefinite, so their nuclear norms equal their traces. By the preceding Taylor bound, these traces are at most $\frac{3}{8}\|\BY_{\BU}^{\top}\BY_{\BU}\|_F^2$ and $\frac{3}{8}\|\BY_{\BV}^{\top}\BY_{\BV}\|_F^2$ respectively.
For the last term, its nuclear norm is bounded by the product of the Frobenius norms of its two factors. Since
\[
\left\|\I_k-(\I_k+\BY_{\BU}^{\top}\BY_{\BU})^{-1/2}\right\|_F
\leq \frac{1}{2}\|\BY_{\BU}^{\top}\BY_{\BU}\|_F
\]
and the same holds for $\BY_{\BV}$, the last term contributes at most $\frac{1}{4}\|\BY_{\BU}^{\top}\BY_{\BU}\|_F\|\BY_{\BV}^{\top}\BY_{\BV}\|_F$.

Finally, the nuclear norm of the remainder is bounded by
\[
\begin{aligned}
& \left\| (\I_k+\BY_{\BU}^{\top}\BY_{\BU})^{-1/2} (\I_k+\BY_{\BV}^{\top}\BY_{\BV})^{-1/2} -\I_k+\frac{1}{2}\BY^{\top}\BY \right\|_* \\
& \leq \frac{3}{8}\left(\|\BY_{\BU}^{\top}\BY_{\BU}\|_F^2 +\|\BY_{\BV}^{\top}\BY_{\BV}\|_F^2\right) +\frac{1}{4}\|\BY_{\BU}^{\top}\BY_{\BU}\|_F   \|\BY_{\BV}^{\top}\BY_{\BV}\|_F\\
&\leq \frac{1}{2}\left(\|\BY_{\BU}^{\top}\BY_{\BU}\|_F^2 +\|\BY_{\BV}^{\top}\BY_{\BV}\|_F^2\right)  \leq \frac{1}{2} \|\BY^{\top}\BY\|_F^2\leq \frac{1}{2}\|\BY\|^2\|\BY\|_F^2.
\end{aligned}
\]

Expanding the product through degree three gives
\begin{equation}\label{eq:retraction-expansion}
\begin{aligned}
R_{\BU_k^{\star}}(\BY_{\BU})
R_{\BV_k^{\star}}(\BY_{\BV})^{\top}
&=(\BU_k^{\star}+\BY_{\BU})
  (\BV_k^{\star}+\BY_{\BV})^{\top}
-\frac{1}{2}\BU_k^{\star}(\BY^{\top}\BY)\BV_k^{\star\top}\\
&\quad-\frac{1}{2}\Big(
\BU_k^{\star}(\BY^{\top}\BY)\BY_{\BV}^{\top}
+\BY_{\BU}(\BY^{\top}\BY)\BV_k^{\star\top}
\Big)+\BE'.
\end{aligned}
\end{equation}


The remainder $\BE'$ consists of the inverse-square-root remainder above multiplied on the left by $\BU_k^{\star}+\BY_{\BU}$ and on the right by $(\BV_k^{\star}+\BY_{\BV})^{\top}$ minus $\frac{1}{2}\BY_{\BU}(\BY^{\top}\BY)\BY_{\BV}^{\top}$.
Since $\|\BU_k^{\star}+\BY_{\BU}\|^2=1+\|\BY_{\BU}\|^2 \leq 1 + \|\BY\|^2$ and similarly for the right factor, we have
\[
\|\BE'\|_*
\leq \frac{1}{2}(1+\|\BY\|^2)\|\BY\|^2\|\BY\|_F^2
+\frac{1}{2}\|\BY\|^2\|\BY_{\BU}\|_F\|\BY_{\BV}\|_F
\leq \|\BY\|^2\|\BY\|_F^2,
\]
where the last inequality uses $\|\BY\|\leq 1/4$ and $\|\BY_{\BU}\|_F\|\BY_{\BV}\|_F \leq \|\BY\|_F^2/2.$

Taking the inner product of~\eqref{eq:retraction-expansion} with $-\BA$, the terms through degree two give $\bar g(\BY)$ by~\eqref{def:barg_svd}. For the cubic term, $\BY\in{\cal H}_{\BX^{\star}}$ gives $\BY_{\BU}^{\top}\BU_k^{\star}=\BV_k^{\star\top}\BY_{\BV}\in\mathfrak{so}(k)$.
Hence
\[
\BU_k^{\star\top}\BA^{\star}\BY_{\BV}
+\BY_{\BU}^{\top}\BA^{\star}\BV_k^{\star}
=\BSigma_k^{\star}(\BV_k^{\star\top}\BY_{\BV})
 +(\BV_k^{\star\top}\BY_{\BV})\BSigma_k^{\star}
\]
is skew-symmetric and orthogonal to $\BY^{\top}\BY$. Thus only the $\BDelta$ part contributes to the cubic term, and we obtain
\[
h(\BY)=\frac{1}{2}\big\langle \BU_k^{\star\top}\BDelta\BY_{\BV}+\BY_{\BU}^{\top}\BDelta\BV_k^{\star}, \BY^{\top}\BY\big\rangle+E_{\BY},
\qquad |E_{\BY}|=|\langle\BA,\BE'\rangle|
\leq \|\BA\|\|\BY\|^2\|\BY\|_F^2.
\]
This proves~\eqref{def:hsvd}.

\medskip
\noindent\textbf{Lipschitz-type bound on $h$.}
Let $\BY,\BY'\in{\cal H}_{\BX^{\star}}$ with
$\|\BY\|,\|\BY'\|\leq 1/4$. As in the eigenvector case, we split the
difference of the cubic terms. Since
\[
\|\BU_k^{\star\top}\BDelta\BY_{\BV}  +\BY_{\BU}^{\top}\BDelta\BV_k^{\star}\|_F \leq \|\BDelta\|(\|\BY_{\BV}\|_F+\|\BY_{\BU}\|_F) \leq \sqrt{2}\|\BDelta\|\|\BY\|_F,
\]
a direct computation of $h(\BY) - h(\BY')$ gives
\[
\begin{aligned}
& |h(\BY)-h(\BY')| \\
& \leq \frac{1}{2} \Big(\| \BU_k^{\star\top}\BDelta\BY_{\BV}+\BY_{\BU}^{\top}\BDelta\BV_k^{\star} \|_F \|\BY^{\top}\BY - \BY'^{\top}\BY'\|_F \\
&\qquad +  \|\BY'^{\top}\BY'\|_F \| \BU_k^{\star\top}\BDelta(\BY_{\BV} - \BY'_{\BV}) + (\BY_{\BU} -\BY'_{\BU})^{\top}\BDelta\BV_k^{\star}\|_F\Big)+|E_{\BY}|+|E_{\BY'}| \\
& \leq \frac{\|\BDelta\|}{\sqrt{2}} \left(\|\BY\|_F\|\BY^{\top}\BY-\BY'^{\top}\BY'\|_F +\|\BY-\BY'\|_F\|\BY'^{\top}\BY'\|_F\right) +|E_{\BY}|+|E_{\BY'}| \\
& \leq \frac{\|\BDelta\|}{\sqrt{2}} (\|\BY\|+\|\BY'\|)(\|\BY\|_F+\|\BY'\|_F) \|\BY - \BY'\|_F + 2\|\BA\|\max\{ \|\BY\|^2\|\BY\|_F^2, \|\BY'\|^2\|\BY'\|_F^2 \}.
\end{aligned}
\]
Using
$\|\BY^{\top}\BY-\BY'^{\top}\BY'\|_F
\leq(\|\BY\|+\|\BY'\|)\|\BY-\BY'\|_F$
and $\|\BY'^{\top}\BY'\|_F\leq\|\BY'\|\|\BY'\|_F$,
together with the remainder bound above, gives~\eqref{eq:h-bound-svd}.
\end{proof}

\section{Proofs of Theorems~\ref{thm:polar-perturb} and~\ref{thm:blockwise}}\label{ss:polar-appendix}
\subsection{Proof of Theorem~\ref{thm:polar-perturb}: polar factor}
\begin{proof}[\bf Proof of Theorem~\ref{thm:polar-perturb}]
Since $\left\|\BDelta\right\|\leq \sigma^{\star}_{\min}/65$, i.e., $\SNR\geq 65$, we know that $\BA$ has full column rank. Hence $\PP(\BA)$ is uniquely defined. Let $\BA=\widehat{\BU}\widehat{\BSigma}\widehat{\BV}^{\top}$ and $\BA^{\star}=\BU^{\star}\BSigma^{\star}\BV^{\star\top}$ be the thin SVDs of $\BA$ and $\BA^{\star}$ respectively. Then $\PP(\BA)=\widehat{\BU}\widehat{\BV}^{\top}$ and $\PP(\BA^{\star})=\BU^{\star}\BV^{\star\top}$.

We apply Theorem~\ref{thm:svd} with $k=n$, writing
$\widehat{\BU}=\widehat{\BU}_{n}$, $\widehat{\BV}=\widehat{\BV}_{n}$, $\BU^{\star}=\BU^{\star}_{n}$ and $\BV^{\star}=\BV^{\star}_{n}$. The first double sums in~\eqref{eq:svd-thm-expansion} and~\eqref{eq:svd-thm-expansion-W} are empty, and Theorem~\ref{thm:svd} yields
\begin{align}
\BE_{U}:=\widehat{\BU}\widehat{\BQ}-\BU^{\star}
&=\sum_{i=n+1}^{m}\sum_{j=1}^{n}
\frac{\bu_{i}^{\star\top}\BDelta\bv^{\star}_{j}}{\sigma^{\star}_{j}} 
\bu^{\star}_{i}\be_{j}^{\top} 
+\frac{1}{2}\sum_{1\leq  i\neq j\leq  n}
\frac{\bu_{i}^{\star\top}\BDelta\bv_{j}^{\star}
-\bv_{i}^{\star\top}\BDelta^{\top}\bu_{j}^{\star}}
{\sigma^{\star}_{i}+\sigma^{\star}_{j}} 
\bu_{i}^{\star}\be_{j}^{\top}
+\BR_{\BU},\label{eq:polar-U}\\
\BE_{V}:=\widehat{\BV}\widehat{\BQ}-\BV^{\star}
&=-\frac{1}{2}\sum_{1\leq  i\neq j\leq  n}
\frac{\bu_{i}^{\star\top}\BDelta\bv_{j}^{\star}
-\bv_{i}^{\star\top}\BDelta^{\top}\bu_{j}^{\star}}
{\sigma^{\star}_{i}+\sigma^{\star}_{j}} 
\bv_{i}^{\star}\be_{j}^{\top}
+\BR_{\BV},\label{eq:polar-V}
\end{align}
where
$\widehat{\BQ}=\PP(\widehat{\BU}^{\top}\BU^{\star} +\widehat{\BV}^{\top}\BV^{\star})$. Since $\sigma^{\star}_{n+1}=0$ by convention, the factor $\sigma^{\star}_{1}/(\sigma^{\star}_{n}-\sigma^{\star}_{n+1})$ equals $\kappa$. Hence~\eqref{eq:svd-residual} with $k=n$ gives
\begin{equation}\label{eq:polar-RUV}
\left\|(\BR_{\BU},\BR_{\BV})\right\|_F
 \lesssim \kappa\sqrt{n} 
\Big(\frac{\left\|\BDelta\right\|}{\sigma^{\star}_{\min}}\Big)^{2} \lesssim \kappa\sqrt{n}\SNR^{-2}.
\end{equation}
Since $\widehat{\BQ}$ is orthogonal, we have
\[
\begin{aligned}
\PP(\BA)=\widehat{\BU}\widehat{\BV}^{\top}
&=\Big(\widehat{\BU}\widehat{\BQ}\Big)
\Big(\widehat{\BV}\widehat{\BQ}\Big)^{\top}
=\Big(\BU^{\star}+\BE_{U}\Big)\Big(\BV^{\star}+\BE_{V}\Big)^{\top} \\
&=\PP(\BA^{\star})+\BE_{U}\BV^{\star\top}+\BU^{\star}\BE_{V}^{\top}
+\BE_{U}\BE_{V}^{\top}.
\end{aligned}
\]
We now identify the first-order terms. Since $\BV^{\star}\be_{j}=\bv^{\star}_{j}$, we have
\[
\begin{aligned}
\BE_{U}\BV^{\star\top} &=\sum_{i=n+1}^{m}\sum_{j=1}^{n} \frac{\bu_{i}^{\star\top}\BDelta\bv^{\star}_{j}}{\sigma^{\star}_{j}} \bu^{\star}_{i}\bv_{j}^{\star\top}
\\ 
& \quad+\frac{1}{2}\sum_{1\leq  i\neq j\leq  n}
\frac{\bu_{i}^{\star\top}\BDelta\bv_{j}^{\star}
-\bv_{i}^{\star\top}\BDelta^{\top}\bu_{j}^{\star}}
{\sigma^{\star}_{i}+\sigma^{\star}_{j}} 
\bu_{i}^{\star}\bv_{j}^{\star\top}
+\BR_{\BU}\BV^{\star\top}.
\end{aligned}
\]
Similarly, since $\BU^{\star}\be_{j}=\bu^{\star}_{j}$, we have
\[
\begin{aligned}
\BU^{\star}\BE_{V}^{\top}
&=-\frac{1}{2}\sum_{1\leq  i\neq j\leq  n}
\frac{\bu_{i}^{\star\top}\BDelta\bv_{j}^{\star}
-\bv_{i}^{\star\top}\BDelta^{\top}\bu_{j}^{\star}}
{\sigma^{\star}_{i}+\sigma^{\star}_{j}} 
\bu_{j}^{\star}\bv_{i}^{\star\top}
+\BU^{\star}\BR_{\BV}^{\top} \\
&=\frac{1}{2}\sum_{1\leq  i\neq j\leq  n}
\frac{\bu_{i}^{\star\top}\BDelta\bv_{j}^{\star}
-\bv_{i}^{\star\top}\BDelta^{\top}\bu_{j}^{\star}}
{\sigma^{\star}_{i}+\sigma^{\star}_{j}} 
\bu_{i}^{\star}\bv_{j}^{\star\top}
+\BU^{\star}\BR_{\BV}^{\top},
\end{aligned}
\]
where the second equality exchanges the roles of $i$ and $j$ and uses that the
coefficient changes sign under this exchange, because
$\bv_{i}^{\star\top}\BDelta^{\top}\bu_{j}^{\star}
=\bu_{j}^{\star\top}\BDelta\bv_{i}^{\star}$. Hence the two half-sums combine into the
second term of the claimed expansion. Moreover, since
$\I_{m}-\BU^{\star}\BU^{\star\top}
=\sum_{i=n+1}^{m}\bu^{\star}_{i}\bu^{\star\top}_{i}$ and
$(\BA^{\star\top}\BA^{\star})^{-1/2}
=\BV^{\star}\BSigma^{\star-1}\BV^{\star\top}$,
\[
\sum_{i=n+1}^{m}\sum_{j=1}^{n}
\frac{\bu_{i}^{\star\top}\BDelta\bv^{\star}_{j}}{\sigma^{\star}_{j}} 
\bu^{\star}_{i}\bv_{j}^{\star\top}
=\left(\I_{m}-\BU^{\star}\BU^{\star\top}\right)\BDelta
\left(\BA^{\star\top}\BA^{\star}\right)^{-1/2}.
\]
Therefore the claimed expansion holds with
\[
\BR:=\BR_{\BU}\BV^{\star\top}+\BU^{\star}\BR_{\BV}^{\top}
+\BE_{U}\BE_{V}^{\top}.
\]
It remains to bound the residual. Since $\BU^{\star}$ and $\BV^{\star}$ have
orthonormal columns,
$\left\|\BR_{\BU}\BV^{\star\top}\right\|_F=\left\|\BR_{\BU}\right\|_F$ and
$\left\|\BU^{\star}\BR_{\BV}^{\top}\right\|_F=\left\|\BR_{\BV}\right\|_F$, both controlled
by~\eqref{eq:polar-RUV}. For the cross term, the perturbation bound stated before
Theorem~\ref{thm:svd} gives
\[
\left\|\BE_{U}\right\|\vee\left\|\BE_{V}\right\|
 \leq  \frac{2\sqrt{2} \left\|\BDelta\right\|}{\sigma^{\star}_{\min}-\left\|\BDelta\right\|} \lesssim \SNR^{-1}
\]
using $\SNR\geq 65$. Since $\rank(\BE_{V})\leq  n$, we have $\left\|\BE_{V}\right\|_F\leq \sqrt{n} \left\|\BE_{V}\right\|$. Hence
\[
\left\|\BE_{U}\BE_{V}^{\top}\right\|_F \leq  \left\|\BE_{U}\right\| \left\|\BE_{V}\right\|_F \lesssim \sqrt{n} \SNR^{-2}.
\]
Combining the three bounds gives
\[
\|\BR\|_F \leq  \left\|\BR_{\BU}\right\|_F+\left\|\BR_{\BV}\right\|_F
+\left\|\BE_{U}\BE_{V}^{\top}\right\|_F
 \lesssim \kappa\sqrt{n} \SNR^{-2},
\]
where the cross term is absorbed using $\kappa \geq 1$. This proves part~(i). For part~(ii), the first term vanishes since $m=n$, and all denominators in the second sum equal $2\sigma^{\star}$. The linear term therefore reduces to $\PP(\BA^{\star})\Skew(\PP(\BA^{\star})^{\top}\BDelta)/\sigma^{\star}$, as claimed.
\end{proof}

\subsection{Proof of Theorem~\ref{thm:blockwise}: blockwise perturbation}\label{sec:proof-spectral}

We adapt the leave-one-out argument of~\cite[Section~5.2]{L22b} and~\cite[Section~3.1]{LLS23} to establish Theorem~\ref{thm:blockwise}. In the present model, the eigenvector equation gives the exact decomposition
\begin{equation}\label{eq:Si-linear-id}
\begin{aligned}
\BSeig_i-[\BC\BZ\BQ\BLambda^{-1}]_i = \theta\BZ_i(\BZ^{\top}\BSeig-n\BQ)\BLambda^{-1} +[\BDelta]_{i:}(\BSeig-\BZ\BQ)\BLambda^{-1}.
\end{aligned}
\end{equation}
The first term is quadratic by Procrustes alignment.
For the second term, we apply the block row estimate below first
to the leave-one-out eigenvectors and then to their error after alignment with $\BZ$.

\begin{lemma}[Noise bounds]\label{lem:Delta}
Suppose $2\leq d\leq n$ and $\theta\gtrsim n^{-1}\log n$.
With probability at least $1-O(n^{-2})$,
\begin{equation}\label{eq:Delta-norm}
\|\BDelta\|\lesssim\sqrt{n\theta}(1+\sigma\sqrt{d})
\lesssim n\theta\SNR^{-1}.
\end{equation}
For each $i$ and each $\BM\in\RR^{nd\times d}$ independent of
$(\xi_{ij},\BW_{ij})_{j\neq i}$, with probability at least $1-O(n^{-2})$,
\begin{equation}\label{eq:Delta-M}
\|[\BDelta]_{:i}^{\top}\BM\|=\|[\BDelta\BM]_i\|
\lesssim n\theta\SNR^{-1}\max_{j\neq i}\|\BM_j\|.
\end{equation}
\end{lemma}

\begin{proof}
\noindent{\bf Estimation of $\|\BDelta\|$.}
Multiplying the sampling part of $\BDelta$ in~\eqref{def:delta}
on the left by $\blkdiag(\BZ_1,\cdots,\BZ_n)^{\top}$ and on the right by $\blkdiag(\BZ_1,\cdots,\BZ_n)$ gives the centered adjacency matrix tensored with $\I_d$. The entries above the diagonal of the centered adjacency matrix are independent, have mean zero and variance $\theta(1-\theta)$, and are bounded in absolute value by one. By~\cite[Corollary~3.12 and Remark~3.13]{BvH16},  the norm of the sampling part is bounded by a constant times
\[
\sqrt{(n-1)\theta(1-\theta)}+\sqrt{\log n}\lesssim\sqrt{n\theta}
\]
with probability at least $1-O(n^{-3})$.

By Bernstein's inequality and a union bound, $\max_i N_i\lesssim n\theta$ with probability at least $1-O(n^{-3})$. Conditional on the measurement pattern $\xi_{ij}$, the Gaussian part of $\BDelta$ has independent upper-triangular entries, maximum row variance sum $\sigma^2 d\max_i N_i$, and entrywise standard deviations at most $\sigma$. By~\cite[Corollary~3.9]{BvH16}, its norm is bounded by a constant times $\sigma(\sqrt{d\max_i N_i} +\sqrt{\log(nd)})$ with conditional probability at least $1-O(n^{-3})$. Combining the two estimates and using $\log(nd)\lesssim n\theta d$ gives
\[
\|\BDelta\|\lesssim \sqrt{n\theta(1-\theta)}+\sqrt{\log n}+\sigma\sqrt{n\theta d} \lesssim\sqrt{n\theta}(1+\sigma\sqrt{d}) \lesssim n\theta \SNR^{-1}.
\]

\noindent{\bf Block row estimate $\|[\BDelta\BM]_i\|$.}
By~\eqref{def:delta},
\[
[\BDelta]_{:i}^{\top}\BM
=\sum_{j\neq i}(\xi_{ij}-\theta)\BZ_i\BZ_j^{\top}\BM_j
+\sigma\sum_{j\neq i}\xi_{ij}\BW_{ij}\BM_j.
\]
Conditional on $\BM$, the summands in the first sum are independent and centered, with norms at most $\max_{j\neq i}\|\BM_j\|$ and variance parameter at most $(n-1)\theta(1-\theta)\max_{j\neq i}\|\BM_j\|^2$. Since $d\leq n$, the matrix Bernstein inequality~\cite[Theorem~1.6]{T12} gives
\[
\left\|\sum_{j\neq i}(\xi_{ij}-\theta)\BZ_i\BZ_j^{\top}\BM_j\right\|
\lesssim\big(\sqrt{n\theta(1-\theta)\log n}+\log n\big)
\max_{j\neq i}\|\BM_j\|
\]
with probability at least $1-O(n^{-3})$.

Conditional on $\BM$ and $(\xi_{ij})_{j\neq i}$, the second term has independent Gaussian rows, each with covariance $\sigma^2\sum_{j\neq i}\xi_{ij}\BM_j^{\top}\BM_j \preceq \sigma^2N_i\max_{j\neq i}\|\BM_j\|^2\I_d$. The Gaussian norm bound gives
\[
\left\|\sigma\sum_{j\neq i}\xi_{ij}\BW_{ij}\BM_j\right\|
\lesssim\sigma\sqrt{N_i}(\sqrt{d}+\sqrt{\log n})\max_{j\neq i}\|\BM_j\|
\]
with probability at least $1-O(n^{-3})$. Combining these bounds and using $N_i\lesssim n\theta$ and $\log n\lesssim n\theta$, we obtain
\[
\|[\BDelta\BM]_i\|\lesssim
\sqrt{n\theta}\big(\sqrt{\log n}+\sigma(\sqrt{d}+\sqrt{\log n})\big) \max_{j\neq i}\|\BM_j\|,
\]
which proves~\eqref{eq:Delta-M}.
\end{proof}

\begin{proof}[\bf Proof of Theorem~\ref{thm:blockwise}]
It suffices to estimate the two terms in~\eqref{eq:Si-linear-id}. By Weyl's inequality and~\eqref{eq:Delta-norm}, we have
$\|\BLambda-n\theta\I_d\|\leq\|\BDelta\|\leq n\theta/4$ and
$\|\BLambda^{-1}\|\leq 2/(n\theta)$. Together with~\eqref{eq:Delta-M} for $\BM=\BZ$, this gives~\eqref{eq:blockwise-main}.

\noindent{\bf The first term in~\eqref{eq:Si-linear-id}.}
The Davis--Kahan theorem gives
\[
\|\BSeig-\BZ\BQ\|\lesssim \frac{\|\BDelta\BZ\|}{n\theta-\|\BDelta\|}
\lesssim \sqrt{n}\SNR^{-1},\qquad \BQ=\PP(\BZ^{\top}\BSeig).
\]
Since $\BQ^{\top}\BZ^{\top}\BSeig$ is symmetric positive semidefinite and
$\BSeigt\BSeig=\BZ^{\top}\BZ=n\I_d$,
\[
(\BSeig-\BZ\BQ)^{\top}(\BSeig-\BZ\BQ)
=2(n\I_d-\BQ^{\top}\BZ^{\top}\BSeig)
\]
and thus
\begin{equation}\label{eq:ZSQ}
\|\BZ^{\top}\BSeig-n\BQ\|=\frac{1}{2}\|\BSeig-\BZ\BQ\|^2
\lesssim n\SNR^{-2}, 
\end{equation}
so the first term satisfies
\[
\|\theta\BZ_i(\BZ^{\top}\BSeig-n\BQ)\BLambda^{-1}\|
\leq \frac{2}{n}\|\BZ^{\top}\BSeig-n\BQ\|\lesssim\SNR^{-2}.
\]

\medskip
\noindent\textbf{The second term in~\eqref{eq:Si-linear-id}.}
Since $[\BDelta]_{i:}$ and $\BSeig-\BZ\BQ$ are dependent, we cannot
apply~\eqref{eq:Delta-M} directly to their product. Let $\BDelta^{(i)}$ be
obtained by setting the $i$-th block row and column of $\BDelta$ to zero.
Choose the top $d$ eigenvectors $\BSeigloo$ using only
$\BC^{(i)}=\theta\BZ\BZ^{\top}+\BDelta^{(i)}$, and let
\begin{equation}\label{eq:loo-defs}
\BSeigloot\BSeigloo=n\I_d,\qquad
\BQ^{(i)}=\PP(\BSeigloot\BSeig),\qquad
\BQ_i=\PP(\BZ^{\top}\BSeigloo).
\end{equation}
We decompose
\begin{equation}\label{eq:loo-decomposition}
\begin{aligned}
\BSeig-\BZ\BQ & = (\BSeig-\BSeigloo\BQ^{(i)})  +(\BSeigloo-\BZ\BQ_i)\BQ^{(i)}   +\BZ(\BQ_i\BQ^{(i)}-\BQ).
\end{aligned}
\end{equation}

The first term in~\eqref{eq:loo-decomposition} depends on $[\BDelta]_{i:}$, so we use~\eqref{eq:Delta-norm} to bound its product with this row. For~\eqref{eq:Delta-M}, we use only $\BM=\BZ$, $\BSeigloo$ and $\BSeigloo-\BZ\BQ_i$. Each is independent of $(\xi_{ij},\BW_{ij})_{j\neq i}$ by
construction. A union bound over these three choices for all $i$, together with~\eqref{eq:Delta-norm}, gives a common event of probability at least $1-O(n^{-1})$. We work on this event throughout.

\medskip
\noindent{\bf First term in~\eqref{eq:loo-decomposition}.}
Since $\|\BDelta^{(i)}\|\leq\|\BDelta\|$, the top $d$ eigenvalues of
$\BC^{(i)}$ are separated from the remaining eigenvalues of $\BC$ by at least
$n\theta-2\|\BDelta\|\geq n\theta/2$. The residual form of the Davis--Kahan
theorem, as in the proof of~\cite[Lemma~5.6]{L22b}, gives
\begin{equation}\label{eq:loo-close}
\begin{aligned}
\|\BSeig-\BSeigloo\BQ^{(i)}\|
&\leq\frac{2\sqrt{2}}{n\theta}\|(\BDelta-\BDelta^{(i)})\BSeigloo\|\\
&\leq\frac{2\sqrt{2}}{n\theta}
  \big(\|[\BDelta\BSeigloo]_i\|+\|\BDelta\|\|\BSeigloo_i\|\big)\\
&\lesssim\SNR^{-1}\max_j\|\BSeigloo_j\|.
\end{aligned}
\end{equation}
The second line separates the deleted block row and column. The last line follows from~\eqref{eq:Delta-M} with $\BM=\BSeigloo$ for the row and from~\eqref{eq:Delta-norm} for the column.

To bound $\max_{i,j}\|\BSeigloo_j\|$, we first consider $j=i$.
Let $\BLambda^{(i)}$ be the diagonal matrix of eigenvalues corresponding to $\BSeigloo$. Since the $i$-th block row of $\BDelta^{(i)}$ vanishes, the eigenvector equation gives
\[
\BSeigloo_i\BLambda^{(i)}=\theta\BZ_i\BZ^{\top}\BSeigloo,\qquad
\|\BSeigloo_i\|\leq n\theta\|(\BLambda^{(i)})^{-1}\|\leq 2,
\]
where the last inequality follows from Weyl's bound
$\|\BLambda^{(i)}-n\theta\I_d\|\leq\|\BDelta\| \lesssim n\theta\SNR^{-1}$. Comparing $\BSeigloo_j\BQ^{(i)}$ with $\BSeig_j$ first for arbitrary $i,j$ and then for $i=j$, we obtain
\[
\begin{aligned}
\max_{i,j}\|\BSeigloo_j\|
&\leq\max_j\|\BSeig_j\|+\max_i\|\BSeig-\BSeigloo\BQ^{(i)}\|\\
&\leq\max_i\|\BSeigloo_i\|+2\max_i\|\BSeig-\BSeigloo\BQ^{(i)}\| \\
&\leq 2+C\SNR^{-1}\max_{i,j}\|\BSeigloo_j\|,
\end{aligned}
\]
where the last step uses~\eqref{eq:loo-close}. Since $\SNR$ is sufficiently large, we absorb the last term and obtain $\max_{i,j}\|\BSeigloo_j\|\lesssim 1$. Thus~\eqref{eq:loo-close} and~\eqref{eq:Delta-norm} give
\begin{equation}\label{eq:error_term1}
\begin{aligned}
\max_i\|\BSeig-\BSeigloo\BQ^{(i)}\|&\lesssim\SNR^{-1},\\
\|[\BDelta]_{i:}(\BSeig-\BSeigloo\BQ^{(i)})\|  & \leq\|\BDelta\|\|\BSeig-\BSeigloo\BQ^{(i)}\|
\lesssim n\theta\SNR^{-2}.
\end{aligned}
\end{equation}

\medskip
\noindent{\bf Second term in~\eqref{eq:loo-decomposition}.}
Since right multiplication by $\BQ^{(i)}$ preserves the operator norm, we only need to bound the blocks of $\BSeigloo-\BZ\BQ_i$ to apply~\eqref{eq:Delta-M}. We first bound $\|\BSeig_i-\BZ_i\BQ\|$.
Dividing the $i$-th block equation above by $n\theta$ and using $\BZ^{\top}\BZ=n\I_d$, we obtain
\[
\begin{aligned}
\BSeig_i-\BZ_i\BQ
&=\BSeig_i-\BSeigloo_i\BQ^{(i)}
 +\BSeigloo_i\left(\I_d-\frac{\BLambda^{(i)}}{n\theta}\right)\BQ^{(i)}\\
&\quad+\frac{1}{n}\BZ_i\BZ^{\top}(\BSeigloo\BQ^{(i)}-\BZ\BQ).
\end{aligned}
\]
The first term is bounded by~\eqref{eq:error_term1}. The second has norm at most $2\|\BDelta\|/(n\theta)\lesssim\SNR^{-1}$ by Weyl's inequality
and~\eqref{eq:Delta-norm}. For the last term, since $\|\BZ\|=\sqrt{n}$,
\[
\begin{aligned}
\frac1n\|\BZ^{\top}(\BSeigloo\BQ^{(i)}-\BZ\BQ)\|
&\leq\frac1{\sqrt{n}}\|\BSeigloo\BQ^{(i)}-\BSeig\|
     +\frac1n\|\BZ^{\top}\BSeig-n\BQ\|\\
&\lesssim n^{-1/2}\SNR^{-1}+\SNR^{-2}
\end{aligned}
\]
by~\eqref{eq:error_term1} and~\eqref{eq:ZSQ}. It follows that $\max_i\|\BSeig_i-\BZ_i\BQ\|\lesssim\SNR^{-1}$.

It remains to compare $\BQ_i\BQ^{(i)}$ with $\BQ$.
Applying the Davis--Kahan theorem and the identity in~\eqref{eq:ZSQ} to $\BSeigloo$ gives $\|\BSeigloo-\BZ\BQ_i\|\lesssim\sqrt{n}\SNR^{-1}$ and $\|\BZ^{\top}\BSeigloo-n\BQ_i\|\lesssim n\SNR^{-2}$. Expanding the product gives
\[
\begin{aligned}
\BSeigloot\BSeig-n\BQ_i^{\top}\BQ
&=(\BSeigloo-\BZ\BQ_i)^{\top}(\BSeig-\BZ\BQ)\\
&\quad+(\BZ^{\top}\BSeigloo-n\BQ_i)^{\top}\BQ
      +\BQ_i^{\top}(\BZ^{\top}\BSeig-n\BQ).
\end{aligned}
\]
Each term has operator norm $O(n\SNR^{-2})$. Applying the same identity to $\BSeigloo$ and $\BSeig$ gives
\[
\|\BSeigloot\BSeig-n\BQ^{(i)}\|
=\frac{1}{2}\|\BSeig-\BSeigloo\BQ^{(i)}\|^2\lesssim\SNR^{-2}
\]
by~\eqref{eq:error_term1}. The triangle inequality now yields
\begin{equation}\label{eq:loo-align}
\|\BQ_i\BQ^{(i)}-\BQ\|=\|\BQ^{(i)}-\BQ_i^{\top}\BQ\|\lesssim\SNR^{-2}.
\end{equation}
Taking the $j$-th block in~\eqref{eq:loo-decomposition}, we conclude that
\[
\begin{aligned}
\max_j\|\BSeigloo_j-\BZ_j\BQ_i\|
&\leq\max_j\|\BSeig_j-\BZ_j\BQ\|
 +\|\BSeig-\BSeigloo\BQ^{(i)}\|+\|\BQ_i\BQ^{(i)}-\BQ\|\\
&\lesssim\SNR^{-1}.
\end{aligned}
\]
Applying~\eqref{eq:Delta-M} with $\BM=\BSeigloo-\BZ\BQ_i$ gives
\[
\begin{aligned}
\|[\BDelta]_{i:}(\BSeigloo-\BZ\BQ_i)\BQ^{(i)}\|
&=\|[\BDelta]_{i:}(\BSeigloo-\BZ\BQ_i)\|\\
&\lesssim n\theta\SNR^{-1}\max_{j\neq i}\|\BSeigloo_j-\BZ_j\BQ_i\|
\lesssim n\theta\SNR^{-2}.
\end{aligned}
\]

\medskip
\noindent{\bf Third term in~\eqref{eq:loo-decomposition}.}
By~\eqref{eq:blockwise-main} and~\eqref{eq:loo-align},
\[
\|[\BDelta]_{i:}\BZ(\BQ_i\BQ^{(i)}-\BQ)\|
\leq\|[\BDelta\BZ]_i\|\|\BQ_i\BQ^{(i)}-\BQ\|
\lesssim n\theta\SNR^{-3}.
\]
Combining the three estimates gives
\begin{equation}\label{eq:loo-second}
\max_i\|[\BDelta]_{i:}(\BSeig-\BZ\BQ)\|\lesssim n\theta\SNR^{-2}.
\end{equation}
Substituting~\eqref{eq:ZSQ} and~\eqref{eq:loo-second} into~\eqref{eq:Si-linear-id}
and using $\|\BLambda^{-1}\|\leq 2/(n\theta)$ proves~\eqref{eq:Si-linear}.
\end{proof}

\section{Proof of Theorem~\ref{thm:lr-main}: low-rank matrix sensing}
\label{s:lr-appendix}

\subsection{Proof of Lemma~\ref{lem:lr-retraction}}\label{ss:lr-retraction}
\begin{proof}[\bf Proof of Lemma~\ref{lem:lr-retraction}]
We identify the normal correction term $\BY_{\cal N}(\BY)$ such that $R_{\BX_{\lambda}^{\star}}(\BY) = \BX_{\lambda}^{\star} + \BY + \BY_{\cal N}(\BY) \in \overline{\cal M}.$
We let $\BX_U:=\BU^{\star}\BSigma_{\lambda}^{\star 1/2}$ and $\BX_V:=\BV^{\star}\BSigma_{\lambda}^{\star 1/2}$, so
that $\BX^{\star}_{\lambda}=(\BX_U,\BX_V)$,
$\BX_U^{\top}\BX_U=\BX_V^{\top}\BX_V=\BSigma_{\lambda}^{\star}$. In stacked notation,
$\BX^{\star\top}_{\lambda}\BY=\BX_U^{\top}\BY_{\BU}+\BX_V^{\top}\BY_{\BV}$, which is symmetric because $\BY$ is a horizontal tangent vector to $\overline{\cal M}$ at $\BX_{\lambda}^{\star}.$

\smallskip\noindent\textbf{Step 1: an exact balancedness identity.}
For any fixed symmetric $\BC\in\RR^{k\times k}$ and any horizontal tangent vector $\BY\in {\cal H}_{\BX^{\star}_{\lambda}}$, we set
$\BR_{\BC}:=(\BX_U+\BY_{\BU}+\BX_U\BC, \BX_V+\BY_{\BV}-\BX_V\BC)$. The pair $\BR_{\BC}$ is balanced if and only if
\[
(\BX_U+\BY_{\BU}+\BX_U\BC)^{\top}(\BX_U+\BY_{\BU}+\BX_U\BC) = (\BX_V+\BY_{\BV}-\BX_V\BC)^{\top}(\BX_V+\BY_{\BV}-\BX_V\BC) 
\]
where
\[
\begin{aligned}
& (\BX_U+\BY_{\BU}+\BX_U\BC)^{\top}(\BX_U+\BY_{\BU}+\BX_U\BC) \\
&~=\BSigma_{\lambda}^{\star}+2\Sym(\BX_U^{\top}\BY_{\BU})+\Big(\BSigma_{\lambda}^{\star}\BC+\BC\BSigma_{\lambda}^{\star}\Big) +\BY_{\BU}^{\top}\BY_{\BU}+2\Sym(\BY_{\BU}^{\top}\BX_U\BC)+\BC\BSigma_{\lambda}^{\star}\BC,\\
& (\BX_V+\BY_{\BV}-\BX_V\BC)^{\top}(\BX_V+\BY_{\BV}-\BX_V\BC)  \\
& ~=\BSigma_{\lambda}^{\star}+2\Sym(\BX_V^{\top}\BY_{\BV})-\Big(\BSigma_{\lambda}^{\star}\BC+\BC\BSigma_{\lambda}^{\star}\Big) +\BY_{\BV}^{\top}\BY_{\BV}-2\Sym(\BY_{\BV}^{\top}\BX_V\BC)+\BC\BSigma_{\lambda}^{\star}\BC.
\end{aligned}
\]
Since $\BY$ is a tangent vector to $\overline{\cal M}$ at $\BX^{\star}_{\lambda}$, we know that $\Sym(\BX_U^{\top}\BY_{\BU})=\Sym(\BX_V^{\top}\BY_{\BV})$ and the balancedness equation becomes
\begin{equation}\label{eq:lr-balance-exact}
\BSigma_{\lambda}^{\star}\BC+\BC\BSigma_{\lambda}^{\star}
+\Sym\Big((\BX^{\star\top}_{\lambda}\BY) \BC\Big)
=-\frac{1}{2}\Big(\BY_{\BU}^{\top}\BY_{\BU}-\BY_{\BV}^{\top}\BY_{\BV}\Big).
\end{equation}
by the symmetry of $\BX^{\star\top}_{\lambda}\BY$ and the definition of $\BM(\BY):= 2\BSigma_{\lambda}^{\star} + \BX_{\lambda}^{\star\top}\BY$, we know that $\BC$ must satisfy
\[
\BM (\BY)\BC + \BC\BM(\BY) = -(\BY_{\BU}^{\top}\BY_{\BU}-\BY_{\BV}^{\top}\BY_{\BV}) \Longleftrightarrow \Sym(\BM(\BY)\BC) = \BD(\BY)
\]
which is exactly the Lyapunov equation~\eqref{eq:lr-lyapunov} with $\BD(\BY):=-\frac{1}{2}(\BY_{\BU}^{\top}\BY_{\BU}-\BY_{\BV}^{\top}\BY_{\BV})$.

\smallskip\noindent\textbf{Step 2: solving the Lyapunov equation.}
By Weyl's inequality (Theorem~\ref{thm:w}) and~\eqref{eq:lr-retraction-small}, it holds that
\[
\lambda_{\min}(\BM(\BY)) \geq \lambda_{\min}(2\BSigma_{\lambda}^{\star})
-\left\|\BX^{\star\top}_{\lambda}\BY\right\|
 \geq 2\sigma_{\lambda,\min}^{\star}-\sigma_{\lambda,\min}^{\star} = \sigma_{\lambda,\min}^{\star} > 0.
\]
Since $\BM\succ 0$, the Lyapunov equation has the unique symmetric solution
\[
\BC(\BY)=2\int_{0}^{\infty}e^{-z\BM(\BY)} \BD(\BY) e^{-z\BM(\BY)}\diff z
\]
with $\BC(0) = 0$ and 
\begin{equation}\label{eq:lr-lyap-bound}
\begin{aligned}
& \left\|\BC(\BY)\right\|
\leq 2\left\|\BD\right\|\int_{0}^{\infty}e^{-2z\lambda_{\min}(\BM)}\diff z =\frac{\left\|\BD\right\|}{\lambda_{\min}(\BM)}\leq\frac{\left\|\BD\right\|}{\sigma_{\lambda,\min}^{\star}} \leq \frac{\|\BY\|^2}{2\sigma_{\lambda,\min}^{\star}}, \\
& \|\BC(\BY)\|_F\leq\frac{\|\BD\|_F}{\sigma_{\lambda,\min}^{\star}} \leq \frac{\|\BY\|\|\BY\|_F}{2\sigma_{\lambda,\min}^{\star}}
\end{aligned}
\end{equation}
where $\|e^{-z\BM}\|=e^{-z\lambda_{\min}(\BM)}$, $\BM\succeq \sigma_{\lambda,\min}^{\star}\I_k$, and
\begin{equation}\label{eq:lr-D-bound}
\left\|\BD(\BY)\right\|\leq\frac{\left\|\BY\right\|^{2}}{2},
\qquad
\|\BD(\BY)\|_F\leq\frac{\left\|\BY\right\| \|\BY\|_F}{2}.
\end{equation}
Since $\BX_{\lambda}^{\star\top}\BR_{\BC(\BY)}=\BM(\BY)\succ0$, the stacked matrix $\BR_{\BC(\BY)}$ has full column rank. Its two blocks have the same Gram matrix by Step~1, so both have full column rank. Hence $\BR_{\BC(\BY)}\in\overline{\cal M}$. We also have $\BY_{\cal N}(0) =0$, $ R_{\BX_{\lambda}^{\star}}(0) = \BX_{\lambda}^{\star}$ and
\[
\begin{aligned}
& \BY_{\cal N}(\BY)=
\begin{bmatrix}
\BX_U \\
-\BX_V
\end{bmatrix}
\BC(\BY),~~~
\|\BY_{\cal N}(\BY)\| \leq \frac{\|\BSigma_{\lambda}^{\star 1/2}\|\|\BY\|^2}{\sqrt{2}\sigma_{\lambda,\min}^{\star}},
~~~\|\BY_{\cal N}(\BY)\|_F \leq \frac{\|\BSigma_{\lambda}^{\star 1/2}\|\|\BY\|\|\BY\|_F}{\sqrt{2}\sigma_{\lambda,\min}^{\star}}
\end{aligned}
\]
where $\BY_{\cal N}(\BY)\in{\cal N}_{\BX^{\star}_{\lambda}}$ and $\|[\BX_U^{\top},-\BX_V^{\top}]^{\top}\|=\sqrt{2} \|\BSigma_{\lambda}^{\star 1/2}\|$. This gives the norm bounds for $\BY_{\cal N}(\BY)$ in~\eqref{eq:lr-YN-bound}. 

\smallskip\noindent\textbf{Step 3: Fr\'{e}chet derivatives of $\BC(\BY)$ and $\BY_{\cal N}(\BY)$.}
The solution $\BC(\BY)$ depends smoothly on $\BY$ since the Lyapunov operator is invertible whenever $\BM(\BY)\succ 0$. For any horizontal $\BY$ satisfying~\eqref{eq:lr-retraction-small}, we have $\BM(t\BY)=2\BSigma_{\lambda}^{\star}+t \BX^{\star\top}_{\lambda}\BY$ and
$\BD(t\BY)=t^{2}\BD(\BY)$. Thus~\eqref{eq:lr-lyap-bound} gives
\[
\left\|\BC(t\BY)\right\|\leq \frac{t^{2}\left\|\BY\right\|^{2}}{2\sigma_{\lambda,\min}^{\star}},~~\forall | t|\leq 1
\]
because $\lambda_{\min}(\BM(t\BY)) \geq 2\sigma_{\lambda,\min}^{\star} - |t|\|\BX_{\lambda}^{\star\top}\BY\|  \geq \sigma_{\lambda,\min}^{\star},~\forall |t|\leq 1.$ Then we note that
\[
{\rm D}\BC(0)[\BY] = \lim_{t\rightarrow 0} \frac{1}{t}(\BC(t\BY) - \BC(0)) = 0
\]
where $\BC(0) = 0$ and also
\[
\|{\rm D}\BC(0)[\BY]\| = \left\|  \lim_{t\rightarrow 0}\frac{1}{t}\BC(t\BY)\right\| \leq \lim_{t\rightarrow 0} \frac{|t|\left\|\BY\right\|^{2}}{2\sigma_{\lambda,\min}^{\star}} = 0.
\]
This immediately implies ${\rm D}\BY_{\cal N}(0)[\BY] = 0$.

Next, we consider 
\[
{\rm D}^2\BC(0)[\BY,\BZ] = \frac{\pa^2}{\pa s\pa t} \BC(t\BY+s\BZ) \Big|_{s=t=0}.
\]
For $t$ and $s$ sufficiently small, it holds that
\begin{align*}
&  \Sym(\BM(t\BY+s\BZ) \BC(t\BY+s\BZ)) = \BD(t\BY+s\BZ) \\
& \qquad = -\frac{1}{2}( (t\BY_{\BU}+s\BZ_U)^{\top}(t\BY_{\BU}+s\BZ_U)  -  (t\BY_{\BV}+s\BZ_V)^{\top}(t\BY_{\BV}+s\BZ_V) ).
\end{align*}
Taking the mixed partial derivative with respect to $s$ and $t$ and evaluating it at $s=t=0$, we have
\[
\Sym( \BM(0) {\rm D}^2\BC(0)[\BY,\BZ] ) = - \frac{1}{2} \left( \BZ_U^{\top}\BY_{\BU} + \BY_{\BU}^{\top}\BZ_U - \BZ_V^{\top}\BY_{\BV} - \BY_{\BV}^{\top}\BZ_V\right)
\]
where ${\rm D}\BC(0)[\BY] = 0$ and ${\rm D}^2\BM(0)[\BY,\BZ] = 0.$
Therefore, ${\rm D}^2\BC(0)[\BY,\BZ]$ is the unique solution $\BK$ of the Lyapunov equation 
\[
\BSigma_{\lambda}^{\star}\BK + \BK \BSigma_{\lambda}^{\star} = -\frac{1}{2}\left( \BZ_U^{\top}\BY_{\BU} + \BY_{\BU}^{\top}\BZ_U - \BZ_V^{\top}\BY_{\BV} - \BY_{\BV}^{\top}\BZ_V\right).
\]
Thus
\[
{\rm D}^2 \BY_{\cal N}(0)[\BY,\BZ] = 
\begin{bmatrix}
\BX_U \\
-\BX_V
\end{bmatrix} {\rm D}^2 \BC(0)[\BY,\BZ]\in {\cal N}_{\BX_{\lambda}^{\star}}.
\]

Hence we have
\[
R_{\BX^{\star}_{\lambda}}(\BY) = \BX^{\star}_{\lambda} + \BY + 
\begin{bmatrix}
\BU^{\star}\BSigma_{\lambda}^{\star 1/2}\BC(\BY) \\
- \BV^{\star}\BSigma_{\lambda}^{\star 1/2}\BC(\BY) 
\end{bmatrix},~~~\|\BX_{\lambda}^{\star\top}\BY\| \leq \sigma_{\lambda,\min}^{\star},~\BY\in {\cal H}_{\BX_{\lambda}^{\star}}
\]
which proves~\eqref{eq:lr-retraction}.
Since the acceleration at the origin is normal, $R_{\BX^{\star}_{\lambda}}$ induces a second-order retraction on the quotient. The bound on $\BC(\BY)$ gives
\[
\| R_{\BX^{\star}_{\lambda}}(\BY) - (\BX^{\star}_{\lambda} + \BY) \| \leq \frac{\|\BSigma_{\lambda}^{\star 1/2}\|\|\BY\|^2}{\sqrt{2}\sigma_{\lambda,\min}^{\star}},~~~\| R_{\BX^{\star}_{\lambda}}(\BY) - (\BX^{\star}_{\lambda} + \BY) \|_F \leq \frac{\|\BSigma_{\lambda}^{\star 1/2}\|\|\BY\|\|\BY\|_F }{\sqrt{2}\sigma_{\lambda,\min}^{\star}}.
\]


\smallskip\noindent\textbf{Step 4: the inverse property.}
For any balanced pair $\widehat{\BX}$, let $\widehat{\BQ}=\PP(\widehat{\BX}^{\top}\BX^{\star}_{\lambda})$ be any orthogonal Procrustes factor.
The first-order optimality condition for $\widehat{\BQ}$ gives
\[
\Skew\Big(\BX_{\lambda}^{\star\top}(\widehat{\BX}\widehat{\BQ}-\BX_{\lambda}^{\star})\Big)=0,\qquad \widehat{\BX}\widehat{\BQ}-\BX_{\lambda}^{\star}\perp {\cal V}_{\BX_{\lambda}^{\star}}.
\]
Thus the aligned error has no vertical component and admits the decomposition
\[
\widehat{\BX}\widehat{\BQ}-\BX_{\lambda}^{\star}
=\widehat{\BY}+(\BX_U\widehat{\BC},-\BX_V\widehat{\BC}),
\qquad \widehat{\BY}=\PP_{{\cal H}_{\BX_{\lambda}^{\star}}}(\widehat{\BX}\widehat{\BQ}-\BX_{\lambda}^{\star}),
\]
where $\widehat{\BC}$ is symmetric. Since $\widehat{\BX}\widehat{\BQ}$ is balanced, Step~1 shows that $\widehat{\BC}$ solves~\eqref{eq:lr-lyapunov} at $\BY=\widehat{\BY}$. If $\|\BX_{\lambda}^{\star\top}\widehat{\BY}\|\leq \sigma_{\lambda,\min}^{\star}$, uniqueness in Step~2 gives $\widehat{\BC}=\BC(\widehat{\BY})$. Hence $R_{\BX^{\star}_{\lambda}}(\widehat{\BY})=\widehat{\BX}\widehat{\BQ}$, which proves~\eqref{eq:lr-retraction-inverse}.
\end{proof}

\subsection{Proof of Lemma~\ref{lem:lr-grad-hess}}\label{ss:lr-grad-hess}
\begin{proof}[\bf Proof of Lemma~\ref{lem:lr-grad-hess}]
Differentiating~\eqref{eq:lr-obj} gives the Euclidean gradient
\[
\nabla f(\BX)=\Big(\A^* \Big(\A(\BU\BV^{\top}-\BZ^{\star})-\beps\Big)\BV+\lambda\BU,
\left[\A^* \Big(\A(\BU\BV^{\top}-\BZ^{\star})-\beps\Big)\right]^{\top}\BU+\lambda\BV\Big).
\]
One can verify the horizontal condition~\eqref{eq:lr-Hspace} directly: for any $\BX=(\BU,\BV)\in\overline{\cal M}$, it holds that
\begin{align*}
\BU^{\top}\nabla_U f(\BX) & =\BU^{\top}\A^* \Big(\A(\BU\BV^{\top}-\BZ^{\star})-\beps\Big)\BV+\lambda\BU^{\top}\BU, \\
\BV^{\top}\nabla_V f(\BX) & = \Big(\BU^{\top}\A^* \Big(\A(\BU\BV^{\top}-\BZ^{\star})-\beps\Big)\BV\Big)^{ \top}+\lambda\BV^{\top}\BV.
\end{align*}
Hence
\[
\Skew\Big(\BU^{\top}\nabla_U f(\BX)\Big)+\Skew\Big(\BV^{\top}\nabla_V f(\BX)\Big)=0,~~
\Sym\Big(\BU^{\top}\nabla_U f(\BX)\Big)=\Sym\Big(\BV^{\top}\nabla_V f(\BX)\Big).
\]
Thus $\nabla f(\BX)\in{\cal H}_{\BX}$, and the Riemannian gradient is the Euclidean gradient itself. At the population global minimizer $\BX^{\star}_{\lambda}=\Big(\BU^{\star}\BSigma_{\lambda}^{\star 1/2}, \BV^{\star}\BSigma_{\lambda}^{\star 1/2}\Big)$, we have
\begin{align*}
\nabla_U f(\BX^{\star}_{\lambda})&=\left[\A^*\A\left( \BZ_{\lambda}^{\star} - \BZ^{\star}\right)-\A^*(\beps)
\right]
\BV^{\star} \BSigma_{\lambda}^{\star 1/2}+\lambda \BU^{\star} \BSigma_{\lambda}^{\star 1/2}\\
& = \left[
\A^*\A\left( \BZ_{\lambda}^{\star} - \BZ^{\star}\right) - \A^*(\beps)-(\BZ_{\lambda}^{\star} - \BZ^{\star})
\right]
\BV^{\star} \BSigma_{\lambda}^{\star 1/2} \\
& = -  \left[\lambda\left(
\A^*\A\left( \BU^{\star}\BV^{\star\top}\right)- \BU^{\star}\BV^{\star\top}\right) + \A^*(\beps) \right]
\BV^{\star} \BSigma_{\lambda}^{\star 1/2}\\
&= \BPhi_{\lambda} \BV^{\star}\BSigma_{\lambda}^{\star 1/2}
\end{align*}
where $\BPhi_{\lambda}=\A^*\A(\BZ^{\star}_{\lambda}-\BZ^{\star})-(\BZ^{\star}_{\lambda}-\BZ^{\star})-\A^*(\beps)$ and the second step uses
\[ (\BZ_{\lambda}^{\star} - \BZ^{\star})\BV^{\star} \BSigma_{\lambda}^{\star 1/2}+\lambda \BU^{\star} \BSigma_{\lambda}^{\star 1/2}
= -\lambda\BU^{\star}\BV^{\star\top}\BV^{\star}\BSigma_{\lambda}^{\star 1/2}+\lambda \BU^{\star} \BSigma_{\lambda}^{\star 1/2}=0 .
\]
Similarly, we have
$\nabla_V f(\BX^{\star}_{\lambda})
= \BPhi_{\lambda}^{\top} \BU^{\star} \BSigma_{\lambda}^{\star 1/2}.$

For any direction $\BY=(\BY_{\BU},\BY_{\BV})\in\RR^{m\times k}\oplus\RR^{n\times k}$, differentiating~\eqref{eq:lr-rgrad} once more shows that the Hessian operator of $f$ at $\BX^{\star}_{\lambda}$ is given by
\begin{align*}
& \nabla^{2} f(\BX^{\star}_{\lambda})[\BY] \\
& =\Big( \A^*\A(\BY_{\BU} \BSigma_{\lambda}^{\star 1/2}\BV^{\star\top} + \BU^{\star} \BSigma_{\lambda}^{\star 1/2}\BY_{\BV}^{\top})\BV^{\star} \BSigma_{\lambda}^{\star 1/2} +\left( \A^*\A\left( \BZ_{\lambda}^{\star} - \BZ^{\star}\right) -\A^*(\beps)\right) \BY_{\BV}+\lambda\BY_{\BU}, \\
& ~~\left[\A^*\A(\BY_{\BU} \BSigma_{\lambda}^{\star 1/2}\BV^{\star\top} + \BU^{\star} \BSigma_{\lambda}^{\star 1/2}\BY_{\BV}^{\top})\right]^{\top} \BU^{\star} \BSigma_{\lambda}^{\star 1/2}  +\left[ \A^*\A \left( \BZ_{\lambda}^{\star} - \BZ^{\star}\right)-\A^*(\beps) \right]^{\top}\BY_{\BU}+\lambda\BY_{\BV}\Big).
\end{align*}
Since $\BPhi_{\lambda}=\A^*\A(\BZ^{\star}_{\lambda}-\BZ^{\star})-(\BZ^{\star}_{\lambda}-\BZ^{\star})-\A^*(\beps)$, the noise factor satisfies $\A^*\A(\BZ^{\star}_{\lambda}-\BZ^{\star})-\A^*(\beps)=\BPhi_{\lambda}+\BZ^{\star}_{\lambda}-\BZ^{\star}$, which gives the form of the Hessian displayed in Lemma~\ref{lem:lr-grad-hess}.

The corresponding quadratic form is given by
\begin{align*}
& \lag
\BY, \nabla^{2} f(\BX^{\star}_{\lambda})[\BY]
\rag \\
&=
\|\A(\BY_{\BU} \BSigma_{\lambda}^{\star 1/2}\BV^{\star\top} + \BU^{\star} \BSigma_{\lambda}^{\star 1/2}\BY_{\BV}^{\top})\|_F^2 +
2\lag
\A^*\A\left( \BZ_{\lambda}^{\star} - \BZ^{\star}\right)-\A^*(\beps),
\BY_{\BU}\BY_{\BV}^{\top}
\rag\\
&\quad+ \lambda\left(\|\BY_{\BU}\|_F^2+\|\BY_{\BV}\|_F^2\right).
\end{align*}

In particular, if $\A^*\A = {\rm Id}$ and $\beps = 0$, then the Hessian of the population objective $f^{\star}$ at $\BX^{\star}_{\lambda}$ is given by
\begin{equation}\label{eq:hessfstar}
\begin{aligned}
& \nabla^{2} f^{\star}(\BX^{\star}_{\lambda})[\BY] \\
& = \Big( (\BY_{\BU} \BSigma_{\lambda}^{\star 1/2}\BV^{\star\top} + \BU^{\star} \BSigma_{\lambda}^{\star 1/2}\BY_{\BV}^{\top})\BV^{\star} \BSigma_{\lambda}^{\star 1/2}  + \left(\BZ_{\lambda}^{\star} - \BZ^{\star}\right) \BY_{\BV}+\lambda\BY_{\BU}, \\
&~~~~~~\left[\BY_{\BU} \BSigma_{\lambda}^{\star 1/2}\BV^{\star\top} + \BU^{\star} \BSigma_{\lambda}^{\star 1/2}\BY_{\BV}^{\top}\right]^{\top} \BU^{\star} \BSigma_{\lambda}^{\star 1/2}  +\left[ \BZ_{\lambda}^{\star} - \BZ^{\star} \right]^{\top}\BY_{\BU}+\lambda\BY_{\BV} \Big).
\end{aligned}
\end{equation}

Its corresponding quadratic form is given by
\begin{align*}
& \lag
\BY, \nabla^{2} f^{\star}(\BX^{\star}_{\lambda})[\BY]
\rag \\
&=
\|\BY_{\BU} \BSigma_{\lambda}^{\star 1/2}\BV^{\star\top} + \BU^{\star} \BSigma_{\lambda}^{\star 1/2}\BY_{\BV}^{\top}\|_F^2 +
2\lag \BZ_{\lambda}^{\star} - \BZ^{\star},\BY_{\BU}\BY_{\BV}^{\top}
\rag + \lambda\left(\|\BY_{\BU}\|_F^2+\|\BY_{\BV}\|_F^2\right)\\
&=
\|\BY_{\BU} \BSigma_{\lambda}^{\star 1/2}\BV^{\star\top} + \BU^{\star} \BSigma_{\lambda}^{\star 1/2}\BY_{\BV}^{\top}\|_F^2 - 
2\lambda \lag \BU^{\star}\BV^{\star\top},\BY_{\BU}\BY_{\BV}^{\top}
\rag + \lambda\left(\|\BY_{\BU}\|_F^2+\|\BY_{\BV}\|_F^2\right).
\end{align*}
The empirical Hessian admits the signal--noise decomposition
\[
\nabla^{2} f(\BX^{\star}_{\lambda})=\nabla^{2} f^{\star}(\BX^{\star}_{\lambda})+\nabla^{2} f^{\BDelta}(\BX^{\star}_{\lambda}),
\]
where $\nabla^{2}f^{\BDelta}(\BX^{\star}_{\lambda})$ is given by
\begin{align*}
	\nabla^{2} f^{\BDelta}(\BX^{\star}_{\lambda})[\BY]
	& = \nabla^{2} f(\BX^{\star}_{\lambda})[\BY] - \nabla^{2} f^{\star}(\BX^{\star}_{\lambda})[\BY] \\
	& = \Big( (\A^*\A - {\rm Id})(\BY_{\BU} \BSigma_{\lambda}^{\star 1/2}\BV^{\star\top} + \BU^{\star} \BSigma_{\lambda}^{\star 1/2}\BY_{\BV}^{\top})\BV^{\star} \BSigma_{\lambda}^{\star 1/2} + \BPhi_{\lambda}\BY_{\BV}, \\
	& \qquad\quad \left[(\A^*\A - {\rm Id})(\BY_{\BU} \BSigma_{\lambda}^{\star 1/2}\BV^{\star\top} + \BU^{\star} \BSigma_{\lambda}^{\star 1/2}\BY_{\BV}^{\top})\right]^{\top} \BU^{\star} \BSigma_{\lambda}^{\star 1/2} + \BPhi_{\lambda}^{\top}\BY_{\BU} \Big),
\end{align*}
where $\BPhi_{\lambda} = \A^*\A(\BZ^{\star}_{\lambda} - \BZ^{\star}) - (\BZ^{\star}_{\lambda} - \BZ^{\star}) - \A^*(\beps)$. The quadratic form is
\begin{align*}
& \lag\BY,\nabla^{2}f^{\BDelta}(\BX^{\star}_{\lambda})[\BY]\rag \\
&=\|\A(\BY_{\BU} \BSigma_{\lambda}^{\star 1/2}\BV^{\star\top} + \BU^{\star} \BSigma_{\lambda}^{\star 1/2}\BY_{\BV}^{\top})\|_F^2-\|\BY_{\BU} \BSigma_{\lambda}^{\star 1/2}\BV^{\star\top} + \BU^{\star} \BSigma_{\lambda}^{\star 1/2}\BY_{\BV}^{\top}\|_F^2+2\lag\BPhi_{\lambda},\BY_{\BU}\BY_{\BV}^{\top}\rag.
\end{align*}

Finally, we argue that the Riemannian Hessian $\Hess f(\BX)$ is the restriction of the bilinear form of $\nabla^2 f(\BX)$ to ${\cal H}_{\BX}.$ The construction in Lemma~\ref{lem:lr-retraction} applies at any balanced full-rank pair $\BX=(\BU,\BV)$, with $\BSigma_{\lambda}^{\star}$ replaced by $\BU^{\top}\BU=\BV^{\top}\BV$. Note that
\[
g(\BY) = f(R_{\BX}(\BY)) = f(\BX+ \BY + \BY_{\cal N}(\BY))
\]
for $\BY\in {\cal H}_{\BX}.$ Then for any $\BZ\in {\cal H}_{\BX}$, it holds that
\begin{align*}
{\rm D} g(\BY)[\BZ] &  = \frac{\diff }{\diff t} f(\BX+ (\BY + t\BZ) + \BY_{\cal N}(\BY + t\BZ)) \Big|_{t=0}\\
& = \lag \nabla f(\BX+ \BY + \BY_{\cal N}(\BY)), \BZ + {\rm D}\BY_{\cal N}(\BY)[\BZ]\rag = \lag \nabla f(R_{\BX}(\BY)), \BZ + {\rm D}\BY_{\cal N}(\BY)[\BZ]\rag.
\end{align*}
Thus ${\rm D} g(0)[\BZ] = \lag \nabla f(\BX), \BZ\rag$ since ${\rm D} \BY_{\cal N}(0)[\BZ] = 0$ for any $\BZ\in {\cal H}_{\BX}$, as shown in~\eqref{eq:lr-YN-bound} in Lemma~\ref{lem:lr-retraction}. For the Hessian, it holds that
\begin{align*}
\lag \BY, \Hess f(\BX)[\BZ]\rag
& = {\rm D}^2g(0)[\BY,\BZ]  = \frac{\diff }{\diff t} {\rm D}g(t\BY) [\BZ] \Big|_{t=0}  \\
& = \lim_{t\rightarrow 0} \frac{1}{t}\lag \nabla f(R_{\BX}(t\BY)) - \nabla f(\BX), \BZ \rag + \lim_{t\rightarrow 0} \frac{1}{t} \lag \nabla f(R_{\BX}(t\BY)), {\rm D}\BY_{\cal N}(t\BY)[\BZ]  \rag \\
& = \lag \nabla^2 f(\BX)[\BY], \BZ\rag + \lag \nabla f(\BX), {\rm D}^2 \BY_{\cal N}(0)[\BY, \BZ] \rag = \lag \nabla^2 f(\BX)[\BY], \BZ\rag
\end{align*}
where we used $\nabla f(\BX)\in {\cal H}_{\BX}$ and the fact that ${\rm D}^2 \BY_{\cal N}(0)[\BY,\BZ] \in {\cal N}_{\BX}$ by Lemma~\ref{lem:lr-retraction}. Therefore, we have
\[
\Hess f(\BX)[\BZ] = \PP_{{\cal H}_{\BX}}\Big(\nabla^2 f(\BX)[\BZ]\Big),\qquad \forall \BZ\in {\cal H}_{\BX}.
\]
\end{proof}

\subsection{Proof of Lemma~\ref{lem:lr-hess-eigen}}\label{ss:lr-hess-eigen}
\begin{proof}[\bf Proof of Lemma~\ref{lem:lr-hess-eigen}]
The population Hessian $\nabla^{2}f^{\star}(\BX^{\star}_{\lambda})$ in~\eqref{eq:hessfstar} admits the following eigen-decomposition. 

\begin{enumerate}

\item For perpendicular directions, we have
\[
\begin{aligned}
\BY& = (\bvarphi \be_i^{\top},0), \qquad \BU^{\star\top}\bvarphi=0,~~~~{\rm dimension} = (m-k)k, \\
\BY& =  (0,\bpsi\be_i^{\top}), \qquad \BV^{\star\top}\bpsi=0,~~~~{\rm dimension} = (n-k)k,
\end{aligned}
\]
and the eigenvalue is $\sigma_i^{\star}$ for $1\leq i\leq k$. We verify this for $\BY=(\bvarphi\be_i^{\top},0)$ with $\BU^{\star\top}\bvarphi=0$; the computation for $\BY=(0,\bpsi\be_i^{\top})$ is identical. Substituting $\BY$ into~\eqref{eq:hessfstar}, we have
\begin{align*}
 \nabla^{2} f^{\star}(\BX^{\star}_{\lambda})[\BY] & = \Big( \bvarphi \be_i^{\top} \BSigma_{\lambda}^{\star} +\lambda \bvarphi \be_i^{\top} , \left[\bvarphi \be_i^{\top} \BSigma_{\lambda}^{\star 1/2}\BV^{\star\top} \right]^{\top} \BU^{\star} \BSigma_{\lambda}^{\star 1/2}  +\left[ \BZ_{\lambda}^{\star} - \BZ^{\star} \right]^{\top}\bvarphi \be_i^{\top} \Big) \\
& = ( (\sigma_{i}^{\star} - \lambda + \lambda) \bvarphi \be_i^{\top}, 0  ) = \sigma_i^{\star}\BY.
\end{align*}
The dimension is $(m+n-2k)k$ in total.

\item For symmetric horizontal directions, take, for $i\leq j$,
\[
\BY=\left( \BU^{\star} \BSigma_{\lambda}^{\star -1/2}(\be_i\be_j^{\top}+\be_j\be_i^{\top}),~
\BV^{\star} \BSigma_{\lambda}^{\star -1/2}(\be_i\be_j^{\top}+\be_j\be_i^{\top})
\right).
\]
We verify that $\BY$ is an eigenvector with eigenvalue $\sigma_i^{\star}+\sigma_j^{\star}-2\lambda$:
\begin{align*}
 \left(\nabla^{2} f^{\star}(\BX^{\star}_{\lambda})[\BY]\right)_{U} & = \BU^{\star}\BSigma_{\lambda}^{\star -1/2} \left(  (\be_i\be_j^{\top}+\be_j\be_i^{\top}) \BSigma_{\lambda}^{\star} + \BSigma_{\lambda}^{\star} (\be_i\be_j^{\top}+\be_j\be_i^{\top}) \right) \\
& = \BU^{\star}\BSigma_{\lambda}^{\star -1/2} ( \sigma_{\lambda,j}^{\star}\be_i\be_j^{\top} +\sigma_{\lambda,i}^{\star} \be_j\be_i^{\top} + \sigma_{\lambda,i}^{\star}\be_i\be_j^{\top} + \sigma_{\lambda,j}^{\star}\be_j\be_i^{\top} )  \\
& = (\sigma_{\lambda,i}^{\star}+\sigma_{\lambda,j}^{\star}) \BU^{\star}\BSigma_{\lambda}^{\star -1/2}  (\be_i\be_j^{\top}+\be_j\be_i^{\top}),
\end{align*}
where $\sigma_{\lambda,i}^{\star}+\sigma_{\lambda,j}^{\star}=\sigma_i^{\star}+\sigma_j^{\star}-2\lambda$ and $(\BZ_{\lambda}^{\star} - \BZ^{\star})\BY_{\BV} + \lambda\BY_{\BU} = 0$. The computation for the $V$-block is identical. The dimension equals $k(k+1)/2$.

\item For skew horizontal directions, take, for $i<j$,
\[
\BY = \left( \BU^{\star} \BSigma_{\lambda}^{\star -1/2}(\be_i \be_j^{\top}-\be_j \be_i^{\top}),~-\BV^{\star} \BSigma_{\lambda}^{\star -1/2}(\be_i \be_j^{\top}-\be_j \be_i^{\top})
\right).
\]
We verify that $\BY$ is an eigenvector with eigenvalue $\sigma_i^{\star}+\sigma_j^{\star}$:
\begin{align*}
 \left(\nabla^{2} f^{\star}(\BX^{\star}_{\lambda})[\BY]\right)_{U}
& = \BU^{\star}\BSigma_{\lambda}^{\star -1/2} ((\be_i \be_j^{\top}-\be_j \be_i^{\top})\BSigma^{\star}_{\lambda} + \BSigma^{\star}_{\lambda}(\be_i \be_j^{\top}-\be_j \be_i^{\top})) + 2\lambda\BY_{\BU} \\
& = \BU^{\star}\BSigma_{\lambda}^{\star -1/2} (\sigma_{\lambda,j}^{\star}\be_i \be_j^{\top}- \sigma_{\lambda,i}^{\star} \be_j \be_i^{\top} + \sigma_{\lambda,i}^{\star} \be_i \be_j^{\top}-\sigma_{\lambda,j}^{\star} \be_j \be_i^{\top}) + 2\lambda\BY_{\BU}  \\
& = (\sigma_{\lambda,i}^{\star}+\sigma_{\lambda,j}^{\star})  \BU^{\star}\BSigma_{\lambda}^{\star -1/2} (\be_i\be_j^{\top} - \be_j\be_i^{\top}) + 2\lambda\BY_{\BU} = (\sigma_i^{\star}+\sigma_j^{\star})\BY_{\BU},
\end{align*}
where
\[
(\BZ_{\lambda}^{\star} - \BZ^{\star})\BY_{\BV} + \lambda\BY_{\BU}  = 2\lambda \BU^{\star}\BSigma^{\star -1/2}_{\lambda}(\be_i\be_j^{\top} - \be_j\be_i^{\top}) = 2\lambda \BY_{\BU}.
\]
The computation for the $V$-block is identical up to a sign. The dimension equals $k(k-1)/2$.

\item For the vertical and normal directions with $\BOmega\in\mathfrak{so}(k)$ and $\BC=\BC^{\top}$, respectively,
\[
\BY = \Big( \BU^{\star} \BSigma_{\lambda}^{\star 1/2}\BOmega, \BV^{\star} \BSigma_{\lambda}^{\star 1/2}\BOmega \Big),
\qquad
\BY = \Big( \BU^{\star} \BSigma_{\lambda}^{\star 1/2}\BC, -\BV^{\star} \BSigma_{\lambda}^{\star 1/2}\BC \Big),
\]
the skewness of $\BOmega$ and the symmetry of $\BC$ give
\[
\BY_{\BU}\BSigma_{\lambda}^{\star 1/2}\BV^{\star\top}+\BU^{\star}\BSigma_{\lambda}^{\star 1/2}\BY_{\BV}^{\top}=0.
\]
Thus
\[
\nabla^{2} f^{\star}(\BX^{\star}_{\lambda})[\BY]
=\Big((\BZ^{\star}_{\lambda}-\BZ^{\star})\BY_{\BV}+\lambda\BY_{\BU}, (\BZ^{\star}_{\lambda}-\BZ^{\star})^{\top}\BY_{\BU}+\lambda\BY_{\BV}\Big).
\]
Substituting $\BZ^{\star}_{\lambda}-\BZ^{\star}=-\lambda\BU^{\star}\BV^{\star\top}$ gives $(\BZ^{\star}_{\lambda}-\BZ^{\star})\BY_{\BV}=-\lambda\BY_{\BU}$ in the vertical case and $(\BZ^{\star}_{\lambda}-\BZ^{\star})\BY_{\BV}=\lambda\BY_{\BU}$ in the normal case (and symmetrically for the $V$-blocks), so the eigenvalues are $0$ and $2\lambda$, with dimensions $k(k-1)/2$ and $k(k+1)/2$, respectively.

\end{enumerate}

The families in items~1--3 span ${\cal H}_{\BX^{\star}_{\lambda}}$, of total dimension $(m+n)k - k^{2}$. Together with the vertical and normal families of item~4, the total dimension is $(m+n)k$, which matches that of the ambient space.
The normalized eigenvectors in Table~\ref{tab:lr-hess-eig} follow by rescaling the directions verified above. In particular, on ${\cal H}_{\BX_{\lambda}^{\star}}$, the smallest eigenvalue of the Hessian $\Hess f^{\star}(\BX_{\lambda}^{\star})$ is bounded below by
\[
\mu_{\min}^{\star} = \min \{ 2(\sigma_{\min}^{\star} - \lambda), \sigma_{\min}^{\star}  \}.
\]
This bound is attained if $m>k$. If $m=n=k$, the perpendicular directions are absent and the smallest eigenvalue is $2(\sigma_{\min}^{\star}-\lambda)$.

Next, we control the operator norm of the noise part of the Hessian:
\begin{align*}
&\|\nabla^{2}f^{\BDelta}(\BX^{\star}_{\lambda})\| \\
&= \sup_{\|\BY\|_F=1}\Big|\lag(\A^*\A-{\rm Id})(\BY_{\BU} \BSigma_{\lambda}^{\star 1/2}\BV^{\star\top}+\BU^{\star}\BSigma_{\lambda}^{\star 1/2}\BY_{\BV}^{\top}), \BY_{\BU} \BSigma_{\lambda}^{\star 1/2}\BV^{\star\top}+\BU^{\star}\BSigma_{\lambda}^{\star 1/2}\BY_{\BV}^{\top}\rag \\
& \qquad +2\lag\BPhi_{\lambda}, \BY_{\BU}\BY_{\BV}^{\top}\rag\Big| \\
&\leq \sup_{\|\BY\|_F=1}\left[ \delta_{2k} \left\|\BY_{\BU} \BSigma_{\lambda}^{\star 1/2}\BV^{\star\top}+\BU^{\star}\BSigma_{\lambda}^{\star 1/2}\BY_{\BV}^{\top}\right\|_F^2
+2\|\BPhi_{\lambda}\| \|\BY_{\BU}\BY_{\BV}^{\top}\|_* \right] \\
&\leq \sup_{\|\BY\|_F=1}\left[ 2\delta_{2k}\Big(\|\BY_{\BU}\BSigma_{\lambda}^{\star 1/2}\|_F^2+\|\BSigma_{\lambda}^{\star 1/2}\BY_{\BV}^{\top}\|_F^2\Big)
+\|\BPhi_{\lambda}\|\Big(\|\BY_{\BU}\|_F^2+\|\BY_{\BV}\|_F^2\Big) \right] \\
&\leq \sup_{\|\BY\|_F=1}\Big(2\delta_{2k}\|\BSigma_{\lambda}^{\star}\|+\|\BPhi_{\lambda}\|\Big)\Big(\|\BY_{\BU}\|_F^2+\|\BY_{\BV}\|_F^2\Big) \\
&= 2\delta_{2k}\|\BSigma_{\lambda}^{\star}\|+\|\BPhi_{\lambda}\|, 
\end{align*}
where $\BY_{\BU} \BSigma_{\lambda}^{\star 1/2}\BV^{\star\top}+\BU^{\star}\BSigma_{\lambda}^{\star 1/2}\BY_{\BV}^{\top}$ has rank at most $2k$.
By Weyl's inequality, it holds that
\begin{align*}
\lambda_{\min}(\Hess f(\BX^{\star}_{\lambda})) &\geq \lambda_{\min}(\Hess f^{\star}(\BX^{\star}_{\lambda})) - \|\nabla^{2}f^{\BDelta}(\BX^{\star}_{\lambda})\| \\
& \geq \mu^{\star}_{\min} - (2\delta_{2k}\|\BSigma_{\lambda}^{\star}\|+\|\BPhi_{\lambda}\|)  = \mu_{\min}^{\star} (1 - (\SNR^{-1}+2\kappa \delta_{2k})).
\end{align*}
\end{proof}

\subsection{Proof of Lemma~\ref{lem:lr-newton-step}}\label{ss:lr-newton-step}
\begin{proof}[\bf Proof of Lemma~\ref{lem:lr-newton-step}]
\textbf{Derivation of~\eqref{eq:lr-pop-newton}.}
We compute the population Newton step
\[
\BY^{\star} = - \Hess f^{\star}(\BX^{\star}_{\lambda})^{-1}\rgrad f(\BX^{\star}_{\lambda}),
\qquad
\rgrad f(\BX^{\star}_{\lambda}) = \Big(\BPhi_{\lambda}\BV^{\star}\BSigma_{\lambda}^{\star 1/2}, \BPhi_{\lambda}^{\top}\BU^{\star}\BSigma_{\lambda}^{\star 1/2}\Big),
\]
by inverting $\Hess f^{\star}(\BX^{\star}_{\lambda})$ on the eigenbasis of Table~\ref{tab:lr-hess-eig}
(Lemma~\ref{lem:lr-hess-eigen}). Since $\rgrad f(\BX^{\star}_{\lambda})\in{\cal H}_{\BX^{\star}_{\lambda}}$ is horizontal, it expands in that basis, and the inverse Hessian divides each eigencomponent by its eigenvalue. 

\smallskip
\noindent\emph{Components orthogonal to the singular spaces (rows~1--2).}
Let $\{\bvarphi_{\ell}\}_{\ell=1}^{m-k}$ and $\{\bpsi_{\ell}\}_{\ell=1}^{n-k}$ be orthonormal bases of the orthogonal complements of $\Ran(\BU^{\star})$ and $\Ran(\BV^{\star})$,  respectively. Then the corresponding components of $\BY^{\star}$ are given by
\[
\begin{aligned}
\BY^{\star}_{\BU,\perp} & = - \sum_{i=1}^k\sum_{\ell=1}^{m-k} \frac{1}{\sigma_i^{\star}}\lag \bvarphi_{\ell}\be_i^{\top}, \BPhi_{\lambda}\BV^{\star} \BSigma_{\lambda}^{\star 1/2}\rag \bvarphi_{\ell}\be_i^{\top} = - \sum_{i=1}^k\sum_{\ell=1}^{m-k} \frac{1}{\sigma_i^{\star}} \bvarphi_{\ell}\bvarphi_{\ell}^{\top} \BPhi_{\lambda}\BV^{\star} \BSigma_{\lambda}^{\star 1/2} \be_i\be_i^{\top} \\
& = - \sum_{i=1}^k \frac{1}{\sigma_i^{\star}} (\I_m - \BU^{\star}\BU^{\star\top}) \BPhi_{\lambda}\BV^{\star} \BSigma_{\lambda}^{\star 1/2} \be_i\be_i^{\top} \\
& =-(\I_m-\BU^{\star}\BU^{\star\top})\BPhi_{\lambda}\BV^{\star}\BSigma_{\lambda}^{\star 1/2}\BSigma^{\star -1} , \\
\BY^{\star}_{\BV,\perp} & =-(\I_n-\BV^{\star}\BV^{\star\top})\BPhi_{\lambda}^{\top}\BU^{\star}\BSigma_{\lambda}^{\star 1/2} \BSigma^{\star-1}, 
\end{aligned}
\]
where $\sum_{\ell=1}^{m-k}\bvarphi_{\ell}\bvarphi_{\ell}^{\top} = \I_m - \BU^{\star}\BU^{\star\top}$ and $\sum_{\ell=1}^{n-k}\bpsi_{\ell}\bpsi_{\ell}^{\top} = \I_n - \BV^{\star}\BV^{\star\top}$.

\smallskip
\noindent\emph{Components in the singular spaces (rows~3--5).}
For the remaining terms, we split $\BU^{\star\top}\BPhi_{\lambda}\BV^{\star}$ into its symmetric and skew-symmetric parts:
\begin{align*}
\BH & := \Sym\Big( \BU^{\star\top}\BPhi_{\lambda}\BV^{\star}\Big)  = \Sym\Big(\BU^{\star\top}\left[\A^*\A(\BZ^{\star}_{\lambda}-\BZ^{\star})-(\BZ^{\star}_{\lambda}-\BZ^{\star})-\A^*(\beps)\right]\BV^{\star}\Big) \\
    & = - \Sym\Big(\BU^{\star\top} \A^*(\lambda \A(\BU^{\star}\BV^{\star\top}) + \beps) \BV^{\star}\Big)  +\lambda\I_k,\\ 
\BK & :=   \Skew\Big( \BU^{\star\top}\BPhi_{\lambda}\BV^{\star}\Big) = - \Skew\Big(\BU^{\star\top}\A^*(\lambda \A(\BU^{\star}\BV^{\star\top}) + \beps) \BV^{\star}\Big)
\end{align*}
where 
\[
\BPhi_{\lambda}=\A^*\A(\BZ^{\star}_{\lambda}-\BZ^{\star})-(\BZ^{\star}_{\lambda}-\BZ^{\star})-\A^*(\beps) = - (\A^*\A - {\rm Id})(\lambda \BU^{\star}\BV^{\star\top}) - \A^*(\beps)
\]
and $\BU^{\star\top}(\BZ^{\star}_{\lambda}-\BZ^{\star})\BV^{\star}=\BSigma_{\lambda}^{\star}-\BSigma^{\star}=-\lambda\I$.

We project the gradient onto the eigenvectors and divide the coefficients by their corresponding eigenvalues. Before applying the minus sign in~\eqref{eq:lr-newton}, the contribution from row~3 is
\begin{align*}
& \sum_{i=1}^k\frac{1}{4(\sigma_i^{\star}-\lambda)}\left\lag \begin{bmatrix}
\BPhi_{\lambda}\BV^{\star}\BSigma_{\lambda}^{\star 1/2}\\
\BPhi_{\lambda}^{\top}\BU^{\star}\BSigma_{\lambda}^{\star 1/2}
\end{bmatrix} , 
\begin{bmatrix}
\BU^{\star}\be_i\be_i^{\top} \\
 \BV^{\star}\be_i\be_i^{\top}
 \end{bmatrix}
\right\rag 
\begin{bmatrix}
\BU^{\star}\be_i\be_i^{\top} \\
\BV^{\star}\be_i\be_i^{\top}
\end{bmatrix} \\
& = \sum_{i=1}^k\frac{2\sigma^{\star 1/2}_{\lambda,i} \lag \BH + \BK, \be_i\be_i^{\top}\rag 
}{4(\sigma_i^{\star}-\lambda)}
\begin{bmatrix}
\BU^{\star}\be_i\be_i^{\top} \\
\BV^{\star}\be_i\be_i^{\top}
\end{bmatrix} \\
& = \frac{1}{2}
\begin{bmatrix}
 \BU^{\star} \\  
 \BV^{\star} 
\end{bmatrix}\ddiag(\BH) \BSigma_{\lambda}^{\star -1/2} 
= 
\begin{bmatrix}
\BU^{\star} \\
\BV^{\star}
\end{bmatrix}(\BS_{\lambda}\odot\ddiag(\BH) )\BSigma_{\lambda}^{\star 1/2}
\end{align*}
where $\ddiag(\BH)$ denotes the diagonal matrix with the same diagonal as $\BH$, and $2\ddiag(\BS_{\lambda})=\BSigma_{\lambda}^{\star -1}$.

For row~4, it holds that
\begin{align*}
& \sum_{i<j} \frac{1}{2(\sigma_i^{\star} + \sigma_j^{\star} - 2\lambda)^2} \left\lag  \begin{bmatrix}
\BPhi_{\lambda}\BV^{\star}\BSigma_{\lambda}^{\star 1/2}\\
\BPhi_{\lambda}^{\top}\BU^{\star}\BSigma_{\lambda}^{\star 1/2}
\end{bmatrix},  \begin{bmatrix}
 \BU^{\star} \\
  \BV^{\star}
  \end{bmatrix}(\be_i\be_j^{\top}+\be_j\be_i^{\top})\BSigma_{\lambda}^{\star 1/2}  \right\rag 
\begin{bmatrix}
 \BU^{\star} \\
  \BV^{\star}
  \end{bmatrix} (\be_i\be_j^{\top}+\be_j\be_i^{\top}) \BSigma_{\lambda}^{\star 1/2}  \\
& =    \sum_{i<j} \frac{1}{2(\sigma_i^{\star} + \sigma_j^{\star} - 2\lambda)^2} \left\lag  \begin{bmatrix}
\BH+\BK \\
\BH - \BK
\end{bmatrix},  
\begin{bmatrix}
\I_k \\
\I_k
  \end{bmatrix} (\be_i\be_j^{\top}+\be_j\be_i^{\top})\BSigma_{\lambda}^{\star }  \right\rag 
\begin{bmatrix}
 \BU^{\star} \\
  \BV^{\star}
  \end{bmatrix} (\be_i\be_j^{\top}+\be_j\be_i^{\top}) \BSigma_{\lambda}^{\star 1/2}  \\
  & =    \sum_{i<j} \frac{H_{ij}}{(\sigma_i^{\star} + \sigma_j^{\star} - 2\lambda)} 
\begin{bmatrix}
 \BU^{\star} \\
  \BV^{\star}
  \end{bmatrix} (\be_i\be_j^{\top}+\be_j\be_i^{\top}) \BSigma_{\lambda}^{\star 1/2}  \\
  & = 
\begin{bmatrix}
 \BU^{\star}  \\
  \BV^{\star} 
  \end{bmatrix} (\BS_{\lambda}  \odot (\BH - \ddiag(\BH))) \BSigma_{\lambda}^{\star 1/2}.
\end{align*}

For row~5, we have $2\Skew(\be_i\be_j^{\top}) = \be_i\be_j^{\top} - \be_j\be_i^{\top}$ and 
\begin{align*}
& \sum_{i<j} \frac{2}{(\sigma_i^{\star} + \sigma_j^{\star} - 2\lambda)(\sigma_i^{\star}+\sigma_j^{\star})} \left\lag  \begin{bmatrix}
\BPhi_{\lambda}\BV^{\star}\BSigma_{\lambda}^{\star 1/2}\\
\BPhi_{\lambda}^{\top}\BU^{\star}\BSigma_{\lambda}^{\star 1/2}
\end{bmatrix},  \begin{bmatrix}
 \BU^{\star} \\
 - \BV^{\star}
  \end{bmatrix}\Skew(\be_i\be_j^{\top})\BSigma_{\lambda}^{\star 1/2}  \right\rag 
\begin{bmatrix}
 \BU^{\star} \\
 - \BV^{\star}
  \end{bmatrix} \Skew(\be_i\be_j^{\top}) \BSigma_{\lambda}^{\star 1/2}  \\
& =    \sum_{i<j} \frac{2}{(\sigma_i^{\star} + \sigma_j^{\star} - 2\lambda)(\sigma_i^{\star} + \sigma_j^{\star})} \left\lag  \begin{bmatrix}
\BH+\BK \\
-\BH + \BK
\end{bmatrix},  
\begin{bmatrix}
\I_k \\
\I_k
  \end{bmatrix} \Skew(\be_i\be_j^{\top})\BSigma_{\lambda}^{\star }  \right\rag 
\begin{bmatrix}
 \BU^{\star} \\
 - \BV^{\star}
  \end{bmatrix} \Skew(\be_i\be_j^{\top}) \BSigma_{\lambda}^{\star 1/2}  \\
  & =   \sum_{i<j}
 \frac{4}{(\sigma_i^{\star} + \sigma_j^{\star} - 2\lambda)(\sigma_i^{\star} + \sigma_j^{\star})} \left\lag  \BK,  \Skew(\be_i\be_j^{\top})\BSigma_{\lambda}^{\star }  \right\rag 
\begin{bmatrix}
 \BU^{\star} \\
  -\BV^{\star}
  \end{bmatrix} \Skew(\be_i\be_j^{\top}) \BSigma_{\lambda}^{\star 1/2}  \\
  & = 2
\sum_{i<j}
 \frac{K_{ij}}{\sigma_i^{\star} + \sigma_j^{\star}} 
 \begin{bmatrix}
 \BU^{\star} \\
  -\BV^{\star}
  \end{bmatrix} \Skew(\be_i\be_j^{\top}) \BSigma_{\lambda}^{\star 1/2}\\ & 
  =  \begin{bmatrix}
 \BU^{\star} \\
  -\BV^{\star}
  \end{bmatrix} (\BS_0 \odot \BK) \BSigma_{\lambda}^{\star 1/2},
\end{align*}
where $\lag \BK, (\be_i\be_j^{\top}-\be_j\be_i^{\top})\BSigma_{\lambda}^{\star }\rag = (\sigma_j^{\star} - \lambda)K_{ij} - (\sigma_i^{\star}-\lambda) K_{ji} = (\sigma_i^{\star}+\sigma_j^{\star}-2\lambda)K_{ij}.$

Combining these terms with the components orthogonal to the singular spaces and using~\eqref{eq:lr-newton} yields
\[
\begin{aligned}
\BY^{\star} & = {\cal J}_{\lambda}(\BPhi_{\lambda})\\
& =  -
\begin{bmatrix}
(\I_m-\BU^{\star}\BU^{\star\top})\BPhi_{\lambda}\BV^{\star} \\
(\I_n-\BV^{\star}\BV^{\star\top})\BPhi_{\lambda}^{\top}\BU^{\star}
\end{bmatrix}\BSigma^{\star -1}  \BSigma_{\lambda}^{\star 1/2} \\
&\qquad  - 
\begin{bmatrix}
 \BU^{\star}  \\
  \BV^{\star} 
  \end{bmatrix} (\BS_{\lambda}  \odot (\Sym(\BU^{\star\top}\BPhi_{\lambda}\BV^{\star})) ) \BSigma_{\lambda}^{\star 1/2}  - \begin{bmatrix}
 \BU^{\star} \\
  -\BV^{\star}
  \end{bmatrix} (\BS_0 \odot (\Skew(\BU^{\star\top}\BPhi_{\lambda}\BV^{\star}))) \BSigma_{\lambda}^{\star 1/2}.
  \end{aligned}
\]

To bound $\|\BY^{\star}\|$, it suffices to bound $\|{\cal J}_{\lambda}(\BPhi)\|$ for any $\BPhi$ and $\BY^{\star}$ is a special case when we let $\BPhi = \BPhi_{\lambda}.$
For each component in ${\cal J}_{\lambda}(\BPhi)$, they are mutually orthogonal. Thus, its operator norm $\|{\cal J}_{\lambda}(\BPhi)\|$ is bounded by the maximum operator norm of each part. 
Note that $\BS_{\lambda} \odot \Sym(\BU^{\star\top}\BPhi \BV^{\star})$ is the solution to the following Lyapunov equation~\eqref{lem:lya}:
\[
\begin{aligned}
& \BSigma_{\lambda}^{\star}\BZ  + \BZ\BSigma_{\lambda}^{\star} = \Sym(\BU^{\star\top}\BPhi \BV^{\star}), \\
& {\cal L}_{\BSigma_{\lambda}^{\star}}^{-1}(\Sym(\BU^{\star\top}\BPhi \BV^{\star})) = \int_0^{\infty} e^{-z\BSigma_{\lambda}^{\star} }  \Sym(\BU^{\star\top}\BPhi \BV^{\star})e^{-z\BSigma_{\lambda}^{\star} } \diff z \leq \frac{\|\Sym(\BU^{\star\top}\BPhi \BV^{\star})\|}{2\sigma_{\min,\lambda}^{\star}}.
\end{aligned}
\]
Similarly, we have
\[
\|\BS_{\lambda}  \odot (\Sym(\BU^{\star\top}\BPhi \BV^{\star}))\| \leq \frac{\|\BPhi\|}{2\sigma_{\min,\lambda}^{\star}},~~~\|\BS_0  \odot (\Skew(\BU^{\star\top}\BPhi \BV^{\star}))\| \leq \frac{\|\BPhi\|}{2\sigma_{\min}^{\star}}.
\]
Thus
\[
\|{\cal J}_{\lambda}(\BPhi)\| \leq \max\left\{ \frac{\sqrt{2}\|\BPhi \| \|\BSigma^{\star 1/2}_{\lambda}\|}{\sigma_{\min}^{\star}}, \frac{\|\BPhi \| \|\BSigma^{\star 1/2}_{\lambda}\|  }{\sqrt{2}\sigma_{\min,\lambda}^{\star}}\right\} = \frac{\sqrt{2}\|\BPhi \| \|\BSigma^{\star 1/2}_{\lambda}\|}{\mu_{\min}^{\star}} 
\]
and $\|\BY^{\star}\| = \| {\cal J}_{\lambda}(\BPhi_{\lambda})\| \leq \sqrt{2}\|\BSigma^{\star 1/2}_{\lambda}\|\SNR^{-1}$ and $\|\BY^{\star}\|_F \leq \sqrt{2k}\|\BSigma^{\star 1/2}_{\lambda}\|\SNR^{-1}$ with $\rank(\BY^{\star})\leq k.$ This gives the estimation of~\eqref{eq:J_oper}.
\end{proof}

\subsection{Proof of Lemma~\ref{lem:lr-first-order}}\label{ss:lr-first-order}
\begin{proof}[\bf Proof of Lemma~\ref{lem:lr-first-order}]
The first-order optimality conditions for~\eqref{eq:lr-obj} are
\[
\A^*\left(\A(\widehat{\BZ}-\BZ^{\star})-\beps
\right)\widehat{\BV}+\lambda\widehat{\BU}=0,~~
\left[\A^*\left(\A(\widehat{\BZ}-\BZ^{\star})-\beps\right)\right]^{\top}\widehat{\BU}+\lambda\widehat{\BV}=0.
\]
This directly gives $\widehat{\BU}^{\top}\widehat{\BU}=\widehat{\BV}^{\top}\widehat{\BV}$ since $\lambda>0$.
Then, it holds that
\[
\frac{1}{2}\left(
\|\widehat{\BU}\|_F^2+\|\widehat{\BV}\|_F^2
\right)=\|\widehat{\BZ}\|_*,
\]
and $\widehat{\BZ}$ is a global minimizer of the rank-constrained matrix LASSO
\[
F(\BZ) := \frac{1}{2}\|\A(\BZ-\BZ^{\star})-\beps\|_F^2 + \lambda\|\BZ\|_* \quad{\rm s.t.}\quad \rank(\BZ)\leq k.
\]

Hence the ranks of $\widehat{\BZ}- \BZ_{\lambda}^{\star}$ and $\BZ_{\lambda}^{\star} - \BZ^{\star}$ are at most $2k$.
The global optimality implies
\[
\begin{aligned}
0 & \geq
F(\widehat{\BZ}) - F(\BZ_{\lambda}^{\star})\\
& = \frac{1}{2}\|\A(\BZ_{\lambda}^{\star} - \BZ^{\star})-\beps+ \A( \widehat{\BZ}- \BZ_{\lambda}^{\star})\|_F^2  - \frac{1}{2}\|\A(\BZ_{\lambda}^{\star} - \BZ^{\star})-\beps\|_F^2  + \lambda (\|\widehat{\BZ}\|_* - \|\BZ_{\lambda}^{\star}\|_*)\\
&= \frac{1}{2}\|\A( \widehat{\BZ}- \BZ_{\lambda}^{\star})\|_F^2 + \lag
\A^*\A(\BZ_{\lambda}^{\star}-\BZ^{\star}) - \A^*(\beps),  \widehat{\BZ}- \BZ_{\lambda}^{\star} \rag  + \lambda \left( \|\widehat{\BZ}\|_* - \|\BZ_{\lambda}^{\star}\|_*\right).
\end{aligned}
\]
Since $\BZ_{\lambda}^{\star}$ minimizes
\[
\frac{1}{2}\|\BZ-\BZ^{\star}\|_F^2+\lambda\|\BZ\|_*,
\]
we have
\[
-\frac{\BZ_{\lambda}^{\star}-\BZ^{\star}}{\lambda}
\in \partial\|\BZ_{\lambda}^{\star}\|_*,~~~  \lambda \left( \|\widehat{\BZ}\|_* - \|\BZ_{\lambda}^{\star}\|_*\right) \geq - \lag \BZ_{\lambda}^{\star} - \BZ^{\star}, \widehat{\BZ} - \BZ_{\lambda}^{\star}\rag.
\]
Therefore, we have
\begin{align*}
0 & \geq \frac{1}{2}\|\A( \widehat{\BZ}- \BZ_{\lambda}^{\star})\|_F^2 + \lag
\A^*\A(\BZ_{\lambda}^{\star}-\BZ^{\star}) - \A^*(\beps),  \widehat{\BZ}- \BZ_{\lambda}^{\star} \rag  - \lag \BZ_{\lambda}^{\star}-\BZ^{\star},  \widehat{\BZ}- \BZ_{\lambda}^{\star} \rag \\
& = \frac{1}{2}\|\A( \widehat{\BZ}- \BZ_{\lambda}^{\star})\|_F^2 + \lag
\BPhi_{\lambda},  \widehat{\BZ}- \BZ_{\lambda}^{\star} \rag
\end{align*}
by the definition of $\BPhi_{\lambda}$ in~\eqref{def:Phi}.

Hence we obtain the basic inequality
\[
\frac{1}{2}\|\A( \widehat{\BZ}- \BZ_{\lambda}^{\star})\|_F^2 \leq -\langle \BPhi_{\lambda}, \widehat{\BZ}- \BZ_{\lambda}^{\star}\rangle \leq \|\BPhi_{\lambda}\|\| \widehat{\BZ}- \BZ_{\lambda}^{\star}\|_* \leq \sqrt{2k}\|\BPhi_{\lambda}\| \| \widehat{\BZ}- \BZ_{\lambda}^{\star}\|_F.
\]
Since $\A$ satisfies the restricted isometry property for matrices of rank at most $2k$, it holds that
\[
\| \widehat{\BZ}- \BZ_{\lambda}^{\star}\|_F \leq \frac{2\sqrt{2k}\|\BPhi_{\lambda}\|}{1-\delta_{2k}},
\]
which is the first claim. Next, with
\[
\widehat{\BX} =
\begin{bmatrix}
\widehat{\BU} \\
\widehat{\BV}
\end{bmatrix},~~~
\BX^{\star}_{\lambda} =
\begin{bmatrix}
\BU^{\star}\BSigma_{\lambda}^{\star 1/2} \\
\BV^{\star}\BSigma_{\lambda}^{\star 1/2}
\end{bmatrix},
\]
we have the dilation identities
\[
\widehat{\BX}\widehat{\BX}^{\top} = 2\left(
\begin{bmatrix}
0 & \widehat{\BU}\widehat{\BV}^{\top} \\
\widehat{\BV}\widehat{\BU}^{\top} & 0
\end{bmatrix}
\right)_+,~~~
\BX^{\star}_{\lambda}\BX^{\star\top}_{\lambda} = 2\left(
\begin{bmatrix}
0 & \BU^{\star}\BSigma_{\lambda}^{\star}\BV^{\star\top} \\
\BV^{\star}\BSigma_{\lambda}^{\star}\BU^{\star\top}  & 0
\end{bmatrix}
\right)_+,
\]
where $(\BM)_+$ denotes the positive semidefinite part of $\BM$, i.e.~the orthogonal projection onto the positive semidefinite cone. This follows from the SVD and the balancedness of $\widehat{\BX}$ and $\BX_{\lambda}^{\star}$. Since the projection onto the positive semidefinite cone is $1$-Lipschitz in the Frobenius norm,
\[
\frac{1}{2}\|\widehat{\BX}\widehat{\BX}^{\top} - \BX^{\star}_{\lambda}\BX^{\star\top}_{\lambda}\|_F\leq \left\|
\begin{bmatrix}
0 & \widehat{\BZ} - \BZ^{\star}_{\lambda} \\
(\widehat{\BZ} - \BZ^{\star}_{\lambda})^{\top} & 0
\end{bmatrix}
 \right\|_F = \sqrt{2}\|\widehat{\BZ} - \BZ^{\star}_{\lambda}\|_F \leq  \frac{4\sqrt{k}\|\BPhi_{\lambda}\|}{1-\delta_{2k}}.
\]
To bound the alignment error, let $\BE=\widehat{\BX}\widehat{\BQ}-\BX_{\lambda}^{\star}$. We have
\begin{align*}
\|\widehat{\BX}\widehat{\BX}^{\top} - \BX^{\star}_{\lambda}\BX^{\star\top}_{\lambda}\|_F^2 
& = \| \BE\BE^{\top} + \BE\BX_{\lambda}^{\star\top} + \BX_{\lambda}^{\star} \BE^{\top} \|_F^2 \\
& = \|\BE^{\top} \BE \|_F^2 + 4\lag \BE^{\top}\BE , \BE^{\top}\BX_{\lambda}^{\star}  \rag  + 2 \| \BE\BX_{\lambda}^{\star\top} \|_F^2+ 2\| \BE^{\top}\BX_{\lambda}^{\star} \|_F^2 \\
& = 2 \| \BE\BX_{\lambda}^{\star\top} \|_F^2 + \| \sqrt{2} \BE^{\top}\BX_{\lambda}^{\star} +  \BE^{\top} \BE \|_F^2  + (4-2\sqrt{2}) \lag \BE^{\top}\BE , \BE^{\top}\BX_{\lambda}^{\star}  \rag \\
& \geq \lag \BE^{\top}\BE, (4-2\sqrt{2})  \BE^{\top}\BX_{\lambda}^{\star}  + 2 \BX_{\lambda}^{\star\top}\BX_{\lambda}^{\star} \rag \\
& \geq 2(\sqrt{2}-1) \lag \BE^{\top}\BE ,  \BX_{\lambda}^{\star\top}\BX_{\lambda}^{\star} \rag \\
& \geq 4(\sqrt{2}-1) \sigma_{\lambda,\min}^{\star} \|\BE\|_F^2
\end{align*}
where $\widehat{\BQ} = \PP(\widehat{\BX}^{\top}\BX_{\lambda}^{\star})$, $(\widehat{\BX}\widehat{\BQ})^{\top}\BX_{\lambda}^{\star}\succeq 0$, $\BE^{\top}\BX_{\lambda}^{\star}$ is symmetric, and $\BX_{\lambda}^{\star\top}\BX_{\lambda}^{\star} = 2\BSigma_{\lambda}^{\star}.$

Therefore, we have
\begin{align*}
\min_{\BQ\in \Od(k)}~\| \widehat{\BX}\BQ - \BX^{\star}_{\lambda} \|_F &  \leq \frac{1}{\sqrt{4(\sqrt{2}-1)\sigma_{\lambda,\min}^{\star}}}\cdot \frac{8\sqrt{k}\|\BPhi_{\lambda}\|}{1-\delta_{2k}} \\
& =  \frac{4\sqrt{k}\|\BPhi_{\lambda}\|}{ \sqrt{(\sqrt{2}-1)\sigma_{\lambda,\min}^{\star}} (1-\delta_{2k})} \lesssim \sqrt{\mu_{\min}^{\star}k}\SNR^{-1}
\end{align*}
where the last step uses $\delta_{2k}\leq 1/2$ and $\sigma_{\lambda,\min}^{\star}\geq \mu_{\min}^{\star}/2$.

Let
\[
\widehat{\BY} = \PP_{{\cal H}_{\BX_{\lambda}^{\star}}}(\widehat{\BX} \widehat{\BQ} - \BX_{\lambda}^{\star}).
\]
Then
\[
\|\widehat{\BY}\|_F \leq \| \widehat{\BX} \widehat{\BQ} - \BX_{\lambda}^{\star} \|_F \lesssim \sqrt{\mu_{\min}^{\star}k}\SNR^{-1}.
\]
If $\SNR\gtrsim\sqrt{\kappa k}$ with a sufficiently large implicit constant, then
\[
\|\BX_{\lambda}^{\star\top}\widehat{\BY}\| \leq \|\BX_{\lambda}^{\star}\| \|\widehat{\BY}\| \lesssim \|\BSigma_{\lambda}^{\star 1/2}\| \cdot \sqrt{\mu_{\min}^{\star}k}\SNR^{-1}  \leq \sigma_{\lambda,\min}^{\star}
\] 
where $\|\BX_{\lambda}^{\star}\|=\sqrt{2}\|\BSigma_{\lambda}^{\star 1/2}\|$ and $\mu_{\min}^{\star}\leq 2\sigma_{\lambda,\min}^{\star}$.  By~\eqref{eq:lr-retraction-inverse}, $\widehat{\BX}\widehat{\BQ}-\BX_{\lambda}^{\star}=\widehat{\BY}+\BY_{\cal N}(\widehat{\BY})$. The bound~\eqref{eq:lr-YN-bound} gives
\[
\|\BY_{\cal N}(\widehat{\BY})\|_F\leq \frac{\|\BSigma_{\lambda}^{\star 1/2}\|  \|\widehat{\BY}\|_F^2}{\sqrt{2}\sigma_{\lambda,\min}^{\star}} \lesssim \|\BSigma_{\lambda}^{\star 1/2}\| k \SNR^{-2}.
\]
\end{proof}

\subsection{Proof of Lemma~\ref{lem:lr-g-expansion}}\label{ss:lr-g-expansion}
\begin{proof}[\bf Proof of Lemma~\ref{lem:lr-g-expansion}]
We first derive the expression for $h^{\rm E}(\BY)$ in~\eqref{def:hlr} and then use it to obtain~\eqref{eq:h-bound-lr}.

\noindent\textbf{Derivation of~\eqref{def:hlr}.}
Let $\BU=\BU^{\star} \BSigma_{\lambda}^{\star 1/2}+\BY_{\BU}$ and $\BV=\BV^{\star} \BSigma_{\lambda}^{\star 1/2}+\BY_{\BV}$, and define
\[
\BT_{\BY}:=\BY_{\BU}\BSigma_{\lambda}^{\star 1/2}\BV^{\star\top} +\BU^{\star} \BSigma_{\lambda}^{\star 1/2}\BY_{\BV}^{\top}
\]
where $\BY = (\BY_{\BU}, \BY_{\BV})$ belongs to $\RR^{m\times k}\oplus \RR^{n\times k}.$
Then
$\BU\BV^{\top}  = \BZ^{\star}_{\lambda} +\BT_{\BY} + \BY_{\BU}\BY_{\BV}^{\top}.$ 

By~\eqref{eq:lr-rgrad} and~\eqref{eq:lr-hess}, the quadratic approximation of $f$ at $\BX^{\star}_{\lambda}$ is
\begin{align*}
& \bar{g}^{\rm E}(\BY)  = f(\BX^{\star}_{\lambda}) + \lag \nabla f(\BX^{\star}_{\lambda}), \BY\rag + \frac{1}{2}\left\lag \BY, \nabla^{2} f(\BX^{\star}_{\lambda})[\BY]\right\rag \\
& = f(\BX_{\lambda}^{\star}) + \lag \BPhi_{\lambda}, \BT_{\BY}\rag + \frac{1}{2}\|\A(\BT_{\BY})\|_F^2  + \lag \BPhi_{\lambda}+\BZ_{\lambda}^{\star}-\BZ^{\star}, \BY_{\BU}\BY_{\BV}^{\top}\rag + \frac{\lambda}{2}\|\BY\|_F^2.
\end{align*}

In addition, it holds for any $\BY\in\RR^{m\times k}\oplus \RR^{n\times k}$ that 
\[
\begin{aligned}
g^{\rm E}(\BY)  & = f(\BX^{\star}_{\lambda} + \BY)= \frac{1}{2}\|\A((\BU^{\star} \BSigma_{\lambda}^{\star 1/2}+\BY_{\BU})(\BV^{\star} \BSigma_{\lambda}^{\star 1/2}+\BY_{\BV})^{\top}-\BZ^{\star})-\beps\|_F^2 \\
&\qquad +  \frac{\lambda}{2}\left(\|\BU^{\star} \BSigma_{\lambda}^{\star 1/2}+\BY_{\BU}\|_F^2+\|\BV^{\star} \BSigma_{\lambda}^{\star 1/2}+\BY_{\BV}\|_F^2\right)  \\
& =  \frac{1}{2}\|\A(\BT_{\BY}+\BY_{\BU}\BY_{\BV}^{\top})+\A(\BZ_{\lambda}^{\star}-\BZ^{\star})-\beps\|_F^2+ \frac{\lambda}{2}(\|\BU^{\star}\BSigma_{\lambda}^{\star 1/2}\|_F^2+\|\BV^{\star}\BSigma_{\lambda}^{\star 1/2}\|_F^2) \\
&\qquad+ \lambda (\lag \BU^{\star}\BSigma_{\lambda}^{\star 1/2}, \BY_{\BU}\rag + \lag \BV^{\star}\BSigma_{\lambda}^{\star 1/2}, \BY_{\BV}\rag )  +  \frac{\lambda}{2}\|\BY\|_F^2 \\
&=
f(\BX^{\star}_{\lambda})+ \langle \A^*( \A(\BZ_{\lambda}^{\star}-\BZ^{\star})-\beps), \BT_{\BY}+\BY_{\BU}\BY_{\BV}^{\top}\rangle+ \lambda\lag \BT_{\BY}, \BU^{\star}\BV^{\star\top}\rag\\
&\qquad+ \frac{\lambda}{2}\|\BY\|_F^2+ \frac{1}{2}\|\A(\BT_{\BY})\|_F^2 + \lag  \A(\BT_{\BY}),   \A(\BY_{\BU}\BY_{\BV}^{\top})   \rag+ \frac{1}{2}\|\A(\BY_{\BU}\BY_{\BV}^{\top})\|_F^2 \\
&=
f(\BX^{\star}_{\lambda})+ \langle \BPhi_{\lambda} + (\BZ_{\lambda}^{\star}-\BZ^{\star}), \BY_{\BU}\BY_{\BV}^{\top}\rangle+ \lag \BPhi_{\lambda} , \BT_{\BY}\rag\\
&\qquad+ \frac{\lambda}{2}\|\BY\|_F^2+ \frac{1}{2}\|\A(\BT_{\BY})\|_F^2 + \lag  \A(\BT_{\BY}),   \A(\BY_{\BU}\BY_{\BV}^{\top})   \rag+ \frac{1}{2}\|\A(\BY_{\BU}\BY_{\BV}^{\top})\|_F^2
\end{aligned}
\]
where $\lag \BT_{\BY}, \BU^{\star}\BV^{\star\top}\rag = \lag \BU^{\star}\BSigma_{\lambda}^{\star 1/2}, \BY_{\BU}\rag +\lag \BV^{\star}\BSigma_{\lambda}^{\star 1/2}, \BY_{\BV}\rag$ and
\[
\A^*( \A(\BZ_{\lambda}^{\star}-\BZ^{\star})-\beps) = \BPhi_{\lambda}+(\BZ_{\lambda}^{\star}-\BZ^{\star}),~~~~\BZ^{\star} - \BZ_{\lambda}^{\star} = \lambda\BU^{\star}\BV^{\star\top}.
\]
Therefore, the exact Taylor residual is
\begin{align*}
 h^{\rm E}(\BY) & = \left\lag  \A\left(  \BY_{\BU} \BSigma_{\lambda}^{\star 1/2}\BV^{\star\top}+ \BU^{\star} \BSigma_{\lambda}^{\star 1/2}\BY_{\BV}^{\top}  \right),  \A(\BY_{\BU}\BY_{\BV}^{\top})  \right\rag + \frac{1}{2} \|\A(\BY_{\BU}\BY_{\BV}^{\top})\|_F^2
\end{align*}
which is~\eqref{def:hlr}.

\noindent\textbf{Derivation of~\eqref{eq:h-bound-lr}.}
For any $\BY=(\BY_{\BU},\BY_{\BV})$ and $\BZ=(\BZ_{\BU},\BZ_{\BV})$ (we abuse the notation $\BZ$ a bit here), differentiating~\eqref{def:hlr} gives
\begin{align*}
{\rm D}h^{\rm E}(\BY)[\BZ]
& = \lag\A(\BT_{\BZ}),\A(\BY_{\BU}\BY_{\BV}^{\top})\rag + \lag\A(\BT_{\BY})+\A(\BY_{\BU}\BY_{\BV}^{\top}), \A(\BZ_{\BU}\BY_{\BV}^{\top}+\BY_{\BU}\BZ_{\BV}^{\top})\rag.
\end{align*}
For $\|\BY\|_F\leq r$, the Cauchy--Schwarz inequality gives
\begin{align*}
& \|\BT_{\BY}\|_F  \leq\sqrt{2}\|\BSigma_{\lambda}^{\star 1/2}\|\|\BY\|_F \leq \sqrt{2}\|\BSigma_{\lambda}^{\star 1/2}\|r,\qquad
\|\BT_{\BZ}\|_F\leq\sqrt{2}\|\BSigma_{\lambda}^{\star 1/2}\|\|\BZ\|_F, \\
& \|\BY_{\BU}\BY_{\BV}^{\top}\|_F \leq \|\BY_{\BU}\|_F\|\BY_{\BV}\|_F\leq r^2/2, \\
& \|\BZ_{\BU}\BY_{\BV}^{\top}+\BY_{\BU}\BZ_{\BV}^{\top}\|_F
\leq \|\BZ_{\BU}\|_F\|\BY_{\BV}\|_F+\|\BY_{\BU}\|_F\|\BZ_{\BV}\|_F\leq r\|\BZ\|_F.
\end{align*}
Each matrix to which $\A$ is applied separately has rank at most $2k$. Thus, by~\eqref{eq:lr-rip} and the triangle inequality, it holds that
\begin{align*}
|{\rm D}h^{\rm E}(\BY)[\BZ]| 
& \leq (1+\delta_{2k})\left(\frac{3\sqrt{2}}{2}\|\BSigma_{\lambda}^{\star 1/2}\|+\frac{r}{2}\right)r^2\|\BZ\|_F \\
& \leq \left(3\sqrt{2}\|\BSigma_{\lambda}^{\star 1/2}\|+r\right)r^2\|\BZ\|_F,
\end{align*}
where $\delta_{2k}\leq 1$. Integrating along the line segment from $\BY'$ to $\BY$ gives~\eqref{eq:h-bound-lr} whenever $\|\BY\|_F\vee\|\BY'\|_F\leq r$.

\noindent\textbf{Derivation of $h(\BY)$.}
By definition, it holds that
\begin{align*}
h(\BY) & = g(\BY) - \bar{g}(\BY)\\
& = g^{\rm E}(\BY + \BY_{\cal N}(\BY) )- \bar{g}^{\rm E}(\BY + \BY_{\cal N}(\BY) ) + \bar{g}^{\rm E}(\BY + \BY_{\cal N}(\BY) ) - \bar{g}(\BY) \\
& = h^{\rm E}(\BY + \BY_{\cal N}(\BY)) +  \lag \BY_{\cal N}(\BY), \nabla^2 f^{\BDelta}(\BX_{\lambda}^{\star})[\BY]\rag + \frac{1}{2}\lag \BY_{\cal N}(\BY), \nabla^2 f(\BX_{\lambda}^{\star})[\BY_{\cal N}(\BY)]\rag
\end{align*}
for $\BY\in {\cal H}_{\BX_{\lambda}^{\star}}$ with $\| \BX_{\lambda}^{\star\top}\BY\| \leq \sigma_{\lambda,\min}^{\star}$. Here we used $\bar{g}^{\rm E}(\BY) = \bar{g}(\BY)$, $g(\BY) = g^{\rm E}(\BY+ \BY_{\cal N}(\BY))$,
and
\begin{align*}
&  \bar{g}^{\rm E}(\BY+ \BY_{\cal N}(\BY)) - \bar{g}(\BY) \\ 
& = \lag \nabla f(\BX_{\lambda}^{\star}), \BY_{\cal N}(\BY)\rag +  \lag \BY_{\cal N}(\BY), \nabla^2 f(\BX_{\lambda}^{\star})[\BY]\rag + \frac{1}{2}\lag \BY_{\cal N}(\BY), \nabla^2 f(\BX_{\lambda}^{\star})[\BY_{\cal N}(\BY)]\rag \\
&= \lag \BY_{\cal N}(\BY), \nabla^2 f^{\BDelta}(\BX_{\lambda}^{\star})[\BY]\rag + \frac{1}{2}\lag \BY_{\cal N}(\BY), \nabla^2 f^{\BDelta}(\BX_{\lambda}^{\star})[\BY_{\cal N}(\BY)]\rag +\lambda \| \BY_{\cal N}(\BY)\|_F^2
\end{align*}
where both $\nabla f(\BX_{\lambda}^{\star})$ and $\nabla^2 f^{\star}(\BX_{\lambda}^{\star})[\BY]$ are horizontal and hence orthogonal to $\BY_{\cal N}(\BY)$. By Lemma~\ref{lem:lr-hess-eigen}, $\nabla^2 f^{\star}(\BX_{\lambda}^{\star})$ acts as $2\lambda\I$ on ${\cal N}_{\BX_{\lambda}^{\star}}$.

Therefore, we have
\begin{align*}
& |h(\BY) - h^{\rm E}(\BY + \BY_{\cal N}(\BY))| \\
& \leq \|\nabla^2 f^{\BDelta}(\BX_{\lambda}^{\star})\|  \|\BY_{\cal N}(\BY)\|_F \left( \|\BY\|_F + \frac{1}{2} \|\BY_{\cal N}(\BY)\|_F \right) + \lambda\|\BY_{\cal N}(\BY)\|_F^2 \\
& \lesssim \mu_{\min}^{\star}(\SNR^{-1}+2\kappa \delta_{2k}) \cdot \frac{\kappa r^3}{\|\BSigma_{\lambda}^{\star 1/2}\|} + \mu_{\min}^{\star} \cdot \frac{\kappa^2r^4}{\|\BSigma_{\lambda}^{\star 1/2}\|^2}  \\
& \lesssim \|\BSigma_{\lambda}^{\star 1/2}\|(\SNR^{-1}+2\kappa \delta_{2k}) r^3+ \kappa r^4  
\end{align*}
where~\eqref{eq:lr-theta} and Lemma~\ref{lem:lr-retraction} give
\begin{align*}
&  \|\nabla^2 f^{\BDelta}(\BX_{\lambda}^{\star})\|\leq \mu_{\min}^{\star}(\SNR^{-1}+2\kappa \delta_{2k}), \\
& \|\BY\|_F \leq r := C \|\BSigma_{\lambda}^{\star 1/2}\| \sqrt{k} \SNR^{-1}\lesssim \|\BSigma_{\lambda}^{\star 1/2}\|, \\
& \|\BY_{\cal N}(\BY)\|_F \leq \frac{\|\BSigma_{\lambda}^{\star 1/2}\| r^2}{\sigma_{\lambda,\min}^{\star}} \leq \frac{2\kappa r^2}{\|\BSigma_{\lambda}^{\star 1/2}\|} \lesssim r, \\
& \frac{\|\BSigma_{\lambda}^{\star 1/2}\| r}{\mu_{\min}^{\star}} = C\kappa \sqrt{k} \SNR^{-1}\lesssim 1.
\end{align*}
Here we used $\lambda\leq \sigma_{\min}^{\star}/2$, $\mu_{\min}^{\star}\leq 2\sigma_{\lambda,\min}^{\star}$, $\kappa\geq 1/2$, and $\kappa\sqrt{k}\SNR^{-1}\lesssim 1$.

Therefore, for any $\BY,\BY'\in{\cal B}_r$, it holds that
\begin{align*}
& |h(\BY) - h(\BY')| \\
& \lesssim  | h^{\rm E}(\BY + \BY_{\cal N}(\BY)) - h^{\rm E}(\BY' + \BY_{\cal N}(\BY'))|  + \|\BSigma_{\lambda}^{\star 1/2}\|(\SNR^{-1}+2\kappa \delta_{2k}) \cdot r^3+ \kappa r^4.
\end{align*}
We also have
\[
\begin{aligned}
\max\{\| \BY + \BY_{\cal N}(\BY)\|_F, \| \BY' + \BY_{\cal N}(\BY')\|_F\} \lesssim (1 + \kappa\sqrt{k} \SNR^{-1})r \lesssim r, \\
\| \BY + \BY_{\cal N}(\BY) - (\BY' + \BY_{\cal N}(\BY'))\|_F \lesssim \|\BY - \BY'\|_F + \frac{\kappa r^2}{\|\BSigma_{\lambda}^{\star 1/2}\|}.
\end{aligned}
\]

Applying~\eqref{eq:h-bound-lr} on an ambient ball of radius at most a constant multiple of $r$ gives
\begin{align*}
 & |h^{\rm E}(\BY+\BY_{\cal N}(\BY))-h^{\rm E}(\BY'+\BY_{\cal N}(\BY'))|  \\
 & \lesssim (3\sqrt{2} \|\BSigma_{\lambda}^{\star 1/2}\| r^2 + r^3)\left( \|\BY - \BY'\|_F + \frac{\kappa r^2}{\|\BSigma_{\lambda}^{\star 1/2}\| } \right) \\
& \lesssim    \left( \|\BSigma_{\lambda}^{\star 1/2}\|  \|\BY - \BY'\|_F +  \kappa r^2\right)r^2
\end{align*}
where $r\lesssim \|\BSigma_{\lambda}^{\star 1/2}\| \sqrt{k}\SNR^{-1}\lesssim  \|\BSigma_{\lambda}^{\star 1/2}\|$ holds under $\kappa\sqrt{k}\SNR^{-1}\lesssim 1.$
Therefore, we have
\begin{align*}
& |h(\BY) - h(\BY')| \\
& \lesssim \left( \|\BSigma_{\lambda}^{\star 1/2}\|  \|\BY - \BY'\|_F +  \kappa r^2\right)r^2 +  \|\BSigma_{\lambda}^{\star 1/2}\|(\SNR^{-1}+2\kappa \delta_{2k}) \cdot r^3+ \kappa r^4 \\
& \lesssim L(r) \|\BY - \BY'\|_F + \eta(r)
\end{align*}
where
\[
\begin{aligned}
& L(r) \lesssim \|\BSigma_{\lambda}^{\star 1/2}\| r^2, \\
& \eta(r) \lesssim \|\BSigma_{\lambda}^{\star 1/2}\|(\SNR^{-1}+2\kappa \delta_{2k}) \cdot r^3+ \kappa r^4 \lesssim \kappa  (r + 2\|\BSigma_{\lambda}^{\star 1/2}\|\delta_{2k})r^3.
\end{aligned}
\]
The last inequality follows from the choice of $r$ and $\kappa\geq 1/2$. This finishes the proof.
\end{proof}

\subsection{Proof of Lemma~\ref{lem:lr-Qlambda}}\label{ss:lr-Qlambda-proof}
\begin{proof}[\bf Proof of Lemma~\ref{lem:lr-Qlambda}]
Recall from~\eqref{def:Phi} and $\BZ^{\star}_{\lambda}-\BZ^{\star}=-\lambda\BU^{\star}\BV^{\star\top}$ that
\[
\BPhi_{\lambda} = (\A^*\A - {\rm Id})(\BZ^{\star}_{\lambda}-\BZ^{\star}) - \A^*(\beps) = -\lambda(\A^*\A - {\rm Id})(\BU^{\star}\BV^{\star\top}) - \A^*(\beps).
\]
We bound the two terms separately, using the Gaussian structure of the sensing matrices.

\noindent{\bf Step 1: the design fluctuation $(\A^*\A - {\rm Id})(\BZ^{\star}_{\lambda}-\BZ^{\star})$.}
For any fixed $\BZ\in\RR^{m\times n}$,
\[
\A^*\A(\BZ) - \BZ = \frac{1}{N}\sum_{i=1}^N( \lag \BG_i, \BZ\rag \BG_i - \BZ)
\]
is a sum of i.i.d. centered random matrices. Using Wick's formula gives 
\[
\E [\lag \BG_i, \BZ\rag^2 \BG_i\BG_i^{\top}] = n\|\BZ\|_F^2\I_m + 2\BZ\BZ^{\top}.
\] 
Together with $\E[\lag \BG_i, \BZ\rag \BG_i] = \BZ$,
\begin{align*}
\E (\A^*\A(\BZ) - \BZ)(\A^*\A(\BZ) - \BZ)^{\top} & = \frac{1}{N} \E( \lag \BG_i, \BZ\rag \BG_i - \BZ)( \lag \BG_i, \BZ\rag \BG_i - \BZ)^{\top} \\
& = \frac{1}{N} \E (\lag \BG_i, \BZ\rag^2 \BG_i\BG_i^{\top} - \BZ\BZ^{\top}) \\
& = \frac{1}{N} \left( n \|\BZ\|_F^2 \I_m + \BZ\BZ^{\top}\right)
\end{align*}
and similarly,
\[
\E (\A^*\A(\BZ) - \BZ)^{\top} (\A^*\A(\BZ) - \BZ) = \frac{1}{N}\left(m\|\BZ\|_F^2\I_n + \BZ^{\top}\BZ\right).
\]
For $\BZ = \BZ^{\star}_{\lambda}-\BZ^{\star} = -\lambda \BU^{\star}\BV^{\star\top}$, we have $\|\BZ\|_F^2 = \lambda^2 k$, $\BZ\BZ^{\top} = \lambda^2 \BU^{\star}\BU^{\star\top}$, and $\BZ^{\top}\BZ = \lambda^2 \BV^{\star}\BV^{\star\top}$, so that
\begin{align*}
\E (\A^*\A(\BZ) - \BZ)(\A^*\A(\BZ) - \BZ)^{\top} & = \frac{\lambda^2}{N}\left( kn \I_m + \BU^{\star}\BU^{\star\top} \right), \\
\E (\A^*\A(\BZ) - \BZ)^{\top} (\A^*\A(\BZ) - \BZ)& = \frac{\lambda^2}{N}\left( km \I_n + \BV^{\star}\BV^{\star\top} \right).
\end{align*}
Therefore, the variance statistic equals
\begin{align*}
\sigma^2
& =\max \left\{ \left\| \E (\A^*\A(\BZ) - \BZ)(\A^*\A(\BZ) - \BZ)^{\top} \right\|, \left\|\E (\A^*\A(\BZ) - \BZ)^{\top} (\A^*\A(\BZ) - \BZ)\right\| \right\} \\
& =\frac{ (k\max\{n,m \} + 1) \lambda^2}{N}.
\end{align*}
To obtain a tail bound, write $g_i=\lag\BG_i,\BZ\rag/\|\BZ\|_F$ and $\bg=(g_1,\ldots,g_N)^{\top}$. The Gaussian projection of $\BG_i$ orthogonal to $\BZ$ is independent of $g_i$. Consequently, conditional on $\bg$,
\[
\A^*\A(\BZ)-\BZ
 \stackrel{d}{=} \left(\frac{\|\bg\|_2^2}{N}-1\right)\BZ+ \frac{\|\BZ\|_F\|\bg\|_2}{N} \left(\BG-\frac{\lag\BG,\BZ\rag}{\|\BZ\|_F^2}\BZ\right),
\]
where $\BG$ is an independent standard Gaussian matrix. For $t\geq1$, the standard Gaussian and chi-square tail bounds~\cite{Ver18} give
\[
\left|\frac{\|\bg\|_2^2}{N}-1\right|\lesssim\sqrt{\frac{t}{N}}+\frac{t}{N},
\qquad
\|\BG\|+\frac{|\lag\BG,\BZ\rag|}{\|\BZ\|_F}
\lesssim\sqrt{m}+\sqrt{n}+\sqrt{t}
\]
except on an event of probability at most $C e^{-t}$. Taking $t=C_1\gamma\log(N+m+n)$ with a sufficiently large absolute constant $C_1$, we obtain
\[
\begin{aligned}
\|\A^*\A(\BZ)-\BZ\| 
& \lesssim \lambda\left(\sqrt{\frac{t}{N}}+\frac{t}{N}\right) +\frac{\lambda\sqrt{k}(\sqrt{N}+\sqrt{t})}{N}
(\sqrt{m}+\sqrt{n}+\sqrt{t}) \lesssim \lambda\rho_N
\end{aligned}
\]
with probability at least $1-(N+m+n)^{-\gamma}/2$. Dividing by $\lambda>0$ gives the first bound in~\eqref{eq:lr-Qlambda-bound}.

\noindent{\bf Step 2: the additive noise $\A^*(\beps)$.} Similarly,
\[
\A^*(\beps) = \frac{1}{\sqrt{N}} \sum_{i=1}^N \eps_i \BG_i
\]
is a sum of i.i.d. centered random matrices. Since $\eps_i$ is independent of $\BG_i$ with $\E \eps_i^2 = \tau_{\eps}^2/N$, and $\E \BG_i\BG_i^{\top} = n\I_m$, $\E \BG_i^{\top}\BG_i = m\I_n$, the variance equals
\[
\E \A^*(\beps)[\A^*(\beps)]^{\top} = \frac{1}{N} \sum_{i=1}^N \E [\eps_i^2]  \E [\BG_i\BG_i^{\top}] = \frac{\tau_{\eps}^2 n}{N}\I_m,~~~\E [\A^*(\beps)]^{\top}\A^*(\beps) = \frac{\tau_{\eps}^2 m}{N}\I_n.
\]
Conditional on $\beps$, the matrix $\A^*(\beps)$ has the same distribution as $\|\beps\|_2\BG/\sqrt{N}$, where $\BG$ is an independent standard Gaussian matrix. Using $\|\beps\|_2\lesssim\tau_{\eps}(1+\sqrt{t/N})$ and the Gaussian norm bound from Step~1, we have
\[
\|\A^*(\beps)\|\lesssim
\frac{\tau_{\eps}}{\sqrt N}\left(1+\sqrt{\frac{t}{N}}\right)
(\sqrt{m}+\sqrt{n}+\sqrt{t})
\lesssim \frac{\tau_{\eps}\rho_N}{\sqrt{k}}
\]
with probability at least $1-(N+m+n)^{-\gamma}/2$.

\noindent{\bf Step 3: combining the two bounds.} With probability at least $1-(N+m+n)^{-\gamma}$, the bounds~\eqref{eq:lr-Qlambda-bound} hold and 
\[
\|\BPhi_{\lambda}\| \leq \lambda \|(\A^*\A - {\rm Id})(\BU^{\star}\BV^{\star\top})\| + \|\A^*(\beps)\| \lesssim \Big(\lambda+\frac{\tau_{\eps}}{\sqrt{k}}\Big)\rho_N,
\]
which completes the proof.
\end{proof}

\subsection{Proof of Corollary~\ref{cor:lr-gaussian}}\label{ss:lr-corollary}

\begin{proof}[\bf Proof of Corollary~\ref{cor:lr-gaussian}]
We first verify the assumptions of Theorem~\ref{thm:lr-main}. Apply Theorem~\ref{thm:rip} with $r=\min\{2k,n\}$ and the deterministic choice $\delta=\sqrt{2c_0 k(m+n)/N}$, where $c_0$ is the constant in that theorem. By~\eqref{eq:lr-cor-cond} and $\kappa\geq1/2$, we have $\delta<1/2$.

Combining this result with Lemma~\ref{lem:lr-Qlambda}, we obtain
\begin{align} \label{eq:lr-SNR-bound}
\delta_{2k} \leq \sqrt{\frac{2c_0k(m+n)}{N}},~~~\SNR^{-1} \lesssim \frac{(\lambda+\tau_{\eps}/\sqrt{k})\rho_N}{\mu_{\min}^{\star}}
\end{align}
with probability at least $1 - (N+m+n)^{-\gamma} - e^{-c_0c_1 k(m+n)}$.
By~\eqref{eq:lr-SNR-bound}, we have
\begin{align} \label{eq:lr-sqrtkSNR}
\sqrt{k} \SNR^{-1}
\lesssim \frac{(\sqrt{k}\lambda+\tau_{\eps})\rho_N}{\mu^{\star}_{\min}}= \Big(\frac{\sqrt{k}\lambda+\tau_{\eps}}{\mu^{\star}_{\min}}\Big) \sqrt{\frac{k(m+n)\Big(1+\gamma\log(N+m+n)\Big)^{2}}{N}}
\end{align}
Under~\eqref{eq:lr-cor-cond}, taking the constant sufficiently large (which does not depend on the dimension) gives $\sqrt{k}\SNR^{-1}\leq 1/2$ and $\kappa\delta_{2k}<1/4$, since $\kappa\geq1/2$. Thus $\sqrt{k}\SNR^{-1}+2\kappa\delta_{2k}<1$, as required.

\noindent\textbf{Residual bound.}
By Theorem~\ref{thm:lr-main}, it holds that
\[
\Big(\widehat{\BU}\widehat{\BQ}-\BU^{\star}\BSigma_{\lambda}^{\star 1/2}, \widehat{\BV}\widehat{\BQ}-\BV^{\star}\BSigma_{\lambda}^{\star 1/2}\Big)={\cal J}_{\lambda}(\BPhi_{\lambda})+\BR
\]
where ${\cal J}_{\lambda}(\cdot)$ is defined in~\eqref{eq:lr-cor-J}. By the definition~\eqref{def:Phi} of the effective noise and $\BZ^{\star}_{\lambda}-\BZ^{\star}=-\lambda\BU^{\star}\BV^{\star\top}$, we have
\[
\BPhi_{\lambda}
=\A^*\A(\BZ^{\star}_{\lambda}-\BZ^{\star})-(\BZ^{\star}_{\lambda}-\BZ^{\star})-\A^*(\beps)
=-\lambda (\A^*\A-{\rm Id})(\BU^{\star}\BV^{\star\top})-\A^*(\beps)
\]
and the linearity of ${\cal J}_{\lambda}(\cdot)$ gives
\[
{\cal J}_{\lambda}(\BPhi_{\lambda})
=-\lambda {\cal J}_{\lambda}\Big((\A^*\A-{\rm Id})(\BU^{\star}\BV^{\star\top})\Big)-{\cal J}_{\lambda}\Big(\A^*(\beps)\Big).
\]
This gives~\eqref{eq:lr-cor-expansion} where the first term accounts for the design fluctuation and the second term is linear in $\beps$.

Applying the operator-norm bound~\eqref{eq:J_oper} of ${\cal J}_{\lambda}$ to the two estimates of Lemma~\ref{lem:lr-Qlambda} gives
\begin{align*}
\left\|{\cal J}_{\lambda}\Big((\A^*\A-{\rm Id})(\BU^{\star}\BV^{\star\top})\Big)\right\| \lesssim \frac{\|\BSigma_{\lambda}^{\star 1/2}\|}{\mu^{\star}_{\min}}\rho_N,~~~~~ \left\|{\cal J}_{\lambda}\Big(\A^*(\beps)\Big)\right\| \lesssim \frac{\|\BSigma_{\lambda}^{\star 1/2}\|}{\mu^{\star}_{\min}}\frac{\tau_{\eps}\rho_N}{\sqrt{k}}
\end{align*}
where we set $\BPhi = (\A^*\A-{\rm Id})(\BU^{\star}\BV^{\star\top})$ and $\A^*(\beps)$,  respectively. Thus
\[
\|\BPhi_{\lambda}\| \lesssim \left( \lambda + \frac{\tau_{\eps}}{\sqrt{k}}\right)\rho_N,~~~\sqrt{k}\SNR^{-1} \lesssim \frac{(\sqrt{k}\lambda + \tau_{\eps})\rho_N}{\mu_{\min}^{\star}}
\]
and substitution into \eqref{eq:lr-residual} gives~\eqref{eq:lr-cor-residual}. To obtain the first-order estimates, we use Lemma~\ref{lem:lr-first-order} directly:
\[
\begin{aligned}
\|\widehat{\BX}\widehat{\BQ} - \BX_{\lambda}^{\star}\|_F
&\lesssim \frac{\sqrt{k}\|\BPhi_{\lambda}\|}{\sqrt{\mu_{\min}^{\star}}} \lesssim \frac{(\sqrt{k}\lambda+\tau_{\eps})\rho_N}{\sqrt{\mu_{\min}^{\star}}}, \\
\|\widehat{\BZ}-\BZ_{\lambda}^{\star}\|_F
& \lesssim \sqrt{k}\|\BPhi_{\lambda}\|
\lesssim (\sqrt{k}\lambda+\tau_{\eps})\rho_N.
\end{aligned}
\]
Since $\kappa=\|\BSigma_{\lambda}^{\star}\|/\mu_{\min}^{\star}\geq 1/2$, these bounds imply~\eqref{eq:lr-classical-factor}.

Finally, we compare $\widehat{\BX}\widehat{\BQ}$ and $\widehat{\BZ}$ with $\BX^{\star}$ and $\BZ^{\star}$,  respectively. Since $\sqrt{\sigma_i^{\star}}-\sqrt{\sigma_i^{\star}-\lambda}=\lambda/(\sqrt{\sigma_i^{\star}}+\sqrt{\sigma_i^{\star}-\lambda})$, we have
\[
\|\BX_{\lambda}^{\star} - \BX^{\star}\|_F \leq \frac{\sqrt{2k}\lambda}{\sqrt{\mu_{\min}^{\star}}},~~~\|\BZ_{\lambda}^{\star} - \BZ^{\star}\|_F = \sqrt{k}\lambda.
\]
By the triangle inequality, we have
\[
\begin{aligned}
\|\widehat{\BX}\widehat{\BQ} - \BX^{\star}\|_F
& \lesssim \frac{(\sqrt{k}\lambda+\tau_{\eps})\rho_N+\sqrt{k}\lambda}{\sqrt{\mu_{\min}^{\star}}},\\
\|\widehat{\BZ} - \BZ^{\star}\|_F
&\lesssim (\sqrt{k}\lambda +\tau_{\eps})\rho_N +\sqrt{k}\lambda.
\end{aligned}
\]
Since $\rho_N\lesssim 1$ and $\kappa\geq1/2$, the condition $\sqrt{k}\lambda\lesssim\sqrt{\kappa}\,\tau_{\eps}\rho_N$ gives~\eqref{eq:lr_bias_error}. For the matrix bound alone, $\sqrt{k}\lambda\lesssim\kappa\tau_{\eps}\rho_N$ suffices.
\end{proof}

\section{Technical ingredients}\label{sec:technical}

\begin{theorem}[Weyl's inequality, \cite{S98}]\label{thm:w}
For two matrices $\BX$ and $\BY$ of the same size, we have
\[
|\sigma_{\ell}(\BX) - \sigma_{\ell}(\BY)| \leq \|\BX - \BY\|, 
\]
where $\sigma_{\ell}(\cdot)$ denotes the $\ell$th largest singular value of a matrix. Likewise, if $\BX$ and $\BY$ are symmetric, then $|\lambda_{\ell}(\BX) - \lambda_{\ell}(\BY)| \leq \|\BX - \BY\|$ for all $\ell$, where $\lambda_{\ell}(\cdot)$ denotes the $\ell$th largest eigenvalue.
\end{theorem}
\begin{theorem}[Davis--Kahan $\sin\Theta$ theorem, \cite{DK70}]
\label{thm:dk}
Let $\BA^{\star},\BA\in\reals^{n\times n}$ be symmetric matrices with $\BA=\BA^{\star}+\BDelta$. Let $\BA^{\star}$ have eigenvalues $\lambda^{\star}_{1}\geq\cdots\geq\lambda^{\star}_{n}$ with corresponding orthonormal eigenvectors $\bu^{\star}_{1},\cdots,\bu^{\star}_{n}$,
and let $\BA$ have eigenvalues $\widehat{\lambda}_{1}\geq\cdots\geq\widehat{\lambda}_{n}$
with orthonormal eigenvectors $\widehat{\bu}_{1},\cdots,\widehat{\bu}_{n}$. Denote the corresponding top-$k$ eigenvector matrices by
$\BU^{\star}_{k}=[\bu^{\star}_{1},\cdots,\bu^{\star}_{k}]$
and $\widehat{\BU}_{k}=[\widehat{\bu}_{1},\cdots,\widehat{\bu}_{k}]$, satisfying $\BU^{\star\top}_k\BU^{\star}_k =\widehat{\BU}_{k}^{\top}\widehat{\BU}_{k} = \I_k$. If $1\leq k<n$ and $\delta:=\lambda^{\star}_{k}-\widehat{\lambda}_{k+1}>0$, then for any unitarily invariant norm $\oinorm{\cdot}$, it holds that 
\begin{align}
\oinorm{\sin\Theta(\widehat{\BU}_{k},\BU^{\star}_k)} := \oinorm{(\I_{n} - \BU^{\star}_k\BU^{\star\top}_k)\widehat{\BU}_{k}}
&\leq
\frac{\oinorm{\BDelta\BU^{\star}_k}}{\delta}.
\end{align}
\end{theorem}

\begin{lemma}[{Perturbation of the polar factor, \cite[Theorem~1]{L95}}]\label{lem:lip}
For two $d\times d$ invertible matrices $\BX$ and $\BY$, it holds that
\begin{align*}
\|\PP(\BX)  - \PP(\BY)\| & \leq \frac{2 \|\BX - \BY\|}{\sigma_{\min}(\BX)+ \sigma_{\min}(\BY)}.
\end{align*}

\end{lemma}

\begin{theorem}[{Gaussian matrices with a variance profile, \cite[Theorem 1.1]{BvH16}}]\label{thm:bvh}
Let $\BDelta\in\RR^{n\times n}$ be symmetric with entries $\Delta_{ij}=\tau_{ij}g_{ij}$ for $i\geq j$,
where $\{g_{ij}:i\geq j\}$ are i.i.d.~$\mathcal{N}(0,1)$ and $\tau_{ij}=\tau_{ji}\geq0$ are
given scalars. Define
\[
\tau_{\infty}^2:=\max_{1\leq i\leq n}\sum_{j=1}^{n}\tau_{ij}^{2},
\qquad
\tau_{\max}:=\max_{1\leq i,j\leq n}\tau_{ij}.
\]
Then, for any $0<\eps\leq\frac{1}{2}$,
\[
\E\|\BDelta\| \leq (1+\eps)\Big(2\tau_{\infty}
+\frac{6 \tau_{\max}\sqrt{\log n}}{\sqrt{\log(1+\eps)}}\Big).
\]
\end{theorem}

\begin{theorem}[{Gaussian concentration, \cite[Theorem 5.2.2]{Ver18}}]\label{thm:gauss-conc}
Let $\bg\sim\mathcal{N}(0 ,\I_{d})$ and let $f:\RR^{d}\to\RR$ be $L$-Lipschitz with
respect to the Euclidean norm, i.e., $|f(\bx)-f(\by)|\leq L \|\bx-\by\|$ for all
$\bx,\by\in\RR^{d}$. Then
\[
\left\|f(\bg)-\E f(\bg)\right\|_{\psi_{2}} \lesssim L,
\]
where $\|Z\|_{\psi_{2}}:=\inf\left\{t>0:\E e^{Z^{2}/t^{2}}\leq2\right\}$ denotes the
sub-Gaussian norm.
\end{theorem}

\begin{lemma}[Spectral norm of the variance-profile noise]\label{lem:profile-noise}
Let $\BDelta\in\RR^{n\times n}$ be symmetric with independent entries
$\Delta_{ij}\sim\mathcal{N}(0,\tau_{ij}^{2})$ for $i\geq j$, where $\tau_{ij}=\tau_{ji}\geq0$.
Define
\[
\tau_{\infty}^2:=\max_{1\leq i\leq n}\sum_{j=1}^{n}\tau_{ij}^{2},
\qquad
\tau_{\max}:=\max_{1\leq i,j\leq n}\tau_{ij}.
\]
Then with probability at least $1-n^{-2}$, it holds that
\begin{equation}\label{eq:profile-noise-norm}
\|\BDelta\| \lesssim \tau_{\infty}+\tau_{\max}\sqrt{\log n}.
\end{equation}
Likewise, if $\BDelta\in\RR^{m\times n}$ has independent entries $\Delta_{ij}\sim\mathcal{N}(0,\tau_{ij}^{2})$, where $\tau_{ij}\geq 0$, $\tau_{\max}:=\max_{1\leq i\leq m, 1\leq j\leq n}\tau_{ij}$, and
\[
\tau_{\infty}^2:=\max\left\{\max_{1\leq i\leq m}\sum_{j=1}^{n}\tau_{ij}^{2}, 
\max_{1\leq j\leq n}\sum_{i=1}^{m}\tau_{ij}^{2}\right\},
\]
then with probability at least $1-(m+n)^{-2}$, it holds that
\begin{equation}\label{eq:profile-noise-norm-rect}
\|\BDelta\| \lesssim \tau_{\infty}+\tau_{\max}\sqrt{\log(m+n)}.
\end{equation}
\end{lemma}

\begin{proof}[\bf Proof of Lemma~\ref{lem:profile-noise}]
We first prove the symmetric case. We write $\BDelta=\BDelta(\bg)$ with $\bg=(g_{ij})_{i\geq j}$ standard Gaussian and $\Delta_{ij}=\tau_{ij}g_{ij}$ for $i\geq j$. By Theorem~\ref{thm:bvh} (\cite[Theorem 1.1]{BvH16}) with $\eps=\frac{1}{4}$,
\[
\E\|\BDelta\| \leq \frac{5}{4}\Big(2\tau_{\infty}
+\frac{6}{\sqrt{\log(5/4)}} \tau_{\max}\sqrt{\log n}\Big)
 \leq \frac{5}{2}\tau_{\infty}+16 \tau_{\max}\sqrt{\log n}.
\]
Moreover, $\bg\mapsto\|\BDelta(\bg)\|$ is Lipschitz with constant
$\sqrt{2} \tau_{\max}$ with respect to the Euclidean norm. Indeed, the map
$\bg\mapsto\BDelta(\bg)$ is linear, so for any $\bg,\bg'$ the reverse triangle inequality
gives
\[
\Big|\|\BDelta(\bg)\|-\|\BDelta(\bg')\|\Big|
\leq\left\|\BDelta(\bg)-\BDelta(\bg')\right\|
=\left\|\BDelta(\bg-\bg')\right\|.
\]
Bounding the spectral norm by the Frobenius norm, we obtain
\[
\begin{aligned}
\left\|\BDelta(\bg-\bg')\right\|
&\leq\left\|\BDelta(\bg-\bg')\right\|_F
=\Big(\sum_{i>j}2\tau_{ij}^{2}(g_{ij}-g'_{ij})^{2}
+\sum_{i}\tau_{ii}^{2}(g_{ii}-g'_{ii})^{2}\Big)^{1/2}\\
&\leq\sqrt{2} \tau_{\max} \|\bg-\bg'\|.
\end{aligned}
\]
Thus Theorem~\ref{thm:gauss-conc} with $L=\sqrt{2} \tau_{\max}$ gives $\left\| \|\BDelta\|-\E\|\BDelta\| \right\|_{\psi_{2}}\lesssim \tau_{\max}$, and hence by Markov's inequality
\[
\Pr\Big(\|\BDelta\|\geq\E\|\BDelta\|+t\Big)\leq 2e^{-ct^{2}/\tau_{\max}^{2}}
\] 
for all $t\geq0$ and an absolute constant $c>0$, when $\tau_{\max}>0$. If $\tau_{\max}=0$, the result is immediate. Choosing $t \asymp\tau_{\max}\sqrt{\log n}$ with a sufficiently large absolute constant makes this probability at most $n^{-2}$. Combining this with the expectation bound proves~\eqref{eq:profile-noise-norm}.

For the rectangular case, consider the augmented matrix
\[
\widetilde{\BDelta}:=\begin{pmatrix}0 &\BDelta\\ \BDelta^{\top}&0 \end{pmatrix}
\in\RR^{(m+n)\times(m+n)},
\]
which is symmetric with independent entries above the diagonal: the off-diagonal block consists of the $mn$ independent entries of $\BDelta$, and the two diagonal
blocks vanish, corresponding to the degenerate choice $\tau_{ij}=0$ there. Since $\widetilde{\BDelta}^{2}=\diag(\BDelta\BDelta^{\top},\BDelta^{\top}\BDelta)$, it
holds that $\left\|\widetilde{\BDelta}\right\|=\left\|\BDelta\right\|$. The row variance sums of $\widetilde{\BDelta}$ equal the row variance sums $\sum_{j=1}^{n}\tau_{ij}^{2}$ of $\BDelta$
for the first $m$ rows and the column variance sums $\sum_{i=1}^{m}\tau_{ij}^{2}$ for the last $n$ rows, so its profile parameters are $\tau_{\infty}^2$ and $\tau_{\max}$. Applying the symmetric case to $\widetilde{\BDelta}$ with $n$ replaced by $m+n$ proves~\eqref{eq:profile-noise-norm-rect}.
\end{proof}

\section*{Use of AI-assisted tools}
This work was initiated in April 2025 after the authors finished the work~\cite{ZL25}. ChatGPT 6.2 and 6.3 (OpenAI) assisted with editing the manuscript and with checking and revising parts of the mathematical exposition and proofs. The authors are fully responsible for the correctness of the argument and results.

\bibliographystyle{abbrv}

\clearpage

\end{document}